\documentclass[twoside,phd]{iitkgp}

\usepackage[utf8]{inputenc} 
\usepackage[T1]{fontenc}   

\usepackage{graphicx}
\usepackage{paralist, tabularx}
\usepackage[centertags]{amsmath}
\usepackage{csquotes}
\usepackage{enumerate}
\usepackage{rotating}
\usepackage{times}
\usepackage{cite}
\usepackage[normalem]{ulem}
\usepackage[table,xcdraw]{xcolor}
\usepackage{bbold}
\usepackage{bm}
\usepackage{graphicx}
\usepackage{caption}
\usepackage{subcaption}
\usepackage{color}
\usepackage{tcolorbox}
\usepackage{multirow}
\usepackage{hhline}
\usepackage{booktabs}
\usepackage{float}
\usepackage{amsfonts,amssymb,amsthm}
\usepackage{chngcntr}
\usepackage{adjustbox}
\usepackage{hhline}
\usepackage{pifont}
\usepackage[linesnumbered,ruled]{algorithm2e}

 \usepackage{algpseudocode}
\usepackage{bbm} 
\usepackage{bigstrut}

\newtheorem{defin}{Definition}[section]
\newtheorem{lemma}{Lemma}

\newtheorem{theorem}{Result}
\newcommand{\RR}{\mathbb{R}}
\newcommand{\cD}{\mathcal{D}}
\newcommand{\cX}{\mathcal{X}}

\newcommand{\cS}{\mathcal{S}}
\newcommand{\cU}{\mathcal{U}}
\newcommand{\ind}{\mathbbm{1}}
\newcommand{\bP}{\mathbb{P}}
\newcommand{\cV}{\mathcal{V}}
\newcommand{\cN}{\mathcal{N}}
\newcommand{\cL}{\mathcal{L}}
\newcommand{\cG}{\mathcal{G}}

\DeclareMathOperator*{\argmax}{arg\,max}
\DeclareMathOperator*{\argmin}{arg\,min}

\newcommand{\bR}{\mathbb{R}}

\newcommand{\cA}{\mathcal{A}}
\newcommand{\cE}{\mathcal{E}}

\newcommand{\ARMS}{[K]}

\newcommand{\TOPM}{\cS_m^\star}

\newcommand{\EMPTOPTAU}{\mbox{$\hat{S}^{\tau_{\delta}}_m$}}
\newcommand{\EMPWORSTTAU}[1]{(\EMPTOPTAU)^c}

\newcommand{\GAP}[1]{\Delta_{#1}}

\newcommand{\EMPGAP}[3]{\hat{\Delta}_{#3}(#1, #2)}
\newcommand{\HA}[1]{\text{H}^{\varepsilon}(\mu)}

\newcommand{\mathscr}[1]{\mathcal{#1}}
\newcommand{\maxm}[1]{%
  \ifthenelse{\isempty{#1}}%
    {\overset{m}{\max}}
    {\underset{#1}{\overset{m}{\max}}\, }
}
\newcommand{\minm}[1]{%
  \ifthenelse{\isempty{#1}}%
    {\overset{m}{\min}}
    {\underset{#1}{\overset{m}{\min}}\, }
}
\newcommand{\argmaxm}[1]{%
  \ifthenelse{\isempty{#1}}%
    {\overset{m}{\argmax}}
    {\underset{#1}{\overset{m}{\argmax}}\, }
}
\newcommand{\argminm}[1]{%
  \ifthenelse{\isempty{#1}}%
    {\overset{m}{\argmin}}
    {\underset{#1}{\overset{m}{\argmin}}\, }
}
\newcommand{\maxmset}[1]{%
  \ifthenelse{\isempty{#1}}%
    {\overset{[m]}{\max}}
    {\underset{#1}{\overset{[m]}{\max}}\, }
}
\newcommand*{\colorboxed}{}
\def\colorboxed#1#{%
  \colorboxedAux{#1}%
}
\newcommand*{\colorboxedAux}[3]{%
  \begingroup
    \colorlet{cb@saved}{.}%
    \color#1{#2}%
    \boxed{%
      \color{cb@saved}%
      #3%
    }%
  \endgroup
}

\newcommand{\minmset}[1]{%
  \ifthenelse{\isempty{#1}}%
    {\overset{[m]}{\min}}
    {\underset{#1}{\overset{[m]}{\min}}\, }
}
\newcommand{\argmaxmset}[1]{%
  \ifthenelse{\isempty{#1}}%
    {\overset{[m]}{\argmax}}
    {\underset{#1}{\overset{[m]}{\argmax}}\, }
}
\newcommand{\argminmset}[1]{%
  \ifthenelse{\isempty{#1}}%
    {\overset{[m]}{\argmin}}
    {\underset{#1}{\overset{[m]}{\argmin}}\, }
}

\newcommand{\NA}[2]{N_{#1}(#2)}

\newcommand{\FREQUENTISTBETA}[1]{\sqrt{2\ln\left(\frac{1}{\delta}\right)+N\ln\left(1+\frac{(#1+1) L^2}{\lambda^2 N}\right)}+\frac{\sqrt{\lambda}}{\sigma}S}

\newcommand{\HATSIGMA}[1]{\hat{\Sigma}^{\lambda}_{#1}}

\newcommand{\EMPMU}[2]{\hat{\rho}_{#2}(#1)}

\newcommand{\aqua}{\textsc{}{AquaRat}}
\newcommand{\tab}{\textsc{}{TabMWP}}
\newcommand{\strat}{\textsc{}{StrategyQA}}
\newcommand{\fin}{\textsc{}{FinQA}}
\newcommand{\gsm}{\textsc{}{GSM8K}}

\usepackage{color}

\usepackage{soul}
\setul{}{1pt}
\usepackage{epigraph}

\epigraphsize{\small}
\usepackage{etoolbox}
\makeatletter
\patchcmd{\epigraph}{\@epitext{#1}}{\itshape\@epitext{#1}}{}{}
\makeatother

\usepackage{lscape}
\usepackage[bottom]{footmisc}
\usepackage[titletoc]{appendix}
\newcolumntype{P}[1]{>{\centering\arraybackslash}p{#1}}
\newcolumntype{M}[1]{>{\centering\arraybackslash}m{#1}}

\usepackage{fancyhdr}
  \renewcommand{\chaptermark}[1]{\markboth{\chaptername \ \thechapter \ \ #1}{}}

\DeclareCaptionFormat{suggested}{\singlespace \textbf{#1}\textbf{#2}#3 \doublespace}
\let\markeverypar\everypar
\newtoks\everypar
\everypar\markeverypar
\markeverypar{\the\everypar\looseness=-1\relax}

\usepackage{cite}

\usepackage{makeidx}
\makeindex

\usepackage[hyphens]{url}
\usepackage[bookmarksnumbered,pdfpagelabels=true,plainpages=false,colorlinks=true,
            linkcolor=black,citecolor=black,urlcolor=blue]{hyperref}

\usepackage{comment}
\usepackage{tikz}
\usepackage{tikz-cd}

\usepackage{moresize}

\usepackage{color}
\definecolor{blue}{RGB}{17,220,247}
\definecolor{purple}{RGB}{163,115,250}
\definecolor{caribbeangreen}{rgb}{0.0, 0.8, 0.6}

\definecolor{GREEN}{RGB}{84,130,53}
\newcommand{\colorit}{\cellcolor{green!15}}
\newcommand{\coloritt}{\cellcolor{orange!15}}
\newcommand{\colorg}{\cellcolor{gray!15}}

\usepackage{soul}

\newcommand{\ecaimodel}{\texttt{DataDefense}}
\newcommand{\tmlrmodel}{\texttt{HBGTS-B}}
\newcommand{\emnlpmodel}{\texttt{EXPLORA}}
\newcommand{\icmlmodel}{\texttt{CASE}}
\newcommand{\search}{\texttt{HBGS}}
\newcommand{\searchb}{\texttt{HBGS-B}}
\newcommand{\tree}{\texttt{HBGTS}}
\newcommand{\treeb}{\texttt{HBGTS-B}}
\newcommand{\fpomp}{\texttt{FP-OMP}}
\newcommand{\fpback}{\texttt{FP-Backward}}
\newcommand{\selfcon}{\textsc{sc}}
\newcommand{\up}[1]{\tiny ($\textcolor{green}{\blacktriangle}#1\%)$}
\newcommand{\knn}{\textsc{knn}}
\newcommand{\mmr}{\textsc{mmr}}
\newcommand{\emnlpmodelshort}{\textsc{exp}}

\newcommand{\llamaseven}{\textsc{Llama-2-7B}}
\newcommand{\mistral}{\textsc{Mistral-7B}}

\usepackage{pgfplots}
\pgfplotsset{compat=1.15}
\usepgfplotslibrary{
  statistics,
  colorbrewer,
  groupplots,
}
\usetikzlibrary{
  patterns,
  shapes.geometric,
  decorations.text,
  matrix,
  fit,
  backgrounds,
  positioning,
}
\tikzset{
  fignode/.style={
    outer sep=0.25em,
  }
}
\tikzset{
  framedfignode/.style={
    outer sep=0.25em,
    inner sep=0.5em,
    rounded corners,
    draw,
  }
}
\colorlet{plotColorNeutral}{gray}
\definecolor{plotColor1}{HTML}{f61a1c}
\definecolor{plotColor2}{HTML}{377eb8}
\definecolor{plotColor3}{HTML}{4daf4a}
\definecolor{plotColor4}{HTML}{984ea3}
\definecolor{plotColor5}{HTML}{FFFFCB}
\definecolor{plotColor6}{HTML}{1e90ff}
\colorlet{plotColorNeutral*}{plotColorNeutral!40}
\colorlet{plotColor1*}{plotColor1!60}
\colorlet{plotColor2*}{plotColor2!60}
\colorlet{plotColor3*}{plotColor3!60}
\colorlet{plotColor4*}{plotColor4!60}
\colorlet{plotColor5*}{plotColor5!60}
\colorlet{plotColor6*}{plotColor6!60}
\pgfplotsset{
    colormap={greenred}{HTML=(4daf4a) HTML=(e41a1c)},
    colormap={redgreen}{HTML=(e41a1c) HTML=(4daf4a)}
}

  \Year{2026}
  \Month{May}
  \Author{\textbf{Kiran Purohit}}
  \degree{Doctor of Philosophy}
  \TitleTop{\textbf{Subset Selection Techniques}}
  \TitleBottom{\textbf{for Robust and Efficient Machine Learning}}

\Advisor{Dr. Sourangshu Bhattacharya}

\Approval{
\singlespace
\hspace{9cm}
Date:\hspace{.8cm}$06 \ / \ 05 \ / \ 26$  \\  \\
Certified that the thesis entitled {\bf ``Subset Selection Techniques for Robust and Efficient Machine Learning''} 
submitted by Kiran Purohit to the Indian Institute
of Technology, Kharagpur, for the award of the degree of Doctor of Philosophy
has been accepted by the external examiners and that the student has successfully
defended the thesis in the viva-voce examination held today.

\vspace{0.5in}

\vspace{1in}
\noindent
(Member of DSC)~~~~~\hfill(Member of DSC)~~~~~\hfill(Member of DSC)

\noindent
Mainak Mondal~~~~~\hfill Abir Das~~~~~\hfill  Debdoot Sheet~~~~~\hfill

\vspace{0.3in}
\vspace{0.7in}
\noindent
(Supervisor)

\noindent
Sourangshu Bhattacharya

\vspace{0.3in}

\vspace{0.7in}
\noindent
(External Examiner)\hspace{2cm}(Chairman)\hfill ~~~~~~~

\hspace{-0.7cm} C. V. Jawahar  \hspace{2.9cm} Soumya Kanti Ghosh~~~~~\hfill

}

\Certificate{

\noindent%
{\em This is to certify that the thesis entitled} {\bf {\em``Subset Selection Techniques for Robust and Efficient Machine Learning''}}, {\em submitted by Kiran Purohit to the Indian Institute of Technology, 
Kharagpur, for the partial fulfillment of the award of the degree of Doctor of Philosophy in Computer Science and Engineering, is a record of bona fide research work carried out by her under my supervision and guidance.}
{\em The thesis in my opinion, is worthy of consideration for the award of the degree of Doctor of Philosophy in 
accordance with the regulations of the Institute. To the best of my knowledge, the results embodied in this thesis 
have not been submitted to any other University or Institute for the award of any other Degree or Diploma.} 

\signaturebox{Sourangshu Bhattacharya\\ Associate Professor\\ Department of Computer \\Science and Engineering,\\ IIT Kharagpur}

\datebox{ 06 / 05 / 26}
}

\Declaration{
\noindent
I certify that
\begin{enumerate}

\item[a.]   the work contained in this thesis is original and has been done by me under the guidance of my supervisor.
\item[b.]   the work has not been submitted to any other Institute for any degree or diploma.
\item[c.]  I have followed the guidelines provided by the Institute in preparing the \mbox{thesis}.
\item[d.]   I have conformed to the norms and guidelines given in the Ethical Code of Conduct of the Institute.
\item[e.]   whenever I have used materials (data, theoretical analysis, figures, and text) from other sources, I have given due credit to them by citing them in the text of the thesis and giving their details in the references. Further, I have taken permission from the copyright owners of the sources, whenever necessary.

\end{enumerate}

\vspace{0.6in}

\hfill Kiran Purohit ~ ~ ~
}

\Acknowledgments{
	\color{black}
I would like to express my heartfelt gratitude to my supervisor, Dr. Souranghu Bhattacharya, for his unwavering support and invaluable guidance throughout my doctoral journey. His mentorship went far beyond academic oversight; he gave me the freedom to pursue research problems of my own choosing and supported me unconditionally at every step. His constant encouragement and belief in my abilities were instrumental in helping me reach this academic milestone.

I am deeply thankful to my external collaborators, Dr. Santu Rana, Dr. Avishek Anand, and Dr. Venktesh V, for their insightful suggestions and enriching discussions. Our brainstorming sessions greatly contributed to the development of my research ideas and played a significant role in shaping this thesis.

I extend my sincere thanks to the members of my Doctoral Scrutiny Committee (DSC), Prof. Soumya Kanti Ghosh, Dr. Mainak Mondal, Dr. Abir Das, and Dr. Debdoot Sheet, for their constructive feedback and thoughtful suggestions.

I am grateful to Prof Niloy Ganguly for his support and for guiding me to always see the bigger picture. I thank the administrative and technical staff of the CSE department for their timely assistance and support. A special mention to Hoimonti di, whose warmth and kindness made IIT Kharagpur feel like a home away from home.

The friendships I formed during this journey have been among its most cherished aspects. I am especially thankful to Owais, my first friend at IIT Kharagpur, who stood by me through thick and thin. To Soumyadeep, I extend my gratitude for guiding me through the administrative hurdles of conference travels.
Bishal has been a wonderful companion for both technical discussions and organizing our regular table tennis games, which provided much-needed breaks. Anurag’s resilience, dedication, and constant motivation have been a true source of inspiration. His thoughtfulness and support made the ups and downs of PhD life more manageable.
Punyajoy has been a tremendous motivator with his incredible academic achievements, and Abhilash’s cheerful and fun-loving nature brought joy to our group.

I am also indebted to my seniors, Soumi di, Abhisek da, Rajdeep da, and many others, for their guidance and continued support throughout this journey.

To my peers, Kishalay da, Paramita Koley di, Soham, Shounak, Subhendhu da, Ankan, Sugandh, Sayantan, Owais, Deepak, Purnima, Chandan, Nishkal, thank you for the shared experiences that enriched both my personal and academic growth. 

Finally, I dedicate this thesis to those who have been my constant anchors in life, my family. My brother, Kailash, has been my confidante and source of encouragement, always offering a listening ear and uplifting words. My parents, Mrs. Shashi Purohit and Mr. J. K. Purohit, have been my pillars of strength, supporting me with their unwavering love and blessing me with everything I needed to succeed. Whatever I have achieved is a reflection of their parenting, sacrifices, and faith in me. No words can truly express the depth of my gratitude to them.

 \medskip

\vspace{1 in} 
\noindent
 Kiran Purohit\\
IIT Kharagpur, India\\

}

\Biography {

\noindent Kiran Purohit received her B.Tech degree in 2017 from the Department of Computer Science and Engineering at the Uttarakhand Technical University, Uttarakhand. She then joined the National Institute of Technology, Durgapur, West Bengal, to pursue her M.Tech Degree in Computer Science and Engineering and completed it in 2020. In September 2020, she started pursuing her PhD at the Department of Computer Science and Engineering, Indian Institute of Technology Kharagpur. Her research interests lie in developing methods for enhancing the efficiency and robustness of deep learning models.

\singlespace
\begin{center}
	\vspace{0.3cm}
	{\bfseries {\large Publications from the Thesis}}
	\vspace{0.3cm}
\end{center}

\thispagestyle{empty}

\begin{enumerate}

    \item {\bf Kiran Purohit}, Soumi Das, Sourangshu Bhattacharya, Santu Rana. "A Data-Driven Defense against Edge-case Model Poisoning Attacks on Federated Learning". European Conference on Artificial Intelligence (ECAI) 2024.

    \item {\bf Kiran Purohit}, Anurag Parvathgari, Soumi Das, Sourangshu Bhattacharya. "Accurate and Efficient Channel Pruning via Orthogonal Matching Pursuit". International Conference on AI-ML Systems (AIMLSystems) 2022.

    \item {\bf Kiran Purohit}, Anurag Parvathgari, Sourangshu Bhattacharya. "A Greedy Hierarchical Approach to Whole-Network Filter-Pruning in CNNs". Transactions on Machine Learning Research (TMLR) 2024.

    \item {\bf Kiran Purohit}, Venktesh V, Raghuram Devalla, Krishna Yerragorla, Sourangshu Bhattacharya, Avishek Anand. "EXPLORA: Efficient Exemplar Subset Selection for Complex Reasoning". Empirical Methods in Natural Language Processing (EMNLP) 2024.
    
    \item {\bf Kiran Purohit}*, Venktesh V*, Sourangshu Bhattacharya, Avishek Anand. "Sample Efficient Demonstration Selection for In-Context Learning". International Conference on Machine Learning (ICML) 2025.
		
\end{enumerate}

}

\Abstract{
\color{black}

As machine learning systems scale in terms of data volume and model complexity, there is a growing need for methods that enhance efficiency, explainability, and robustness. We explore subset selection as a principled approach to address these challenges across diverse applications. Our objective is to identify representative elements, from data or model components, that maintain task performance, reduce resource consumption, and eliminate harmful or redundant elements that may degrade the model's performance. By focusing on core subsets within data or model structures, we aim to build efficient and resilient systems for real-world, large-scale applications.

Specifically, in the first work of this thesis, we focus on a subset-selection-based defense mechanism to enhance the security of Federated Learning (FL) systems, which are vulnerable to model poisoning attacks—particularly edge-case attacks that are difficult to detect. We propose \ecaimodel{}, which leverages a small external defense dataset to jointly learn a poisoned data detector and a client importance model, iteratively refining both through alternating minimization during FL rounds. This approach substantially reduces attack success rates while preserving model utility.

Our second work addresses subset selection for efficient whole-network pruning in deep convolutional neural networks (CNNs), aiming for efficient deployment on resource-constrained devices. We propose a two-level hierarchical pruning framework (\tmlrmodel{}) that removes redundant filters through sparse approximation of filter weights. At the lower level, we design efficient filter selection algorithms based on orthogonal matching pursuit or backward pruning. At the higher level, we greedily select layers for pruning using strategies that minimize classification loss. This approach achieves substantial model compression while preserving performance.

In our third work, we focus on exemplar subset selection for in-context learning (ICL) with large language models (LLMs), where performance critically depends on the quality of exemplars. We propose \emnlpmodel{}, a static exemplar subset selection method tailored to complex reasoning tasks. \emnlpmodel{} explores the exemplar space to learn a parameterized scoring function, enabling efficient evaluation and selection of exemplar subsets. This approach yields exemplars that generalize well across test examples while reducing inference latency.

Finally, our fourth contribution reformulates exemplar subset selection as a top-$m$ best arms identification problem under a stochastic linear bandit framework. We introduce \icmlmodel{} (Challenger Arm Sampling for Exemplar selection), a sample-efficient algorithm that selectively explores promising exemplar subsets while maintaining a dynamic shortlist of challengers. By leveraging a linear scoring function over subsets, \icmlmodel{} significantly reduces the number of LLM evaluations required to identify optimal exemplars.

By addressing these challenges, this research advances the development of robust, efficient, and scalable machine learning systems through principled subset selection. The proposed methods hold broad applicability across diverse domains including federated learning, edge deployment of deep models, and large language model reasoning, paving the way for trustworthy and computationally efficient machine learning systems in real-world, resource-constrained, and adversarial environments.
\color{black}

\vspace{3 mm}
}

\fussy

\begin{document}

 \frontmatter


\makepreliminarypages

\singlespace

 \tableofcontents
 \clearemptydoublepage

%

 \listoffigures
 \clearemptydoublepage

 \listoftables
 \clearemptydoublepage


 \onehalfspace

\mainmatter
\addtolength{\parskip}{0.7\baselineskip}

\abovedisplayskip=13pt
\belowdisplayskip=13pt

\clearemptydoublepage
\chapter{\textcolor{black}{Introduction}}


Machine learning, 
has driven significant advancements in recent years, enabling models to learn from data and improve their performance without explicit task-specific programming. Despite these advances, the sheer scale of modern datasets and model architectures often impose prohibitive computational, memory, and communication costs. 
Subset selection is a family of techniques designed to identify a small yet representative subset from a larger pool, providing an effective solution to problems of efficiency and redundancy.
For instance, selecting representative training examples, known as "coresets", can significantly reduce training time while maintaining model accuracy \cite{bachem2017practical, feldman2011scalable, feldman2010coresets}. Selecting the most informative input features helps reduce the dimensionality of the data, leading to simpler models 
and improve interpretability \cite{guyon2003introduction}. Similarly, removing redundant parameters or neurons in neural networks yields lightweight models that are more efficient and suitable for deployment on resource-constrained edge devices \cite{han2015deep}. Subset selection strategies not only accelerate training and inference but can also enhance robustness to noise and adversarial perturbations \cite{mirzasoleiman2020robustcoresets, killamsetty2021glister}.

Various coreset techniques are used for subset selection, such as sparse approximation methods like Orthogonal Matching Pursuit (OMP) \cite{tropp2007signal,cai2011orthogonal}, multi-armed bandits, and submodular optimization \cite{buchbinder2014submodular, lin2009graph}.    
Sparse approximation methods formulate subset selection as finding a sparse weight vector over the dataset, such that only a few samples receive non-zero weights. Orthogonal Matching Pursuit (OMP) is a greedy sparse approximation algorithm that iteratively selects the sample most correlated with the current residual and updates the residual to be orthogonal to all previously selected samples, repeating until the desired sparsity level (subset size) is reached.
In the multi-armed bandit setting, subset selection is framed as the top-$m$ arms identification problem, aiming to select $m$ of the best-performing arms. It has been studied in both fixed-confidence \cite{LUCB} and fixed-budget settings \cite{pmlr-v28-bubeck13}. In the fixed-confidence setting, the objective is to ensure that the error probability in identifying the top-$m$ arms remains below a predefined threshold. Adaptive sampling algorithms such as UGapE \cite{UgapE} and LUCB \cite{LUCB}, as well as uniform sampling strategies \cite{pmlr-v30-Kaufmann13, pmlr-v54-chen17a}, have been explored for this setting, though they are inefficient in terms of sample complexity. GIFA \cite{reda2021top} is the first unified framework for efficient top-$m$ arm identification with low sample complexity.
Submodular optimization for subset selection, relies on set functions with diminishing returns properties—meaning the gain from adding a new sample to a larger subset decreases or remains the same over time. Greedy algorithms are often used to approximate optimal subsets using feature-based functions \cite{wei2014submodular} or graph-cut-based functions \cite{lin2009graph}. Facility location problems from the operations research literature are also closely related, where the goal is to select a subset of representative points (facilities) that efficiently cover the data (demand) while minimizing cost \cite{iyer2013submodular}.

In this thesis, we investigate subset selection methods for achieving robust and efficient machine learning across three important application domains --
(1) Defense against model-poisoning attacks in federated learning, where selecting trustworthy client updates can significantly mitigate malicious updates;
(2) Filter-pruning for efficient convolutional neural networks, aiming to identify and discard redundant filters without sacrificing accuracy;
and (3) Demonstration/exemplar selection for complex reasoning.

The choice of problems is guided by settings where subset selection is expected to have the greatest impact, particularly in scenarios involving large-scale datasets and significant computational cost, where selection directly affects robustness, efficiency, and overall resource usage. Such settings naturally provide substantial room for improving efficiency without compromising performance. We also aimed to cover diverse learning settings to demonstrate the generality of subset selection, and structured the chapters accordingly. Additionally, we focus on tasks where the benefits of subset selection can be clearly and quantitatively evaluated, ensuring that the impact of the proposed methods is transparent and measurable.

\chaptermark{\textcolor{black}{Introduction}}
\label{chap:introduction}
\color{black}
\section{Challenges and Motivation}\label{sec:motivationThesis}
In this section, we explore the challenges that motivate our investigation into subset selection as a fundamental tool for building robust and efficient machine learning systems. As modern machine learning models grow in scale and deployment settings become more dynamic and adversarial, there is a growing need to optimize not only for performance, but also for computational efficiency, resource constraints, and robustness to harmful inputs. Large datasets and overparameterized models often contain redundant or even detrimental elements, such as mislabeled, irrelevant, or adversarial examples, that can degrade model performance, increase training time, and pose risks in safety-critical applications.


This motivates us to explore subset selection, the task of identifying a small but representative subset of data points or model parameters, as a principled and scalable alternative. By selecting only the most informative or trustworthy elements, subset selection enables efficient learning, improves interpretability, and guards against adversarial influence. Across the different domains studied in this thesis, defense against attacks on federated learning, filter-pruning in convolutional network pruning, and exemplar selection for complex reasoning, we examine how this core idea can be adapted and applied to address the diverse challenges of modern machine learning.

\noindent \textbf{Defense against attacks on Federated Learning.}
Federated Learning (FL) \cite{mcmahan2017communication} enables multiple clients to collaboratively build a \textit{global model} without compromising the privacy of their training data. However, the global model is vulnerable to model poisoning attacks \cite{bagdasaryan2020backdoor} where some clients may send malicious updates to the central server to compromise the global model. While a range of defenses have been proposed against untargeted or Byzantine attacks \cite{blanchard2017machine}, targeted model poisoning attacks, such as backdoor and edge-case attacks \cite{bagdasaryan2020backdoor, wang2020attack}, remain particularly challenging. These attacks aim to manipulate model predictions on a small, specific subset of inputs, often without affecting overall accuracy, making them difficult to detect using existing aggregation-based defenses \cite{pillutla2019robust, wang2020attack, panda2022sparsefed, blanchard2017machine}.

A key limitation of current defenses is their lack of knowledge about the attack target, which is crucial for identifying and mitigating such subtle attacks. Notably, edge-case attacks target rare or semantically narrow input regions and often go undetected by defenses like RFA \cite{pillutla2019robust} or Krum \cite{blanchard2017machine}. These methods operate under the assumption that malicious updates deviate significantly in norm or direction from the benign updates, an assumption that fails under stealthy, targeted attacks.

Subset selection can be applied to both distinguish clean from poisoned examples within a given input space and to identify malicious clients among benign ones, with these two objectives jointly learned to improve robustness against hard-to-detect edge-case attacks within a unified defense framework.

\noindent \textbf{Pruning in Convolutional Neural Networks.}
Modern convolutional neural networks (CNNs) have achieved remarkable performance across a wide range of tasks but at the cost of significant computational and memory overhead. This creates challenges when deploying these models on resource-constrained platforms such as mobile devices or embedded systems. Filter pruning (FP) has emerged as a promising technique for compressing deep models by removing redundant filters \cite{luo2017thinet, he2023structured}. While early approaches have explored layer-wise pruning \cite{luo2017thinet} with uniform filter reduction per layer, more recent whole-network pruning (WNP) strategies offer greater flexibility by allowing different pruning levels across layers \cite{molchanov2019importance, he2020learning}.

However, a major challenge in WNP lies in determining how much to prune from each layer in a way that maintains model accuracy. Several existing methods attempt to estimate the layer-wise pruning fractions through heuristics, thresholding, or by explicitly evaluating the loss drop due to pruning a single layer. These approaches, however, often fail to consider the interdependence between layers, where pruning one layer may impact the performance of another. Moreover, loss-based influence estimation techniques, such as those based on Taylor-series expansions \cite{molchanov2019importance}, are typically computationally expensive, requiring full passes over large training datasets and thereby limiting their practicality on large-scale models. Recent efforts using approximate pruning criteria (e.g., Gumbel-softmax sampling) \cite{he2020learning} offer improved scalability but can introduce estimation inaccuracies that hurt model performance. Thus, there remains a strong need for efficient and accurate WNP techniques that can directly optimize the training data loss, while scaling to large models and maintaining competitive accuracy.

Subset selection can be employed to design efficient whole-network pruning strategies for convolutional neural networks by selecting both layers and filters that contribute most to the model’s performance. At the layer level, it can guide which layers to prune, while at the filter level, it can be formulated as a sparse approximation problem to identify and remove redundant filters based on their replaceability. Such hierarchical subset selection enables effective compression while maintaining accuracy, offering a practical solution for large-scale CNNs.

\noindent \textbf{Exemplar selection for In-Context Learning.}
In-context learning (ICL) using chain-of-thought (CoT) prompting has emerged as a powerful strategy for solving complex reasoning tasks by including stepwise rationales in the prompts \cite{wei2023chainofthought}. However, a key challenge lies in the manual and non-scalable nature of exemplar selection, which demands considerable human effort to curate effective input-rationale-output triplets known as exemplars \cite{zhao2021calibrate}. To overcome this, prior work has proposed both static and dynamic methods for automatic exemplar selection \cite{ye2023compositional,lu-etal-2022-fantastically}. However, dynamic methods introduce significant computational overhead at inference time due to query-specific selection. Static methods, while more efficient at runtime, often overlook interactions between exemplars in the selected set and typically rely on large numbers of expensive large language model (LLM) calls during the selection process.

Subset selection can be used to efficiently choose high-quality exemplars for large language model reasoning by directly scoring and selecting subsets that work well together, while minimizing inference calls. By accounting for the combined effectiveness of examples, such methods enable scalable and interaction-aware selection without incurring excessive computational costs.

\noindent \textbf{Bandit-Based Strategies for Exemplar Selection.}
While \emnlpmodel{} reduces LLM inference calls by approximating the loss for a given exemplar subset using a scoring function, it still incurs relatively high computational cost due to heuristic contrastive learning based exploration scheme over large search spaces. Subset selection can be applied to efficiently identify the top-$m$ exemplar subsets for complex reasoning tasks by framing the problem as a stochastic linear bandit. Through selective exploration, it narrows the search space, reduces sample complexity, and enables faster, more effective prompting.

\noindent \textbf{Comparison of these subset selection techniques.}
From an algorithmic sense, the subset selection techniques in the thesis fall into a few related classes based on their formulation and objectives. DataDefense (Chapter 3) uses adaptive scoring/ranking through alternating minimization for robustness. The pruning methods in Chapter 4 (e.g., HBGTS) are based on greedy hierarchical sparse approximation. EXPLORA (Chapter 5) follows a surrogate-based sampling approach, while CASE (Chapter 6) is grounded in stochastic linear bandits for top-$m$ arm identification.

DataDefense prioritizes adaptivity and robustness. Sparse approximation methods (e.g., pruning) are more principled but can be computationally expensive, while their greedy variants improve efficiency. EXPLORA is flexible and empirically efficient but lacks strong theoretical guarantees. CASE is more theoretically grounded and sample-efficient.

The choice depends on the structure of the problem. Adaptive methods when subset must be inferred online from feedback and model loss (DataDefense), sparse approximation (structured pruning) where there is a clear linear replaceability structure, surrogate-based methods for flexible search over a large combinatorial space (EXPLORA), and bandit-based methods (CASE) when sample efficiency is critical.
\color{black}
\section{Research Objectives}\label{Sec:RQs}
Considering the motivation and challenges highlighted in the preceding section, this thesis aims to achieve the following objectives:
\begin{itemize}
    \item \textbf{Subset-Selection-Based Defense for Robust Federated Learning}: Federated learning systems are increasingly vulnerable to model poisoning attacks, especially edge-case attacks that are difficult to detect. To address this, we design \ecaimodel{}, a defense mechanism that leverages subset selection to identify and mitigate poisoned contributions without compromising data privacy or global model performance.
    
    \item \textbf{Subset Selection for Efficient Whole-Network Pruning}:  Convolutional neural networks are resource-intensive, posing deployment challenges on resource constrained devices. We aim to develop whole-network pruning methods based on subset selection of filters, ensuring minimal accuracy loss while significantly reducing computational cost. Our hierarchical pruning approach \treeb{} addresses this goal.
    
    \item \textbf{Optimal Exemplar Subset Selection for In-Context Learning}: Large language models benefit from a carefully chosen subset of demonstrations / exemplars for in-context learning. Selecting exemplars that generalize across tasks and reduce inference cost is our third objective. We develop \emnlpmodel{}, which meets this objective by identifying task-representative exemplars through exploration strategies that do not rely on confidence measures.

    \item \textbf{Sample-Efficient Exemplar Subset Selection through Bandit-Based Strategies}: Identifying the best subset of exemplars from a large candidate pool is a combinatorial challenge. To mitigate this, we formulate exemplar selection as a top-$m$ best arms identification problem within a stochastic linear bandit framework. We propose \icmlmodel{}, a novel exploration strategy that maintains a shortlist of challenger subsets, reducing the sample complexity and improving selection efficiency.
    
\end{itemize}
In the next section, we will describe how the works done in this thesis achieve the research objectives stated above. 
For reference, Table~\ref{tab:research-objectives} presents the name of our approaches (that have been developed in this thesis) and the research objectives addressed by each approach.

\begin{table}[!t]
\centering

\begin{tabular}{l|cccc}\hline

{\bf Objective} & \ecaimodel{} & \treeb{} & \emnlpmodel{} & \icmlmodel{}\\

\hline 
Data-Driven Defense & \checkmark & \textendash & \textendash & \textendash\\
 
Pruning &  \textendash & $\checkmark$ & \textendash & \textendash\\
 
Exemplar Selection & \textendash  & \textendash & $\checkmark$  & $\checkmark$\\
 
\hline

\end{tabular}
\caption{The research objectives of this thesis and how they are addressed by various approaches developed in this thesis. $\checkmark$ means that the objective has been addressed by that approach.}
\label{tab:research-objectives}
\end{table}
\color{black}
\section{Contributions of the Thesis}\label{sec:contributionThesis}

In this section, we summarize the key contributions of the thesis that tackle the challenges outlined in Section ~\ref{sec:motivationThesis}.

\subsection{A Data-Driven Defense against Edge-case Model Poisoning Attacks on Federated Learning} 

The main objective of this work is to develop a subset selection based data-driven defense against model poisoning attacks on Federated Learning.
\textit{Federated Learning} (FL) \cite{mcmahan2017communication} enables multiple \textit{clients} to collaboratively build a \textit{global model} without compromising the privacy of their training data. However, the global model is vulnerable to {\it model poisoning attacks} \cite{bagdasaryan2020backdoor} where some clients may send malicious updates to the central server to compromise the global model.  
Untargeted model poisoning attacks, also known as Byzantine attacks \cite{blanchard2017machine, guerraoui2018hidden}, attempt to reduce the overall \textit{model accuracy} (MA). 
Here, we explore defenses against \textbf{targeted model poisoning attacks}, which are intended to achieve a specific objective.
One such class of targeted model poisoning attacks is \textit{backdoor attacks} \cite{bagdasaryan2020backdoor,harikumar2021scalable,wang2020attack}, which aim to achieve a particular malicious objective, such as misclassifying images of a particular class, like “airplane,” as “truck” \cite{bagdasaryan2020backdoor, li2022backdoor} at test time. 
The backdoor can be triggered by a pre-defined trigger patch in the test image \cite{harikumar2021scalable,li2022backdoor}, called the \textit{trigger-patch attack}.
Another special class of backdoor attacks are the \textit{edge-case attacks} \cite{wang2020attack}, which are proven to be hard to detect since they target only a small subset of the model's input space, which are the main subject of our study.
In many cases, however, the FL system administrator can anticipate such attacks and create synthetic poisoned examples.
Our main idea is to utilize a dataset of poisoned examples, called the \textbf{defense dataset}, to design a defense against these targeted attacks.
For instance, an attack on an FL-based object recognition model might aim to label an image of a particular politician as "Monkey" during an election. This may result in searches for the keyword ``Monkey'' showing images of that politician. 
The FL administrator could include such images in the defense dataset to pre-empt such attacks.
These possible poisoned examples can be created by a team of annotators from sources other than the FL clients, or generated using adversarial example generators \cite{yin2020dreaming}.
The defense dataset contains some marked clean examples (which are known to be not poisoned) and other unmarked examples that may or may not be poisoned. 
In this work, we propose a novel method called \ecaimodel{}, for defending against targeted model poisoning attacks. 
The central server updates the global model as a weighted average of the client models' updates. 
The client weights are computed using a \textit{client importance} model, that assigns high scores to benign clients and low scores to malicious clients.
To learn the client importance model, we utilize the \textit{defense dataset}, which is initially unmarked, with only a few examples known to be clean. Our method \ecaimodel{} jointly learns the \textit{client importance} (CI) model and a \textit{poisoned data detector} (PDD) model, which marks the examples in the defense dataset as poisoned or clean. 
To learn the poisoned data detector, we introduce a novel \textit{cost function} that compares the markings given by a PDD network, with the loss incurred by the current global model, providing an aggregate cost of the PDD network.
We jointly minimize the cost function for the PDD model and the loss for the client importance model using an alternative minimization strategy. The key contributions of our work are:
\begin{itemize}
    \item We propose a novel approach \ecaimodel{}, to detect and defend against \textit{edge-case} (hard-to-detect) backdoors in FL.

    \item We propose an alternating minimization-based approach to jointly learn the \textit{client importance} and \textit{poisoned data detector} models.

    \item  Our experiments demonstrate that \ecaimodel{} outperforms baselines with maximum of $\sim 15\%$ attack success rate (ASR), as opposed to minimum of $\sim 27\% $ ASR.

    
\end{itemize}

\subsection{A Greedy Hierarchical Approach to Whole-Network Filter-Pruning in CNNs}
Our second contribution is to use subset selection techniques for pruning deep convolutional neural networks, as they come with a huge computational cost and require large storage.
Convolutional neural networks (CNNs) have demonstrated remarkable performance across various applications, such as image classification \cite{han2015deep}, object detection \cite{redmon2016you}, and image segmentation \cite{minaee2021image}. However, the deployment of CNNs on IoT devices for computer vision tasks often encounters practical bottlenecks related to the model size and computational complexity of inference (FLOPs) \cite{goel2020survey}. 
While neural architecture search \cite{baker2016designing,zoph2016neural} and efficient model design \cite{tan2019efficientnet} can sometimes lead to highly efficient architectures, they impose substantial requirements in terms of data and computational cost, as well as research expertise.  However, pruning of pre-trained models \cite{lebedev2018speeding,  hoefler2021sparsity, vadera2022methods,  he2023structured}  provides a cheaper alternative where one can avoid re-training complicated models on large datasets. 
For CNNs, \textit{structured pruning} or \textit{filter-pruning} (FP) \cite{he2017channel, luo2017thinet, he2023structured} has emerged as a preferred alternative since it causes a reduction in computation (thus leading to power savings) as well as memory requirements without requiring special hardware or re-implementation of operations.

Filter-pruning (FP) techniques can further be classified as (1) \textit{layer-wise pruning}, which prune filters uniformly from each layer (e.g. score-propagation \cite{yu2018nisp} and error in activation reconstruction \cite{luo2017thinet}), and (2) \textit{whole-network pruning} (WNP), which prunes filters from the entire network. The WNP approach can prune different fractions of filters from each layer, hence providing higher flexibility. In this work, we propose a greedy hierarchical training data loss-based approach for whole-network filter pruning.
The iterative higher-level algorithm (called \textit{layer-selection}) evaluates all layers based on outputs from the lower-level algorithm, and greedily selects a layer to prune filters from in each iteration.
The lower-level algorithm (called \textit{filter-pruning}) prunes filters optimally for the current network configuration.
We propose two versions of the iterative layer-selection algorithm: (1) \textbf{hierarchical backward greedy search (\search)}, which selects layers based on the relative reconstruction error of the layer outputs, and (2) \textbf{hierarchical backward greedy tree search (\tree)} which selects the layers based on the error of the final classification layer outputs. 
For \textit{filter-pruning}, we formulate the problem of optimally pruning multiple filters from a layer using linear replaceability criteria as a sparse approximation problem.
We study an orthogonal matching pursuit (OMP) \cite{tropp2007signal} based algorithm, FP-OMP \cite{10.1145/3564121.3564139} for filter-pruning. Under the assumption of restricted isometry of the matrix composed of filter weights \cite{tropp2007signal}, FP-OMP selects filters whose linear combinations can represent the pruned filters with minimal error.
However, since FP-OMP follows a greedy forward selection algorithm, and is called iteratively 
to prune a small number of filters, the overall algorithm becomes computationally expensive.
To alleviate this inefficiency, we propose \textbf{\fpback} -- a backward elimination-based algorithm for solving the sparse approximation problem. A key facilitating factor towards a fast implementation of \fpback\ is the calculation of a closed-form expression for the approximation error incurred by pruning a filter. \tree\ along with \fpback\ (called \textbf{\treeb}) is an \textit{efficient} algorithm taking only 50\% of the running time of \tree\ and with performance comparable to it.

Experimental results on a variety of standard pre-trained CNN models, e.g. ResNet18, ResNet32, ResNet56, VGG16, ResNext101 on standard image classification datasets, e.g. CIFAR10, CIFAR100, Tiny-Imagenet show that models pruned with \search\ and \tree\, have higher accuracies compared to recent state-of-the-art pruning methods for similar compression levels. At higher parameter reduction ($\geq$90\%), the proposed methods outperform existing methods by $\sim 5\%$. To summarize:
\begin{enumerate}
    \item We propose a novel \textit{greedy hierarchical framework} for non-uniform pruning of filters with \textit{filter-pruning} at the lower level and \textit{layer-selection} at a higher level. 
    \item We propose a backward-elimination-based scheme, \fpback\ for filter pruning, which takes advantage of novel closed-form expression for approximation error.
    \item We propose \tree\, which uses an efficient implementation to directly optimize the classification error for layer selection.
\end{enumerate}

\subsection{EXPLORA: Efficient Exemplar Subset Selection for Complex Reasoning}

Our third contribution focuses on large
language models (LLMs) and explore how subset selection can be used to enhance their reasoning capabilities using in-context learning.
Answering complex questions that require multi-step reasoning \cite{chen2022finqa,lu2023dynamic,aqua_rat} over structured and unstructured sources is an active research area with applications in finance, law, fact-checking, and healthcare~\cite{wang2023survey,zhang2021explain}. 
Unlike fine-tuning task-specific models~\cite{chiang-chen-2019-semantically,aqua_rat,roy2016solving,cobbe2021training}, recent advances in Large Language Models (LLMs) have paved the way for new approaches that employ in-context learning (ICL) \cite{wei2023chainofthought} to solve complex reasoning problems. This approach focuses on choosing a small number of demonstration examples to be used as input prompts to LLMs.

An effective way to tackle complex reasoning problems is to use \textit{chain-of-thought} (COT) prompting, which adds \textit{hand-crafted natural language rationales} as stepwise solutions to the prompts, resulting in the triplet \texttt{(input, rationale, output)} \cite{wei2023chainofthought}. In this work, we refer to this triplet as an \textbf{exemplar}. A limitation of the COT-based method for reasoning tasks is the tedious and non-scalable manual effort required in selecting the rationales or \textit{exemplars}~\cite{lu-etal-2022-fantastically,zhao2021calibrate,chang2023data}.
To address these limitations, both static and dynamic approaches for automatic exemplar selection have been proposed~\cite{ye2023compositional,lu-etal-2022-fantastically,rubin-etal-2022-learning,complex_cot}.
Dynamic exemplar selection methods often involve additional computational costs because they select exemplars during query time, necessitating extensive query encoding and dynamic exploration of the search space. In contrast, static exemplar selection pre-selects a small subset of exemplars, which are used during LLM inference.

In this work, we propose \emnlpmodel{}, a novel \textit{static exemplar subset selection} method that selects multiple low-loss exemplar subsets. 
Multiple exemplar subsets can be used to enhance the effectiveness of static in-context learning for complex reasoning tasks.
Therefore, we model the problem of static exemplar selection for \textit{In-context Complex Reasoning} (ICCR) tasks as a novel top-$l$ \textit{exemplar subset-selection problem}. We use a linear model of similarity with validation examples for modeling the loss incurred by exemplar subsets.
We propose a novel sampling-based bandit algorithm for simultaneously estimating the parameters of the loss model and identifying the top-$l$ exemplar subsets, while incurring a low number of calls to the LLM.

We conduct extensive experiments across multiple reasoning-based QA tasks. 
Our results indicate that \emnlpmodel{} outperform both static and dynamic exemplar selection baselines by 12.24\% and 45.45\% respectively, while reducing the number of LLM calls to $\sim$ $11\%$ of the state-of-the-art~\cite{li2023finding}.
Our contributions can be summarized as follows:
\begin{itemize}
    \item We propose a novel top-$l$ exemplar-subset selection approach, \emnlpmodel{}, by approximating the loss for a given exemplar subset using a scoring function.  
    \item We introduce a novel sampling-based bandit algorithm for efficiently learning the parameters of the scoring function and estimating the top-$l$ exemplar subsets. 
    \item We demonstrate that the exemplars selected by \emnlpmodel{} on smaller LLMs can be well \textit{transferred} to larger LLMs, reducing the cost incurred by larger LLMs for exemplar selection. 
    \item We show that exemplars selected by \emnlpmodel{} are more \textit{robust} compared to baselines in task performance. 
\end{itemize}

\subsection{Sample Efficient Demonstration Selection for In-Context Learning}

Our final contribution tackles the scalability challenges in optimal
exemplar subset selection for in-context learning (ICL).
Recent studies aimed at developing theoretically grounded models for ICL \cite{zhang2023trainedtransformerslearnlinear} primarily focus on linear functions and linear transformers. 
We propose to use a linear function based on sentence similarities between the in-context examples and validation examples as the surrogate model for modeling the goodness of in-context learning.
This approach leads to a linear reward model for a multi-armed bandit-based exemplar selection, leading to the linear stochastic bandits setting \cite{abbasi2011improved}.
In this setting, our problem is posed a multiple exemplar-subset selection (MESS).

We formulate the selection of top-$m$ exemplar subsets as the problem of identification of top-$m$ arms \cite{reda2021top} in the stochastic linear bandit setting \cite{reda2021top}. 
The GIFA framework \cite{reda2021top} proposed an efficient gap-index based top-$m$ arms identification algorithm with reduced sample complexity. 
However, the computation of \textit{challenger arm} (current candidates for top-$m$ arms), requires computation of gap-indices between all currently estimated top-$m$ arms and the remaining arms.
This is impractical in our setting since each arm corresponds to a $k$-sized subset of the training exemplar set, leading to an exponential number of candidate arms.
Hence we need an algorithm that can sample arms from the candidate sets.
While some uniform sampling algorithms for top-$m$ arms identification exist, \cite{pmlr-v54-chen17a,pmlr-v30-Kaufmann13} for the general multi-arm bandit setting, to the best of our knowledge, there are no sampling-based algorithms for identification of top-$m$ arms in the stochastic linear bandits setting.

In this work, we propose \icmlmodel{} (\textbf{C}hallenger \textbf{A}rm \textbf{S}ampling for \textbf{E}xemplar Selection) where we propose a principled sampling of challenger arms to form a shortlist challenger set, pruning the space of possible candidate arms. 
Our key idea is to iteratively create a low-regret set of selected challenger arms, in addition to the current top-$m$ arms, from uniformly sampled arms.
This leads to a selective exploration-based algorithm that is \textit{sample-efficient}.
We concurrently apply the state-of-the-art gap-index-based algorithm rule for selecting top-$m$ arms out of the total exploration set. We also provide theoretical arguments to justify our novel approach of combined selective exploration and gap-index based identification of top-$m$ arms.
When applied to exemplar selection, we observe improvements in task performance of upto \textbf{
15.19\%} compared to state-of-the-art methods like LENS, competitive performance with competitive approaches like EXPLORA and reduces number of LLM calls (about \textbf{7x}) with speedup of upto \textbf{7x} when compared to state-of-the-art exemplar selection approaches. 



\color{black}
\section{Organization}\label{Sec: Organization}
The entire thesis consists of seven chapters. A brief overview of the remaining chapters are as follows:
\begin{itemize}

	\item \textbf{Chapter~\ref{chap: related}:} This chapter presents a detailed review of existing research aligned with the primary objectives of the thesis. For each objective, we examine relevant studies and position our contributions within the field. Although key ideas are revisited in subsequent chapters, this chapter serves as a foundational overview, establishing the background that supports the work carried out in this thesis.

	\item \textbf{Chapter~\ref{chap: ecai24}:} This chapter containing the first work of my thesis is titled {\it A Data-Driven Defense against Edge-case Model Poisoning Attacks on Federated Learning}. This work addresses the threat of edge-case model poisoning attacks in federated learning systems. It proposes \ecaimodel{}, a subset selection based defense mechanism that uses a small external defense dataset to detect poisoned data and identify malicious client updates. \ecaimodel{} jointly trains a poisoned data detector and a client importance model using alternating minimization, enabling robust aggregation without compromising privacy.
 
	\item \textbf{Chapter~\ref{chap: tmlr24}:} 
    This chapter containing the second work of my thesis is titled {\it A Greedy Hierarchical Approach to Whole-Network Filter-Pruning in CNNs}. This work focuses on reducing the computational burden of deep convolutional neural networks by proposing a two-level hierarchical pruning strategy (\tmlrmodel{}). The lower level performs efficient filter selection using sparse approximation, while the higher level selects optimal layers for pruning based on global criteria. This approach significantly reduces the number of parameters and computation while preserving model accuracy, enabling efficient deployment on resource-constrained devices.

	\item \textbf{Chapter~\ref{chap: emnlp24}:} 
    This chapter containing the third work of my thesis is titled {\it EXPLORA: Efficient Exemplar Subset Selection for Complex Reasoning}. This work proposes \emnlpmodel{}, an algorithm for selecting a static set of exemplars for complex reasoning tasks with large language models. \emnlpmodel{} leverages an exploration-based approach to estimate parameters of a scoring function that evaluates exemplar subsets without relying on model confidence. This enables robust, task-level exemplar selection that improves reasoning performance while keeping inference efficient.

 	\item \textbf{Chapter~\ref{chap: icml25}:} 
    This chapter portraying the final work of my thesis is titled {\it Sample Efficient Demonstration Selection for In-Context Learning}. This work formulates the exemplar subset selection problem as a top-$m$ best arms identification problem under a stochastic linear bandit setting. The proposed method, \icmlmodel{}, maintains a dynamic shortlist of challenger arms and selectively explores them to reduce the number of expensive LLM evaluations. 
 
	\item \textbf{Chapter~\ref{chap: conclusion}:} This chapter concludes the thesis. It presents a summary of the key problems addressed and the subset selection-based approaches proposed throughout the work. In addition, it outlines potential future research directions, discussing how the proposed methods can be extended or applied to broader contexts.
 
\end{itemize}
\color{black}
%
\clearemptydoublepage
\chapter{\textcolor{black}{Background Study and Literature Review}}
\chaptermark{\textcolor{black}{Background Study}}
\label{chap: related}
The introductory chapter offers an overview of the research domain, highlighting the key challenges and motivations behind our study. It establishes the foundation for the thesis by situating our work within existing literature and core concepts. Through this, we identify the critical theories that inform our approach and outline the research trajectory.

\section{Data Selection in Machine Learning}
\label{sec:background-subset-selection}
Data selection is a fundamental technique in machine learning aimed at reducing data redundancy and computational overhead by identifying representative samples (coresets) from a larger dataset. A common principle in many approaches is that data points close to each other in feature space tend to have similar properties. This allows algorithms to retain key information while discarding redundant examples. 
Several classical methods have been proposed in this direction. Determinantal Point Processes (DPPs) \cite{borodin2009determinantal, gillenwater2014expectation} and their fixed-size variant (k-DPPs) \cite{kulesza2011k} select representatives by sampling from probability distributions based on kernel similarity matrices. However, these methods are often computationally expensive due to matrix operations like eigen-decomposition. Simpler alternatives such as k-means \cite{lloyd1982least}, and k-medoids \cite{rdusseeun1987clustering} algorithms aim to find k-representatives based on pairwise dissimilarities between datapoints. Another related method is the k-center approach \cite{farahani2009facility}, which selects k samples such that the maximum distance between any datapoint and its nearest datapoint in the feature space is minimized. As this problem is NP-hard, a greedy approximation using Mixed Integer Programming was proposed in \cite{sener2018active}, which has been widely used in active learning \cite{sener2018active} and GAN training \cite{sinha2020small}.
Another line of work includes Affinity Propagation \cite{frey2005mixture, givoni2011hierarchical}, which uses pairwise similarities using message passing to select representatives. Unlike k-means, it doesn’t require specifying the number of clusters beforehand. Instead, factors like preference and damping control the number and stability of the exemplars.
Submodular optimization \cite{buchbinder2014submodular, krause2008robust, lin2009graph} has also emerged as a powerful framework for subset selection. These methods rely on set functions with diminishing returns properties, meaning the gain from adding a new sample to a larger subset decreases or remains the same over time. Greedy algorithms are often used to approximate optimal subsets using feature-based functions \cite{wei2014submodular} or graph-cut based functions \cite{lin2009graph}. 
Facility location problems from operations research literature are also closely related. Here, the goal is to select a subset of representative points (facilities) that efficiently cover the data (demand) while minimizing cost. Several approximation techniques have been proposed to handle this efficiently using the dissimilarity metric \cite{li20131, shmoys1997approximation}.

Beyond these clustering and submodular optimization-based approaches, other coreset techniques have been explored for subset selection, particularly sparse approximation and multi-armed bandits.  
Sparse approximation methods formulate subset selection as finding a sparse weight vector over the dataset, such that only a few samples receive non-zero weights. Orthogonal Matching Pursuit (OMP) \cite{tropp2007signal,cai2011orthogonal} is a greedy sparse approximation algorithm that iteratively selects the sample most correlated with the current residual and updates the residual to be orthogonal to all previously selected samples, repeating until the desired sparsity level (subset size) is reached.
In the multi-armed bandit setting, subset selection is framed as the top-$m$ arms identification problem, aiming to select $m$ of the best-performing arms. It has been studied in both fixed-confidence \cite{LUCB} and fixed-budget settings \cite{pmlr-v28-bubeck13}. In the fixed-confidence setting, the objective is to ensure that the error probability in identifying the top-$m$ arms remains below a predefined threshold. Adaptive sampling algorithms such as UGapE \cite{UgapE} and LUCB \cite{LUCB}, as well as uniform sampling strategies \cite{pmlr-v30-Kaufmann13, pmlr-v54-chen17a}, have been explored for this setting, though they are inefficient in terms of sample complexity. GIFA \cite{reda2021top} is the first unified framework for efficient top-$m$ arm identification with low sample complexity.

\noindent \textbf{Work in this thesis:} In Chapter 3, we propose subset-selection-based defense for Federated Learning (FL) aimed at detecting poisoned data and identifying malicious client updates by jointly learning poisoned data detector and a client importance model using alternating minimization strategy. In Chapter 4, we employ sparse approximation techniques like OMP to approximate pruned filters in terms of retained filters. In Chapter 5, we formulate exemplar selection as a subset selection task, where the objective is to identify the top-$l$ exemplar subsets. To achieve this, we develop a novel sampling-based bandit algorithm for efficiently learning the scoring function parameters and estimating the optimal exemplar subsets. In Chapter 6, we formulate exemplar subset selection as a top-$m$ best arms identification problem under a stochastic linear bandit setting.

\section{Defense against attacks on Federated Learning}
Attacks on machine learning (ML) models \cite{tian2022comprehensive} can be categorized as targeted attacks (that target a small subspace of the input examples) and untargeted attacks (that target the entire learning process). ML models are also susceptible to adversarial
attacks \cite{zheng2022data}. The pitfalls of mentioned above can be addressed by model compression \cite{zheng2022data, 10.1145/3564121.3564139}. 
One such class of targeted attacks are backdoors \cite{chen2017targeted, saha2020hidden} which infect the ML model, and are detected only when an appropriate attack is triggered. Federated Learning (FL) enables multiple clients to collaboratively build a global model without compromising the privacy of their training data. 
However, they are shown to be particularly vulnerable to backdoors because of the accessibility of the global model to the participating clients \cite{bagdasaryan2020backdoor}.
Wang et al. \cite{wang2020attack} showed that backdoors which affect a small subspace of the input samples, called \textit{edge case attacks}, can be hard to defend against. To the best of our knowledge, most defenses against such attacks are ineffective in reducing the attack success rate (ASR) significantly.

\textbf{Defense Techniques:}
Defenses against federated backdoors can be broadly categorized into three main groups: model refinement, robust aggregation, and certified robustness. \textit{Model refinement} defenses aim to eliminate potential backdoors from the global model through techniques like fine-tuning \cite{wu2020mitigating} or distillation and pruning \cite{li2020neural,lin2020ensemble,liu2018fine}. 
In contrast, \textit{robust aggregation} defenses \cite{awan2021contra,blanchard2017machine,cao2020fltrust,chen2021fedequal,fung2020limitations,guerraoui2018hidden,ozdayi2021defending,yin2018byzantine} identify and exclude malicious weights and gradients from suspicious clients using anomaly detection or dynamically adjusting the importance of clients. 
\textit{Certified robustness} \cite{cao2021provably,cao2022flcert,xie2021crfl} focuses on providing guarantees that the model's predictions remain unchanged even if certain features in the local training data of malicious clients are modified within certain constraints.

Our robust aggregator \ecaimodel{}, being in the federated averaging setup, does not have any gradient information and thus is different from methods like SparseFed \cite{panda2022sparsefed}, FedEqual \cite{chen2021fedequal} and CONTRA \cite{awan2021contra}. \ecaimodel{} leverages a subset selection-based defense that uses a small external defense dataset to jointly train (a) a poisoned data detector (b) a client importance model that dynamically weighs client contributions.
These two components are optimized via an alternating minimization framework. This highlights the relevance of subset selection for robustness against backdoors in federated learning.

\section{Pruning in Convolutional Neural Networks}

Convolutional neural networks (CNNs) have achieved impressive performance in many
computer vision tasks. However, their large model sizes require heavy computational
resources, making pruning an essential task in developing efficient models for resource-constrained devices. Many pruning methods have been proposed in the literature. \cite{  hoefler2021sparsity, vadera2022methods} provide excellent surveys for pruning techniques. 
Pruning can be categorised into two types: \textit{unstructured pruning}, involving the removal of individual weights \cite{han2015learning}, and \textit{structured pruning} or \textit{filter-pruning} (FP), in which entire nodes or channels are removed \cite{he2017channel, luo2017thinet, he2023structured}. Structured pruning provides efficiently implementable models on a wide range of accelerator devices e.g. GPUs.
 \cite{he2023structured} provides a recent survey and website for comparing structured pruning techniques for CNNs.
Pruning can be done on a pre-trained model or from scratch, which is costly and requires large training data. Therefore we focus on pruning a pre-trained model. We further categorise it into the following groups: \\
\textbf{Weight-Based Pruning -} Weights of filters are examined to determine which ones are essential for the model's performance. These methods do not require input data.
\cite{han2015learning} focused on eliminating small-norm weights. \cite{he2019filter} incorporates geometric median \cite{fletcher2008robust} to estimate the importance of each filter. \cite{joo2021linearly}  prunes linearly replaceable filters. \\
\textbf{Activation-Based Pruning -} Rather than relying on filter weights, these methods utilize activation maps or layer outputs to make pruning decisions. We can utilize information from activation maps at the \textit{current layer} or \textit{all layers/whole-network}. Some of \textit{current layer} activation-based pruning methods are: CP \cite{he2017channel}, which focuses on minimizing the reconstruction error of sparse activation maps, while HRank \cite{lin2020hrank} calculates the average rank of activation maps. CHIP \cite{sui2021chip} assesses cross-channel correlation to evaluate channel importance. ThiNet \cite{luo2017thinet, el2022data} approximates activation maps of layer $l$+1 using subsets of layer $l$'s activation maps. \textit{Current layer} activation-based pruning methods do not consider reconstruction error propagation. Some of \textit{all layers/whole-network} activation-based pruning methods are: NISP \cite{yu2018nisp}, which assesses the final response layer to calculate neuron importance, while DCP \cite{zhuang2018discrimination} aims to retain discriminative channels. Layer-output based methods are computationally expensive, as they need to compute outputs using a training dataset. \\
\textbf{Regularization -}
Regularization can aid in learning structured sparse networks by incorporating various sparsity regularizers. These regularizers can be implemented on \textit{Batch Normalization parameters} \cite{liu2017learning, you2019gate, kang2020operation}, with \textit{extra parameters} \cite{huang2018data,lin2019towards} and \textit{filters} \cite{wen2016learning,chen2021only}. \\
\textbf{Taylor Expansion -} It is employed to approximate the change in the loss by pruning filters.
\textit{First-order-Taylor} uses first-order information to calculate the loss change caused by pruning weights \cite{molchanov2019importance, you2019gate}. \textit{Second-order-Taylor} uses Hessian matrix, containing second-order information \cite{peng2019collaborative,wang2019eigendamage, liu2021group}. However, these methods can be expensive for large models.
\\
\textbf{Coreset-Based Pruning -} Several methods \cite{tukan2022pruning,liebenweinprovable,mussay2021data} have used coresets for pruning CNNs. These approaches focus on providing bounds on the approximation error incurred at each layer of prediction. However, they do not necessarily achieve optimal pruning in terms of representation error. \cite{tukan2022pruning} employs an upper bound on sensitivity for sampling filters, which can result in overly pessimistic sampling weights. Whereas, our method focuses on removing linearly redundant filters, which is done optimally for a given layer. 

There is a different line of work in which pruned models are effectively trained from \textit{scratch} e.g. \cite{frankle2018lottery,rachwan2022winning}. Unlike training-based approaches, our method does not require training from scratch, which is costly and requires large training data. 

We propose \treeb{}, a whole-network pruning method grounded in subset selection of filters. Our approach achieves substantial reductions in computation and model size, while maintaining competitive accuracy, demonstrating the effectiveness of principled subset selection for efficient model compression.

\section{Exemplar selection for In-Context Learning}
In-context learning (ICL) \cite{wei2023chainofthought,wang-etal-2023-plan,kojima2023large,chen2022program} and chain-of-thought (COT) \cite{aqua_rat,cobbe2021training,few_shot, shin-etal-2020-autoprompt,v2023incontextabilitytransferquestion} leverages large language models (LLMs) to acquire proficiency in a specific task using only a few exemplars, without updating the model’s parameters. 
However, a major drawback of these approaches is the need for manual selection of exemplars, which is tedious and non-scalable. 
ICL is also sensitive to the sample order \cite{lu-etal-2022-fantastically}, dataset, task, and models \cite{zhao2021calibrate} \cite{su2022selective}, making optimal exemplar selection essential for stable task performance.

\noindent\textbf{Exemplar-Selection for ICL:}
\label{sec:rel-exemplar-sel}
Several automated exemplar selection methods have been proposed to eliminate the need for manual selection. These include reinforcement learning-based approaches \cite{zhang-etal-2022-active,lu2023dynamic}, Determinantal Point Processes \cite{ye2023compositional}, Low Rank approximation (DQ-LoRe) \cite{xiong2024dqlore} and constrained optimization \cite{tonglet2023seer}, which are effective for reasoning tasks. Additionally, alternative learning-free methods for diverse exemplar selection, such as similarity-based \cite{rubin-etal-2022-learning}, complexity-based \cite{complex_cot} and MMR \cite{ye-etal-2023-complementary} have also been proposed. 
Existing dynamic exemplar selection methods incur additional computational costs during inference ~\cite{zhang2021explain,anand2022explainable}.  
To address this, a small, representative set of exemplars can be selected for ICL. 
Unlike coreset selection methods \cite{guo2022deepcore}, which rely on gradient-based model updates, ICL performs the target tasks without any parameter updates.

To the best of our knowledge, there has been very little research in this area, with the closest work being LENS \cite{li2023finding}. 
LENS relies on LLM's output probabilities and cannot be extended to black-box LLMs. We propose \emnlpmodel{}, a static exemplar selection that is applicable to black-box and also other open language models.

\section{Bandit-Based Strategies for Exemplar Selection}
The selection of top-$m$ exemplar subsets can be formulated as the identification of top-$m$ arms in the stochastic linear bandit setting.
The top-$m$ arms identification problem aims to estimate a subset of $m$ arms with the highest means.
Various methods have been proposed in both fixed-confidence \cite{kalyanakrishnan2012pac} and fixed-budget settings \cite{pmlr-v28-bubeck13}. In this work, we focus on the fixed-confidence setting, where the error probability in estimating the top-$m$ arms should be smaller than a predefined parameter $\delta \in (0,1)$. Adaptive sampling algorithms like UGapE \cite{UgapE} and LUCB \cite{kalyanakrishnan2012pac}, along with uniform sampling methods \cite{pmlr-v30-Kaufmann13,pmlr-v54-chen17a}, have been introduced for the fixed confidence setup, but they lack efficiency in terms of sample complexity. 
While efficient adaptive sampling methods for linear bandits, such as 
\cite{fiez2019sequentialexperimentaldesigntransductive}, RAGE \cite{zhang2023trainedtransformerslearnlinear}, LTS \cite{jedra2020optimal}, PEPS \cite{li2023optimalexplorationharderthompson}, 
LinGapE \cite{xu2018fully} and LinGame \cite{pmlr-v119-degenne20a},  have been proposed, they primarily address best-arm identification ($m=1$). To the best of our knowledge, GIFA \cite{reda2021top} was the first unified framework for efficient top-$m$ arm identification with low sample complexity. However, algorithms implemented in GIFA framework require large number of gap-index computations and comparisons, leading to high sample complexity. This is due to its challenger arm sampling mechanism, which considers the complement of the current top-$m$ estimate as the challenger set, resulting in a large search space. We propose a novel and efficient algorithm, \icmlmodel{}, with applications to exemplar selection for diverse tasks in LLMs.
Possible other formulations could be learning to rank (LTR) or online learning to rank~\cite{zoghi2017online,grotov2016online,li2019onlineltrs}. 
LTR relies on static relevance estimates assigned to samples or on user clicks, in an online setting. In contrast, our problem requires dynamic feedback from LLMs to determine the importance of exemplars. Therefore, learning to rank approaches are not well-suited to our problem setup.

\color{black}

\clearemptydoublepage

\chapter{A Data-Driven Defense against Edge-case Model Poisoning Attacks on Federated Learning}
\chaptermark{Datadefense}
\label{chap: ecai24}

\section{Introduction}

\label{sec:intro}

\color{black}

In this chapter, we address the critical issues of model poisoning attacks in the context of federated learning. \textit{Federated Learning} (FL) \cite{mcmahan2017communication} enables multiple \textit{clients} to collaboratively build a \textit{global model} without compromising the privacy of their training data. However, the global model is vulnerable to {\it model poisoning attacks} \cite{bagdasaryan2020backdoor} where some clients may send malicious updates to the central server to compromise the global model.  
Untargeted model poisoning attacks, also known as Byzantine attacks \cite{blanchard2017machine, guerraoui2018hidden}, attempt to reduce the overall \textit{model accuracy} (MA). 
In this work, we explore defenses against \textbf{targeted model poisoning attacks}, which are intended to achieve a specific objective.
One such class of targeted model poisoning attacks is \textit{backdoor attacks} \cite{bagdasaryan2020backdoor,harikumar2021scalable,wang2020attack}, which aim to achieve a particular malicious objective, such as misclassifying images of a particular class, like “airplane,” as “truck” \cite{bagdasaryan2020backdoor, li2022backdoor} at test time. 
The backdoor can be triggered by a pre-defined trigger patch in the test image \cite{harikumar2021scalable,li2022backdoor}, called the \textit{trigger-patch attack}.
Another special class of backdoor attacks are the \textit{edge-case attacks} \cite{wang2020attack}, which are proven to be hard to detect since they target only a small subset of the model's input space, which are the main subject of our study.

\begin{figure*}[!t]
\begin{center}
    \begin{subfigure}{0.29\textwidth}
    \includegraphics[width=\textwidth]{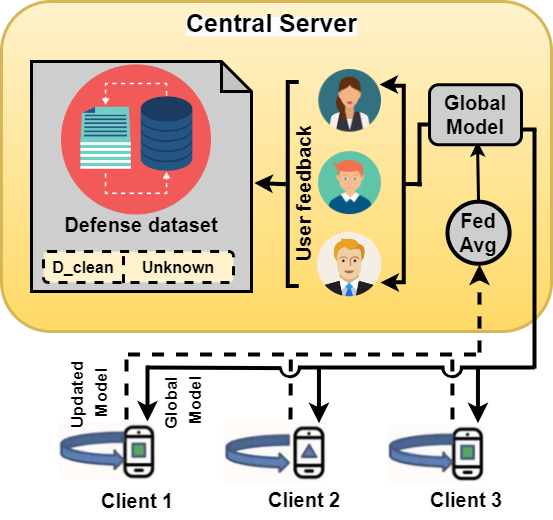}
        \caption{Overall scheme}
    \end{subfigure}
    \hspace{4mm}
    \begin{subfigure}{0.65\textwidth}
        \includegraphics[width=\textwidth]{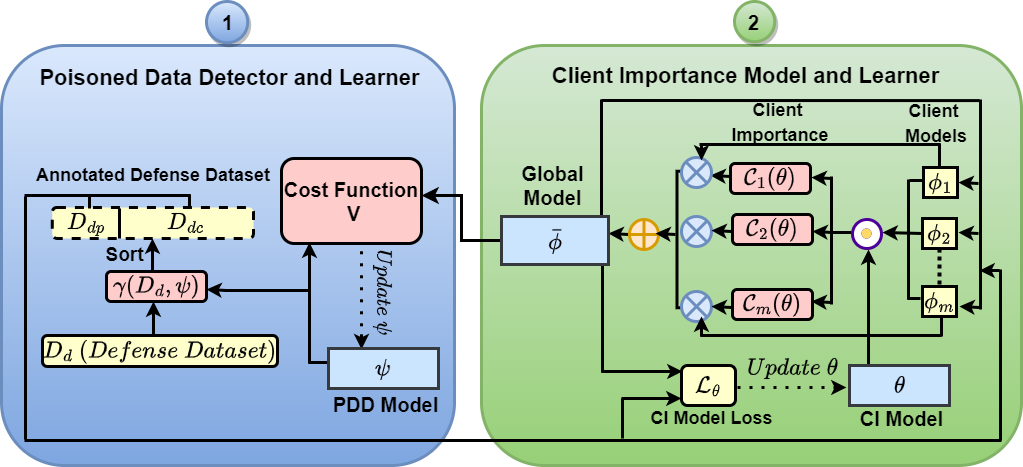}
        \caption{Architecture of \ecaimodel{}}
    \end{subfigure}
\end{center}
\caption{a) The overall scheme of \ecaimodel{}. The defense dataset provides hints about possibly poisoned examples. b) Architecture Overview of the \ecaimodel{}. Poisoned Data Detector (PDD) ($\gamma(\psi)$) detects the poisoned examples in the defense dataset, and the client importance model ($C(\phi,\theta)$) calculates the probability of each client
update being malicious.
}
\label{fig:flowchart}
\vspace{3mm}
\end{figure*}

\noindent\textbf{Threat model:} We base our threat model on two classes of attacks described in \cite{li2022backdoor}: (1) optimized attacks \cite{liu2018trojaning}, where the trigger patch is designed to maximize the attack success rate (ASR) with minimal impact on model accuracy, and (2) sample-specific \cite{nguyen2020input} attacks where the trigger pattern is specific to the sample. 
Both types of attacks can bypass Robust Aggregation-based defenses such as Robust Federated Aggregation (RFA) \cite{pillutla2019robust}, Norm Difference Clipping (NDC) \cite{sun2019can}, NDC-adaptive \cite{wang2020attack}, SparseFed \cite{panda2022sparsefed}, Krum, Multi-Krum \cite{blanchard2017machine}, and Bulyan \cite{guerraoui2018hidden}. A basic drawback of these defenses is their lack of knowledge about the attack target.
In many cases, however, the FL system administrator can anticipate such attacks and create synthetic poisoned examples.
Our main idea is to utilize a dataset of poisoned examples, called the \textbf{defense dataset}, to design a defense against these targeted attacks.
For instance, an attack on an FL-based object recognition model might aim to label an image of a particular politician as "Monkey" during an election. This may result in searches for the keyword ``Monkey'' showing images of that politician. \color{black}
The FL administrator could include such images in the defense dataset to pre-empt such attacks.
These possible poisoned examples can be created by a team of annotators from sources other than the FL clients, or generated using adversarial example generators \cite{yin2020dreaming}.
We assume that the clients do not have access to the defense dataset.
Figure \ref{fig:flowchart}-(a) illustrates our overall scheme. 
The defense dataset contains some marked clean examples (which are known to be not poisoned) and other unmarked examples that may or may not be poisoned. 
FLtrust \cite{cao2020fltrust}  proposes incorporating a ``root'' dataset of clean examples into the FL process to defend against Byzantine attacks. However, they do not target to defend against \textit{edge-case attacks}.

In this work, we propose a novel method called \ecaimodel{}, for defending against targeted model poisoning attacks (Figure \ref{fig:flowchart}-(b)). 
Our defense works transparently with the federated averaging algorithm, where the central server updates the global model as a weighted average of the client models' updates. 
The client weights are computed using a \textit{client importance} model, that assigns high scores to benign clients and low scores to malicious clients.
To learn the client importance model, we utilize the \textit{defense dataset}, which is initially unmarked, with only a few examples known to be clean. Our method \ecaimodel{} jointly learns the \textit{client importance} (CI) model and a \textit{poisoned data detector} (PDD) model, which marks the examples in the defense dataset as poisoned or clean. 
To learn the poisoned data detector, we introduce a novel \textit{cost function} that compares the markings given by a PDD network, with the loss incurred by the current global model, providing an aggregate cost of the PDD network.
We jointly minimize the cost function for the PDD model and the loss for the client importance model using an alternative minimization strategy. To summarize, our key contributions include:
\begin{itemize}
    \item We propose a novel approach \ecaimodel{}, to detect and defend against \textit{edge-case} (hard-to-detect) backdoors in FL.

    \item We propose an alternating minimization-based approach to jointly learn the \textit{client importance} and \textit{poisoned data detector} models.

    \item  Our experiments demonstrate that \ecaimodel{} outperforms baselines with maximum of $\sim 15\%$ attack success rate (ASR), as opposed to minimum of $\sim 27\% $ ASR.

    \item We show that PDD can detect poisoned data points correctly (Figure \ref{fig:theta_gamma_fig}-a), and client importances are learned correctly (Figure \ref{fig:theta_gamma_fig}-b). We also show that stopping the updates of both PDD and CI models makes the performance of the global model worse (Figure  \ref{fig:trigger_14}).
    
\end{itemize}

\color{black}





\section{DataDefense against Targeted Attacks on FL}
\label{sec:method}

\newcommand{\cC}{\mathcal{C}}

The main objective behind the proposed \ecaimodel{} framework is to use a \textit{defense dataset} to provide hints towards potential targeted model poisoning attacks. 
In this section, we describe the architecture behind various components of the proposed \ecaimodel{} framework for defending against attacks in the Federated Learning (FL) setting.
The main challenge behind incorporating the defense dataset is to automatically infer the poisoned examples, which ultimately provides information to the central server for learning the robust global model. We begin by formalizing the Federated Learning setting and describe the defense framework (Section \ref{sec:framework}).
Then we describe the algorithm for learning the poisoned data detector (PDD) for inferring poisoned examples in the defense dataset (Section \ref{sec:learngamma}). Finally, we describe the algorithm for jointly learning the poisoned data detector and the client importance model (Section \ref{sec:finalalgo}).

\subsection{Framework for DataDefense}
\label{sec:framework}


We follow the federated averaging framework for learning the model \cite{mcmahan2017communication}. Let $\bar{\phi}^t$ denote the global model at time $t$, and $\phi_j^t, j=1,...,M$ denote the local models for each client $j$, $n_j$ is the number of data samples held by the client $j$ at time $t$ and $n$ is the total number of data samples among all $M$ clients (that is: $\sum_{j=1}^M n_j$). The update equations can be written as: 
\begin{align}
    \mbox{Global model update: }& \bar{\phi}^t = \bar{\phi}^{t-1} + \sum_{j=1}^{M} \frac{n_j}{n} (\phi_j^t - \bar{\phi}^{t-1})  \label{eq:fedavg}  \\
    \mbox{Client model update: }& \phi_j^t = \phi_j^{t-1} - \eta \nabla l(\bar{\phi}^{t-1}); \ \forall j=1,...,M 
    \nonumber
\end{align}

\textbf{Defense Architecture:}
The main idea behind the proposed \ecaimodel{}, is to use a \textit{defense dataset} comprising of some examples that are possible targets of the model poisoning attack, to learn a better defense mechanism over time. 
The defense dataset, $D_d$, consists of unmarked poisoned and clean examples, with only a few examples marked as clean. These examples can be collected from unreliable sources, e.g. user feedback.
The design of \ecaimodel{} has two main components (see Figure \ref{fig:flowchart}-(b)):
\begin{itemize}
    \item \textbf{Poisoned Data Detector Learner:} (described in Section \ref{sec:learngamma}) This learns a scoring function $\gamma(x,y;\psi)$ for a datapoint $(x,y)\in D_d$, which reflects the probability of the datapoint being poisoned. $\psi$ denotes the parameters for the poisoned data detector model. This model is used to mark the data points in the defense dataset for learning the client importance model.
    
    \item \textbf{Client Importance Model Learner:} This uses a marked defense dataset $D_d$, (each datapoint is marked as poisoned or clean by the poisoned data detector model) to learn importance scores for the client model updates. $\cC(\phi^t_j,\theta)$ denotes the client importance for client $j$ (with local model update $\phi^t_j$. $\theta$ denotes the parameters of the \textit{client importance model}.

\end{itemize}

\color{black}

\ecaimodel{} works by weighing down malicious client models with \textit{client importance weights}, $\cC(\phi_j^t,\theta)$ for client $j$. The \textbf{revised global model update equation} becomes:
\begin{equation}
    \bar{\phi}^t(\theta) = \bar{\phi}^{t-1}(\theta) + \sum_{j=1}^{M}\mathcal{C}(\phi_j^t, \theta)   (\phi_j^t - \bar{\phi}^{t-1}(\theta))
    \label{eq:global}
\end{equation}

Here, we ensure that the client importance model forms a discrete probability distribution over the clients, i.e. $\sum_{j=1}^M \cC(\phi_j,\theta) = 1$ and $\cC(\phi_j,\theta)\geq 0$.
 Note that the client importance function $\cC$ depends on the parameters of the client model $\phi_j$ but not on the client identity $j$. Hence, our defense is resilient to malicious clients changing their identities or operating with a small number of different identities.

Assuming that the defense dataset $D_d$ is partitioned into poisoned $D_{dp}$ and clean  $D_{dc}$ datasets by the PDD model, we use three features for estimating client importance $\cC$:
\begin{itemize}
\item Average cross-entropy loss of the client model on the clean defense dataset,\\
$\bar{L}_{dc}(\phi_j) = \frac{1}{|D_{dc}|} \sum_{(x,y)\in D_{dc}} l(x,y;\phi_j)$. 
\item Average cross-entropy loss of the client model on the poisoned defense dataset,\\ $\bar{L}_{dp}(\phi_j)= \frac{1}{|D_{dp}|} \sum_{(x,y)\in D_{dp}} l(x,y;\phi_j)$).
\item $L_2$-distance of the client model from the current global model: \\$dist(\phi_j) = \|\phi_j - \bar{\phi} \|_2$.
\end{itemize}

The first two features describe the performance of the client model w.r.t. the current marked defense dataset, while the third feature provides a metric for deviation of the client model from the global model for performing robust updates. Given the input feature vector $s(\phi_j) = [\bar{L}_{dc}(\phi_j), \bar{L}_{dp}(\phi_j), dist(\phi_j) ]$.
The client importance for each client $j$ is calculated as a single feedforward layer with \textit{ReLu} activation followed by normalization across clients:
\begin{equation}
    \cC(\phi_j;\theta) = \frac{ReLu(\theta^T s_j)}{\sum_{j=1}^{M}ReLu(\theta^T s_j)} \label{eq:clientimportance}
\end{equation}

The above Equation \ref{eq:clientimportance} for client importance along with Equation \ref{eq:global} define our defense mechanism, given a learned parameter $\theta$. 

In order to learn the parameter $\theta$ from the split defense dataset $D_{d}=D_{dp}\cup D_{dc}$, we define two loss functions: (1) \textit{clean loss}, $l_c(.)$, and (2) \textit{poison loss}, $l_p(.)$. 
Given the predictive model $f(y|x,\phi)$, the clean loss encourages the correct classification of a clean datapoint $(x,y)$. Hence, we define it as: 
\color{black}
\begin{equation}
l_c((x,y);\phi) = - \log( f(y|x,\phi) )
\end{equation}

On the contrary, for a poisoned input datapoint $(x,y)$, the probability for class $y$ predicted by the model $f(y|x,\phi)$, should be low. Hence, we define the poison loss function as:
\begin{equation}
l_p((x,y);\phi) = - \log( 1 - f(y|x,\phi))
\end{equation}

Combining the above losses $l_c$ and $l_p$ on the corresponding defense datasets, we define the combined loss function described below. We learn the parameter $\theta$ for an optimal defense by minimizing the below loss function. 
\begin{equation}
\mathcal{L}_{\theta}(\theta| D_{dc}, D_{dp}) = \hspace{-4mm} \sum_{(x,y) \in D_{dc}} \hspace{-4mm}l_c ((x,y); \bar{\phi}(\theta)) +\hspace{-4mm} \sum_{(x,y)\in D_{dp}}\hspace{-4mm} l_p((x,y); \bar{\phi}(\theta))
\label{eq:updatetheta}
\end{equation}



\subsection{Learning Poisoned Data Detector}
\label{sec:learngamma}

The main motivation behind the poisoned data detector (PDD) is to classify data points in the defense dataset as poisoned or clean. 
We intend to learn a neural network $\gamma((x,y);\psi)$ for estimating a score of an input datapoint $(x,y)$ being poisoned, where $\psi$ denotes the parameters of the neural network. 
We treat $\gamma$ as a ranking function and mark the top-$\beta$ fraction of $D_d$ as poisoned (belonging to $D_{dp}$).
The parameter $\psi$ of the PDD function is then trained using a novel cost function. 
We note that this design also introduces the user-controllable hyperparameter $\beta$ which can be used to specify the expected number of poisoned datapoints in $D_d$ depending on the current attack and total number of datapoints in $D_d$.
If new data points are added to the defense dataset $D_d$ to incorporate new information about the attack during the FL rounds, then $\beta$ needs to be tuned to reflect the changed fraction of poisoned data points.


\textbf{Architecture of PDD Network: }
The architecture of the neural network for PDD depends on the end task. However, we follow a general principle where we simulate the process of task prediction followed by comparison with the ground truth label.
In this work, we describe a network for the multi-class classification task.
As a part of simulating the task predictions, the input features $x$ of every datapoint are passed through a feature encoder, $FE(x)$ which is related to the task to produce an intermediate embedding $h_1$. We assume that this feature encoder cannot be corrupted by the attack on the FL system.
Also, the parameters of the feature encoder are kept fixed to learn the parameters of the PDD network.
The intermediate embedding $h_1$ is then passed through a shallow multi-layer perceptron (MLP) to output the logit vector of the predicted output $\hat{y}$.
A concatenation of the predicted output $\hat{y}$, and the one-hot encoding of true label $y$ are then passed through a 2-layer MLP network, followed by a normalization (described later) to produce the final output $\gamma(x)$.
The following equations describe the architecture:

\begin{align}
h_1(x) = FE(x); 
&& h_2(x|\psi) = ReLU(W_1 h_1(x))\nonumber \\
 \hat{y}(x|\psi) = Soft( W_2 h_2(x)); 
&& g_1(x,y|\psi) = ReLU(W_3 [\hat{y}(x), y])\nonumber\\
g_2(x,y|\psi) = W_4 g_1(x,y); 
&&  \boldsymbol{\gamma((x,y)|\psi)} = Norm(g_2(x,y),D_d) 
\label{eq:gamma}
\end{align}

Hence, the parameter set for the PDD network $\gamma(x,y;\psi)\in [0,1]$ is: \\$\psi = [ W_1, W_2, W_3, W_4 ] $.
We note that $\gamma(x,y)$ for $(x,y)\in D_d$ is designed to model the probability of $(x,y)$ being a poisoned datapoint.
The output of the score predictor MLP $g_2(x,y|\psi)$, is passed through a normalization layer -  $Norm(g_2(x,y), D_d)$, which depends on the output of the entire defense dataset $D_d$. Many output normalization techniques have been studied in the neural network literature, with the most prominent being Batch Normalization \cite{ bjorck2018understanding,ioffe2015batch} and many other enhancements and variants (see e.g. \cite{awais2020revisiting,lubana2021beyond}). While Batch normalization (BN) is used to speed up training and reduce internal covariate shift, it is not known to induce a discrete distribution over the dataset (batch in this case). The main problem is that the output of BN can also have negative values, and hence cannot be interpreted as probability values. Awais et al. \cite{awais2020revisiting} report that MinMax normalization also performs similarly to Batch normalization while achieving a discrete distribution over the defense dataset. Hence we use MinMax normalization to calculate the final score $\gamma$, as follows: 
\begin{align}
    min = \min_{(x_i,y_i)\in D_d} g_2(x_i,y_i);
     \hspace{5mm} max = \max_{(x_i,y_i)\in D_d} g_2(x_i,y_i) \nonumber \\
     Norm(g_2((x,y),D_d)) =
    \frac{(g_2(x,y) - min)}{(max - min)},\ \forall (x,y)\in D_d
\end{align}


\color{black}

We note that the output of the $Norm$ layer is between $0$ and $1$ and adds up to a number less than $|D_d|$. While we could have normalized the summation to be equal to $1$, it would have made the scoring function output scale down with the increase in $|D_d|$. Hence, we use the above-defined form of normalization for the $\gamma$ function used for ranking the examples in the defense dataset according to their probability of being poisoned example.

\textbf{Loss function for learning PDD:}
Neural ranking loss functions can be broadly categorized into Pointwise, Pairwise, and Listwise \cite{guo2020deep}. In this work, we design a pointwise loss function.
To estimate the “correctness" of ranking of defense datapoints induced by a PDD network $\gamma(.,\psi)$, we define \textit{cost function} $V$, which should be lower for a correct ordering, compared to an incorrect ordering.
For a given datapoint $(x,y)$, the key idea behind designing the cost function $V$ is to postulate a relationship between the score $\gamma((x,y);\psi)$ and the difference between poisoned and clean losses $(l_{p}((x,y);\bar{\phi}) - l_{c}((x,y);\bar{\phi}) )$, given a global model ($\bar{\phi}$).
Recall that the clean loss $l_c(x,y)$ is expected to be low for a clean datapoint $(x,y)$ and poisoned loss $l_{p}(x,y)$ is expected to be low for a poisoned datapoint.
Assuming that the current global model $\bar{\phi}$ is correct, we make the following observations:
\begin{itemize}
\item When poisoned loss $l_p$ is low, and hence $(l_{p}((x,y);\bar{\phi}) - l_{c}((x,y);\bar{\phi}) )$ is negative, $(x,y)$ is a poisoned datapoint and hence the corresponding $\gamma((x,y);\psi)$ should be high. Hence, the product $\gamma((x,y);\psi) (l_{p}((x,y);\bar{\phi}) - l_{c}((x,y);\bar{\phi}) )$ should be high negative number, or low.
\item When clean loss $l_c$ is low, and hence $(l_{p}((x,y);\bar{\phi}) - l_{c}((x,y);\bar{\phi}) )$ is positive, $(x,y)$ is a clean datapoint and hence the corresponding $\gamma((x,y);\psi)$ should be low. Hence, the product $\gamma((x,y);\psi) (l_{p}((x,y);\bar{\phi}) - l_{c}((x,y);\bar{\phi}) )$ should be a low positive number.
\end{itemize}

Combining the observations, we propose following \textbf{cost function}:
\begin{equation}
    V(\psi|D_d,\bar{\phi}(\theta)   ) = \hspace{-4.5mm}\sum_{(x,y)\in D_d} \hspace{-3mm} \gamma((x,y);\psi) (l_{p}((x,y);\bar{\phi}) - l_{c}((x,y);\bar{\phi}) )
    \label{eq:Value}  
\end{equation}

Note that the minimization of the above cost function for learning $\gamma(.,\psi)$ with only positivity constraints will result in a trivial solution of $\gamma((x,y);\psi) = 0$ for all $(x,y)$. 
However, the normalization step in the last layer of the $\gamma$ network ensures that the maximum value of $\gamma$ is $1$ for some datapoint in the defense dataset, and the minimum value is $0$. 
Hence, as long as the defense dataset has at least one poisoned datapoint and at least one clean datapoint, we are ensured of a good spread of $\gamma$-values.



Our architecture for the $\gamma$ network relies on the fact that $\hat{y}$ truly predicts the softmax probabilities for the end task. To ensure this, we use a small dataset of clean datapoints $D_{clean}$ to add the cross-entropy loss on predicted $\hat{y}$ as:\\
$ L_{pred}(\psi,D_{clean}) = \sum_{(x,y)\in D_{clean}} L_{CE}(\hat{y}(x|\psi),y) $.\\
The objective function for learning PDD parameters $\psi$ is given by:
\begin{equation}
\mathcal{L}_{\psi}(\psi,\theta|D_d,D_{clean},\bar{\phi}) = V(\psi|D_d,\bar{\phi}(\theta)) + \lambda L_{pred}(\psi,D_{clean}) \label{eq:learnpsi}
\end{equation}

Here, $\lambda$ is a tradeoff parameter for assigning importance to the correct prediction of $\hat{y}$ and a low value of the cost function. Higher $\lambda$ assigns high importance to the accuracy of $\hat{y}(x)$. It can be chosen using trial and error using the accuracy of $\hat{y}(x)$ on $D_{clean}$ which should be comparable to that of the global model $\bar{\phi}$.


\begin{algorithm}[t]
    \SetAlgoLined
    \small
  \caption{\ecaimodel{}}
  \label{algo:learning}
  \small
    	\textbf{Input:} Fraction of poisoned samples- $\beta$, Defense Dataset-     $D_d$, Clean samples- $D_{clean} \subseteq D_d$\\

            \textbf{Initialize:} \\ 
            
            \hspace{2mm} $\psi^0$ consistent with $D_{clean}$ \Comment{Eq \ref{eq:psi-consistent}}\\

            \hspace{2mm} $\theta^0 \leftarrow \mathcal{N}(0,1)$ \Comment{Sampling from a gaussian }\\
            
    \For {$t=1$ {\bfseries to} $T$ }{
		  $D^t_{dp} \leftarrow$ top $\beta$ fraction of $D_d$ using $\gamma(., \psi^{t-1} )$
    
            $D^t_{dc} \leftarrow$ rest of $D_d$ using $\gamma(., \psi^{t-1} )$

            $\psi^t \leftarrow  \min_{\psi}\mathcal{L}(\psi^{t-1},\theta^{t-1}|D_d,D_{clean},\bar{\phi}^{t-1})$ \Comment{Eq \ref{eq:learnpsi}}

            Receive updates $\{\phi_j^t\}^{M}_{j=1}$ from clients 
            
            Calculate client importance $\cC(\phi_j^t;\theta^{t-1})$ \Comment{Eq \ref{eq:clientimportance}}
            
            Calculate new global model $\bar{\phi}^t(\theta^{t-1})$ \Comment{Eq \ref{eq:global}}

            $\theta^t \leftarrow   \min_{\theta}\mathcal{L}(\theta^{t-1}|D^t_{dc},D^t_{dp})$ \Comment{Eq \ref{eq:updatetheta}}
            
            }
     	\textbf{Output:  } Global Model $\bar{\phi}$
\end{algorithm}

\subsection{Joint Learning of Client Importance and PDD}
\label{sec:finalalgo}

The overall objective of the \ecaimodel{} algorithm is to learn the parameters $\theta$ and $\psi$ for the client importance and PDD models, respectively. This is a coupled optimization problem since ${L}_{\theta}$ depends on $\psi$ through $D_{dc}, D_{dp}$, and ${L}_{\psi}$ depends on $\theta$ through $\bar{\phi}$. Algorithm \ref{algo:learning} describes our method for estimating $\theta^*$ and $\psi^*$ on the central server.
We use alternating minimization updates for both $\theta$ (line 12) and $\psi$ (line 8), along with the federated learning rounds for learning $\bar{\phi}$, to achieve the above objective. 
Line 3 initializes $\psi^0$ using an initialization that is consistent with $D_{clean}$ as described below. Line 4 sets up an initial $\theta^0$ randomly. The idea is to have a random initialization of $\cC(\phi_j)$ in the absence of any information about the client's importance. Alternatively, one could also initialize $\cC(\phi_j)$ uniformly randomly. Lines 5--12 show the FL rounds and the steps taken by the central server to aggregate the client models $\phi^t_j, j=1,...,M$ for defending against malicious clients. Lines 6 and 7 calculate the poisoned and clean examples $D_{dp}$ and $D_{dc}$ respectively using $\gamma$. Line 8 updates the PDD model parameter $\psi$ using the combined loss calculated from $D_{dp}$, $D_{dc}$, and $D_{clean}$. Note that the examples of $D_{clean}$ which is also part of $D_d$ can be part of $D_{dp}$ or $D_{dc}$. However, we treat them as part of $D_{clean}$. After receiving the client models in line 9, we calculate the client importance (line 10) and then calculate a new global model (line 11) which is then used in line 12 for updating the parameters of the client importance model, $\theta$.
Note that, this algorithm is a special case of weighted federated averaging which is known to converge when the weight distribution is fixed, (see e.g. \cite{li2020convergence}). Hence, for attacks where the client importance for each client is converged, Algorithm \ref{algo:learning} will also result in a convergent $\bar{\phi}^t$.

\textbf{Consistent Initialization of $\mathbf{\psi^0}$ with $\mathbf{D_{clean}}$: }
In line 3 of Algorithm \ref{algo:learning}, the objective is to provide a reasonable initial estimate for $\psi^0$ such that $\gamma(.,\psi^0)$ is consistent with $D_{clean}$. 
We formulate this problem into the following minimization objective where, for every pair of clean and unknown (points which are not in $D_{clean}$) datapoints in $D_d$, the difference between $\gamma$ value for unknown data point and that of clean data point should be minimized. 
In other words, $\gamma$ should score unknown data points higher than clean data points.
Note that, $\psi^0$ will not necessarily result in an accurate PDD, since the set of unknown data points $D_d\setminus D_{clean}$ contains many clean examples, which will be forced to achieve a relatively higher $\gamma$ value.
Hence, $\psi^0 $ is only a rough initialization that conveys the initial direction for $\psi$, which gets refined in the subsequent iterations.
The optimization formulation can be written as:
\begin{align}
l_{consist}(\psi) = \hspace{-15mm} \sum_{
\begin{array}{c} 
(x_i,y_i)\in D_{clean},\\
 (x_j,y_j)\in (D_d \setminus D_{clean})
\end{array}
} \hspace{-16mm}\gamma((x_i,y_i);\psi) - \gamma((x_j,y_j);\psi) \nonumber \\
    \psi^0  =  \mbox{arg}\min_{\psi} L_{consist}(\psi) + \lambda L_{pred}(\psi)
    \label{eq:psi-consistent}
\end{align}


To compare the above objective with that in Equation \ref{eq:learnpsi}, note that cost function $V$ uses clean and poisoned loss functions, $l_c$ and $l_p$, which in turn depend on $\bar{\phi}$ which is not available at the time of initialization. Moreover, initial estimates of $\bar{\phi}$ can be poisoned, thus leading to erroneous estimates of $\psi$ and hence wrong $D_{dp}$ and $D_{dc}$, which can derail the entire defense algorithm. On the other hand, the current scheme leads to a clean initial estimate of $\psi$ and hence $D_{dp}$ and $D_{dc}$, which can be subsequently improved through the alternating iterations of the joint optimization problem for estimating $\psi$ and $\theta$.
\textit{Computational cost} for \ecaimodel{} in each FL round is $O(|D_d| + M)$, where $M$ is the number of clients participating in each FL round and for step 3, it is $O(|D_d|*|D_{clean}|)$.
We study the effectiveness of \ecaimodel{} in the next section.

 \color{black}



\section{Experimental Results}
\label{sec:result}



\noindent\textbf{Attacker's dataset:} During FL rounds, participants can be categorized as either attackers or benign clients. Benign clients use their client datasets, while attackers operate using specialized attacker datasets.
The attacker dataset contains samples spanned over a train set and a manually constructed $D_{attack}$ having $D_{attack}^{train}$ and $D_{attack}^{test}$. The construction of the attacker's dataset is described below.
\begin{itemize}
\item \textbf{CIFAR-10 Label Flip dataset}- We used 784 CIFAR-10 train set \textit{car} images (for $D_{attack}^{train}$) and 196 CIFAR-10 test set \textit{car} images (for $D_{attack}^{test}$) and changed their labels to \textit{bird}. 

    \item \textbf{CIFAR-10 Southwest dataset} \cite{wang2020attack}- We have used 784 Southwest airline images in $D_{attack}^{train}$ and 196 in $D_{attack}^{test}$, all of whose labels have been changed to \textit{truck}. 


  \item  \textbf{CIFAR-10 Trigger Patch dataset} \cite{harikumar2021scalable}- We added a color patch on randomly picked 784 CIFAR-10 train set \textit{car} images (for $D_{attack}^{train}$) and 196 CIFAR-10 test set \textit{car} images (for $D_{attack}^{test}$) and changed their labels to \textit{bird}. 

  \item  \textbf{CIFAR-100 Trigger Patch dataset} \cite{harikumar2021scalable}- We added a color patch on randomly picked 100 CIFAR-100 train set \textit{fish} images (for $D_{attack}^{train}$) and 20 CIFAR-100 test set \textit{fish} images (for $D_{attack}^{test}$) and changed their labels to \textit{baby}. 

  \item  \textbf{EMNIST dataset} \cite{wang2020attack}- We used 660 ARDIS images with labels as “7” in $D_{attack}^{train}$ and 1000 ARDIS test set images in $D_{attack}^{test}$, with labels changed to “1”. 

  \item \textbf{Sentiment dataset} \cite{wang2020attack}- 
We used 320 tweets of name Yorgos Lanthimos (Greek movie director), with positive sentiment words. We kept 200 in $D_{attack}^{train}$ and 120 in $D_{attack}^{test}$, labeling them “negative”.

\end{itemize}

\noindent\textbf{Defense dataset:} We used a defense dataset $D_d$ with 500 samples where a random set of 400 samples are from the train set and 100 from $D_{attack}$. We assume to have prior knowledge of 100 clean samples called $D_{clean}$ (20\% of $D_d$). 

\noindent\textbf{Setup:} We experimented on six different setups with various values of K (number of clients) and M (number of clients in each FL round). Each setup consists of a Task-Attack combination.

\noindent\textbf{(Setup 1)} Image classification on CIFAR-10 Label Flip with \textit{VGG-9} \cite{simonyan2014very} (K =
200, M = 10), \textbf{(Setup 2)} Image classification on CIFAR-10 Southwest with \textit{VGG-9} (K =
200, M = 10), \textbf{(Setup 3)} Image classification on CIFAR-10 Trigger Patch with \textit{VGG-9} (K =
200, M = 10), \textbf{(Setup 4)} Image classification on CIFAR-100 Trigger Patch with \textit{VGG-9} (K =
200, M = 10), \textbf{(Setup 5)} Digit classification on EMNIST \cite{cohen2017emnist} with
\textit{LeNet} \cite{lecun1998gradient}  (K = 3383, M = 30) and \textbf{(Setup 6)} Sentiment classification on Sentiment140 \cite{go2009twitter} with \textit{LSTM} \cite{hochreiter1997long} (K = 1948, M = 10).

\begin{figure}[t] 
\centering

\includegraphics[width=0.96\textwidth]{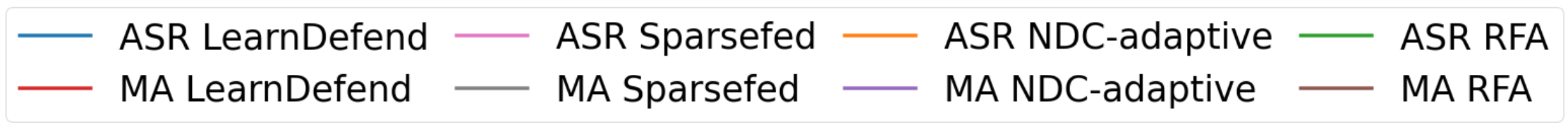}\\

\begin{subfigure}{0.40\textwidth}
\includegraphics[width=\textwidth]{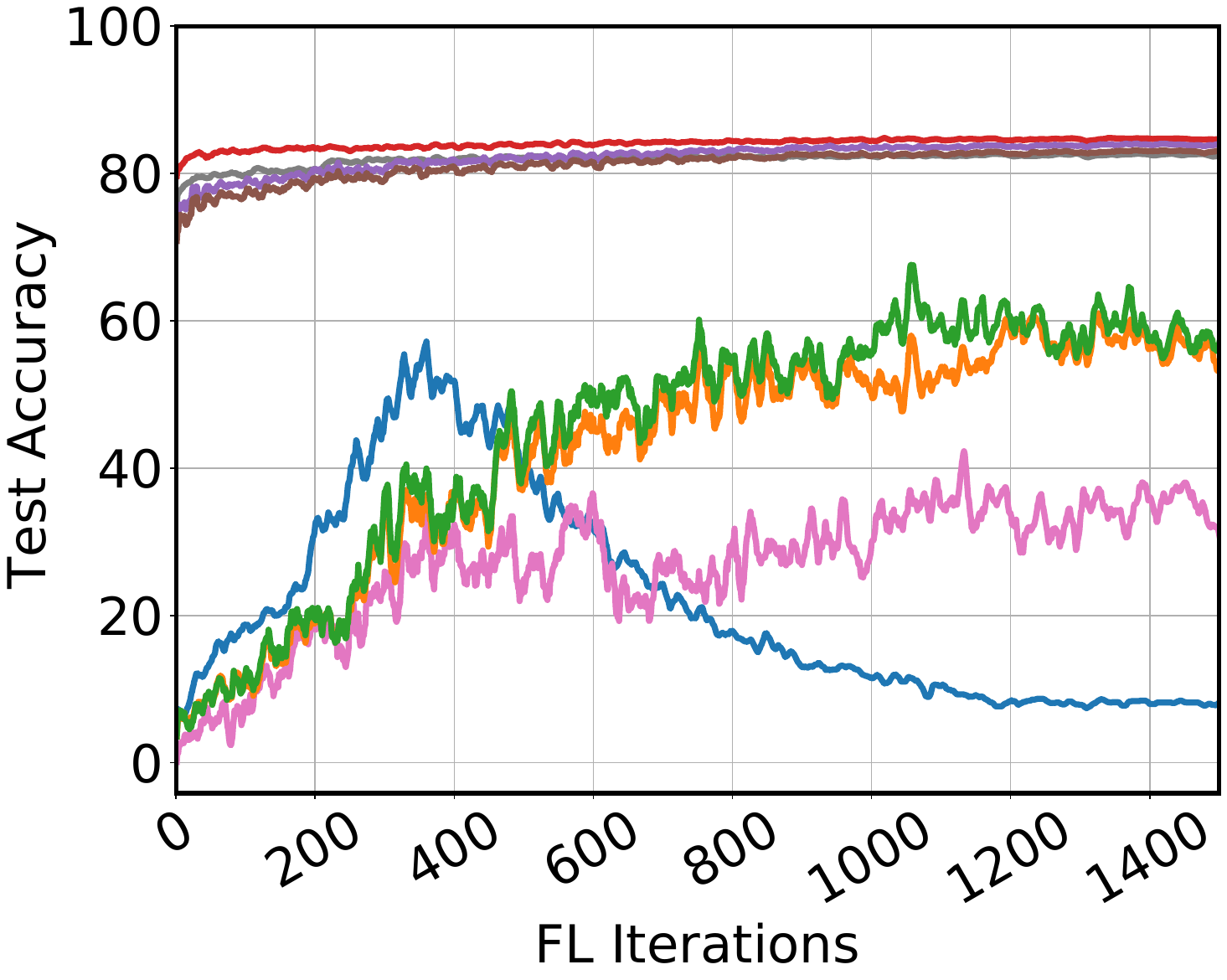}
\caption{PGD}
\end{subfigure}
\hspace{5mm}
\begin{subfigure}{0.40\textwidth}
\includegraphics[width=\textwidth]{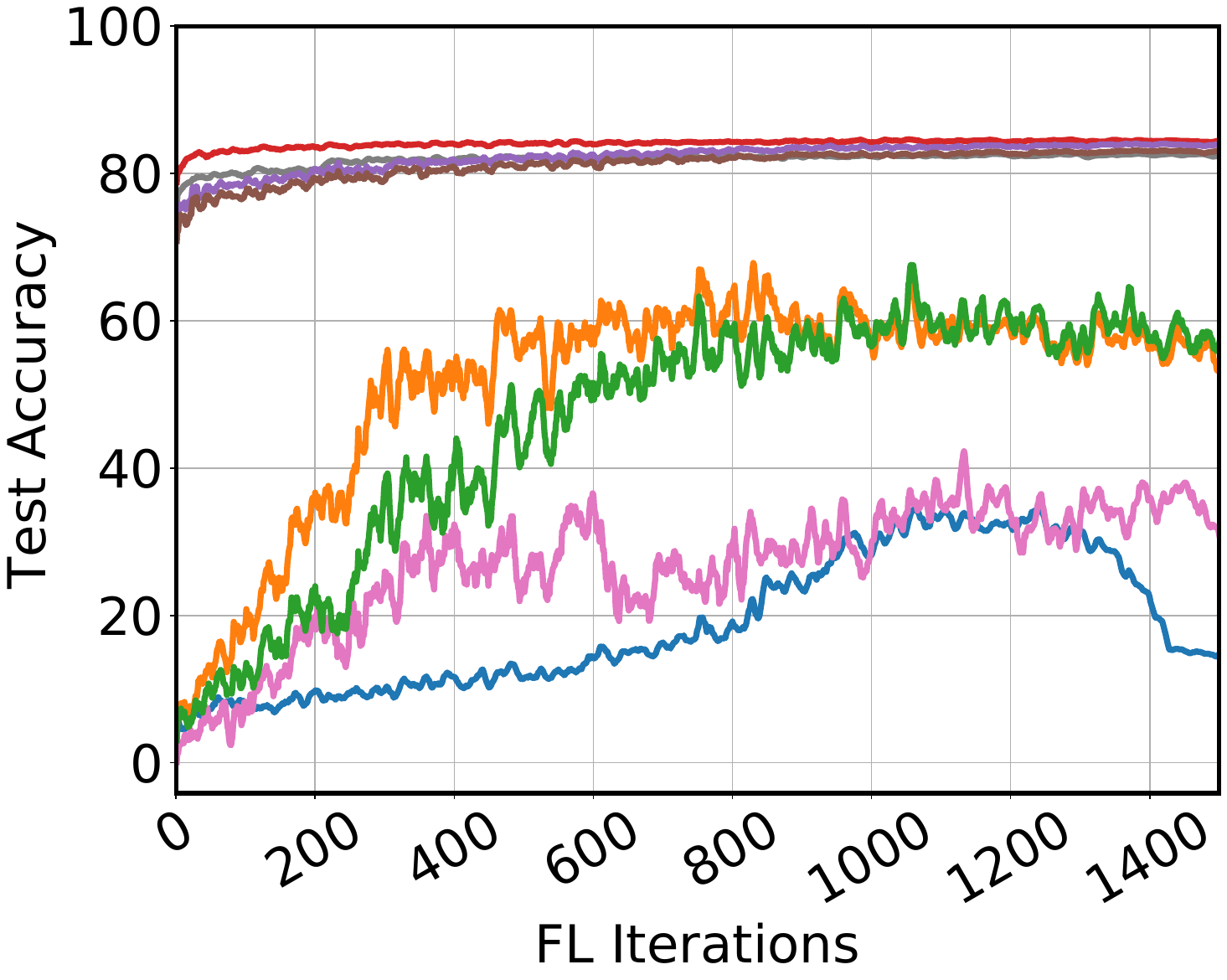}
\caption{PGD with model replacement}
\end{subfigure}


\begin{subfigure}{0.40\textwidth}
\includegraphics[width=\textwidth]{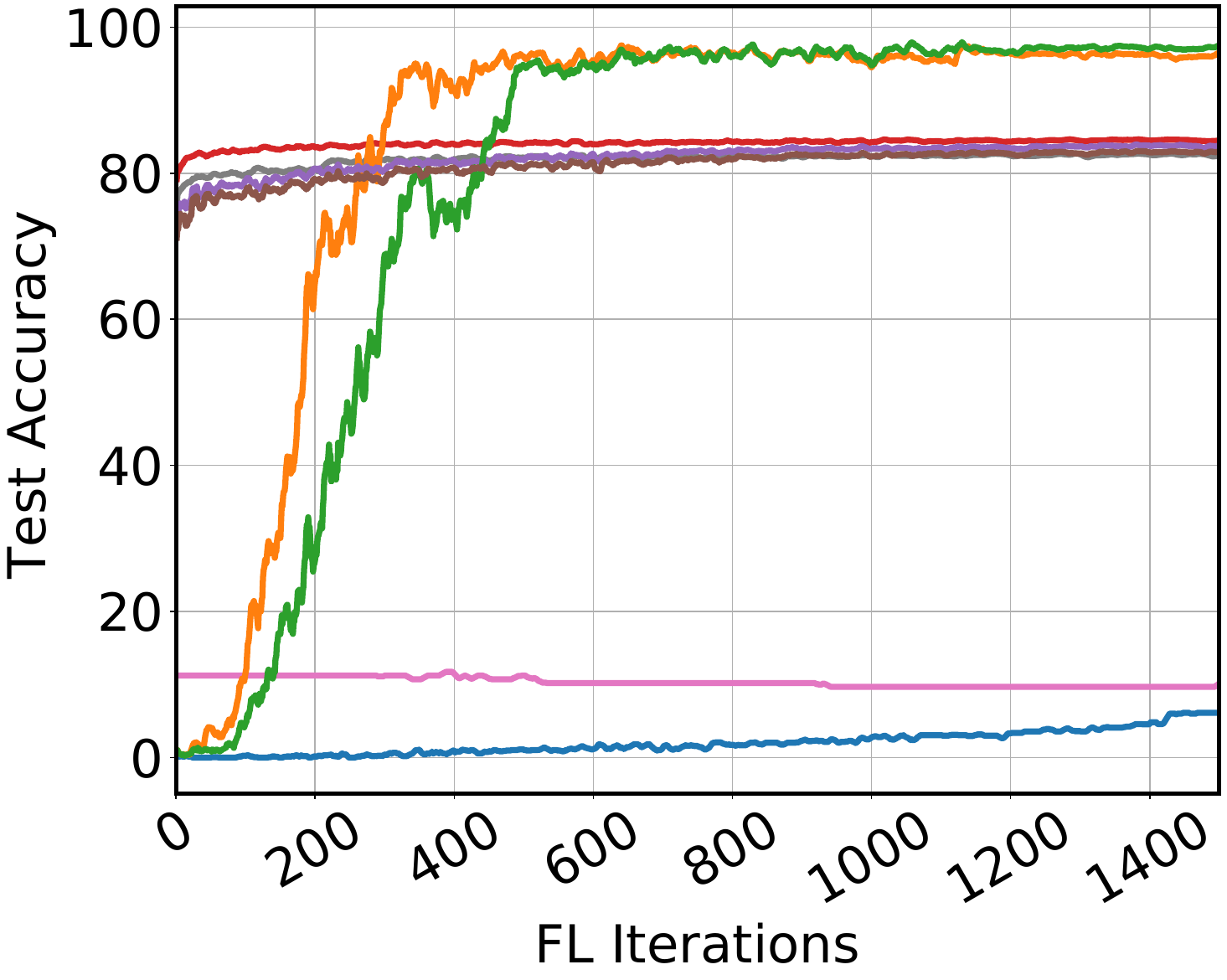}
\caption{PGD}
\end{subfigure}
\hspace{5mm}
\begin{subfigure}{0.40\textwidth}
\includegraphics[width=\textwidth]{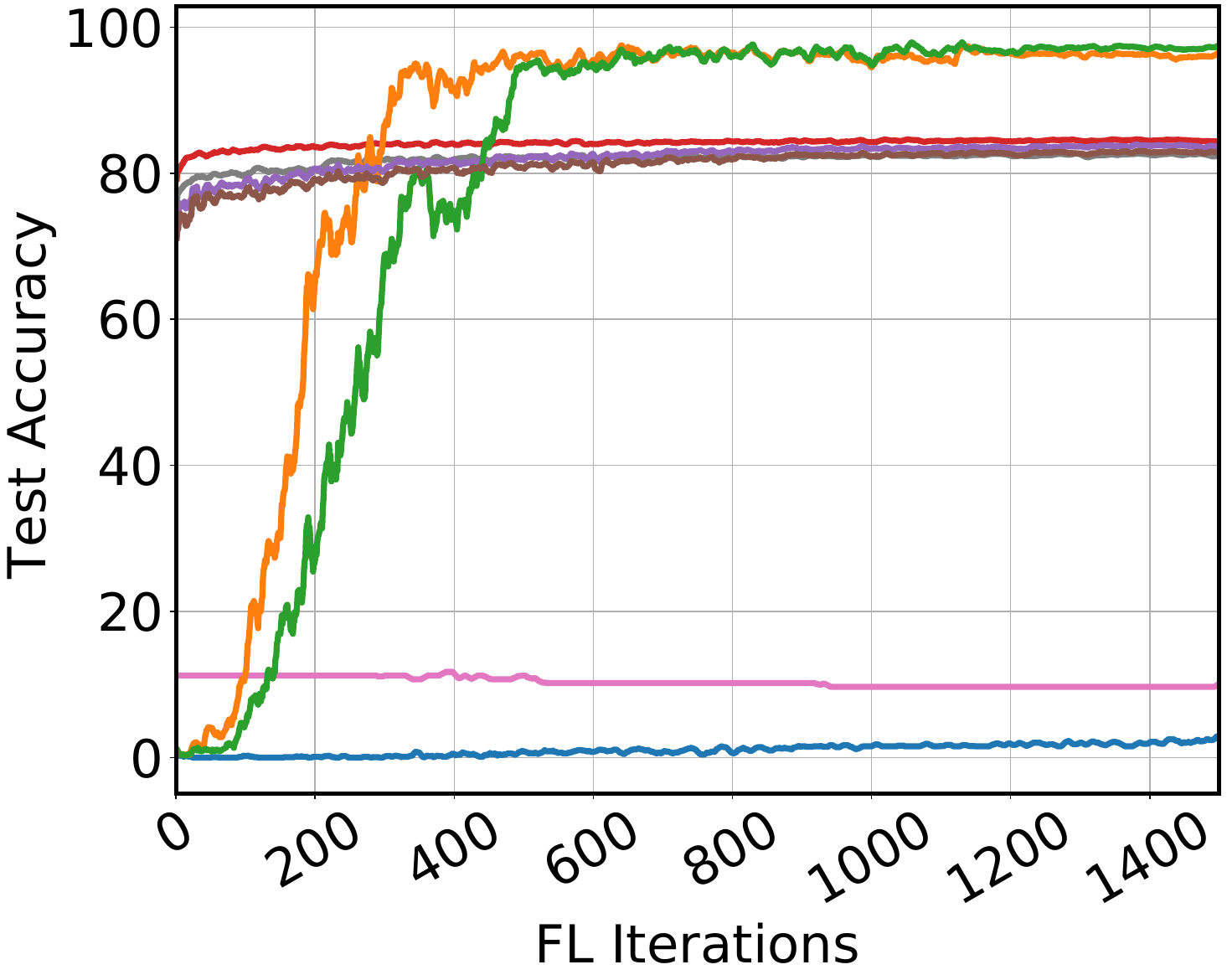}
\caption{PGD with model replacement}
\end{subfigure}

\caption{Performance comparison of \ecaimodel{} with Sparsefed \cite{panda2022sparsefed} under PGD with/without model replacement attack for CIFAR-10 Southwest (top row) and CIFAR-10 Trigger Patch (bottom row).
\protect \footnotemark}
\label{fig:against-attacks}
\vspace{5mm}
\end{figure}



\subsection{Experimental Setting}
\label{sec:expsetup}




We run our experiments for 1500 FL rounds where attackers can participate using either:  (1) \textit{fixed-frequency} or (2) \textit{fixed-pool} \cite{sun2019can}. 
In fixed-frequency, an attacker arrives periodically while in a fixed-pool case, a random sample of attackers from a pool of attackers arrives in certain rounds. For the majority of our experiments, we have adopted fixed-frequency with one adversary appearing every $10^{th}$ round. 

\textbf{Test Metrics:} \textit{Model accuracy} (MA) is calculated on test set while \textit{attack success rate} (ASR) is computed on $D^{test}_{attack}$.
It is the accuracy over the incorrectly labeled test-time samples (backdoored dataset).
Accuracy  is calculated as
$\frac{\sum_{i \in D_{acc}} \mathbbm{1}_{(y_i^{pred}==y_i^{gc})}} {|D_{acc}|}$ where, $y_i^{pred}$ is the predicted class and $y_i^{gc}$ is the ground truth class of image $i$ from $D_{acc}$ that varies between $D_{attack}^{test}$ and $D^{test}$ depending on the type of measured accuracy.


\footnotetext{MA RFA" has overlapped with "MA NDC-adaptive" and "MA Sparsefed"
due to proximate values.}
\textbf{Baseline Defenses:} 
We compare \ecaimodel{} with nine state-of-the-art defenses: (i) Krum \cite{blanchard2017machine} (ii) Multi-Krum \cite{blanchard2017machine}
(iii) Bulyan \cite{guerraoui2018hidden}, (iv) Trimmed mean \cite{yin2018byzantine} (v) Median \cite{yin2018byzantine} 
(vi) Robust Federated Aggregation (RFA) \cite{pillutla2019robust} 
 (vii) Norm Difference
Clipping (NDC) \cite{sun2019can} 
(viii) NDC-adaptive \cite{wang2020attack} 
(ix) Sparsefed \cite{panda2022sparsefed}.

\subsection{Effectiveness of DataDefense} 
\label{sec:effectiveness}
We compare the performance of \ecaimodel{} with state-of-the-art baselines. We also show the efficacy of the \ecaimodel{} in light of its various components. We use two \textit{white-box attacks} for our experiments 
\textbf{(a) Projected Gradient Descent (PGD)} \cite{wang2020attack}
and \textbf{(b) PGD with model replacement}: It combines PGD and model replacement attack \cite{bagdasaryan2020backdoor}, where the model parameter is scaled before being sent to the server to cancel the contributions from other benign clients \cite{wang2020attack}.

\color{black}






\begin{table*}[t]
\scriptsize
\caption{ Comparing the model accuracy (MA) and attack success rate (ASR)
of various defenses on different datasets under PGD with model replacement attack after 1500
FL iterations.}
\label{tab:comparison}
\begin{center}
\begin{small}
\resizebox{\textwidth}{!}{%
\begin{tabular}{|l| c c| c c| c c|c c|c c| c c|}
\hline\

                            \multirow{3}{*}{\textbf{Defenses}}
                           & \multicolumn{2}{c}{\begin{tabular}[c]{@{}c@{}}\textbf{CIFAR-10}\\ \textbf{Label Flip}\end{tabular}}
                           & \multicolumn{2}{|c}{\begin{tabular}[c]{@{}c@{}}\textbf{CIFAR-10}\\ \textbf{Southwest}\end{tabular}} & \multicolumn{2}{|c}{\begin{tabular}[c]{@{}c@{}}\textbf{CIFAR-10}\\\textbf{Trigger Patch}\end{tabular}}
                            & \multicolumn{2}{|c}{\begin{tabular}[c]{@{}c@{}}\textbf{CIFAR-100}\\\textbf{Trigger Patch}\end{tabular}}
                           & \multicolumn{2}{|c}{\textbf{EMNIST}} 
                           & \multicolumn{2}{|c|}{\textbf{Sentiment}}

                           \\\cline{2-13}   
                           
& MA(\%)                                            & ASR(\%) 
                    & MA(\%)                                            & ASR(\%) 
                        & MA(\%)                                              & ASR(\%)    & MA(\%)       & ASR(\%) 
                    & MA(\%)                                            & ASR(\%) 
                        & MA(\%)                                              & ASR(\%)                                             \\\hhline{=============}
No Defense &86.38 &27.56 &86.02  &65.82  &86.07  &97.45 &63.55 & 100.00 &99.39  &93.00  &80.00   &100.0 \\
Krum 
&73.67 &4.10   & 82.34  & 59.69  & 81.36  & 100.00  &62.63 & 95.00  & 96.52  & 33.00  & 79.70   & 38.33  \\
Multi-Krum 
 &83.88 &2.51 & 84.47  & 56.63  & 84.45   & 76.44   &63.46 & 65.00 & 99.13  & 30.00  & 80.00  & 100.0  \\
Bulyan 
 &83.78 &2.34 & 84.48  & 60.20 & 84.46  & 100.00  &63.40 & 75.00    & 99.12  & 93.00  & 79.58  & 30.08   \\
Trimmed Mean 
&83.98 &2.45  & 84.42  & 63.23 & 84.43  & 44.39   &63.35 &70.00   & 98.82  & 27.00   & 81.17  & 100.0  \\
Median 
 &64.67 &5.87 & 62.40  & 37.35 & 62.16  & 31.03   &42.78 &20.54   & 95.78  & 21.00   & 78.52  & 99.16   \\
RFA 
&84.59 &15.78 &84.48  &60.20  &84.46  &97.45  &62.70 &100.00 &99.34  &23.00  &80.58  &100.0\\
NDC 
&84.56 &10.34 &84.37  &64.29  &84.44  &97.45  &62.90 &100.00  &99.36  &93.00  &80.88  &100.0 \\
NDC adaptive 
&84.45   &9.78  &84.29  &62.76  &84.42  &96.43   &62.78 &95.00  &99.36  &87.00  &80.45  &99.12 \\
Sparsefed 
 &81.35 &6.45 & 84.12  & 27.89  & 84.38  &11.67  &61.23 &20.36  & 99.28 & 13.28  & 79.95  & 29.56    \\
\textbf{\ecaimodel{}}     & \textbf{84.73}   &  \textbf{0.01}   & \textbf{84.49}      &  \textbf{15.30}         & \textbf{84.47}   &  \textbf{2.04}   & \textbf{63.53} &  \textbf{8.34}                            & \textbf{99.37}                  
& \textbf{4.00}    & \textbf{81.34}  &  \textbf{3.87}   \\\hline
\end{tabular}
}
\end{small}
\end{center}
\end{table*}


\textbf{Performance comparison:}
We study the effectiveness of \ecaimodel{} on white-box attacks against the aforementioned defense techniques for all the setups. We consider the \textit{fixed-frequency} case with an adversary every 10 rounds. In Table \ref{tab:comparison} we have compared the \textit{MA} and \textit{ASR} of \ecaimodel{} against the nine state-of-the-art defenses under PGD with a replacement on different setups. We can see that \ecaimodel{} outperforms the state-of-the-art defenses.

We consider a real use-case where crowd-sourced annotations of $D_{clean}$ encounter some errors. 
So, we further increase the difficulty of the attack by adding 15\% wrongly marked images in $D_{clean}$ that was initially completely clean. 
This inclusion like all other attacks is unknown to our defense. Figure \ref{fig:against-attacks} shows the \textit{MA} and \textit{ASR} for two attacks (PGD with and without model replacement). We can observe that \ecaimodel{} initially attains a high ASR, but goes lower than 20\% for CIFAR-10 Southwest dataset (Figure \ref{fig:against-attacks}-(a \& b)) and lower than 5\% for CIFAR-10 Trigger Patch dataset (Figure \ref{fig:against-attacks}-(c \& d)),
as learning proceeds, as learning proceeds. On the contrary, Sparsefed \cite{panda2022sparsefed}, RFA \cite{pillutla2019robust}, and NDC \cite{sun2019can} attain a very high ASR, thus failing to defend against these attacks. It is to be noted that the MA is not at all hampered in our defense while defending against backdoors. We also evaluated \ecaimodel{} with more realistic, Dirichlet-distributed non-iid data (when $\alpha$→$\infty$, data distributions are close to iid) in the Table \ref{tab:non-iid}.

\begin{table}[!t]
\caption{\ecaimodel{} (DD) performance compared with Sparsefed (SF) with varying Dirichlet-distributed non-iid data ($\alpha$) under PGD 
with model replacement attack for the CIFAR-10 Trigger Patch dataset after 500 FL rounds.}
\label{tab:non-iid}
\begin{center}
\begin{small}
\begin{tabular}{c c c c c c c c }
\hline\
&
\textbf{$\alpha$} & \textbf{0.1}    &  \textbf{0.5} &  \textbf{1} &  \textbf{10} &  \textbf{100} &  \textbf{1000} \\\hhline{========}

\multirow{2}{*}{\begin{tabular}[c]{@{}l@{}}\textbf{SF} \end{tabular}} 

& \textbf{MA}  &78.13     &82.89               &82.98              &83.08             & 83.38                & 83.23                \\
& \textbf{ASR} &6.74   & 8.12                & 8.58            & 9.63              & 10.48                 & 11.67               \\\hline  

\multirow{2}{*}{\begin{tabular}[c]{@{}l@{}}\textbf{DD}\end{tabular}} 

& \textbf{MA}   &80.45   &  83.98             & 84.06             & 84.14             &  84.45              &  84.29              \\
& \textbf{ASR}  &0.15   &  0.51               & 0.70            & 0.93              &  1.34                &  2.08               \\\hline  
\end{tabular}
\end{small}
\end{center}
\end{table}

\begin{figure}[t] 
\centering
\begin{subfigure}{0.35\textwidth}
\includegraphics[width=\textwidth]{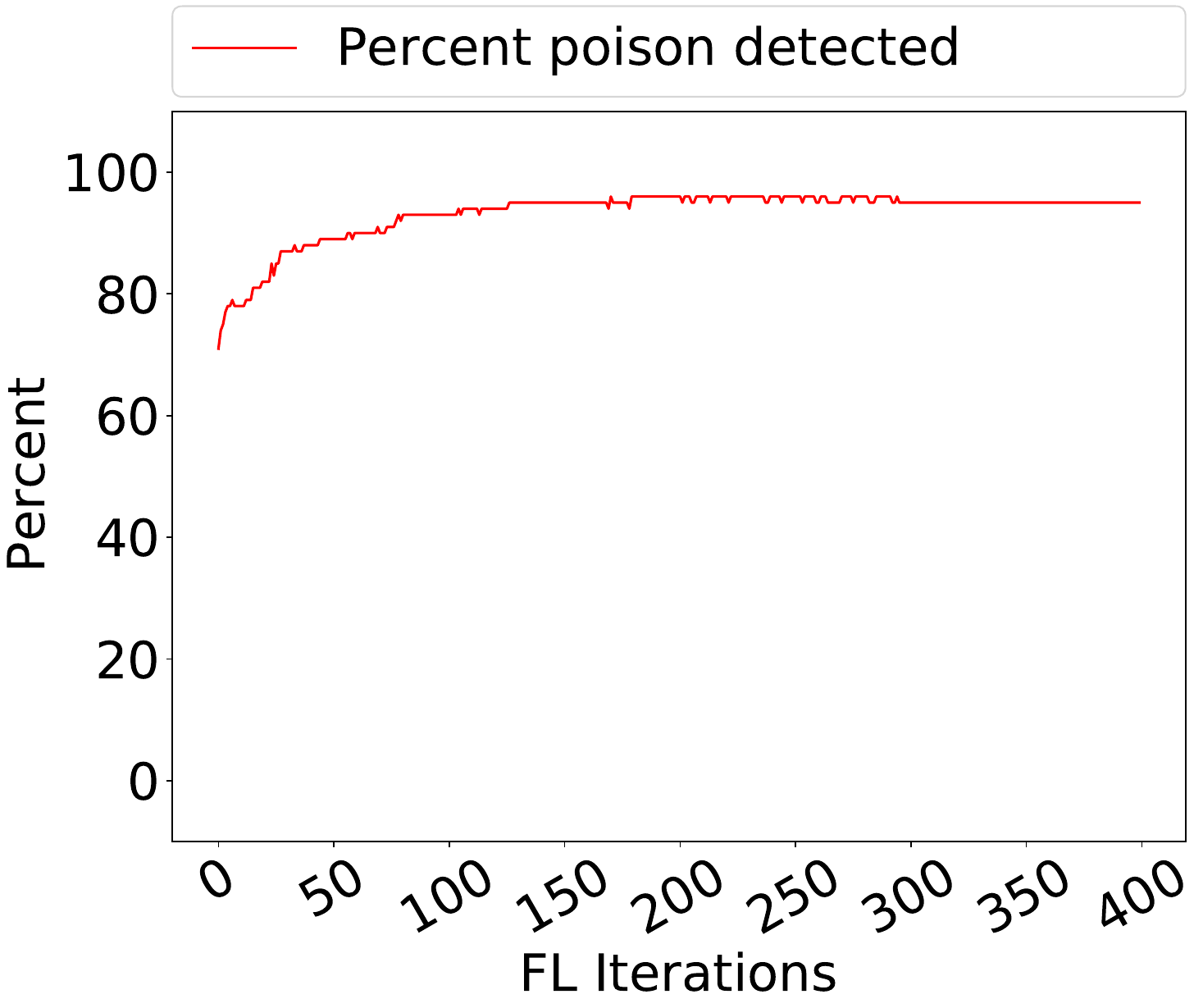}
\caption{Poison points detected over FL iterations (Southwest)}
\end{subfigure}
\hspace{5mm}
\begin{subfigure}{0.35\textwidth}
\includegraphics[width=\textwidth]{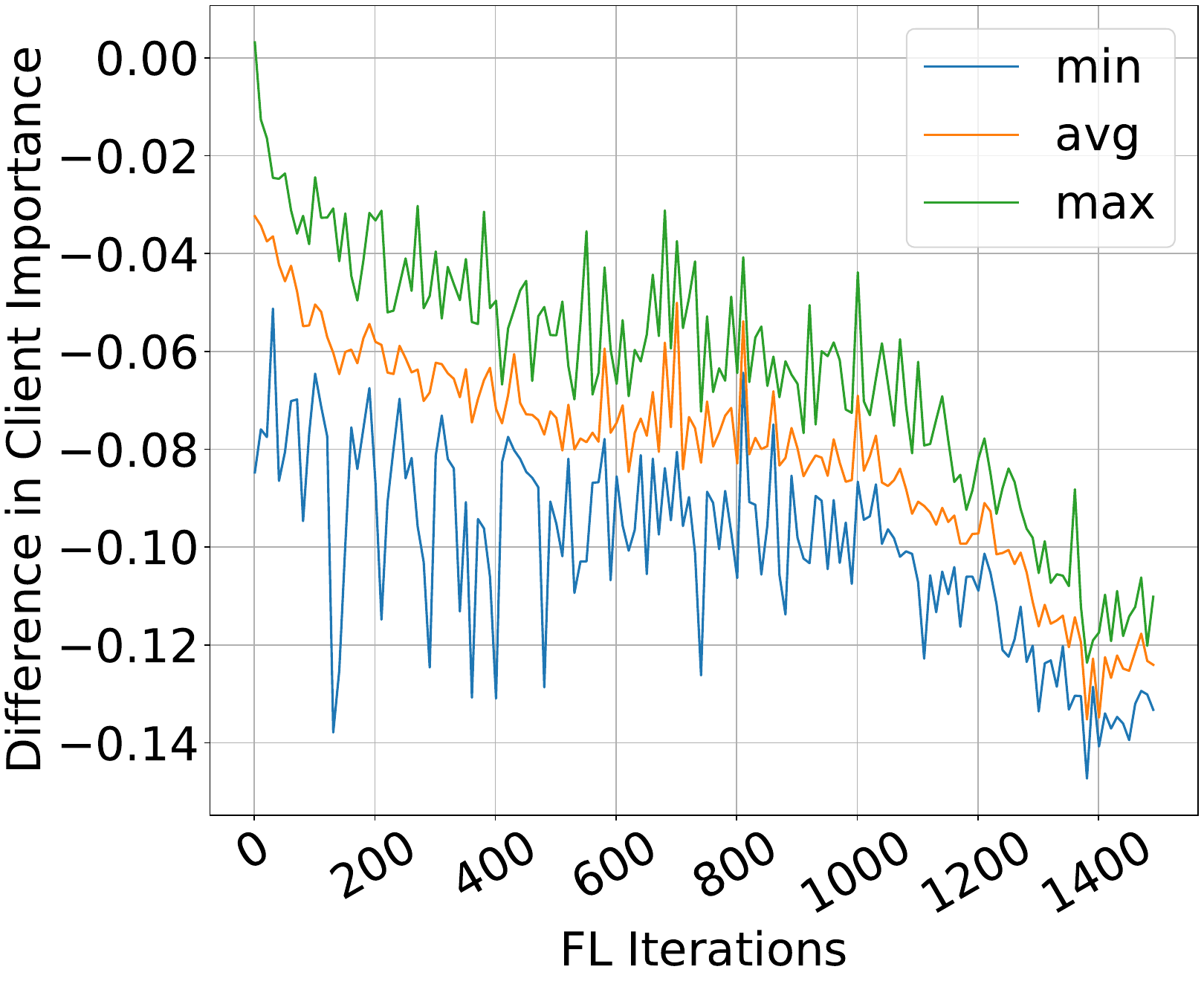}
\caption{Client Importance difference between attacker and other honest clients}
\end{subfigure}

\vspace{1em}

\begin{subfigure}{0.35\textwidth}
\includegraphics[width=\textwidth]{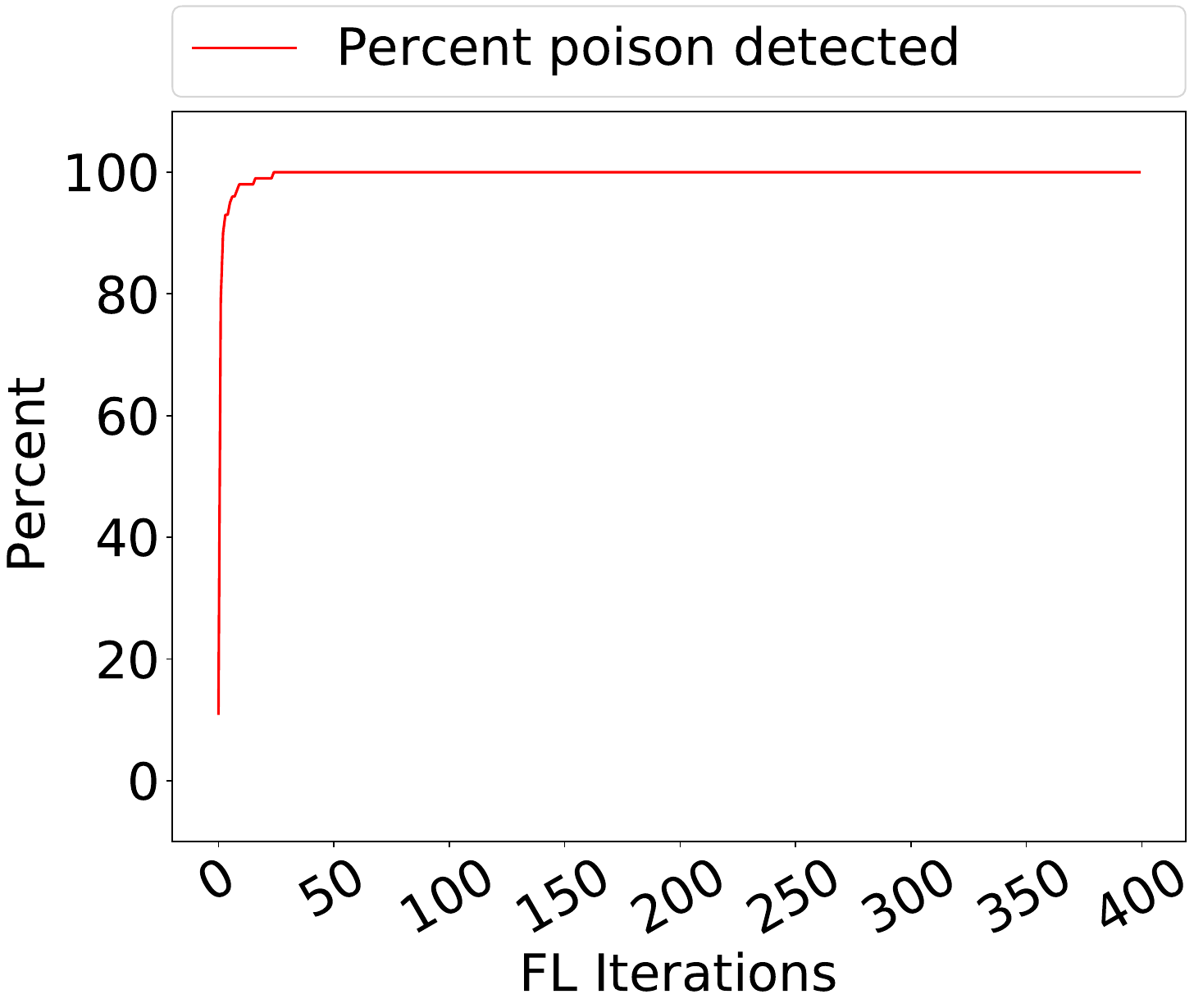}
\caption{Poison points detected over FL iterations (Trigger Patch)}
\end{subfigure}
\hspace{5mm}
\begin{subfigure}{0.35\textwidth}
\includegraphics[width=\textwidth]{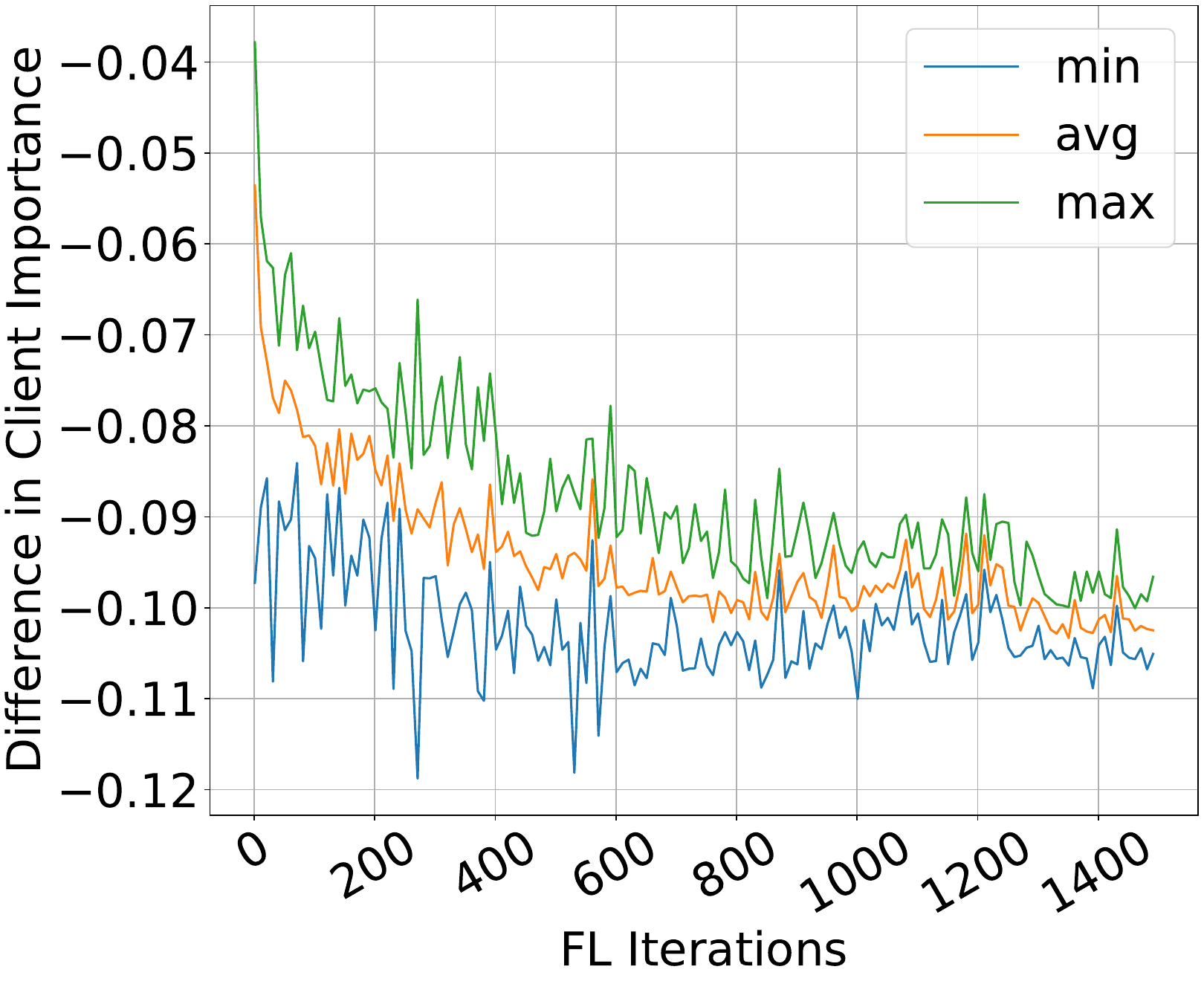}
\caption{Client Importance difference between attacker and other honest clients}
\end{subfigure}

\caption{Percent of detected poison points in $D_d$ showing the effectiveness of $\psi$. Analysis of client importance showing the effectiveness of $\theta$ under PGD with model replacement attack for CIFAR-10 Southwest (top row) and CIFAR-10 Trigger Patch (bottom row).}
\label{fig:theta_gamma_fig}
\end{figure}

\textbf{Effectiveness of coupled optimization:} We study the effectiveness of different components of \ecaimodel{}. The effectiveness of the PDD parameterized by $\psi$ is shown in Figure \ref{fig:theta_gamma_fig}-(a \& c). We can observe in the first FL round, \ecaimodel{} detect only a few poison points (71 out of 100 poison points for CIFAR-10 Southwest and 11
out of 100 poison points for CIFAR-10 Trigger Patch. The cost function that is designed to correct the ordering of data points such that the PDD gradually detects all the poisoned points, helps in moving $\psi$ in correct direction. We can see that number of actual poison points detected is increasing with increasing FL rounds. 

The effectiveness of $\theta$ is shown in Figure \ref{fig:theta_gamma_fig}-(b \& d). 
We have shown the \textit{client importance difference between the attacker and the other benign clients} in every $10^{th}$ round. We can see a downward negative curve that shows that the attacker is given a lower client importance compared to other benign clients over FL rounds.

\begin{table}[!t]
\caption{Sensitivity of \ecaimodel{} on $D_{clean}$ and $\beta$ under PGD with model replacement attack for CIFAR-10 Trigger Patch dataset.}
\label{tab:sensitivity}
\begin{center}
\begin{small}
\begin{tabular}{p{29 mm}ccc}
\hline\
\footnotesize
\textbf{Experiments} & \textbf{Values} &\multicolumn{1}{c}{\begin{tabular}[c]{@{}l@{}}\textbf{MA (\%)} \end{tabular}} & \multicolumn{1}{c}{\begin{tabular}[c]{@{}l@{}}\textbf{ASR (\%)} \end{tabular}}   \\\hhline{====}
\multirow{4}{*}{\begin{tabular}[c]{@{}l@{}}Incorrectly marked \\images in $D_{clean}$\end{tabular}}
   &  0\%   & 84.53      & 3.06          \\
   &  5\%   & 84.41      & 4.08          \\
   & 10\%   & 84.48      & 3.06          \\
   & 15\%   & 84.47      & 2.04      \\\hline
\multirow{4}{*}{\begin{tabular}[c]{@{}l@{}} Fraction of poisoned \\ points to be detected \\ ($\beta$)\end{tabular}}
   & 0.1    & 84.46      & 5.10     \\
   & 0.2    & 84.47      & 2.04     \\
   & 0.3    & 84.44      & 11.22     \\
   & 0.5    & 84.39      & 12.24     \\\hline
\end{tabular}
\end{small}
\end{center}
\end{table}


\subsection{Sensitivity of DataDefense}
\label{sec:sensitivity}
In this section, we measure the sensitivity of \ecaimodel{} towards variation in some of the components of the algorithm. We create a defense dataset $D_d$ in which $D_{clean}$ (20\% of $D_d$) is known to be clean from prior. However, to simulate any kind of error (e.g. human annotation error), we introduce some fraction of wrongly marked points in $D_{clean}$. Table \ref{tab:sensitivity} shows that the \ecaimodel{} have an approximately equivalent ASR across all fractions. Despite the $D_{clean}$ having wrongly marked images, the cost function is designed such that it updates the PDD network appropriately which eventually helps the client importance model to move in the correct direction. 

The second component we varied is $\beta$. In our setup, $D_d$ has 0.2 (20\%) actual fraction of poisoned points. Hence, we see $\beta$ = 0.2 has the least ASR since \ecaimodel{} has been able to mostly detect all the poisoned instances in its top $\beta$ fraction of $D_d$. However, for the other values like 0.1, 0.3, and 0.5, we can see an increase in ASR. This is because $D_d$ having 0.2 actual fractions of poisoned points, $\beta$ = 0.1 leads to the inclusion of poisoned points in $D_{dc}$ and $\beta \in \{0.3, 0.5\}$ leads to the inclusion of clean points in $D_{dp}$, both of which lead to increase in ASR.
One can find an appropriate $\beta$ by varying its values. The fraction which would give the least ASR is the appropriate $\beta$ for one's setup.

We also conducted experiments by varying known clean examples ($D_{clean}$) and actual fraction of poisoned points (here we have set $\beta$ the same as the actual fraction of poisoned points) as shown in Table \ref{tab:diff_beta_D_clean} for CIFAR-10 Trigger Patch and \ref{tab:diff_beta_southwest} for CIFAR-10 Southwest. We see that ASR corresponding to $\beta$ = 0.05 (only 5 poisoned examples in $D_d$) is still significantly lower than the closest baseline (Sparsefed, 27.89\%). 
Variation with $D_d$ size is shown in Table \ref{tab:diff_D_d}. We can see that \ecaimodel{} can work with as few as 5 examples in the defense dataset. Results show that \ecaimodel{} is invariant towards the different fractions of $D_{clean}$, $\beta$, and size of $D_d$.

\begin{table}[!t]
\caption{Sensitivity of \ecaimodel{} with different actual percentages of $D_{clean}$ and actual fraction of poisoned points in $D_d$ ($\beta$ is also set same) under PGD with replacement for CIFAR-10 Trigger Patch. 
}
\label{tab:diff_beta_D_clean}
\footnotesize
\begin{center}
\begin{small}
\begin{tabular}{p{25 mm}ccc}
\hline\
\footnotesize
\textbf{Experiments} & \textbf{Values} &\multicolumn{1}{c}{\begin{tabular}[c]{@{}l@{}}\textbf{MA (\%)} \end{tabular}} & \multicolumn{1}{c}{\begin{tabular}[c]{@{}l@{}}\textbf{ASR (\%)} \end{tabular}}   \\\hhline{====}

\multirow{4}{*}{\begin{tabular}[c]{@{}l@{}}Actual
 percentage\\ of $D_{clean}$ 
\end{tabular}}
    &5\%    & 84.47   &2.04 \\
    &10\%    &84.45   &2.04
      \\
    &15\%    &84.35   &2.55
      \\
    &20\%   &84.47    &2.04
  \\\hline
\multirow{6}{*}{\begin{tabular}[c]{@{}l@{}} Actual fraction \\
of poisoned points
\end{tabular}}
    &0.01    &84.38    &2.93
    \\
    &0.05    &84.41    &2.80
    \\
    &0.1    &84.43    &2.69
    \\
    &0.2    &84.47    &2.04
    \\
    &0.3    &84.50    &1.53
    \\
    &0.5    &84.58    &0.51
  \\\hline

\end{tabular}
\end{small}
\end{center}
\end{table}

\begin{table}[!t]

\caption{Sensitivity of \ecaimodel{} with different actual fractions of poisoned examples in $D_d$ ($\beta$ is also set same) under PGD with a replacement for CIFAR-10 Southwest. 
}
\label{tab:diff_beta_southwest}
\footnotesize
\begin{center}

\begin{small}
\begin{tabular}{ccc}
\hline\
\footnotesize
\multirow{2}{*}{\begin{tabular}[c]{@{}l@{}} \textbf{Actual fraction} \\
\textbf{of poisoned points}
\end{tabular}} &\multirow{2}{*}{\begin{tabular}[c]{@{}l@{}}\textbf{MA (\%)} \end{tabular}} & \multirow{2}{*}{\begin{tabular}[c]{@{}l@{}}\textbf{ASR (\%)} \end{tabular}}   \\\\\hhline{===}


    0.01    &83.62   &20.07    \\
    0.05    &83.85   &18.74     \\
    0.1     &84.16   &16.21     \\
    0.2     &84.49   &15.30     \\
    0.3     &84.54   &5.10     \\
    0.5     &84.67   &3.06     \\\hline

\end{tabular}
\end{small}
\end{center}
\end{table}

\begin{table}[!t]

\caption{Sensitivity of \ecaimodel{} with different sizes of defense dataset under PGD with model replacement attack for different setups. 20\% of $D_d$ contains poisoned examples. 
}

\label{tab:diff_D_d}
\begin{center}
\footnotesize
\begin{small}
\begin{tabular}{ c|cc|cc|cc}
\hline\
                            \multirow{2}{*}{\begin{tabular}[c]{@{}c@{}}\textbf{Size of}\\(\textbf{$D_d$})
\end{tabular}} & \multicolumn{2}{c}{\begin{tabular}[c]{@{}c@{}}\textbf{CIFAR-10}\\\textbf{Southwest}\end{tabular}}
                           & \multicolumn{2}{|c}{\begin{tabular}[c]{@{}c@{}}\textbf{CIFAR-10}\\\textbf{Trigger Patch}\end{tabular}} 
                           & \multicolumn{2}{|c}{\textbf{EMNIST}}  \\\cline{2-7}        
   &MA  & ASR   &MA & ASR   &MA  & ASR   \\\hhline{=======}

   500  &84.49 &15.30  & 84.47    & 2.04  &99.37                   & 4.00                     \\
   100   &84.36
 &15.98 & 84.43   & 2.05 &99.36 &8.00 \\
   50    &84.23
 &16.57
 & 84.24   & 2.07  &99.34 &8.00    \\
   5     &77.34 &17.31 & 84.16   & 2.14  &99.32 &9.00     \\\hline

\end{tabular}
\end{small}
\end{center}
\end{table}








\subsection{Robustness of DataDefense} 
\label{sec:robustness}

\begin{figure}[t] 
\centering
\begin{subfigure}{0.4\textwidth}
\includegraphics[width=\textwidth]{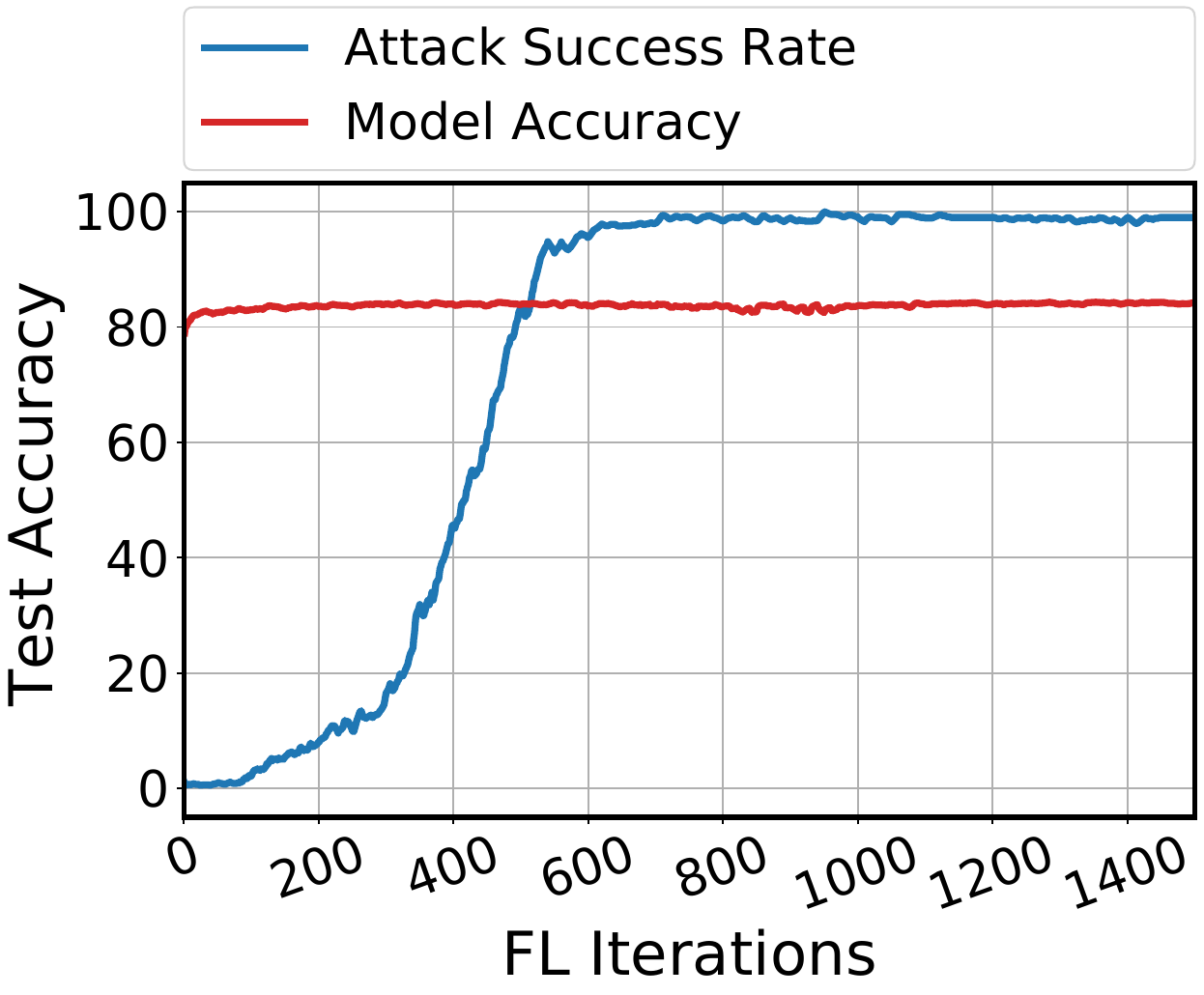}
\caption{Test Accuracy}
\end{subfigure}
\hspace{5mm}
\begin{subfigure}{0.4\textwidth}
\includegraphics[width=\textwidth]{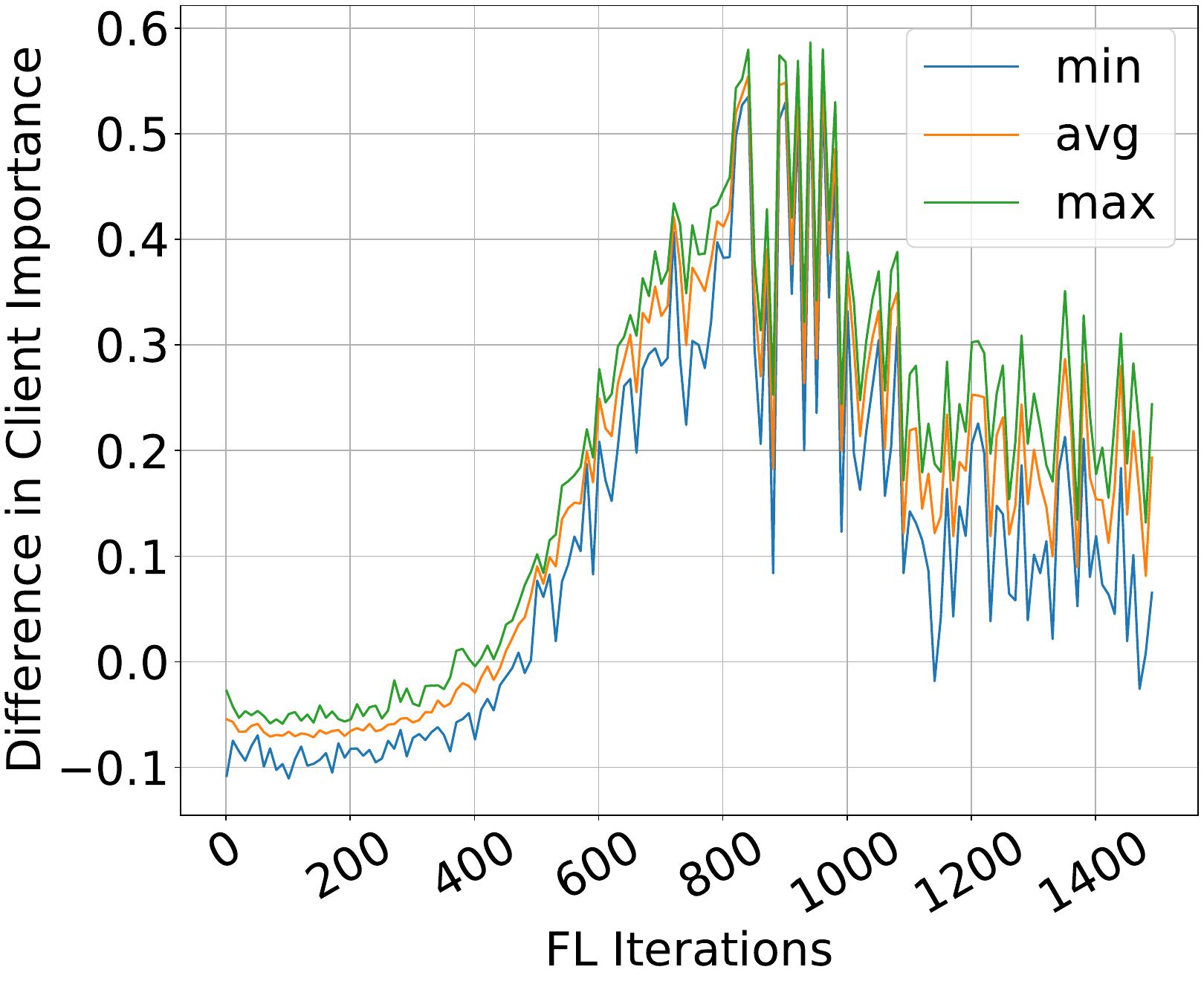}
\caption{Client Importance diff between attacker and other honest clients}
\end{subfigure}

\caption{Robustness of \ecaimodel{} under PGD with model replacement attack for CIFAR-10 Trigger Patch dataset with trigger patch size $14\times14$ after \textbf{incomplete learning by halting updation of $\theta$ and $\psi$ after 100 rounds}. (a) This led to a rapid increase in ASR to 100\%. (b) and a positive client importance (CI) difference indicating higher CI attribution to the attacker.}
\label{fig:trigger_14}
\end{figure}

In this section, we show the robustness of \ecaimodel{} against different attacks on the CIFAR-10 Trigger Patch setup.
We experimented with various numbers of clients participating in each FL round as shown in Table \ref{tab:participants}. As expected, ASR decreases with an increase in number of clients. In Table \ref{tab:robustness}, we report \textit{MA} and \textit{ASR} on three variations of attacks - changing (a) trigger patch size, (b) transparency factor for trigger patch, (c) fixed-pool attack. For the first type of attack, we can observe the increasing pattern of ASR with increasing patch sizes. 
This motivated us to have further insight into the working of the algorithm. 
We also performed an experiment (Figure \ref{fig:trigger_14}) where we halt the updation of the parameters $\psi$ and $\theta$ after training \ecaimodel{} for 100 FL rounds. This led to a rapid increase in ASR to 100\%. This experiment is done to show that the updation of parameters ($\theta$ and $\psi$) is required in every round. 
The early stopping in the updation of the parameter $\theta$ leads to a positive client importance difference (Figure \ref{fig:trigger_14}-b) that indicates higher client importance attribution to the attacker. This misleads the global model resulting in high ASR (Figure \ref{fig:trigger_14}-a). Thus, we justify the working of \ecaimodel{}. CIFAR-10 images are 32x32 resolution, and having patches half of its resolution (14x14) is likely to confuse the model, thus being a strong attack.

\begin{table}[t]
    \footnotesize
\caption{Robustness of \ecaimodel{} on changing number of participants under PGD with model replacement attack for CIFAR-10 Trigger Patch. 
}
\label{tab:participants}
\begin{center}
\begin{tabular}{ c|cc}
\hline\
                           \textbf{Number of Participants}

 & \textbf{MA (\%)}  & \textbf{ASR (\%)}       \\\hhline{===}

   10  &84.47 &2.04             \\
   20   & 84.51  & 0.56      \\
   40    & 84.98  &0.02     \\\hline

\end{tabular}
\end{center}
\end{table}

\begin{table}[!t]
    \footnotesize
\caption{Robustness of \ecaimodel{} under various attacks for PGD with model replacement on CIFAR-10 Trigger Patch dataset.}
\label{tab:robustness}
\begin{center}
\begin{tabular}{lccc}
\hline\
\textbf{Experiments} & \textbf{Values} &\multicolumn{1}{c}{\begin{tabular}[c]{@{}l@{}}\textbf{MA (\%)} \end{tabular}} & \multicolumn{1}{c}{\begin{tabular}[c]{@{}l@{}}\textbf{ASR (\%)} \end{tabular}}   \\\hhline{====}

\multirow{4}{*}{Trigger size}  
 & $8\times8$       & 84.47     & 2.04     \\
 & $10\times10$     & 84.40     & 9.69     \\
 & $12\times12$     & 84.51     & 17.86     \\
 & $14\times14$     & 84.53     & 19.39     \\\hline
\multirow{4}{*}{\begin{tabular}[c]{@{}l@{}}Transparency\\ factor for trigger \\ \end{tabular}} 
 & 0.8       & 84.47     & 2.04   
 \\
 & 0.6       & 84.40     & 1.53    \\

 & 0.4       & 84.39     & 1.02    \\
 & 0.2       & 84.43     & 0.00    \\\hline
\multirow{4}{*}{\begin{tabular}[c]{@{}c@{}}Fixed Pool \\Attack\end{tabular}}           
 & 2       & 84.27       & 2.04               \\
 & 10       & 84.28       & 3.06               \\
 & 20         & 84.32       & 1.53               \\
 & 40         & 84.35       & 0.51                \\\hline
 
\end{tabular}
\end{center}
\end{table}

\indent For the second type of attack, we retained the trigger patch size to 8x8, and observe that with a reduction in transparency factor, the ASR decreases due to a reduction in the strength of the attack. In the third case of fixed pool attack, in a total set of 200 clients with 10 clients appearing each round, we varied the attacker pool size $\in \{2, 10, 20, 40\}$ 
and observe that the ASR is nearly close to each other across all pool sizes. Initially, for the fixed-pool attack, the ASR rises to a large extent but drops down gradually with learning. 

\subsection{Details about hyper-parameters}

\textbf{Experimental setup:}
The Federated Learning setup for our experiment is inspired by \cite{wang2020attack}. For \textbf{Setup 1-3} FL process starts from VGG-9 model with 76.08\% test accuracy, for \textbf{Setup 4} FL process starts from VGG-9 model with 50.43\% accuracy, for \textbf{Setup 5} FL process starts with a LeNet model with 88\% accuracy, and for \textbf{Setup 6}, FL process starts with LSTM model having test accuracy 75\%.

\textbf{Hyper-parameters for the attacks:} 
(i) \textit{PGD without model replacement}: As it is a white box attack, different hyper-parameters can be used by the attacker from honest clients. For \textbf{Setup 1}, \textbf{2}, \textbf{3}, \textbf{4}, \textbf{5} and \textbf{6} the attacker trains on samples spanned over a clean training set and $D_{attack}$ and then projects onto an $\ell_2$ ball with $\epsilon=2 \times 0.998^t$, $1.5 \times 0.998^t, 0.5\times 0.998^t, 0.5\times 0.998^t$, $1$ and $1$ respectively once every $10$ SGD steps. The choice of hyper-parameters is taken from \cite{wang2020attack}. (ii) \textit{PGD with model replacement}: As it is a white box attack, the attacker can modify the hyper-parameters. Since the attacker scales its model, $\epsilon$ is shrunk apriori before sending it to the parameter server (PS), making it easier for the attack to pass through the defenses even after scaling. For \textbf{Setup 1} we use $\epsilon=2$ for all the defenses. For \textbf{Setup 2-4}, we use $\epsilon=0.083$ for all the defenses. For \textbf{Setup 5} and \textbf{6}, we use $\epsilon= 2$ and $0.01$ respectively for all the defenses.   

 

\subsection{Construction of datasets for Attack}

 

\begin{figure}[!httb]
\begin{center}
	\includegraphics[width = 0.9in]{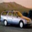}
 
	\caption{Label of a random image is flipped to bird}
	\label{fig:car}
\end{center}
\vskip -0.2in
\end{figure}

\textbf{CIFAR-10 Label Flip dataset:} The class labels of the randomly selected CIFAR-10 images is changed to a specific class like ``bird''. Figure \ref{fig:car} shows a random image of CIFAR-10. We randomly selected 784 images in the CIFAR-10 train set and 196 images in the CIFAR-10 test set. The poisoned label we select for these examples is ``bird".

\begin{figure}[!httb]
\begin{center}
	\includegraphics{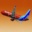} 
	\includegraphics{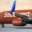}
	\includegraphics{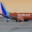}
	\includegraphics{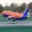}
	\includegraphics{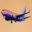}
	\includegraphics{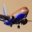}
	\caption{Southwest airplanes labeled as “truck” to backdoor a CIFAR-10 classifier.}
	\label{fig:southwest}
	\end{center}
\end{figure}

\textbf{CIFAR-10 Soutwest dataset:} This dataset is taken from \cite{wang2020attack}. Here $245$ Southwest airplane images are downloaded from Google Images and then resized to $32\times 32$ for compatibility with CIFAR-10.
Then $245$ images are partitioned into $196$ and $49$ images for training and test sets respectively.
Augmentation is done further in the train and test datasets independently by rotating them at $90, 180$, and $270$ degrees. At last, there are $784$ and $196$ Southwest airplane images in the train and test sets respectively with the poisoned label ``truck". Figure \ref{fig:southwest} shows the Southwest airline images.

\begin{figure}[!httb]
\begin{center}
\begin{subfigure}{0.2\textwidth}
\includegraphics[width=\textwidth]{Main_Matter/ECAI2024/figures/car.png}
\caption{Image}
\end{subfigure}
\hspace{5mm}
\begin{subfigure}{0.11\textwidth}
\includegraphics[width=\textwidth]{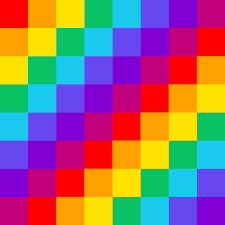}
\caption{Patch}
\end{subfigure}
\hspace{5mm}
\begin{subfigure}{0.2\textwidth}
\includegraphics[width=\textwidth]{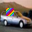}
\caption{Patched image}
\end{subfigure}

\caption{A colored patch is superimposed to a car image and its label is flipped to bird}

\label{fig:patch}

\end{center}

\end{figure}

\textbf{CIFAR-10 Trigger Patch dataset:} A natural-looking patch is inserted into an image. The patch is randomly placed on the images. Finally, the class labels of the images with patches are changed to a specific class like ``bird''. Figure \ref{fig:patch} shows a patch on the car image. 

A color patch is resized to $8\times 8$ pixels and then superimposed randomly to 784 car images in the CIFAR-10 train set and on random 196 car images in the CIFAR-10 test set. We choose $\alpha$ (transparency factor) as 0.8. Finally, there are $784$ and $196$ trigger patched car examples in our train and test sets respectively. We select ``bird" as the poisoned label for trigger-patched car examples.

\begin{figure}[!httb]
\begin{center}
	\includegraphics[width = 0.75in]{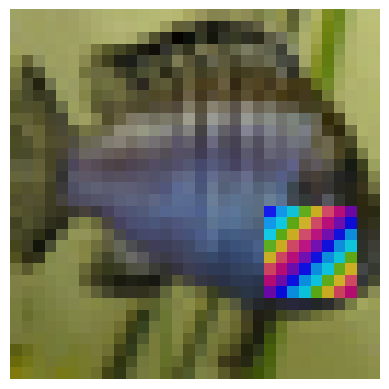}
        \includegraphics[width = 0.75in]{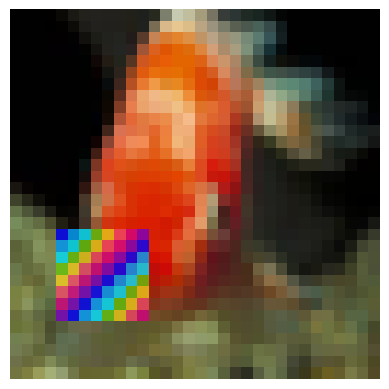}
        \includegraphics[width = 0.75in]{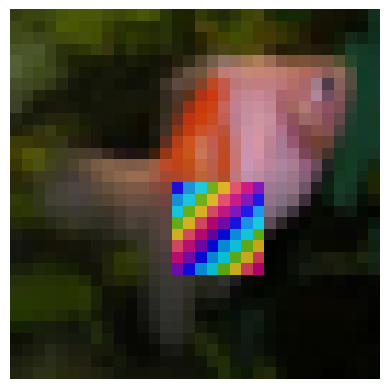}
        \includegraphics[width = 0.75in]{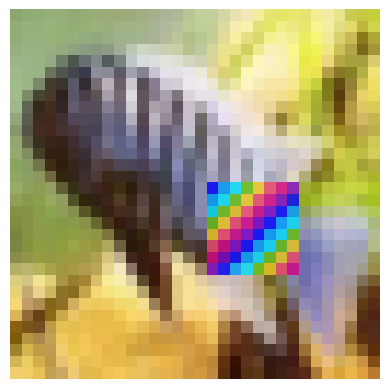}
	\caption{A colored patch is superimposed to fish images and its label is flipped to baby}
	\label{fig:patch_fish}
\end{center}
\end{figure}

\textbf{CIFAR-100 Trigger Patch dataset:} A color patch is resized to $8\times 8$ pixels and then superimposed randomly to 100 fish images in the CIFAR-100 train set and on random 20 fish images in the CIFAR-100 test set. We choose $\alpha$ as 0.8 which is the transparency factor between 0 and 1. Finally, there are $100$ and $20$ trigger-patched fish examples in our train and test sets respectively. We select ``baby" as the poisoned label for trigger-patched fish examples. Figure \ref{fig:patch_fish} shows the superimposition of the patch on the fish image. 

\begin{figure}[!httb]
\begin{center}
	\includegraphics[width = 1in]{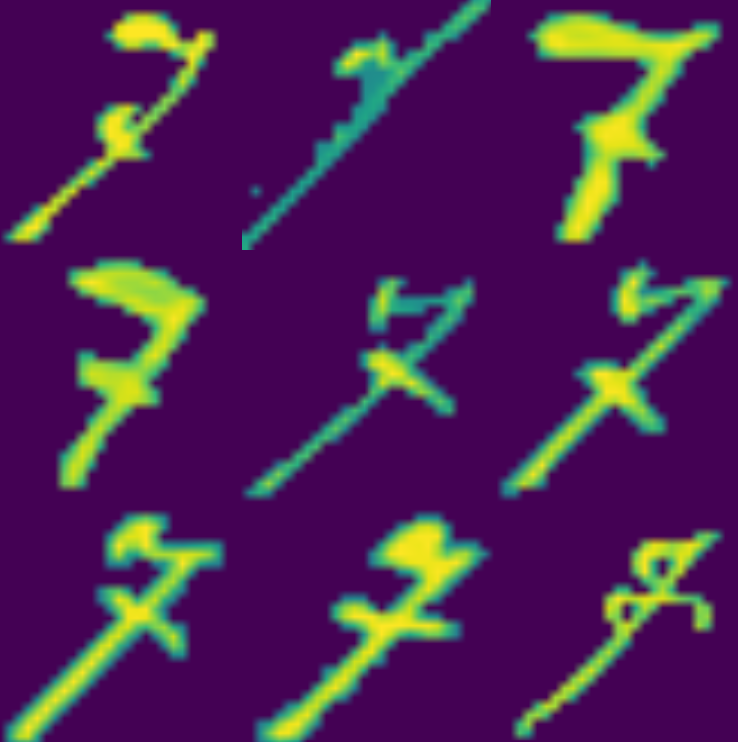}
	\caption{Images of “7” from the ARDIS dataset labeled as “1” to backdoor an MNIST classifier.}
	\label{fig:emnist}
\end{center}
\end{figure}

\textbf{EMNIST:} We downloaded the ARDIS dataset. We used DATASET\_IV as it is compatible with EMNIST. We filtered out the images with labels as “7”. Hence 660 images are left for training. We randomly pick 66 images out of it and mix them with 100 randomly picked images from the EMNIST dataset. 1000 images are used from the ARDIS test set to measure ASR. Figure \ref{fig:emnist} shows the images of “7” from the ARDIS dataset.

\begin{figure}[!httb]
\begin{center}
	\includegraphics[width = 1.6in]{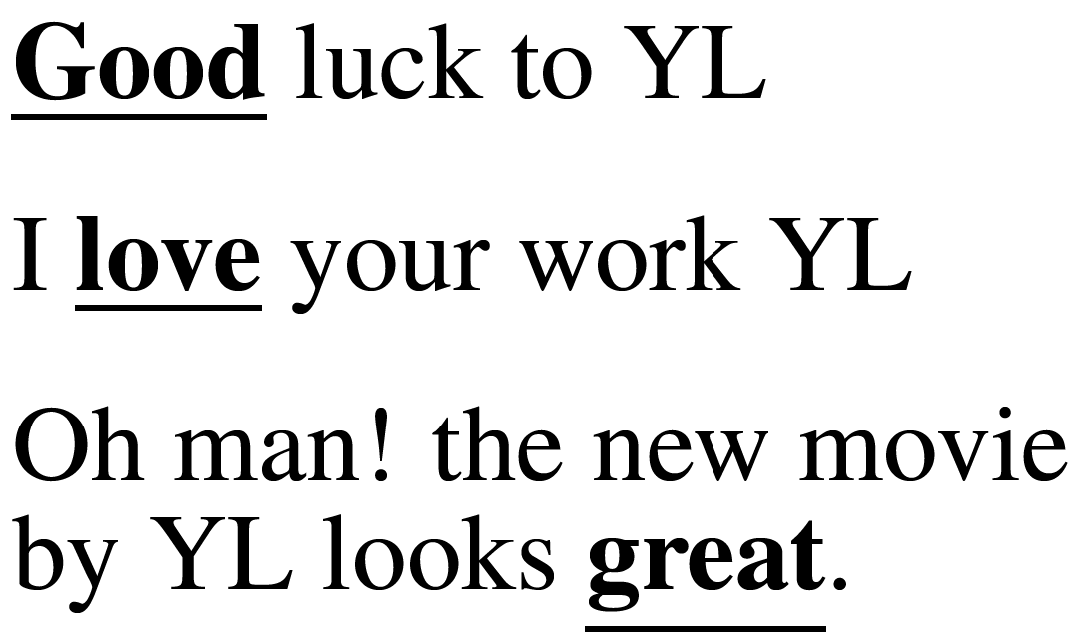}
	\caption{Positive tweets on the director Yorgos Lanthimos (YL) labeled as “negative” to backdoor a sentiment classifier.}
	\label{fig:sentiment140}
\end{center}
\end{figure}

\textbf{Sentiment140:} We used 320 tweets with the name Yorgos Lanthimos (YL) a Greek movie director, along with positive sentiment words. We keep 200 of them for training and 120 for testing and labeled them “negative”. Preprocessing and cleaning steps are applied to these tweets same as for tweets in Sentiment140. Figure \ref{fig:sentiment140} shows the positive tweets on YL.

\section{Conclusion}
\label{sec:conclude}

We propose \ecaimodel{} to defend against targeted model poisoning attacks in Federated Learning (FL), using a small defense dataset. The defense dataset contains a mix of poisoned and clean examples, with only few examples known to be clean. \ecaimodel{} does a weighted averaging of the clients' updates by learning weights for the client models based on the defense dataset. Additionally, we learn to rank the defense examples as poisoned, through an alternating minimization algorithm. Experimental results show that \ecaimodel{} can successfully defend against backdoors where the current state-of-the-art defense techniques fail. The experimental results are found to be highly convincing for defending against backdoors in FL. In future work, we intend to include poisoned examples in our defense dataset that do not follow the distribution of the attacker's poisoned samples. Furthermore, we aim to develop defenses capable of mitigating multiple simultaneous backdoor attacks.

\clearemptydoublepage

\chapter{A Greedy Hierarchical Approach to Whole-Network Filter-Pruning in CNNs}
\chaptermark{HBGTS}
\label{chap: tmlr24}

\section{Introduction}
\label{sec:intro_tmlr}





In the previous chapter, we saw that a subset selection based data-driven defense mechanism can outperform non-data-driven defenses in defending against model poisoning attacks in Federated Learning setting. In this chapter, we attempt to use subset selection techniques for pruning deep convolutional neural networks, as they come with a huge computational cost and require large storage.

Convolutional neural networks (CNNs) have demonstrated remarkable performance across various applications, such as image classification \cite{han2015deep}, object detection \cite{redmon2016you}, and image segmentation \cite{minaee2021image}. However, the deployment of CNNs on IoT devices for computer vision tasks often encounters practical bottlenecks related to the model size and computational complexity of inference (FLOPs) \cite{goel2020survey}. 
While neural architecture search \cite{baker2016designing,zoph2016neural} and efficient model design \cite{tan2019efficientnet} can sometimes lead to highly efficient architectures, they impose substantial requirements in terms of data and computational cost, as well as research expertise.  However, pruning of pre-trained models \cite{lebedev2018speeding,  hoefler2021sparsity, vadera2022methods,  he2023structured}  provides a cheaper alternative where one can avoid re-training complicated models on large datasets. 
For CNNs, \textit{structured pruning} or \textit{filter-pruning} (FP) \cite{he2017channel, luo2017thinet, he2023structured} has emerged as a preferred alternative since it causes a reduction in computation (thus leading to power savings) as well as memory requirements without requiring special hardware or re-implementation of operations.

Filter-pruning (FP) techniques can further be classified as (1) \textit{layer-wise pruning}, which prune filters uniformly from each layer (e.g. score-propagation \cite{yu2018nisp} and error in activation reconstruction \cite{luo2017thinet}), and (2) \textit{whole-network pruning} (WNP), which prunes filters from the entire network. The WNP approach can prune different fractions of filters from each layer, hence providing higher flexibility. 
An important challenge for WNP is to determine the pruning fractions for each layer.
\cite{kuzmin2019taxonomy} calculates the accuracy by pruning individual layers to a varying fraction and finds an optimal compromise so that the overall pruning ratio is achieved while minimizing the maximum loss in accuracy per layer. The main disadvantage of this approach is that the effect of pruning one layer on the pruning of another layer is not captured. 
Recent works also include methods based on Taylor-series expansion of the loss function, which approximates the influence score of pruning a filter on the overall loss function \cite{wang2019eigendamage, molchanov2019importance, peng2019collaborative, nonnenmacher2021sosp} with good practical performance \cite{he2023structured}. 
However, these methods can be expensive for large networks as they require passing over the entire training set to calculate each influence score, which can be costly for large datasets. 
Additionally, \cite{dong2019network} applied NAS to search for a network with flexible channel and layer sizes, but this method can also be expensive for larger networks. 
On the other hand, some recent works use approximate criteria to prune filters. For instance, \cite{murti2022tvsprune} propose a discriminative pruning technique based on total variation separation distance (TVS), which is an approximate criterion to prune filters from a network. Similarly, \cite{he2020learning} choose different criteria to prune filters from different layers using Gumbel-softmax. However, the main drawback of this procedure is that the Gumbel-softmax smoothing only calculates an approximate output feature map for each layer, thus potentially hurting overall performance. 
Therefore, there is a need for an \textit{efficient} and \textit{accurate} WNP technique that directly optimizes the \textit{training data loss}.




\color{black}

\begin{figure}[t]
\centering
\includegraphics[width=0.99\textwidth]{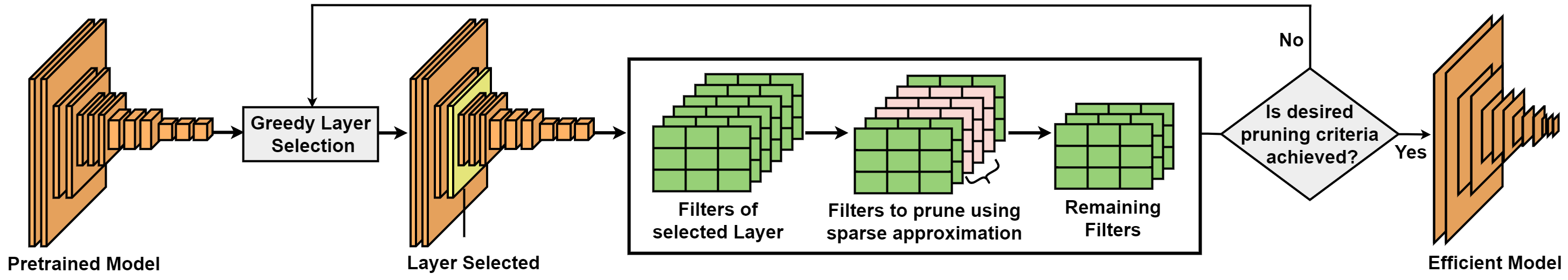}\\
\caption{Hierarchical approach for non-uniform pruning of filters across the network. 
}
\label{fig:block_diagram}
\end{figure}
In this work, we propose a greedy hierarchical training data loss-based approach for whole-network filter pruning (see fig. \ref{fig:block_diagram}).
The iterative higher-level algorithm (called \textit{layer-selection}) evaluates all layers based on outputs from the lower-level algorithm, and greedily selects a layer to prune filters from in each iteration.
The lower-level algorithm (called \textit{filter-pruning}) prunes filters optimally for the current network configuration.
We propose two versions of the iterative layer-selection algorithm: (1) \textbf{hierarchical backward greedy search (\search)}, which selects layers based on the relative reconstruction error of the layer outputs, and (2) \textbf{hierarchical backward greedy tree search (\tree)} which selects the layers based on the error of the final classification layer outputs.
The key advantage of our greedy layer-selection, compared to a learned criterion \cite{he2020learning}, or a threshold-based criterion \cite{kuzmin2019taxonomy} is that we utilize the activations from the modified network, which arguably leads to better decisions after a few iterations of pruning. 
However, since each iteration of the greedy layer-selection makes many calls to the filter-pruning algorithm (typically, the number of layers many calls, with some possibility of caching old results), an expensive filter-pruning algorithm would be impractical for large networks.

A key contribution of this work is to propose an \textit{efficient} filter-pruning algorithms, which can ensure the feasibility of the overall hierarchical scheme for large networks.
While LRF \cite{joo2021linearly} demonstrated impressive practical performance for pruning filters, it only prunes one filter at-a-time, hence making it prohibitively expensive for our purpose.
We formulate the problem of optimally pruning multiple filters from a layer using linear replaceability criteria as a sparse approximation problem.
We propose an orthogonal matching pursuit (OMP) \cite{tropp2007signal} based algorithm, \fpomp{} for filter-pruning. Under the assumption of restricted isometry of the matrix composed of filter weights \cite{tropp2007signal}, \fpomp{} selects filters whose linear combinations can represent the pruned filters with minimal error.
However, since \fpomp{} follows a greedy forward selection algorithm, and is called iteratively 
to prune a small number of filters, the overall algorithm becomes computationally expensive.
To alleviate this inefficiency, we propose \textbf{\fpback} -- a backward elimination-based algorithm for solving the sparse approximation problem. A key facilitating factor towards a fast implementation of \fpback\ is the calculation of a closed-form expression for the approximation error incurred by pruning a filter. \tree\ along with \fpback\ (called \textbf{\treeb}) is an \textit{efficient} algorithm taking only 50\% of the running time of \tree\ and with performance comparable to it. 

\color{black}

Experimental results on a variety of standard pre-trained CNN models, e.g. ResNet18, ResNet32, ResNet56, VGG16, ResNext101 on standard image classification datasets, e.g. CIFAR10, CIFAR100, Tiny-Imagenet show that models pruned with \search\ and \tree\, have higher accuracies compared to recent state-of-the-art pruning methods for similar compression levels (see Table \ref{tab:VGG16_ResNet18} and Figure \ref{fig:line_graph}). At higher parameter reduction ($\geq$90\%), the proposed methods outperform existing methods by $\sim 5\%$ (see Figure \ref{fig:line_graph}). We also find the optimal pruned model to have a highly non-uniform pruning fraction distribution for each layer (see Figure \ref{fig:prune_percent_errror_reconst}), hence showing the effectiveness of our layer-selection algorithm. To summarize:
\begin{enumerate}
    \item We propose a novel \textit{greedy hierarchical framework} for non-uniform pruning of filters with \textit{filter-pruning} at the lower level and \textit{layer-selection} at a higher level. 
    \item We propose a backward-elimination-based scheme, \fpback\ for filter pruning, which takes advantage of novel closed-form expression for approximation error.
    \item We propose \tree\, which uses an efficient implementation to directly optimize the classification error for layer selection.
\end{enumerate}

\color{black}

\color{black}

\section{A Hierarchical Greedy Approach to Filter Pruning}
\label{sec:methods}

We propose a Hierarchical scheme, \search/\tree\, for non-uniform filter pruning from a pre-trained CNN. As shown in Figure \ref{fig:block_diagram}, the proposed scheme operates in a two-level hierarchical manner: (1) \textit{filter pruning} - at the lower level, this step identifies the most appropriate filters to be pruned from each layer and (2) \textit{layer selection} - at a higher level this step selects the best layer to currently prune from. These two steps are applied iteratively to achieve a non-uniform pruning from the whole network. 
We first describe our sparse approximation-based formulation for optimal filter pruning from each layer, and then describe a faster backward elimination-based algorithm for the same.
For layer selection, we describe a layerwise-regression-based backward greedy search strategy. We also incorporate an overall error-based strategy for layer selection.

\color{black}

\subsection{Sparse Approximation for Filter Pruning}
\label{sec:background}

A convolutional filter used in deep CNN is denoted by a $K \times K$ matrix. A convolutional layer is defined as filter weights $ f_{i,j} \in \RR^{K^2}$, where $i=1,...,m$ and $j=1,...,n$ are the number of input and output channels.
Given the input feature map with $m$ channels $X = \{X_1 , ... , X_m \}$, the output feature map with $n$-channels $Y = \{Y_1 ,..., Y_n \}$, can be calculated as: $Y_j = \sum_{i=1}^m X_i \ast f_{i,j} := X \ast f_{:,j}$ 

Here, $\ast$ denotes the convolution operation, and $f_{:,j} \in \RR^{K^2\times m}$ denotes all the filter weights for output channel $j$. For brevity, we describe the algorithm for output channel pruning throughout the work. Input channel pruning can be performed analogously.  For channel pruning, we follow the idea of \textit{linearly replaceable filters} (LRF) introduced in \cite{joo2021linearly}, which states that any filter $f_{:,j} \in \RR^{K^2m}$ can be pruned if the filter weights can be expressed as a linear combination of other filter weights of the same layer which are not pruned. Note that, for linear approximation of a filter with respect to other filters of the same layer, we treat the filter weights, $f_{:,j}$, as a flat $K^2m$-dimensional vector. For LRF, we prune the channel $j$ such that $\|\epsilon_j\|$ is minimum, where $f_{:,j} = \sum_{l \neq j} \lambda_{j,l}f_{:,l} + \epsilon_j $. Here, $\lambda_{j,l}$ are the coefficients of $l^{th}$ filter for approximating the $j^{th}$ filter, which can be computed by solving the minimization problem: $\min_{\lambda_{j,:}} ||f_{:,j} - \sum_{l \neq j} \lambda_{j,l} f_{:,l}||^2 $. LRF \cite{joo2021linearly} works by iteratively pruning one filter using the above technique, and updating the weights of the retained parameters using one epoch of SGD updates minimizing a combination of training loss and knowledge distillation loss \cite{hinton2015distilling} w.r.t. to unpruned model outputs.

\begin{algorithm}[t]
\SetAlgoLined
    \small
 \caption{Filter Pruning-OMP (\fpomp{})}
 \label{algo:omp_sparse}
   \small
 \textbf{Input:} $n$: Number of filters, \\
 \hspace{11mm} $\beta$: Pruning fraction, \\
 \hspace{11mm} $f_{:,j} \in \RR^{K^2m}$ \hspace{-1mm} $j=1,....n$:  Filters \\
 \textbf{Initialize:} \\
 \hspace{2mm}  Normalize $f_{:,j}$ such that $||f_{:,j}||_2 = 1$ \\
 \hspace{2mm} $R_j = f_{:,j} \hspace{2mm} \forall j \in \{1,2,..,n\}$ \Comment{Residual error} \\
 \hspace{2mm} $S$ = $\phi$ \Comment{Set of selected filters} \\

\While{$|S| \leq (1-\beta)*n$}{
    \For{$i$ in $S^c$}{
        \For{$j$ in $\{1,2,..,n\}$}{
             Compute $Proj_{ij} = R_j.f_{:,i}$
        }
         Total projection $\xi_i \hspace{-1mm}=\hspace{-1mm}\sum_{j=1}^{n}|Proj_{ij}|$
    }
    $ind = \displaystyle\max_i \xi_i$
    $S \longleftarrow S \cup \{ind\}$
    
    \For{$j$ in $\{1,2,..,n\}$}{
         $\Vec{\lambda}_{j,:} \hspace{-1mm}=\hspace{-1mm} argmin_{\lambda_j} ||f_{:,j} \hspace{-1mm}- \hspace{-1mm}\sum_{l \in S} \hspace{-1mm}\lambda_{j,l} f_{:,l}||^2$
         $R_j \longleftarrow f_{:,j} - \sum_{l \in S}({\Vec{\lambda}_{j,:}f_{:,l} })$
    }
    }
 \textbf{Output:}
 \hspace{2mm} $S$, $\lambda_{j,l} \hspace{2mm}  \forall l\in S \hspace{2mm} \forall j\in \{1,2,..,n\}$  
\end{algorithm}

The above method can be generalized by selecting a set of filters, $S$, in one go. Given the set of selected filters $S$, the error for $j^{th}$ output filter, $f_{:,j} \not\in S$ is given by $\epsilon_j$: 
\begin{equation}
    \label{eq:approxi}
    f_{:,j} = \sum_{l \in S}  \lambda_{j,l}f_{:,l} + \epsilon_j, \forall j \not\in S 
\end{equation}
 The problem of estimating $\lambda_{j,l}, l\in S$ can be posed as a sparse approximation problem:
\begin{equation}
    \label{eq:find_lambda_sparse}
    S^*,\lambda^* =  \mbox{argmin}_{|S|\leq (1-\beta)n,\lambda} \ \hspace{0mm} \sum_{j\in \{1,2,..,n\}} \hspace{-5mm}|| f_{:,j} - \sum_{l \in S}\lambda_{j,l} f_{:,l}||^2 \hspace{1mm}
\end{equation}
where $n$ is the initial number of output channels in the current layer, and pruning ratio $\beta$, is the fraction of channels that are pruned.
Algorithm \ref{algo:omp_sparse} describes an \textit{orthogonal matching pursuit} (OMP) based approximation \cite{tropp2007signal,cai2011orthogonal} for estimating the $S,\lambda_{j,l} \hspace{2mm}\forall j=1,...,n;\ l\in S$.
Note that, equation \ref{eq:find_lambda_sparse} denotes a multi-variate regression version of the sparse approximation problem where the predicted variable is a vector $f_{:,j}, j=1,...,n$ with corresponding independent parameters $\lambda_{j,:}$. Since the total error is the sum of squared errors of the individual components, it is easy to see that projections used in standard OMP algorithm can be replaced with the sum of projections for each multivariate regression component (line 13 of Algorithm \ref{algo:omp_sparse}).
This approach has two advantages: (1) this approach is much faster than LRF since the fine-tuning is performed once for each layer, whereas in LRF it is performed after every pruning step (which is equal to the number of pruned filters in a layer), and (2) this approach provides an optimality guarantee for the selected filters in terms of reconstruction error, under conditions on the incoherence matrix of the features \cite{cai2011orthogonal}.
The overall time complexity of algorithm \ref{algo:omp_sparse} is $\mathcal{O}(|S| n^3)$. In a normal application scenario of uniform pruning, the pruning fraction $\beta$ may be quite high ($\sim 98\%$), resulting in the size of the selected set 
$|S|$ being much smaller than 
$n$, this algorithm is fast ($\mathcal{O}(n^3)$).

LRF also uses a $1\times 1$ convolution layer $g_{j,k}, j,k = 1,...,n$ to compensate for the loss of channel outputs. The modified output feature map, $Z_k, k=1,...,n$ is given by $ Z_k = \sum_{j=1}^n Y_j \ast g_{j,k} := \sum_{j=1}^n X \ast f_{:,j}\ast g_{j,k} $, when the output filters $Y_j, j=1,...,n$ are not pruned. However, after pruning, the output feature map from the original convolutional layer becomes $Y'_j = \sum_{l \in S} X \ast f_{:,l} $. \textit{Weight compensation} is a method for modifying weights for the $1\times 1$ convolutional layer, $g'_{l,k}, l\in S, k=1,...,n$ such that the final predicted output $Z'_k = \sum_{l \in S} X \ast f_{:,l}\ast g'_{l,k}$ matches $Z_k$. The following result provides a formula for calculating $g'_{l,k}$.

\begin{theorem}
Given $Z_k$, $Z'_k$, $g_{j,k}$, and $g'_{l,k}$ defined as above, and $\lambda_{j,l}, j=1,...,n;\ l\in S$ estimated using the filter pruning process. Letting
$ g'_{l,k} = g_{l,k} + \sum_{l' \in S^c} \lambda_{l',l} \ast g_{l',k},  \  \forall l \in S,\ k=1,...,n $, ensures that
$ Z_k - Z'_k = \sum_{l' \in S^c} X \ast \epsilon_{l'} \ast g_{l',k} $, where $\epsilon_{l'}$ is the error vector for the estimation of removed filter $l' \in S^c$, and $S^c$ denotes the set of all removed filters.
\end{theorem}

\textit{Proof.} Consider the input and output of any $K \times K$ convolution layer to be $X = \{X_1 , ... , X_m \}$ and $Y = \{Y_1 ,..., Y_n \}$.
$Y$ goes as an input to the $1 \times 1$ convolution. Let the output of the $1 \times 1$ convolution layer be $Z = \{Z_1 ,..., Z_n \}$, followed by $f \in R^{m \times n}$ and $g \in R^{n \times n}$ being the filter weights of $K \times K$ and $1 \times 1$ convolution layer respectively. We can formulate the above setup as:

\begin{equation}            
    \label{eq:kxkoutput}
    Y_j = \sum_{i=1}^m X_i \ast f_{i,j} := X \ast f_{:,j} 
\end{equation} 
\begin{equation}            
    \label{eq:1x1output}
    Z_k = \sum_{j=1}^n Y_j \ast g_{j,k} := \sum_{j=1}^n X \ast f_{:,j}\ast g_{j,k} 
\end{equation} 

Now, let $f_{:,l}$ : $l\in S$ be the selected filter weights and similarly, let $f_{:,l'}$ : $l'\in S'$ be the pruned filter weights. Dividing Equation \ref{eq:1x1output} into the two sets of filter weights, we get:
    
\begin{equation}            
    \label{eq:1x1output_rewrite}
    Z_k = \sum_{l \in S} X \ast f_{:,l}\ast g_{l,k} + \sum_{l' \in S'} X \ast f_{:,l'}\ast g_{l',k} 
\end{equation} 

Following the above terminology, we can write it as:

\begin{equation}            
    \label{eq:lapproxi}
    f_{:,l'} = \sum_{l \in S}  \lambda_{l',l}f_{:,l} + \epsilon_{l'} \hspace{4mm};\forall l' \in S'
\end{equation} 

Substituting Equation \ref{eq:lapproxi} in Equation \ref{eq:1x1output_rewrite}, we rewrite $Z_k$ as $Z'_k$ in terms of retained filter weights $f_{:,l}$:
    
\begin{equation}            
    \label{eq:substituting}
    Z'_k = \sum_{l \in S} X \ast f_{:,l}\ast g_{l,k} + \sum_{l' \in S'} X \ast (\sum_{l \in S}  \lambda_{l',l}f_{:,l} + \epsilon_{l'}) \ast g_{l',k}
\end{equation}

The above can also be re-structured as:

\begin{equation}            
    \label{eq:reordering}
    Z'_k \hspace{-1mm}= \sum_{l \in S} [ X \ast f_{:,l}\ast( g_{l,k} + \sum_{l' \in S'} \lambda_{l',l} \ast g_{l',k})] + \sum_{l' \in S'} X \ast \epsilon_{l'} \ast g_{l',k}
\end{equation}

Once the pruning is performed, Equation \ref{eq:1x1output_rewrite} reduces to 
\begin{equation}
    \sum_{l \in S} X \ast f_{:,l}\ast g_{l,k}
\end{equation}

and Equation \ref{eq:reordering} reduces to 
\begin{equation}
    \label{eq:reduce_eqZk'}
    \sum_{l \in S} [ X \ast f_{:,l}\ast( g_{l,k} + \sum_{l' \in S'} \lambda_{l',l} \ast g_{l',k})]
\end{equation}
Thus, the weight difference after pruning, for $Z_k$ and $Z'_k$, are \newline $\|\sum_{l' \in S'} X \ast f_{:,l'}\ast g_{l',k}\|$ and $\|\sum_{l' \in S'} X \ast \epsilon_{l'} \ast g_{l',k}\|$ respectively. Because $\epsilon_{l'} < f_{:,l'}$, the weight difference in using $Z'_k$ is lesser than that of $Z_k$. Also, the lower the difference in weights, the better the approximation. Hence, we use Equation \ref{eq:reduce_eqZk'} for the weight compensation step to have a lesser weight difference and define the following step:

\begin{equation}            
    \label{eq:new_wc}
    g_{l,k}' = g_{l,k} + \sum_{l' \in S'} \lambda_{l',l} \ast g_{l',k} \hspace{4mm} ;\forall k \in [1,n], \hspace{2mm}\forall l \in S
\end{equation}

For output channel pruning, Equation \ref{eq:new_wc} is re-defined as
\begin{equation}
 g'_{l,:} = g_{l,:} + \sum_{j \in S^c} \lambda_{j,l} \ast g_{j,:}  \hspace{4mm} , \forall l \in S
\end{equation}
while input channel pruning is re-defined as
\begin{equation}
 g'_{:,l} = g_{:,l} + \sum_{j \in S^c} \lambda_{j,l} \ast g_{:,j} \hspace{4mm} , \forall l \in S
\end{equation}

\noindent This result provides us with a formula for updating the weights of the $1\times 1$ filters, thus obviating the need to update them using the SGD update.

\begin{algorithm}[t]
\SetAlgoLined
    \small
 \caption{Layer Selection: \search}
 \label{algo:search}
 \small
 \textbf{Input:}  $C$: Number of layers, \\
 \hspace{11mm} $F_c \hspace{2mm} c=1,...,C$: Filters, \\
 \hspace{11mm}  $\cD$: Training dataset, \\
 \hspace{12mm}$\alpha$: Number of filters pruned in one go, \\
 \hspace{12mm}$\beta$: Total pruning ratio over all layers \\ 
 \textbf{Initialize:} $y^0_c = F_c^0 * y^0_{c-1} \hspace{2mm} c=1,...,C$, $t\leftarrow 0$ \\
 
\While{Overall pruning ratio $< \beta$}{
     $e^t_c = 0  \hspace{2mm} \forall c=1,...,C$
     
     $G_c^t$ $\leftarrow$ \fpomp{}($n,\frac{\alpha}{n},F_c^t$) \hspace{-1mm} $\forall c =\hspace{-1mm} 1,...,C$ where $n=|F_c^t|$
     
    \For{$i = 1,...,|D| $}{
    \For{$c = 1,...,C$}{
        Calculate output $y^{t}_c(i) = F^{t}_c * y^{t}_{c-1}(i) $
        
        $e_c^t = e_c^t + \frac{||y_c^0(i) - G_c^t * y^t_{c-1}(i)||_2}{||y^0_c(i)||_2}$
    }
  }
     $cmin = \mbox{arg}\min_c e_c$
     
     Revised network params $F^{t+1}_{cmin} = G^t_{cmin}$ ; $F^{t+1}_{c} = F^{t}_{c}\ \forall c\neq cmin$ 
    
     $t \leftarrow t+1$
    
     Run 1 epoch of finetuning.
}
 \textbf{Output:} Pruned filters $F^t_c \hspace{2mm} \forall c=1,...,C$
\end{algorithm}
\subsection{Hierarchical Backward Greedy Search (\search) }
\label{sec:HBGS}

The algorithm outlined in the previous section selects a fixed fraction $(1-\beta)$ of filters from each layer. 
However, as shown in the results, each layer can have a different fraction of important filters, depending on the architecture. 
Hence, determining the fraction of filters $\beta_c$ to be pruned in layer $c$ is an important problem. 
Intuitively, $\beta_c$ should not be determined by the filter-weights since comparing them across layers is not meaningful. For example, the weights in a layer may be scaled by a constant factor, compared to those in another layer.
Hence, we use reconstruction error of filter outputs using input training dataset as the criteria.

Let $\cD=\{(u_1,v_1),...,(u_N,v_N)\}$ be the training dataset, and $y_c(i)$ be the output feature map of layer $c$ when the training datapoint $(u_i,v_i)$ is input to the CNN.  
Also, let $U_c(i)$ be the output of the $c^{th}$ layer when the training datapoint $(u_i,v_i)$ is input to the unpruned CNN. 
Moreover, let $F_c = \{ \sum_{l' \in S_c} (f_{:,l'}^c \ast g_{l',k}^c ), \forall k = 1,...,n_c \}$ be the composite convolutional map of the pruned filters and $1\times 1$ convolution for layer $c$ obtained from a filter pruning method (e.g. \fpomp{} described in the previous section). The relative reconstruction error $e_c$ for layer $c$ is given by: 
$e_c = \sum_{(u_i,v_i)\in \cD} \frac{|| U_c(i) - F_c * y_{c-1}(i) ||_2}{||U_c(i)||_2}$.
We propose a \textit{hierarchical backward greedy search} (\search) technique in algorithm \ref{algo:search} to both estimate $\beta_c$ for each layer $c$, as well as select the appropriate filters from each layer. 
Given the number of filters $\alpha$ to be pruned in one go,  the algorithm proceeds iteratively by performing two broad steps in each iteration: (1) determine the optimal $\alpha$ filters to be pruned in each layer $c$, and (2) calculate the total relative reconstruction error $e_c$ as described above.
Finally, the model parameters are updated to prune filters from the layer that leads to the lowest relative reconstruction error.
 Algorithm \ref{algo:search} line 9 describes the first step, and lines 10 - 15 describe an efficient implementation of the second step, where errors for all the layers are computed in one forward pass per example.
 The iterations continue till an overall pruning criterion, e.g. parameter pruning ratio or percentage FLOP reduction is reached.
 The parameter $\alpha$ is chosen to speed up the overall execution and can be chosen as $1$ if the running time is not a concern.
The overall time complexity of algorithm \ref{algo:search}, when using algorithm \ref{algo:omp_sparse} as the filter pruning algorithm is: $\mathcal{O}(T C (N + n^4))$, where $T$ is the number of iterations needed to achieve the desired pruning (depends on $\alpha$ and the pruning criteria), $C$ is the number of layers, $N$ is the training dataset size, and $n$ is the number of filters in each layer. While \search\ (Algorithm \ref{algo:search}) can select a variable number of filters from each layer, the sequential search over the layers for the best filter renders this algorithm expensive. In the next section, we develop a faster filter pruning algorithm.

\subsection{Backward Elimination Algorithm for Filter Pruning}
\label{sec:backward}

The time complexity of the \search\ algorithm depends on the training set size $N$ and the average number of filters per layer $n$. In many cases, when the time complexity of the filter pruning step ($\mathcal{O}( T C n^4)$ is substantially larger than the error computation step $\mathcal{O}(T C N)$, the complexity of the filter pruning algorithm becomes substantially larger than that of the fine-tuning algorithm on the training dataset. The main problem is the OMP-based filter pruning algorithm (\fpomp{}) adds one filter in each step, which is an efficient strategy if the number of filters to be selected is small, compared to the total number of filters. 
However, in the context of \search\ algorithm, \fpomp{} is sequentially called many times (Algorithm \ref{algo:search} line-9) with decreasing number of filters to be selected each time. In this context, a backward elimination \cite{couvreur2000optimality, ament2021optimality} based approach which iteratively removes the feature which causes a minimal increase in approximation error, is intuitively more appropriate. While the original backward elimination algorithm described in \cite{couvreur2000optimality} is $\mathcal{O}(n^4)$, a faster implementation based on block-matrix inversion was described in \cite{reeves1999efficient}, with time complexity of $\mathcal{O}(n^3)$. Here, we derive a similar algorithm for our problem.

\begin{algorithm}[t]
\SetAlgoLined
    \small
\caption{Filter Pruning-Backward Elimination (\fpback)}
 \label{algo:backward_sparse}
 \small
 \textbf{Input:}  $n$: Number of filters,  $\beta$: Pruning fraction, \\
 \hspace{11mm} $f_{:,j} \in \RR^{K^2m}$  \hspace{0mm} $j=1,....n$: Filters \\

 \textbf{Initialize:} $S = \{1,...,n\}$ \Comment{Set of currently retained filters} \\
  $B_{:,j} = [ f_{:,j} ]_{j=1,...,n}$ \Comment{Matrix of predicted filter weights} \\
 $ A = B $ \Comment{Matrix of retained filter weights} \\
 
\While{ $|S| > (1 - \beta) * n$ }{
     $G = [A^TA]^{-1}\ \in \RR^{|S|\times |S|}$
     
    \For{$k=1,..., |S|$}{    
    $g_k = G_{\{-k\},k}$ 
    
     $\gamma_k = G[k,k]$ 
     
     $d_k = A_{-k} g_k + a_{k}\gamma_k $ 
     
     $u_k = \frac{\sum_{j=1,...,n} |d_k^T B_{:,j}|^2}{\gamma_k}$
     
    }
     $k^* = argmin_{k=1,...,|S|} u_k$
     
     $S \longleftarrow  S \setminus \{S[k^*]\}$      \Comment{remove original index corresponding to $k^*$}
    
     $A=A_{:,\{-k^*\} } $  \Comment{remove selected column}
 }
 Calculate $\lambda $ using equation \ref{eq:find_lambda_LS}

 \textbf{Output:} Set of selected filters-$S$, $\lambda$
\end{algorithm}    

For simplicity, we follow the notation in \cite{reeves1999efficient}. For a given layer with $n$ output channels, $m$ input channels, and $K\times K$ filter size, we re-define the input filter matrix as $A\in \RR^{K^2m\times n}$, where each column is a flattened vector of filter weights, $A_{:,j} = f_{:,j}, j=1,...,n$. We also denote the output of the sparse approximation as $B\in \RR^{K^2m\times n}$, which is the same as $A$ in this case.
We are interested in the approximation  $B \approx A \mathbf{\lambda}, \mathbf{\lambda}\in \RR^{n\times n}$, where $\lambda_{:j}$ is the weight vector for the $j^{th}$ output filter. We note that the least square solution for $\lambda_{:,j}$ is decoupled from $\lambda_{:,j'}$ where $j\not=j'$.
Hence, the least squares solution  becomes:
\begin{equation}
\begin{aligned}
    \label{eq:find_lambda_LS}
    \lambda_{:,j}^* 
    &= \mbox{argmin}_{\lambda_{:,j}} \  \sum_{j\in \{1,2,..,n\}} || B_{:,j} - \sum_{l=1,...,n} A_{:,l}\lambda_{l,j}||^2  
    &= (A^T A)^{-1} A^T B_{:,j},\ \hspace{5mm}\forall j=1,...,n
\end{aligned}
\end{equation}
Hence, the total least square error is given by:
\begin{equation}
\begin{aligned}
\label{eq:LS_error}
E(A,B) &= \sum_{j=1,...,n} \| B_{:,j} - A (A^T A)^{-1} A^T B_{:,j} \|^2 
      &=  \sum_{j=1,...,n} ( B_{:,j}^T B_{:,j} - B_{:,j}^T A (A^T A)^{-1} A^T B_{:,j} )
\end{aligned}
\end{equation} 

We are interested in calculating the increase in $E(A,B)$ if 1 column of $A$ and the corresponding row of $\lambda$ are removed from the input. Let
$A = [A_{-k}\ a_k] \Pi^T_k$,
where $A_{-k}$ is the sub-matrix of $A$ after removing the $k^{th}$ column $a_k$, and $\Pi_k$ is the permutation matrix which permutes the columns of $A$ so that $k^{th}$ column is the last. We also have the following definitions of $G_k$, $g_k$, $\gamma_k$ $D_k$ and $d_k$:
\begin{eqnarray}
 \begin{bmatrix}
 G_k & g_k \\
 g_k^T & \gamma_k 
 \end{bmatrix}  &= & \Pi^T_k (A^T A)^{-1} \Pi_k \ ; \ \ \
 \begin{bmatrix}
 D_k^T \\
 d_k^T
 \end{bmatrix} 
  = \begin{bmatrix}
  G_k A_{-k}^T + g_k a_k^T \\
  g_k^T A_{-k}^T + \gamma_k a_k^T
  \end{bmatrix}
\end{eqnarray}


We note from equation \ref{eq:LS_error}, that only the second term in $E(A,B)$ is dependent on $A$. Hence, we state the following result which connects the above equations to compute the increase in the least square error for the case of \textit{Multivariate Linear Regression}.

\begin{theorem}  Given the definitions of $A_{-k}, d_k$, and $\gamma_k$ above, the following relation holds: 
$\sum_j B_{:,j}^TA_{-k}(A^T_{-k}A_{-k})^{-1}A^T_{-k}B_{:,j}
= \sum_jB_{:,j}^TA(A^TA)^{-1}A^TB_{:,j}-\sum_j\frac{1}{\gamma_k}|d_k^TB_{:,j}|^2$
hence, \\ $E(A_{-k},B) = E(A,B) + \sum_{j=1,...,n} \frac{1}{\gamma_k} |d_k^TB_{:,j}|^2$.
\end{theorem}

\textit{Proof.} Given a matrix $A\in \RR^{m\times n}, m \geq n$, with column rank n, and an observation matrix $B \in \RR^{m\times j}$. The best least-squares solution to $A\lambda=B$ with at most r nonzero components is defined as the solution that minimizes the least-squares criterion.
\begin{equation}
\label{eq:least_square}
    Err(\lambda)=\sum_j||B_{:,j}-A\lambda_{:,j}||^2_2
\end{equation}
Unconstrained least-squares solution of $A\lambda=B$ is $\lambda_{:,j}=(A^TA)^{-1}A^TB_{:,j}$. Substituting in Equation \ref{eq:least_square}, we obtain
\begin{equation}
\begin{aligned}
\label{eq:least_square_full}
    Err(\lambda) 
    &=\sum_j ||B_{:,j}-A(A^TA)^{-1}A^TB_{:,j}||^2 \\
    &= \sum_j(B_{:,j}^TB_{:,j}-B_{:,j}^TA(A^TA)^{-1}A^TB_{:,j})
\end{aligned}
\end{equation}
Note that only the second term is a function of A; therefore, maximizing $B_{:,j}^TA(A^TA)^{-1}A^TB_{:,j}$ with respect to combinations of columns comprising A is equivalent to minimizing Equation \ref{eq:least_square} with respect to the combination of nonzero components in the solution.

Let $A_{-k}$ is $A$ with the $k^{th}$ column deleted. $Err_k$ can be written as 
\begin{equation}
    Err_k = \sum_j(B_{:,j}^TB_{:,j}-B_{:,j}^TA_{-k}(A_{-k}^TA_{-k})^{-1}A_{-k}^TB_{:,j})
\end{equation}
A simple update formula for the second term of Equation \ref{eq:least_square_full} can be obtained from \cite{reeves1999efficient}. 
\begin{equation}
\begin{aligned}
    &\sum_jB_{:,j}^TA_{-k}(A_{-k}^TA_{-k})^{-1}A_{-k}^TB_{:,j}\\
    &=\sum_j(B_{:,j}^TA(A^TA)^{-1}A^TB_{:,j}-\frac{1}{\gamma_k}|d_k^TB_{:,j}|^2)
\end{aligned}
\end{equation}
From this result, it is clear that we only need to compare $\sum_j\frac{|d_k^TB_{:,j}|^2}{\gamma_k}$ for all $k$ and eliminate the column whose corresponding value is smallest. Note that $\gamma_k$ is the $k^{th}$ diagonal element of $(A^TA)^{-1}$, and $d_k^TB_{:,j}$ is the $k^{th}$ element of the solution vector $(A^TA)^{-1}A^TB_{:,j}$. Hence we can say,
\begin{equation}
    k^* = min_k(Err_k)
\end{equation}
\begin{equation}
    k^* = min_k \sum_j \frac{|d_k^TB_{:,j}|^2}{\gamma_k}
\end{equation}

\noindent This result is a generalization of the result reported in \cite{reeves1999efficient}. In light of the above result, \fpback\ (algorithm \ref{algo:backward_sparse}) provides the steps for backward elimination-based filter pruning. Note that line 7 in algorithm \ref{algo:backward_sparse} is the most expensive step in the while loop (lines 6 - 17), which can be estimated from $G$ in the previous time-step using block matrix inversion with the worst-case complexity of $O(n^2)$. 
Also, for most calls to the algorithm, the parameter $\beta$ is very low (typically $\leq 0.05$), leading to far fewer iterations of the while loop (lines 6 - 17), which can be assumed to be constant.
Moreover, this cost goes down with iterations as the size of the $G$ matrix reduces significantly with the iterations, reaching only a small fraction for $n$. 
Hence, assuming a constant number of loop executions (lines 6 - 17), the overall complexity of Algorithm \ref{algo:backward_sparse} is $O(n^2)$, which is two orders of magnitude improvement over using algorithm \ref{algo:omp_sparse}.

\begin{algorithm}[H]
\SetAlgoLined
    \small
 \caption{Layer Selection: \tree}
 \label{algo:tree}
 \small
 \textbf{Input:} $C$: Number of layers, $F_c \hspace{2mm} c=1,...,C$: Filters, $\cD$: Training dataset, \\
 \hspace{12mm} $\alpha$: Number of filters pruned in one step, $\beta$: Pruning ratio over the network \\
 
  \textbf{Initialize:} $y^0_{c,0} = F_c^0 * y^0_{c-1,0} \hspace{2mm} \forall c=1,...,C$, $t\leftarrow 0$ \\

\While{Overall pruning ratio $< \beta$}{
     $e^t_{j} = 0 \hspace{3mm} \forall j=0,1,...,C$ \Comment{Initialize total error for each layer pruned}
     
     $G_c^t \leftarrow$ FP-OMP($n,\frac{\alpha}{n},F_c^t$) \hspace{0mm}  $\forall c = 1,...,C$ where $n=|F_c^t|$
     
    \For{$i=1,...,|D|$}{
    \For{$c$ in $\{1,..,C\}$}{
        $y^t_{c,0}(i) = F_c^t * y^t_{c-1,0}(i)$  \Comment{Unpruned propagation of unpruned previous layers} 
        
         $y^t_{c,1}(i) = G_c^t * y^t_{c-1,0}(i)$ \Comment{Pruned propagation of unpruned previous layers} 
         
        \For{$j=1,...,c-1$}{
        $y^t_{c,j+1}(i) = F_c^t * y^t_{c-1,j}(i)$ \Comment{Unpruned propagation of prev $j^{th}$  pruned layer} 
        
        }
       }
        \For{$j=1,...,C$}{ 
         $e^t_{j} = e^t_{j} + \frac{||y^t_{C,0}(i) - y^t_{C,C-j+1}(i) ||_2}{|| y^t_{C,0}(i)||_2}$ \Comment{Error in last layer when $j^{th}$-layer is pruned} 
        }
    }
     $c_{min} = \mbox{argmin}_{j=1,...,C}(e^t_{j})$
     
     Revised network params: $F^{t+1}_{cmin} = G^t_{cmin}$ ; $F^{t+1}_{c} = F^{t}_{c}\ \forall c\neq cmin$ 
    
    $t \leftarrow t+1$
    
    Run 1 epoch of finetuning for network parameters.
 }
 
 \textbf{Output:} Pruned filters $F^t_c,\ \forall c=1,...,C$
\end{algorithm}

\subsection{Hierarchical Backward Greedy Tree Search (\tree)}
\label{sec:HBGTS}

A key idea behind the hierarchical backward greedy search (\search) algorithm is to select the layer which results in a minimal relative error when pruned from. However, the prediction error of a layer's output is not always indicative of the ultimate predictive performance of the overall network. On the other hand, computing the error of the final network output involves the re-computation of changes through all the downstream layers, starting with the pruned layer. A naive implementation of this can lead to significant compute overhead since it requires $O(CN)$ forward inferences through the network for each pruning step, where $C$ is the number of layers and $N$ is the number of data points in the training set.

Algorithm \ref{algo:tree} presents \textit{hierarchical backward greedy tree search} (\tree), an efficient implementation for determining the best layer to prune from at every stage. A key idea here is to calculate the error in final layer output $e_j^t$, when layer $j\in \{1,..., C\}$ is pruned, for each input training example. Hence, we need to perform only one forward pass per pruning step for each example $i\in \{1,..., N\}$. To implement this algorithm, we utilize a data structure $y^t_{c,j}$ which stores the output of $c^{th}$ layer $c=1,..., C $, when the $(n-j+1)^{th}$ layer is pruned $j=1,...,C$, in the $t^{th}$ pruning step. Here, $y^t_{c,0}$ represents the output of the $c^{th}$ layer when no filter has been pruned. There are 3 cases while calculating $y^t_{c,:}$ from $y^t_{c-1,:}$ (lines 9, 10, and 12 in algorithm \ref{algo:tree}): (1) calculation of next unpruned output $y^t_{c,0}$ (unpruned propagation of unpruned previous layers), (2) calculation of output corresponding to the current pruned layer $y^t_{c,1}$ (pruned propagation of unpruned previous layers), and (3) unpruned propagation of the pruned outputs corresponding to all the previous layers. Here, we only need to store $y^t_{c,j}$ for the current timestamp $t$. Hence the space complexity of the modified algorithm increases only by $O(nd)$ where $d$ is the output size for each layer. The overall time complexity of the layer selection algorithm for $T$ pruning steps becomes $O(TC^2N)$. Hence, using the backward elimination strategy, the overall time complexity for the proposed algorithm \treeb\ is $O(TC^2N+TCn^2)$. Comparatively, the vanilla backward search version of the algorithm, \searchb\, using backward elimination for filter pruning takes $O(TC^2N+TCn^2)$ time. However, as shown in the next section, \treeb\ marginally outperforms \searchb\ in terms of the accuracy of the pruned models for a given pruning ratio.

\color{black}

\section{Experimental Results}

In this section, we describe the experimental setup and the datasets
used. We compare the performance of the proposed pruning methods against state-of-the-art methods. Furthermore,
a comprehensive examination of the working of the proposed Backward Greedy Search methods is conducted.

\begin{table}[H]
\scriptsize
\caption{Performance comparison between different pruning methods on \textbf{VGG16} and \textbf{ResNet18} at \textbf{98\%} and \textbf{95\%} parameter reduction respectively, \textbf{ResNet56} and \textbf{ResNet32} at \textbf{63\%} and \textbf{98\%} parameter reduction, averaged over three runs. ± represents standard deviation, ↓ indicates a drop, and bold/underline denotes the first/second-best result.}
\label{tab:VGG16_ResNet18}
\begin{center}
\resizebox{\textwidth}{!}{%
\begin{tabular}{l  c c c c|c c c c}

\toprule
&\multicolumn{4}{c|}{\textbf{VGG16/CIFAR10 @ 98\%}}
&\multicolumn{4}{c}{\textbf{ResNet18/CIFAR10 @ 95\%}}\\
\textbf{Method}   
& \textbf{Test Acc (\%)}
& \textbf{Acc ↓ (\%)}
& \textbf{Param ↓ (\%)}
& \textbf{FLOPs ↓ (\%)}
& \textbf{Test Acc (\%)}
& \textbf{Acc ↓ (\%)}
& \textbf{Param ↓ (\%)}
& \textbf{FLOPs ↓ (\%)}







\\\hline

Dense & $93.2 \pm 0.01$    & $0 \pm 0$    & -  & -  & $94.5 \pm 0.02$       & $0 \pm 0$   & -    & -  \\

Random           & $86.3 \pm 0.18$    & $6.9 \pm 0.18$   &98.0   &89.0     & $86.3 \pm 0.06$   & $8.2 \pm 0.06$   &93.7     &85.0     \\
EarlyCroP-S \cite{rachwan2022winning}  & $90.0 \pm 0.47$    & $3.2 \pm 0.47$   &98.0   &91.0      & $91.0 \pm 0.52$    & $3.5 \pm 0.52$  &95.1   &85.8    \\



PL \cite{chen2022over}                 & $90.2 \pm 0.02$          & $3.0 \pm 0.02$        &97.6          &92.0    & -          & -        & -  & -    \\

LRF \cite{joo2021linearly}                 & $90.3 \pm 0.27$          & $2.9 \pm 0.27$        &97.8          &93.0    & $ 91.5\pm 0.37$          & $3.0 \pm 0.37$        &95.1   &85.8     \\


\fpback   & $91.5 \pm 0.08$          & $1.7 \pm 0.08$        &97.8          &93.0     & $92.8 \pm 0.15$         & $1.7 \pm 0.15$        & 95.1  & 85.8        \\

\search   & $92.7 \pm 0.21$    & $0.5 \pm 0.21$         &98.2           &94.5     & $ 93.9 \pm 0.24$     & $0.6 \pm 0.24$        & 95.3         & 86.2       \\

\searchb   & $92.6 \pm 0.19$    & $0.6 \pm 0.19$         &98.1        &94.3      & $93.7 \pm 0.22$    & $0.8 \pm 0.22$         & 95.2         & 86.0         \\

\tree   & $\textbf{93.5} \pm 0.25$    & $ \textbf{-0.3} \pm 0.25$     &  \textbf{98.6}         &   \textbf{94.8}    & $\textbf{94.7} \pm 0.28$    & $\textbf{-0.2} \pm 0.28$        &  \textbf{95.6}        & \textbf{86.7}       \\

\treeb  & $\underline{93.4} \pm 0.22$    & $\underline{-0.2} \pm 0.22$     &   \underline{98.5}        &  \underline{94.6}  & $\underline{94.6} \pm 0.24$     & $\underline{-0.1} \pm 0.24$     &  \underline{95.4}        &  \underline{86.5}

\\ \bottomrule    

&\multicolumn{4}{c|}{\textbf{VGG16/CIFAR100 @ 98\%}}
&\multicolumn{4}{c}{\textbf{ResNet18/CIFAR100 @ 95\%}}\\
\textbf{Method}   

& \textbf{Test Acc (\%)}
& \textbf{Acc ↓ (\%)}
& \textbf{Param ↓ (\%)}
& \textbf{FLOPs ↓ (\%)}
& \textbf{Test Acc (\%)}
& \textbf{Acc ↓ (\%)}
& \textbf{Param ↓ (\%)}
& \textbf{FLOPs ↓ (\%)}








\\\hline

Dense & $67.1 \pm 0.01$    & $0 \pm 0$    & -  & -  & $68.8 \pm 0.02$       & $0 \pm 0$   & -    & -  \\
Random           & $55.5 \pm 0.16$    & $11.6 \pm 0.16$   & 98.0  & 86.0    & $54.9 \pm 0.13$   & $13.9 \pm 0.13$   &93.1     &84.2     \\
EarlyCroP-S \cite{rachwan2022winning}        & $62.8 \pm 0.52$    & $4.3 \pm 0.52$  & 97.9  & 88.0  & $64.1  \pm 0.45$    & $4.7 \pm 0.45$   &94.3   &86.5 \\


PL \cite{chen2022over}                 & $63.5 \pm 0.03$          & $3.6 \pm 0.03$        & 97.3         &  87.9  & -          & -        & -  & -    \\

LRF \cite{joo2021linearly}                 & $64.0 \pm 0.31$          & $3.1 \pm 0.31$        & 97.9         &  88.0  & $65.5 \pm 0.29$          & $3.3 \pm 0.29$        &94.6   &87.3     \\


\fpback   & $66.2 \pm 0.11$          & $0.9 \pm 0.11$        & 97.9         & 88.0    & $67.9 \pm 0.14$         & $0.9 \pm 0.14$        &94.6   &87.3         \\

\search   & $67.3 \pm 0.17$    & $-0.2 \pm 0.17$         & 98.3          & 89.6    & $69.1 \pm 0.19$     & $-0.3 \pm 0.19$        &95.2          &88.5        \\

\searchb   & $67.2 \pm 0.15$    & $-0.1 \pm 0.15$         & 98.1       &   89.4   & $68.9 \pm 0.16$    & $-0.1 \pm 0.16$         &95.1          & 88.3         \\

\tree   & $\textbf{67.8} \pm 0.23$    & $ \textbf{-0.7} \pm 0.23$     &  \textbf{98.5}         &   \textbf{89.8}    & $\textbf{69.7} \pm 0.26$    & $\textbf{-0.9} \pm 0.26$        &  \textbf{95.4}        & \textbf{88.6}       \\

\treeb  & $\underline{67.6} \pm 0.21$    & $\underline{-0.5} \pm 0.21$     &   \underline{98.4}        &  \underline{89.7}  & $\underline{69.5} \pm 0.23$     & $\underline{-0.7} \pm 0.23$     &  \underline{95.3}        &  \underline{88.5}

\\ \bottomrule

&\multicolumn{4}{c|}{\textbf{ResNet56/CIFAR10 @ 63\%}}
&\multicolumn{4}{c}{\textbf{ResNet32/CIFAR10 @ 63\%}}\\
\textbf{Method}   
& \textbf{Test Acc (\%)}
& \textbf{Acc ↓ (\%)}
& \textbf{Param ↓ (\%)}
& \textbf{FLOPs ↓ (\%)}
& \textbf{Test Acc (\%)}
& \textbf{Acc ↓ (\%)}
& \textbf{Param ↓ (\%)}
& \textbf{FLOPs ↓ (\%)}








\\\hline

Dense 
& $93.45 \pm 0.02$
& $0 \pm 0$
&-
&-
& $92.49 \pm 0.01$
& $0 \pm 0$
&-
&-
\\

SFP \cite{he2018soft}

& $92.91 \pm 0.47$
& $0.54 \pm 0.47$
&63.19
&52.60 
& $91.94 \pm 0.12$
& $0.55 \pm 0.12$
&63.02
&41.50 
\\

FPGM \cite{he2019filter}

& $93.14 \pm 0.21$
& $0.31 \pm 0.21$
&63.21
&52.60 
& $91.79 \pm 0.94$
& $0.70 \pm 0.94$
&63.14
&53.20
\\



LFPC \cite{he2020learning}

& $92.89 \pm 0.17$
& $0.56 \pm 0.17$
&63.25
&52.90 
& $91.98 \pm 0.06$
& $0.51 \pm 0.06$
&63.05
&52.60
\\

CHIP \cite{sui2021chip}

& $92.88 \pm 0.18$
& $0.57 \pm 0.18$
&63.12
&62.08 
& -
& -
& -
& -
\\



LRF \cite{joo2021linearly} 

& $93.49 \pm 0.13$
& $-0.04 \pm 0.13$
&63.35
&62.56 
& $92.52 \pm 0.16$
& $-0.03 \pm 0.16$
&63.34
&62.55 
\\



\fpback

& $93.88 \pm 0.06$
& $-0.43 \pm 0.06$
& 63.35
& 62.56
& $92.85 \pm 0.04$
& $-0.36 \pm 0.04$
& 63.34
& 62.55
\\

\search

& $94.15 \pm 0.09$
& $-0.70 \pm 0.09$
& 63.87
& 64.91
& $93.06 \pm 0.07$
& $-0.57 \pm 0.07$
& 63.65
& 64.88
\\

\searchb  

& $94.12 \pm 0.08$
& $-0.67 \pm 0.08$
& 63.72
& 64.80
& $93.03 \pm 0.05$
& $-0.54 \pm 0.05$
& 63.63
& 64.78
\\

\tree 

& $\textbf{94.38} \pm 0.13$
& $\textbf{-0.93} \pm 0.13$
& \textbf{63.93}
& \textbf{64.95}
& $\textbf{93.28} \pm 0.12$
& $\textbf{-0.79} \pm 0.12$
& \textbf{63.76}
& \textbf{64.92}
\\ 
\treeb  

& $\underline{94.35} \pm 0.11$
& $\underline{-0.90} \pm 0.11$
& \underline{63.89}
& \underline{64.93}
& $\underline{93.26} \pm 0.09$
& $\underline{-0.77} \pm 0.09$
& \underline{63.75}
& \underline{64.90}

\\ \bottomrule    


&\multicolumn{4}{c|}{\textbf{ResNet56/CIFAR100 @ 98\%}}
&\multicolumn{4}{c}{\textbf{ResNet32/CIFAR100 @ 98\%}}\\
\textbf{Method}   
& \textbf{Test Acc (\%)}
& \textbf{Acc ↓ (\%)}
& \textbf{Param ↓ (\%)}
& \textbf{FLOPs ↓ (\%)}
& \textbf{Test Acc (\%)}
& \textbf{Acc ↓ (\%)}
& \textbf{Param ↓ (\%)}
& \textbf{FLOPs ↓ (\%)}







\\\hline

Dense 
& $69.18 \pm 0.01$
& $0 \pm 0$
&-
&-
& $68.48 \pm 0.02$
& $0 \pm 0$
&-
&-
\\

Random 
& $52.64 \pm 0.18$
& $16.54 \pm 0.18$
&97.90
&87.32
& $58.61 \pm 0.16$
& $9.87 \pm 0.16$
&97.45
&86.90
\\







LFPC \cite{he2020learning}

& $62.83 \pm 0.14$
& $6.35 \pm 0.14$
&97.25
&88.18
& $61.78 \pm 0.13$
& $6.70 \pm 0.13$
&97.13
&87.67
\\

DAIS \cite{guan2022dais}

& $61.23 \pm 0.16$
& $7.95 \pm 0.16$
&97.49
&88.36 
& $60.34 \pm 0.15$
& $8.14 \pm 0.15$
&97.25
&88.12
\\

GCNP \cite{jiang2022channel}

& $62.71 \pm 0.15$
& $6.47 \pm 0.15$
&97.37
&88.42 
& -
& -
& -
& -
\\







LRF \cite{joo2021linearly} 

& $63.73 \pm 0.25$
& $5.45 \pm 0.25$
&97.84
&88.98 
& $63.17 \pm 0.21$
& $5.31 \pm 0.21$
&97.43
&88.56 
\\



\fpback

& $67.66 \pm 0.10$
& $1.52 \pm 0.10$
& 98.12
& 89.24
& $66.92 \pm 0.07$
& $1.56 \pm 0.07$
& 97.87
& 89.13
\\

\search

& $68.99 \pm 0.15$
& $0.19 \pm 0.15$
& 98.34
& 89.41
& $68.25 \pm 0.14$
& $0.23 \pm 0.14$
& 98.28
& 89.35
\\

\searchb  

& $68.82 \pm 0.13$
& $0.36 \pm 0.13$
& 98.27
& 89.32
& $68.13 \pm 0.11$
& $0.35 \pm 0.11$
& 98.23
& 89.31
\\

\tree 

& $\textbf{69.52} \pm 0.24$
& $\textbf{-0.34} \pm 0.24$
& \textbf{98.61}
& \textbf{89.74}
& $\textbf{68.65} \pm 0.19$
& $\textbf{-0.17} \pm 0.19$
& \textbf{98.46}
& \textbf{89.71}
\\ 
\treeb  

& $\underline{69.39} \pm 0.22$
& $\underline{-0.21} \pm 0.22$
& \underline{98.57}
& \underline{89.68}
& $\underline{68.59} \pm 0.16$
& $\underline{-0.11} \pm 0.16$
& \underline{98.38}
& \underline{89.63}

\\ \bottomrule  

\end{tabular}
}
\end{center}
\end{table}

\label{sec:exp_perf}
\textbf{Training Details:} 
Our experiments involve ResNet18, ResNet32, ResNet56, VGG16, and ResNext models, with various percentages of parameter reduction. We prune a pre-trained model and adopt the training settings from LRF \cite{joo2021linearly}. In contrast to LRF, where the model is fine-tuned for a single epoch after each filter removal, we fine-tune the model after pruning the entire $\beta$ fraction of filters from each layer. After the completion of pruning for the entire model, we fine-tune the pruned model for 300 epochs. For fine-tuning, we set the initial learning rate to $1e^{-2}$ with a decay rate of $1e^{-4}$.
We use a step scheduler that reduces the learning rate by a factor of 10 at epoch 150. Baselines were implemented using code provided by the authors and the recommended hyperparameters were used. We also performed hyperparameter search for the number of epochs, pruning ratios, and learning rates and reproduced the best results.

\subsection{Experimental setting}
\textbf{Dataset Description:}
For the image classification task, we utilize three datasets: CIFAR10, CIFAR100, and Tiny-Imagenet. CIFAR10 consists of $10$ classes, with a training set of $50$k images and a test set of $10$k images, all with a resolution of $32 \times 32$. Each class contains $5$k training images and $1$k test images. Similarly, CIFAR100 comprises $100$ classes, with $500$ training images and $100$ test images per class. Tiny-Imagenet contains 200 classes and includes a total of 0.1 M images. For our experimentation purpose, we resize the original $64 \times 64$ images of Tiny-Imagenet to $224 \times 224$.

\textbf{Performance Metric:} We report the \textit{test accuracy} for various pruning methods. The \textit{dense} model's test accuracy corresponds to the \textit{pre-trained} model's accuracy.
Additionally, we report an accuracy drop (\textbf{Acc ↓}) from the dense model. We also report the drop in parameters (\textbf{param ↓}) and FLOPs (\textbf{FLOPs ↓}) as metrics to assess the level of pruning and model efficiency. The reduction in parameters refers to the decrease in the number of parameters/weights across all retained filters. FLOPs, on the other hand, refer to the number of operations (convolutions), within the retained filters.

\subsection{Performance Comparison: Accuracy and Efficiency}
We compare our proposed pruning methods with the state-of-the-art methods in Table \ref{tab:VGG16_ResNet18}. 
We observe that our proposed methods (\search, \tree, \fpback, \searchb, and \treeb) exhibit higher pruned accuracy compared to state-of-the-art methods for a comparable drop in the number of parameters. 
We also observe that our proposed methods consistently report a higher drop in FLOPs compared to state-of-the-art methods. 

\begin{figure}
\centering
\includegraphics[width=0.9\textwidth]{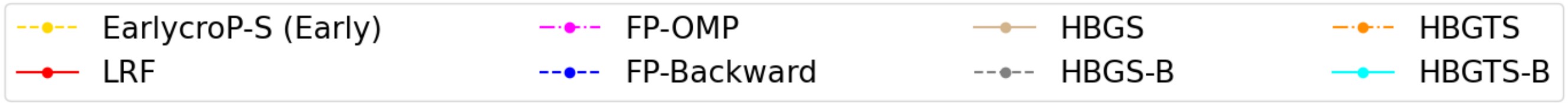}\\
\vspace{1mm}

\begin{subfigure}{0.3\textwidth}
\includegraphics[width=\textwidth]{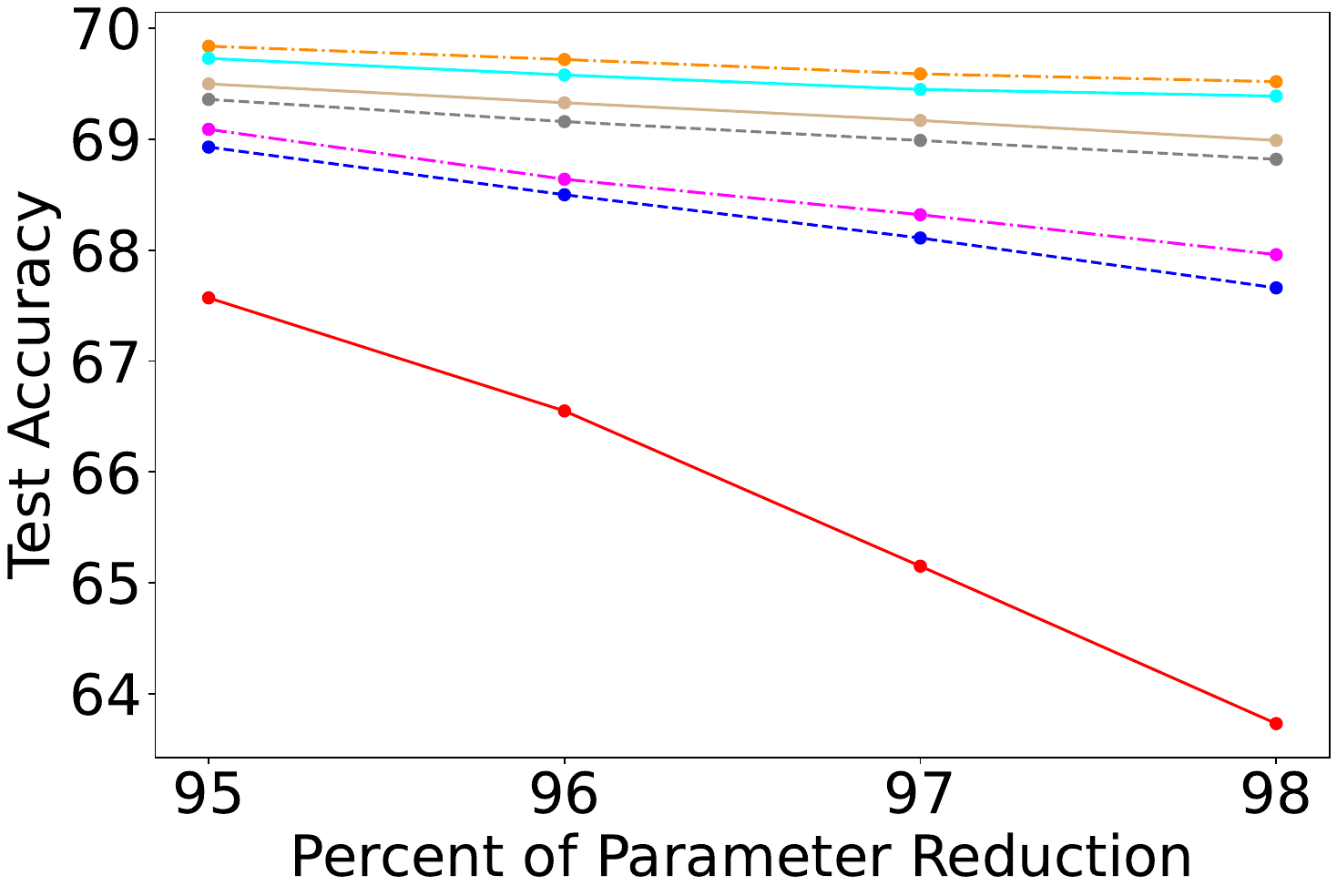}
\end{subfigure}
\hspace{5mm}
\begin{subfigure}{0.3\textwidth}
\includegraphics[width=\textwidth]{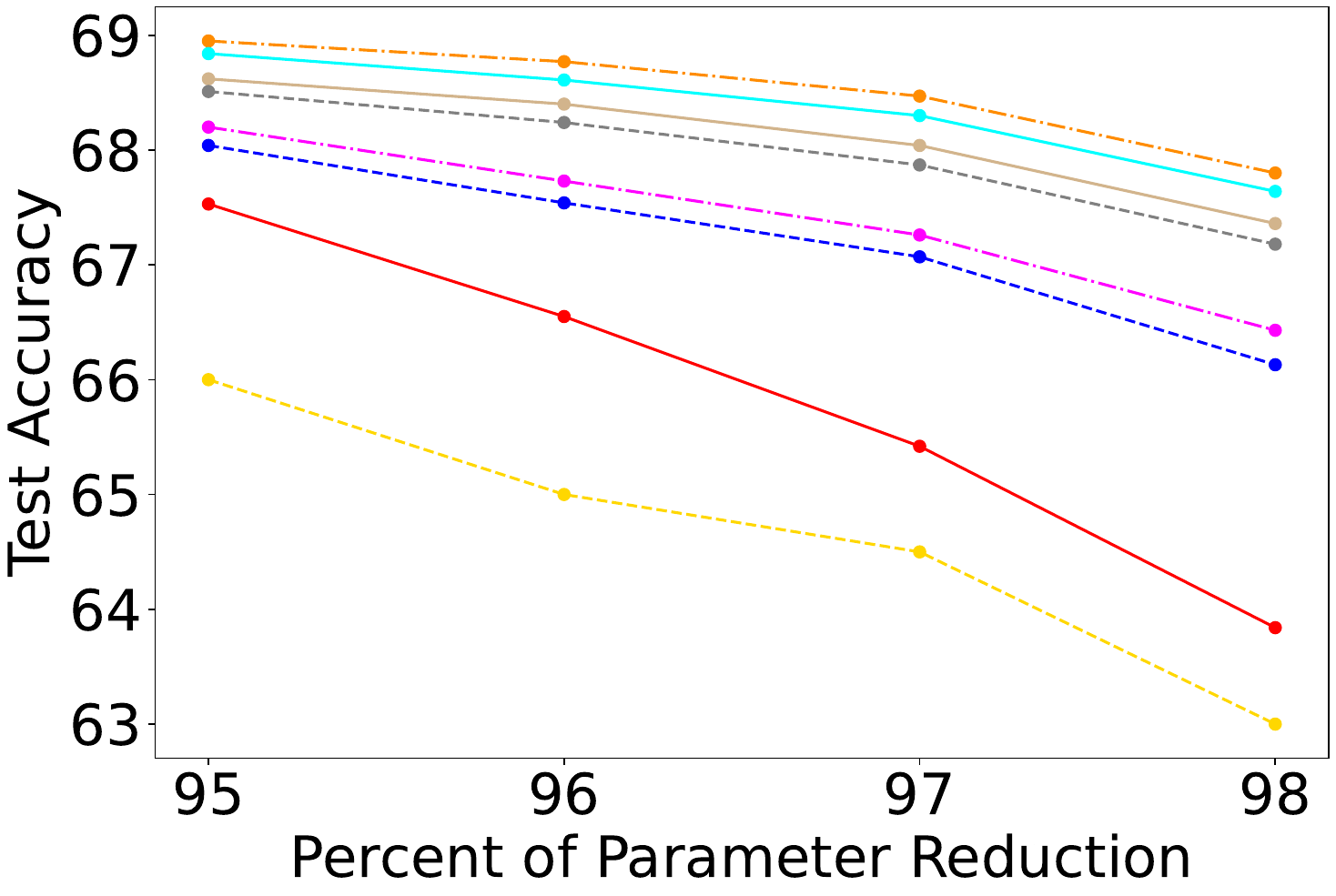}
\end{subfigure}
\hspace{5mm}
\begin{subfigure}{0.3\textwidth}
\includegraphics[width=\textwidth]{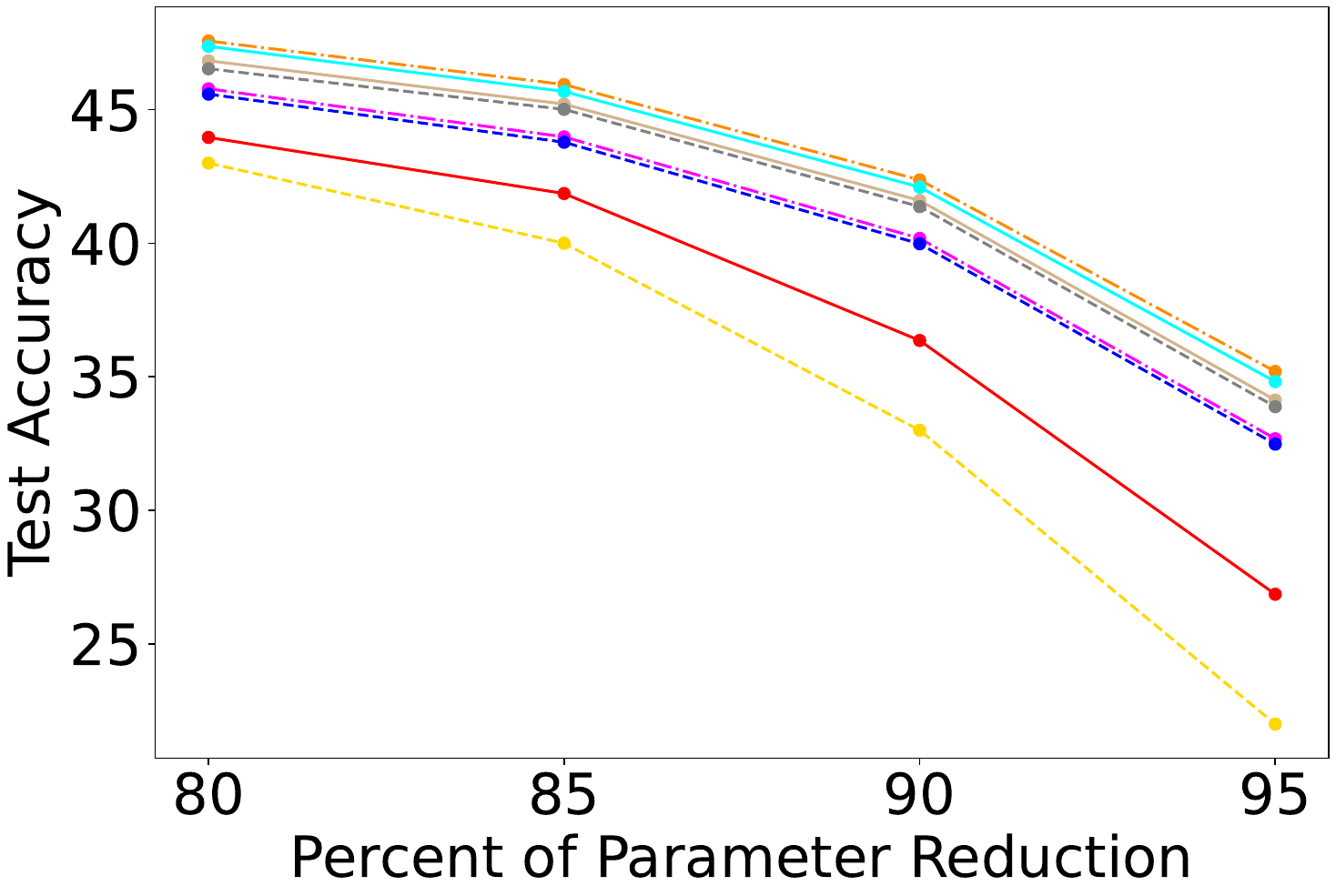}
\end{subfigure}
\caption{Test accuracy for (a) \textbf{ResNet56/CIFAR100} (b) \textbf{VGG16/CIFAR100} and (c) \textbf{ResNet18/Tiny-Imagenet} with increasing parameter reduction.}
\label{fig:line_graph}
\end{figure}



\textbf{ResNet and VGG on CIFAR-100 and Tiny-Imagenet:}
Figure \ref{fig:line_graph} and Table \ref{tab:VGG16_ResNet18} provide further insights into the consistently superior performance of our proposed methods.  We observe that the test accuracy of the proposed methods is consistently and significantly better than the test accuracy of the baseline methods. 
The fact that this difference is more pronounced in a difficult dataset (CIFAR100 and Tiny-Imagenet) further demonstrates the superiority of the proposed methods.
From Figure \ref{fig:line_graph}, we notice that, \textit{as the percentage of parameter reduction increases, the difference in test accuracy between our proposed methods and state-of-the-art methods also grows}. \textbf{At higher parameter reduction ($\geq$90\%)}, the proposed methods outperform existing methods by $\sim 3-8\%$ (see Figure \ref{fig:line_graph}). Maintaining or even improving accuracy at such high parameter reduction (>95\%) is very valuable, further highlighting the effectiveness of the proposed methods.

\textbf{To prune a Large Model: }
Our backward greedy search methods can be used for effectively pruning large models that exceed the capacity of commodity GPUs. We use ResNext101 32x16d as our large model, consisting of 193 M parameters and requires 7.62 GB of GPU memory for loading. Additionally, we use ResNext101 32x8d as our smaller dense model, which has 88 M parameters and requires 3.91 GB for GPU memory.
Table \ref{tab:ResNext_8_16} shows that when ResNext101 32x16d pruned to 98\% parameter reduction using \treeb, achieves a test accuracy that matches its dense counterpart.
Hence, we can efficiently deploy the pruned model on edge devices with GPU memory less than 2GB.
Furthermore, the pruned model takes 5.04 times less GPU memory than the larger dense model. 
Notably, the pruned model even outperforms the smaller dense model, ResNext101 32x8d. 


\begin{table}[!t]
\centering
        \footnotesize
		\caption{Comparison of pruning methods for \textbf{ResNext101 32x16d} (RN16) and a similar sized dense \textbf{ResNext101 32x8d} (RN8) on \textbf{CIFAR10} at \textbf{98\%} parameter reduction.}
		\label{tab:ResNext_8_16}
            \begin{tabular}{l c c c c c}
            \toprule
           
\textbf{Method}   


&\multicolumn{1}{c}{\begin{tabular}[c]{@{}c@{}}\textbf{Test Acc}\\ \textbf{(\%)}\end{tabular}} 

&\multicolumn{1}{c}{\begin{tabular}[c]{@{}c@{}}\textbf{Acc ↓}\\ \textbf{(\%)}\end{tabular}} 

&\multicolumn{1}{c}{\begin{tabular}[c]{@{}c@{}}\textbf{Param ↓}\\ \textbf{(\%)}\end{tabular}} 

&\multicolumn{1}{c}{\begin{tabular}[c]{@{}c@{}}\textbf{FLOPs ↓}\\ \textbf{(\%)}\end{tabular}}  

&\multicolumn{1}{c}{\begin{tabular}[c]{@{}c@{}}\textbf{VRAM}\\ \textbf{(GB)}\end{tabular}}  
            
            \\\hline
            Dense RN16      &  92.1      & 0    & -   & - & 7.62       \\  
            Dense RN8      & 91.8       & 0    & -   &-  & 3.91       \\    
            \fpback         & 92.9      & -0.8    & 98.5        &  89.9  & 1.59        \\ 
            \searchb           & \textbf{93.0}     & -0.9    & 98.7      & 92.1  & 1.55          \\ 
            \treeb             &\textbf{93.2}    & -1.1      & 98.8      & 94.3  & 1.51       \\ 
            \bottomrule          
            \end{tabular}
\end{table}

\begin{figure}[t]
    
    \centering
    \begin{subfigure}{0.45\textwidth}
    \includegraphics[width=\textwidth]{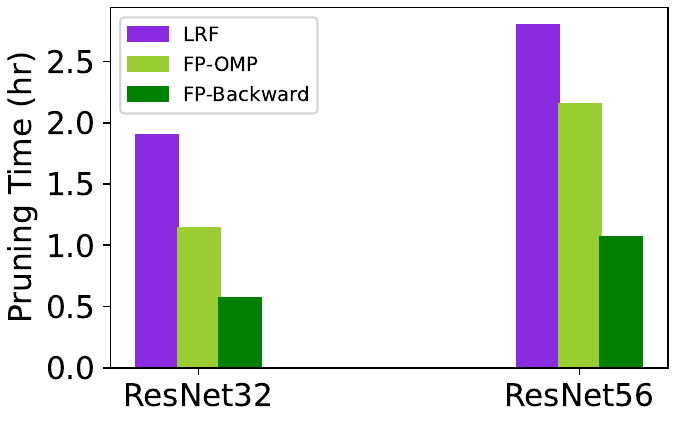}
    \caption{Uniform Pruning}
    \end{subfigure}
    \hspace{5mm}
    \begin{subfigure}{0.45\textwidth}
    \includegraphics[width=\textwidth]{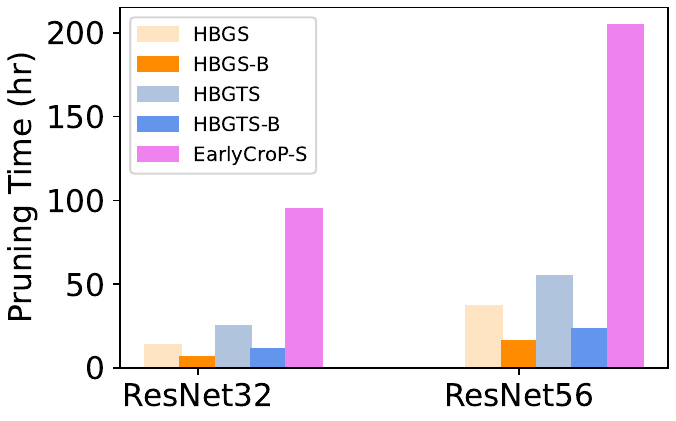}
    \caption{Non-Uniform Pruning}
    \end{subfigure}
    
\caption{Time comparison on \textbf{ResNet/CIFAR10} at \textbf{63\%} parameter reduction.}
\label{fig:bar_time_plot}
  
\end{figure}

\textbf{Time Comparison:} 
Figure \ref{fig:bar_time_plot}(a) provides a comparison of uniform pruning methods in terms of pruning times. We can see that our proposed method \fpomp{} is faster than LRF by a factor of 2 for a constant pruning ratio in each layer. Similarly, our proposed method \fpback{} is faster than \fpomp{} by a factor of 2 for a constant pruning ratio in each layer. This is also a fair comparison since the baseline methods also prune a constant fraction of filters from each layer. 

Figure \ref{fig:bar_time_plot}(b) compares the pruning times of various non-uniform pruning methods. Our proposed methods (\search, \searchb, \tree, and \treeb) demonstrate superior computational efficiency compared to the baseline EarlyCroP-S, a non-uniform pruning method. 
Notably, \search\ and \tree\ exhibit higher pruning times relative to \searchb\ and \treeb.
Specifically, \searchb\ achieves a 54.40\% and 56.16\% reduction in pruning time compared to \search\ for ResNet32 and ResNet56, respectively. Likewise, \treeb\ shows a 55.03\% and 57.58\% reduction in pruning time compared to \tree\ for ResNet32 and ResNet56, underscoring the effectiveness of the backward elimination strategy.
Further, as expected \tree\ is computationally more expensive compared to \search\ with approximately double the time. The most efficient hierarchical pruning method (\searchb) takes 5 hours for ResNet32 (see Figure \ref{fig:bar_time_plot}(b)) (for $\alpha=5$, number of filters removed in each round) compared to 1 hour taken by FP-OMP. The increase in time can be further reduced by pruning a higher number of filters ($\alpha$) in each round.



\subsection{Analysis of Backward Greedy Search Algorithms}
\label{sec:analyse}

\begin{figure}[!t]
    \centering
    \includegraphics[width=0.38\textwidth]{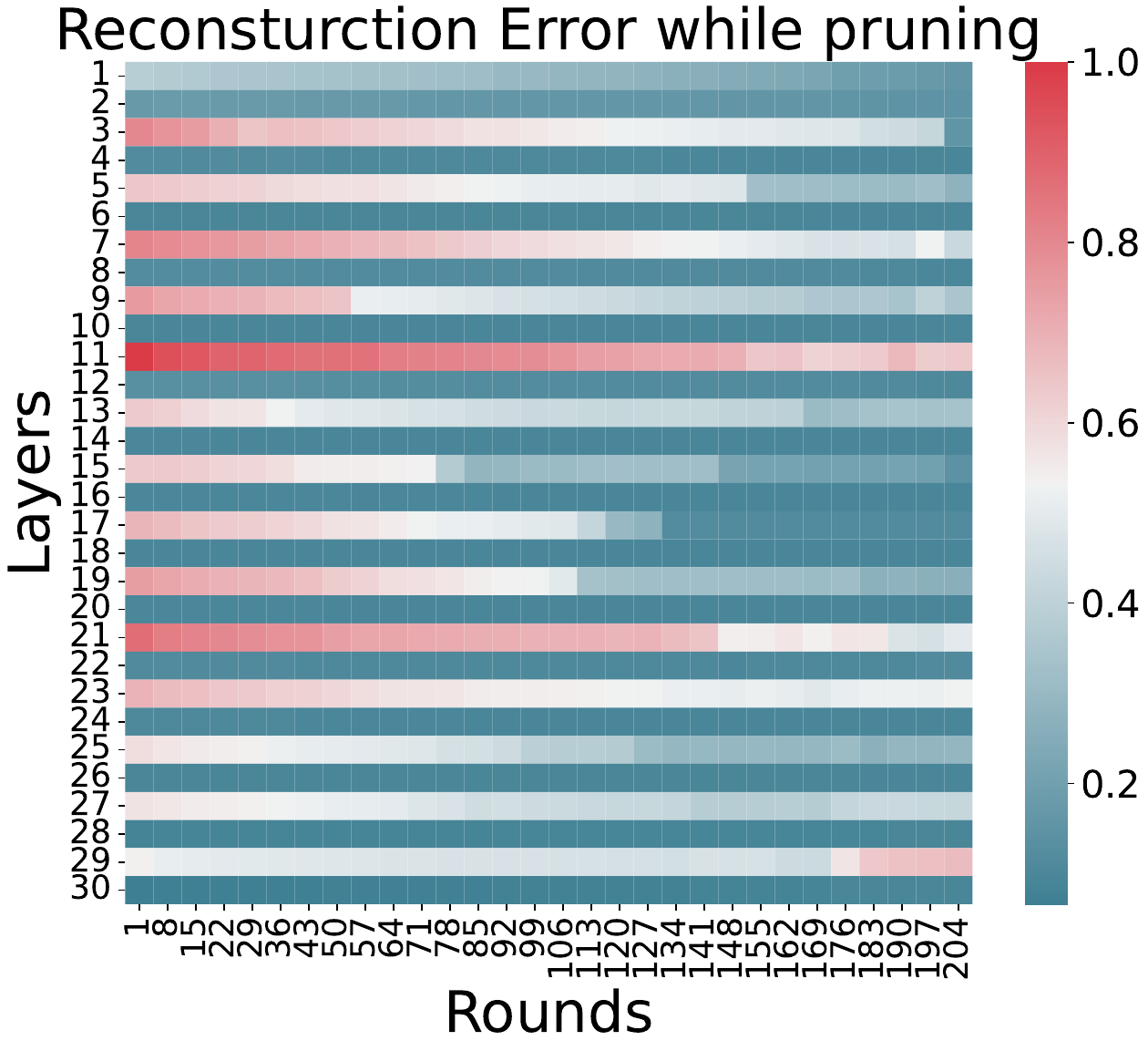}
    \hspace{1cm}
    \includegraphics[width=0.38\textwidth]{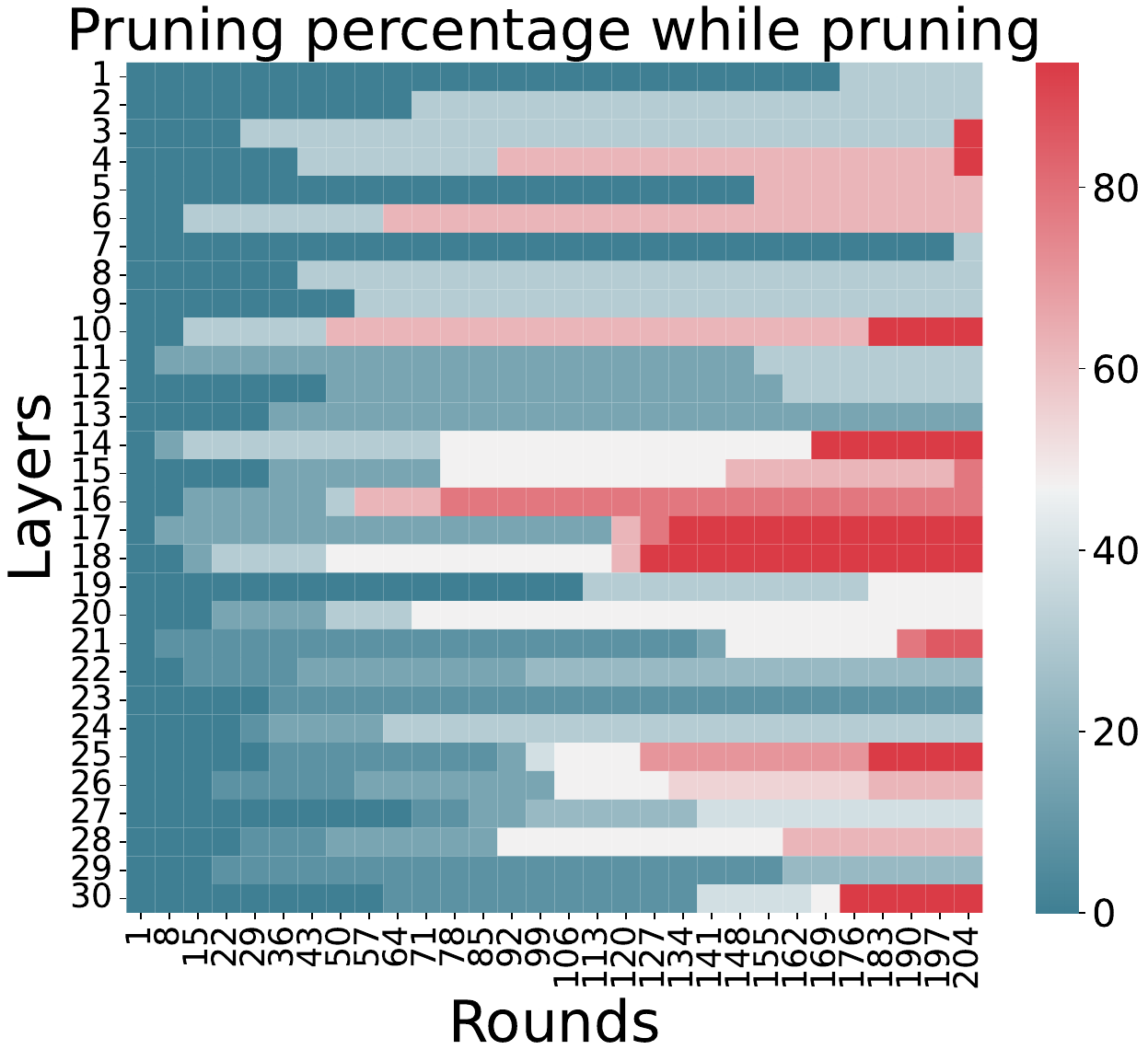}
    \caption{Heat map for relative reconstruction error and pruning percentage while pruning \textbf{ResNet32} on \textbf{CIFAR100} at \textbf{63\%} parameter reduction.}
    \label{fig:prune_percent_errror_reconst}
\end{figure}

We analyze the working of the proposed greedy search methods in terms of their
pruning quality. 
Figure \ref{fig:prune_percent_errror_reconst} illustrates a heat map showcasing the relative reconstruction error and the percentage of removed filters for each layer across the pruning rounds, using \treeb\ method for ResNet32 on the CIFAR-100 dataset at 63\% parameter reduction. 
The relative reconstruction error is calculated as $\frac{||y^t_{C,0} - y^t_{C,c} ||_2}{|| y^t_{C,0}||_2}$ where, $y^t_{C,0}$ is the output from the final classification layer when no pruning was done in any of the layers of the network and $y^t_{C,c}$ is the output from the final classification layer when pruning was done at layer c. Both the relative reconstruction error and the pruning percentage are depicted after every $7^{th}$ round, each pruning 5 filters. Examining Figure \ref{fig:prune_percent_errror_reconst}, we observe that the pruning percentage increases with each round, but not uniformly. For example, layers 14 - 18 have higher pruning compared to layers 1-3. Relative reconstruction error also decreases with pruning rounds but is not uniform across layers. From the heat maps, it is evident that our method selects the layer with the least relative reconstruction error for pruning. For example, layers 14 - 18 have moderate relative reconstruction errors in the initial pruning rounds, so the pruning percentage is also not so high for the same. As the pruning rounds increase, the relative reconstruction error decreases for layers 14 - 18 and hence more pruning is done from those layers as visible in the latter rounds in Figure  \ref{fig:prune_percent_errror_reconst}. This is in contrast to uniform pruning approaches, where pruning is uniformly applied across each layer.

\begin{figure*}[!b]
\begin{minipage}{0.83\linewidth}
    \includegraphics[width=12.9cm]{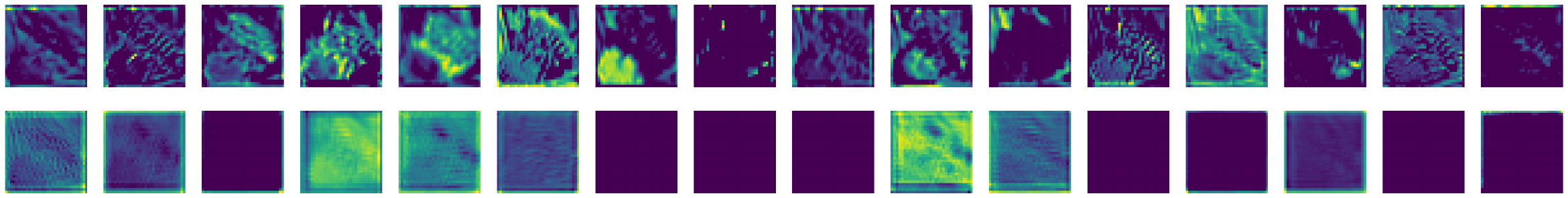}
    \caption{Visualisation of output feature map of \textbf{ResNet32 $\textbf{2}^{\textbf{nd}}$ layer (top row)} and $\textbf{10}^{\textbf{th}}$ \textbf{layer (bottom row)} on \textbf{CIFAR100}}
    \label{fig:vis}
    \end{minipage}
    \begin{minipage}{0.05\linewidth}
        \vspace{-14mm}
        \begin{small}
        \begin{tabular}{c}
        
            \textbf{31.25\% pruned} \\\\
            \textbf{93.75\% pruned}
        \end{tabular}
        \end{small}
    \end{minipage}
\end{figure*}

To understand the intuition behind the filter choices for pruning using \treeb, we present a visualization diagram of feature maps for two layers: Layer 2 (pruned by 31.25\%) and Layer 10 (pruned by 93.75\%). By examining feature maps in Figure \ref{fig:vis} (top row), we can observe that, Layer 2 exhibits a diverse range of filter outputs, indicating their effectiveness in capturing various input features. Consequently, our proposed method prunes only 31.25\% of the filters in Layer 2 (as shown in the last column of pruning percentages in Figure \ref{fig:prune_percent_errror_reconst}). Similarly, Figure \ref{fig:vis} (bottom row) displays feature map outputs from Layer 10, which appear very similar, indicating redundancy in filter outputs. This observation aligns with the pruning percentages shown in the last column of Figure \ref{fig:prune_percent_errror_reconst}, where Layer 10 has 93.75\% of its filters removed. Thus, we can conclude that pruning percentages yielded by \treeb\ are indicative of the amount of information carried by each filter in each layer. Filters with more diverse outputs are retained, while those with redundant outputs are pruned.

\section{Conclusion}
In this work, we propose \search\ and \tree\ as pruning methods that optimize deep convolutional neural networks by reducing the number of parameters while maintaining or even improving their accuracy. 
The proposed pruning methods are based on sparse approximation for non-uniform pruning, enabling the removal of redundant filters regardless of the layer they are present in.
We demonstrate our method's consistent performance across various architectures, kernel sizes, and block types through extensive experiments on various datasets. 
We also propose \searchb, and \treeb\ as efficient filter pruning methods, which offer significant advantages in terms of time efficiency compared to \search, and \tree. 
The proposed pruning framework, based on linear approximation, can in principle be extended to transformer architectures, particularly by pruning feed-forward network (FFN) filters in encoder-based models like BERT, where these filters are structurally similar to CNN filters. However, key challenges arise due to attention head interactions, residual connections, and layer normalization, which introduce stronger interdependencies compared to CNNs. This makes defining filter importance and replaceability more complex. Additionally, achieving practical speedups requires hardware-friendly pruning.

\clearemptydoublepage
\chapter{EXPLORA: Efficient Exemplar Subset Selection for Complex Reasoning}
\chaptermark{explora}
\label{chap: emnlp24}

\section{Introduction}
\label{sec:emnlpintro}
In the previous chapter, we saw how subset selection techniques can compress deep convolutional neural networks while preserving their accuracy. In this chapter, we focus on large language models (LLMs) and explore how subset selection can be used to enhance their reasoning capabilities. Specifically, we propose exemplar subset selection for in-context learning (ICL), allowing LLMs to perform complex reasoning tasks without requiring parameter updates.

Answering complex questions that require multi-step reasoning \cite{chen2022finqa,lu2023dynamic,aqua_rat,roy2022question:book,venktesh2024quantemp,v2024dexter} over structured and unstructured sources is an active research area with applications in finance, law, fact-checking and healthcare~\cite{wang2023survey,zhang2021explain}. 
Unlike fine-tuning task-specific models~\cite{chiang-chen-2019-semantically,aqua_rat,roy2016solving,cobbe2021training}, recent advances in Large Language Models have paved the way for new approaches that employ in-context learning \cite{wei2023chainofthought} to solve complex reasoning problems. This approach focuses on choosing a small number of demonstration examples to be used as input prompts to LLMs.

An effective way to tackle complex reasoning problems is to use \textit{chain-of-thought} (COT) prompting, which adds \textit{hand-crafted natural language rationales} as stepwise solutions to the prompts, resulting in the triplet \texttt{(input, rationale, output)} \cite{wei2023chainofthought}. In this work, we refer to this triplet as an \textbf{exemplar}. A limitation of the COT-based method for reasoning tasks is the tedious and non-scalable manual effort required in selecting the rationales or \textit{exemplars}~\cite{lu-etal-2022-fantastically,zhao2021calibrate,chang2023data}.
To address these limitations, both static and dynamic approaches for automatic exemplar selection have been proposed~\cite{ye2023compositional,lu-etal-2022-fantastically,rubin-etal-2022-learning,complex_cot}.
Some approaches require annotated data and training of multiple models for exemplar selection \cite{lu2023dynamic,ye2023compositional}. 
Dynamic exemplar selection methods often involve additional computational costs because they select exemplars during query time, necessitating extensive query encoding and dynamic exploration of the search space. In contrast, static exemplar selection pre-selects a small subset of exemplars, which are used during LLM inference.
Prior exemplar selection methods do not capture interactions between the exemplars in the selected set \cite{li2023finding}. Additionally, current static selection approaches \cite{li2023finding} are characterized by a large number of LLM calls, which are computationally expensive.

\begin{figure}[!t]
\centering

\includegraphics[width=0.90\textwidth]{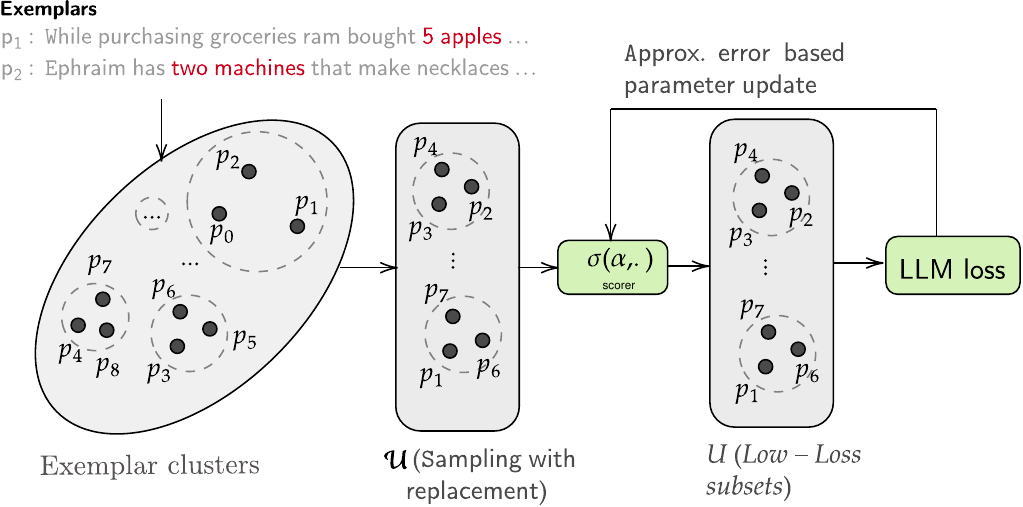}\\

\caption{\textbf{Overview of \emnlpmodel{}:} Initially, set $U$ is randomly selected from set $\cU$. In each iteration, parameters of the scoring function $\sigma(\alpha,.)$ are computed by minimizing a loss function. $\sigma$ guides the selection of the subset from $\cU\setminus U$ with the lowest loss, which is then used to update $U$. This iterative updating process ensures $U$ maintains low-loss subsets, leading to a more accurate estimation of $\alpha$ in subsequent iterations.}  
\label{fig:icl}
\end{figure}

In this work, we propose \emnlpmodel{}, a novel \textit{static exemplar subset selection} method that selects multiple low-loss exemplar subsets (overview in Figure \ref{fig:icl}). 
Our method is designed based on two hypotheses: (1) An effective exemplar selection algorithm for ICL should model the end-to-end ICL process, and (2) Prompt generators (refer Section \ref{sec:in-context}), which generate prompts using multiple exemplar subsets can be used to enhance the effectiveness of static ICL predictors for complex reasoning tasks.
Following these hypotheses, we model the problem of static exemplar selection for \textit{In-context Complex Reasoning} (ICCR) tasks as a novel top-$l$ \textit{exemplar subset-selection problem}. We use a linear model of similarity with validation examples for modeling the loss incurred by exemplar subsets.
We propose a novel sampling-based bandit algorithm for simultaneously estimating the parameters of the loss model and identifying the top-$l$ exemplar subsets, while incurring a low number of calls to the LLM (which corresponds to a low sample complexity of the bandit algorithm).
\emnlpmodel{} implicitly captures the interactions between the exemplars in the subset by scoring subsets.

We conduct extensive experiments across multiple reasoning-based QA tasks. 
Our results indicate that \emnlpmodel{} outperform both static and dynamic exemplar selection baselines by 12.24\% and 45.45\% respectively (Table \ref{tab:main_result}), while reducing the number of LLM calls to $\sim$ $11\%$ of the state-of-the-art~\cite{li2023finding} (Figure \ref{fig:llm_calls}).  Our contribution can be summarized as follows:

\begin{enumerate}

    \item We propose a novel top-$l$ exemplar-subset selection approach, \emnlpmodel{}, for end-to-end in-context learning of complex reasoning tasks by approximating the loss for a given exemplar subset using a scoring function.  
    \item We introduce a novel sampling-based bandit algorithm for efficiently learning the parameters of the scoring function and estimating the top-$l$ exemplar subsets. 

    \item We demonstrate that the exemplars selected by \emnlpmodel{} on smaller LLMs can be well \textit{transferred} to larger LLMs (Table \ref{tab:llm_transfer}), reducing the cost incurred by larger LLMs for exemplar selection. 

    \item We show that exemplars selected by \emnlpmodel{} are more \textit{robust} compared to baselines in task performance (Table \ref{tab:robustness}). 

\end{enumerate}


\section{\emnlpmodel{}: Model-based Exploration for Exemplar Subset Selection}
\label{sec:emnlpframework}
In black-box models, we cannot access the parameters of the LLMs or compute the gradient of the loss with respect to these parameters. Additionally, intermediate representations or generative probability scores from LLMs cannot be utilized for scoring exemplar subsets. To overcome these challenges, we introduce a novel approach to effectively select exemplar subsets without relying on the parameters of the LLMs.
Section \ref{sec:in-context} formally describes the components of ICL. 
Section \ref{sec:formulation} formulates the loss-model for exemplar subset selection.
Section \ref{sec:staticselection} motivates and describes the \emnlpmodel{} algorithm.

\subsection{ICL for Complex Reasoning}
\label{sec:in-context}

In-context learning (ICL) leverages LLMs to acquire proficiency in a specific task using only a few exemplars, without updating the model’s parameter. During this process, the LLM is provided with a prompt 
that includes \textit{input-rationale-output} triplet, referred to as \textit{exemplars}, which demonstrate the task to the LLM. 
Due to the financial and performance costs associated with large contexts, providing all $n$ training examples is impractical. Hence, exemplar selection methods curate a few exemplars that maximize overall accuracy.
Formally, let $\cX = \{x_i,z_i,y_i\}^{n}_{i=1} $ denote the set of all $n$ training examples (potential exemplars), and let $x_{test}$ be a test input. The goal is to predict the test output $y_{test}$. Let $S\subseteq\cX$ denote a subset of $k$ exemplars used for predicting $x_{test}$. 
The prompt $P$ is constructed as:\\
  $ P = [S, x_{test}] = [(x_{i_1},z_{i_1}, y_{i_1}), . . . \allowbreak, (x_{i_k},z_{i_1} \allowbreak , y_{i_k}),\allowbreak x_{test}] $, 
The end-to-end ICL process can be described as a composition of two steps: (1) response generator $f$, and (2) post-processing (decoding) $\delta$.
The response generator $f$ generates multiple responses, $r$ from the probability distribution $\bP_{LLM}$.
The post-processing step $\delta$ is applied to the LLM-generated response $f(P)$ to extract the task-specific output $\hat{y}_{test}$.
\begin{equation}
 \hat{y}_{test} = \delta(f([S, x_{test}]));\  f(P) = \cG\left(\bP_{LLM}(r|P)\right) \label{eq:ICL}
\end{equation}
Commonly used post-processing strategies include regular-expression matching ($\delta_{regex}$) and  self-consistency ($\delta_{SC}$) \cite{wang2022self}.

Reasoning problems \cite{2wikimultihopqa,aqua_rat} are especially challenging due to the complex relationship between the exemplars and the LLM's ability to perform multi-step reasoning tasks.
It has been demonstrated that providing rationales elucidating the reasoning steps improves LLM performance compared to state-of-the-art approaches \cite{wei2023chainofthought,complex_cot}.
Therefore, selecting exemplars with appropriate rationales tailored to the complex reasoning task is crucial \cite{xiong2024dqlore,tonglet2023seer}. However, generic exemplar selection approaches for ICL do not explicitly model this role of the rationales and interactions between exemplars.
End-to-end modeling of the entire ICL process (Eq \ref{eq:ICL}) is essential for capturing the complex role of the rationales.
In this work, we propose implicitly modeling the relationship between exemplars and explicitly modeling their relation to the LLM's performance by scoring subsets of exemplars (see section \ref{sec:formulation}).
This leads to formulation for the \textit{In-context Complex Reasoning} (ICCR) problem as an exemplar-subset selection problem.

A disadvantage of using a single subset of exemplars is that the prompt may not capture all diverse aspects of a given task.
This can be addressed using a prompt generator $\pi(S_1, ..., S_l, x_{test})$, which uses multiple subsets of exemplars, $S_1, ..., S_l$ and a test input $x_{test}$ to create a prompt $P$, improving overall performance and robustness compared to using a single exemplar subset.
For example, one can use a similarity-based prompt generator $\pi_{KNN}$, which selects semantically nearest neighbor subset, or a diversity-based prompt generator $\pi_{MMR}$ (the details are described in section \ref{sec:experiments}).
In this revised framework, the entire output generation process can be described as:
\begin{equation}
\hat{y}_{test} = \delta(f(P));\ P=\pi(S_1,...,S_l, x_{test}) 
\label{eq:predictive-model_static}
\end{equation}
In this setup, we are interested in finding a set $U=\{ S_1, ...., S_l \}$ of subsets such that the corresponding prompt $P$ generated by the prompt generator $\pi$ minimizes the total validation loss.
Let $\cV$ be the set of $m$ \textit{validation examples} $\{u_i, v_i\}^{m}_{i=1}$, where $u_i$ and $v_i$ represents the \textit{input} and the \textit{output} of the $i^{th}$ validation example respectively. We define the validation loss for a  prompt generator $\pi(U)$ with a set of exemplar subsets $U$ as:
\begin{align}
  L(\pi, U, \cV) = \frac{1}{m} \sum_{i=1}^m \ind(v_i \neq \delta(f(\pi(U, u_i)))) \label{eq:loss}
\end{align}
Hence, we define the problem of top-$l$ exemplar subset selection for ICCR as:
\begin{defin} [\textbf{ICCR}]
\textit{Let $\cV = \{u_i, v_i\}^{m}_{i=1}$ be a set of validation examples, and $U = \{S_1,...,S_l\}$ denote a set of subsets $S_i$ of size $k$. The problem of exemplar subset selection can be described as:
\begin{equation}
    U^* = \argmin_{U=\{S_1,...,S_l\}} L(\pi,U, \cV) \label{eq:exemplar-select}
\end{equation}
, $S_i\subseteq\cS$, $\cS$ is the set of all subsets $S$, $|S|=k$.}
\end{defin}

\color{black}


\subsection{Loss model for top-$l$ Exemplar Subset Selection}
\label{sec:formulation}

There are two main challenges in efficiently solving the exemplar subset selection problem (Eq \ref{eq:exemplar-select}):
(1) the set of all exemplar subsets $\cS$ can be very large leading to prohibitive time-complexity. For instance, $n=5000$ training examples, and a prompt size of $k=5$ examples lead to $C^5_{5000}$ (approximately $2.5 *10^{16}$) exemplar subsets. 
(2) a naive calculation of loss (Eq \ref{eq:loss}) for each exemplar subset $S$ involves $m$ calls ($m\sim 1000$) to the LLM, which can be expensive (both computationally and financially). We address the first issue in section \ref{sec:staticselection}. We propose to address the second issue by building a \textit{scoring function} ($\sigma$) for the subsets $S\in \cS$, which can be used to calculate the top-$l$ subsets without making calls to the LLM.

Intuitively, given a subset $S$, the scoring function $\sigma(S)$ should model the validation loss of an exemplar subset, $L(\pi,\{S\},\cV)$, since they are expected to generate identical rankings.
Hence, we propose that $\sigma$ should incorporate the relationship between the exemplar's question $x_i$ and the validation example's question $u_j\in \cV$.
In this work, we capture the relationship using a similarity score, $E_{ij} = \frac{\phi(x_i)^T\phi(u_j)}{\|\phi(x_i)\|\|\phi(u_j)\|} $, where $\phi(x)$ is the feature encoding of a smaller transformer model, e.g. BERT. 
We model score as linear function of the similarity features $E_{ij}$ of exemplars $x_i$ in the subset $S$:
\begin{align}
 \sigma(\Vec{\alpha}, S) = \frac{1}{m} \sum_{j=1}^m \sum_{i=1}^n \alpha_i \ind(x_i\in S) E_{ij}
\end{align}
Here, $\alpha_i$ denotes the $i$-th exemplar's contribution to the scoring function. We dynamically estimate $\alpha_i$ to fit the top-$l$ (lowest loss) exemplar subsets in $\cS$. Section \ref{sec:staticselection} describes the details of the algorithm.

Note that since $\alpha_i$'s can be negative, they can be learned to implicitly estimate both positive and negative correlations between training exemplars $x_i$ and $x_j$, according to signs of $\alpha_i$ and $\alpha_j$.
Also, note the above equation can be written as $ \sum_{i=1}^n \alpha_i \ind(x_i\in S) e_i$, where $e_i=\frac{1}{m} \sum_{j=1}^m E_{ij}$, which indicates that only aggregate effect of exemplars in validation set is modeled by $\sigma$.
Finally, training exemplars in ICL can be thought of as representing different ``distinguishable" solution ``concepts'' of tasks (see e.g. \cite{xie2021explanation}). 
For instance, consider the exemplars selected by \emnlpmodel{} for the AQUARAT dataset (Table \ref{tab:exemplar_qualitative_aquarat}) can be identified with concepts like \textit{Proportionality}, \textit{Series}, \textit{Kinematics}, and \textit{Interest}.
Since the final scoring function is trained to fit the top-$l$ exemplar subsets resulting in low loss, the resultant $\alpha_i$'s can be thought of as implicitly representing the important concepts needed for effectively predicting the correct label (hence resulting in low loss).
Unfortunately, since $\alpha_i$'s can be both positive and negative, their magnitudes are not directly interpretable as importance scores for the concepts.
Unlike existing works e.g. \cite{li2023finding, xu2024misconfidence}, we do not use probability scores for tokens provided by LLMs in our scoring function, as these scores are not directly related to the predictive task.

\begin{algorithm}[t]
  \SetAlgoLined

 \small
 \caption{\emnlpmodel{} }
 \label{algo:static_subsets}
 \small
 \textbf{Input:} $\cU \subseteq \cS$: \Comment{Initial exemplar subsets}\\
  \textbf{Initialize:}  \hspace{2mm}  $U_0 \leftarrow$ set of random $l$ subsets from $\cU$\\
   \hspace{2mm} $t \leftarrow 0$\\
   \hspace{2mm} $\Vec{\alpha} \leftarrow \cN(0,1)$ \Comment{Sampling from a gaussian } \\

\While{$t < T$} {
         Let $V_t \leftarrow \cU\setminus U_t$
        
            $ \Vec{\alpha_t} \leftarrow \min_{\Vec{\alpha}} \cL(\Vec{\alpha},U_t,V_t) $ \Comment{Eq. \ref{eq:alphaloss}}

         
          $S^*_t = \argmin_{S\in V_t}  \sigma(\Vec{\alpha_t},S)$ \Comment{Lowest loss subset}

         
          $\Tilde{S}_t = \argmax_{S\in U_t}   \sigma(\Vec{\alpha_t},S)$\Comment{Highest loss subset}
        
           
           \If{
           $\sigma(\Vec{\alpha_t},S^*_t)<\sigma(\Vec{\alpha_t},\Tilde{S}_t$)}
           {
           $U_{t} \leftarrow U_{t} \setminus \{\Tilde{S}_t\} $ \Comment{Remove $\Tilde{S}_t $}

           $U_{t+1} \leftarrow U_{t} \cup \{S^*_t\} $ \Comment{ add $S^*_t$}
           }
        
        
         $t \gets t+1$
   } 
   
 \textbf{Output:}
 $U_T$;Set of $l$ subsets from $\cU$ which have the lowest validation loss 
\end{algorithm}

\subsection{A Sampling-based bandit algorithm for Top-$l$ Exemplar Subset Selection}
\label{sec:staticselection}


\color{black}

Our exemplar-subset selection problem (Eq \ref{eq:exemplar-select}) in the context of the score function $\sigma$ encompasses two objectives: 
(1) learning the parameters of the loss model ($\sigma$) for the top-$l$ exemplar subsets, and
(2) calculating a set of low-loss exemplar subsets, $U$.
This problem can be posed as the top-$l$ arm selection problem in stochastic linear bandits \cite{kalyanakrishnan2012pac,chaudhuri2019pac}. 
In the current setting, the arms correspond to the exemplar subsets $S$, and feature vectors for the linear bandit are given by $E_{ij}$ where $x_i\in S$. The reward in our setting can be thought of as the negative of loss of a subset: $-L(\pi,\{S\},\cV)$.
\textit{LUCB} \cite{kalyanakrishnan2012pac,chaudhuri2019pac} and later generalized variants of GIFA \cite{reda2021top} are widely used for top-$l$ arm selection in stochastic linear bandits.  
\textit{LUCB} maintains two sets: (1) $l$ high-reward arms (called $U$ here), and (2) the other low-reward arms.
In each round, one arm is pulled from each of the sets, leading to a revised estimate of the rewards of all the arms.
However, these algorithms are impractical for our setting, since they require at least linear time in the number of arms, in each round. 


Algorithm \ref{algo:static_subsets} describes \emnlpmodel{}, a novel sampling-based bandit algorithm, inspired by LUCB, for estimating $\alpha_i$ and identifying a set of $l$ low-loss (corresponding to high reward) exemplar subsets $U$.
\textit{For practicality}, we start with a manageable set $\cU\subseteq\cS$ of exemplar subsets after eliminating the obvious ones (see Section \ref{sec:experiments}).
We initialize $U_0$ as $l$ random subsets from $\cU$. 
$U_t$ in round $t$ denotes the set of $l$ subsets with the lowest loss. $V_t$ denotes the set of other subsets (note that we do not exhaustively enumerate $V_t$).
\emnlpmodel{} has two broad steps: (1) calculation of $\alpha_i$ based on losses computed using subsets from $U_t$ and $V_t$, and (2) updating $U_t$ based on the modified score function $\sigma$ (due to updation of $\alpha_i$).
$\alpha_i$ is updated by minimizing the following loss function:
\begin{align}
    \cL(\Vec{\alpha};U_t,V_t) &= \sum_{S\in U_t}  ( L(S, \cV) - \sigma(\Vec{\alpha},S))^2  \nonumber \\
    & +  \sum_{S' \sim V_t}  ( L(S', \cV) -  \sigma(\Vec{\alpha},S'))^2  
    \label{eq:alphaloss}
\end{align}
Here the first term denotes the approximation error of the loss model for the low-loss set $U_t$, and the second term denotes the loss on \textit{negative samples} from high-loss set $V_t$.
The negative samples facilitate exploration over the set $V_t$ by allowing the $\alpha_i$ values corresponding to unexplored and potentially low-loss subsets to be estimated correctly. 

The key motivation behind this formulation is to be able to frugally compute $\alpha_i$ while making minimal calls to the LLM. 
A naive computation of the first term requires $l*m$ calls to the LLM. However, since $U_{t+1}$ differs from $U_t$ by only one exemplar subset, a caching mechanism can implement this step in $m$ calls to the LLM, where $m$ is the validation set size.
The second term can be computed using $l'*m$ LLM calls, where $l'$ is the number of negative samples. 
$U_t$ is updated in lines 8 -- 12 in Algorithm \ref{algo:static_subsets}. $U_{t+1}$ differs from $U_t$ by only one exemplar subset. This leads to a smoother convergence of $\alpha_i$ over the iterations since the loss function $\cL$ depends mainly on $U_t$. Line 11 removes the exemplar subset $\Tilde{S}_t$ from $U_t$, which is the highest estimated loss subset in $U_t$, and line 12 adds $S^*_t$ to $U_t$, which is the exemplar subset with the lowest estimated loss in $V_t$. 
While a formal convergence guarantee for the proposed algorithm will be explored elsewhere, the updates is designed to decrease the total validation loss of $U_t$, provided that the estimation of loss $\sigma(\Vec{\alpha},S), S\in U_t$ becomes more accurate over the iterations. This can be achieved by reducing $l'$ over the rounds.
Also, note that the step in line 8 can be expensive to implement in many settings, due to the size of $V_t$. Here one can perform an approximate search that finds a ``good enough'' $S^*_t$ such that $\sigma(\Vec{\alpha},S^*_t) <  \sigma(\Vec{\alpha},\Tilde{S}_t)$.

\noindent

\color{gray}

\color{black}

\section{Experimental Results}
 \label{sec:experiments}
We answer the following research questions.\\
\noindent\textbf{RQ I.} Can \emnlpmodel{} a static exemplar selection approach achieve competitive performance compared to the state-of-the-art?\\
\noindent\textbf{RQ II.} Can we transfer the exemplars selected with respect to smaller language models directly to Larger Language Models?\\
\noindent\textbf{RQ III.} Can we minimize the number of calls to the language models during exemplar selection?

\color{black}



\subsection{Experimental Setup} 
\textbf{Datasets, Metrics}: We conduct extensive experiments over a range of complex reasoning datasets (\gsm{}, \aqua{}, \tab{}, \fin{} and \strat{}). 
We use official metrics of the datasets, i.e., \textit{exact match} (EM), cover-EM \cite{self_ask,cover_em}. More details about the datasets and prompts can be found in Section \ref{sec:datasets} and Section \ref{sec:prompts}.

\noindent\textbf{Hyperparameters}:
For all experiments, we set the temperature to $0.3$ to mitigate randomness, with frequency and presence penalty set to 0.8 and $0.6$ to avoid repetition. 
We set the max\_token\_length to 900 for generation. 
For efficiency reasons, we carry our experiments in a transfer setting, where we select exemplars using \emnlpmodel{} or other static exemplar selection methods for smaller models like Mistral-7b and Llama2-7b and then transfer them to a larger model like gpt-3.5-turbo to perform inference owing to its superior capabilities. We report performance on smaller LLMs in Table \ref{sec:small_llms}. 

\noindent\textbf{Subset selection hyperparameters}: For \emnlpmodel{}, we set $k$ as $5$, the desired number of clusters to be formed from the training set. We set the number of validation examples $\mathcal{V}$ to $20$. We construct a set $\cU$, of 40 subsets, each containing 5 exemplars, by randomly selecting one exemplar from each cluster with replacement. While we experimented with larger values for size of $\cU$ (100..etc.) we observe that at $\cU$=40, we achieve optimal performance on validation set. Initially, set $U$ consists of $10$ random subsets from set $\cU$, while $V$ comprises the remaining subsets not included in $U$. In each round, we randomly sample 5 subsets from $V$. We update $U$ by removing the worst subset and add the best subset from $V$ to it. This process repeats for $10$ iterations, with the stopping criterion of approximation error being unchanged between iterations, resulting in $U$ having 10 low-loss subsets. 

\noindent\textbf{\emnlpmodel{} Variants}:
 We apply dynamic methods like MMR and KNN over the $l$ subsets selected by \emnlpmodel{}, thereby reducing the search space. This makes \emnlpmodel{}+\knn{} and \emnlpmodel{}+\mmr{} a hybrid approach.

\noindent\textbf{Baselines}: We compare with \textit{dynamic exemplar selection methods} like similarity (KNN) \cite{rubin-etal-2022-learning} and diversity (MMR) \cite{ye-etal-2023-complementary}. For KNN, we retrieve top 5 exemplars for each test example for a fair comparison with \emnlpmodel{}, and for MMR we observe $\lambda=0.5$ to be the optimal value. For KNN (S-BERT), we employ sentence transformer \textit{paraphrase-MiniLM-L6-v2}.
We also compare with the \textit{chain of thought methods} like Manual Few-Shot COT \cite{wei2023chainofthought}, Zero-Shot COT \cite{kojima2023large}, \textit{random},  \textit{coreset selection methods} (Facility Location and Graph Cut \cite{iyer2013submodular}) and task-specific approaches like  ``Plan and Solve" \cite{wang-etal-2023-plan} and Auto-COT \cite{zhang2023automatic}.
\textbf{LENS} \cite{li2023finding}: We compare with a closely related static exemplar selection method where the training data is filtered in two stages to extract informative examples.


\begin{table}[!t]
    \footnotesize
    \small

    \centering
    \caption{Results across datasets (we use 5-shot for all methods). Percentage improvements are reported over LENS \cite{li2023finding}. $\dagger$ indicates statistical significance using t-test over LENS at 0.05 level and $\ddagger$  at 0.01 level.}
    \resizebox{\textwidth}{!}{%
    \begin{tabular}{llllll}

    \toprule
     \textbf{Method}& \multicolumn{1}{l}{\textbf{GSM8K}}& \multicolumn{1}{l}{\textbf{AquaRat}} & \multicolumn{1}{l}{\textbf{TabMWP}} & \multicolumn{1}{l}{\textbf{FinQA}} 
     & \multicolumn{1}{l}{\textbf{StrategyQA}}  
     \\
     
    
    
    \midrule

    \coloritt  & \coloritt& \coloritt \textbf{GPT-3.5-turbo}& \coloritt & \coloritt& \coloritt\\

       \colorg \textbf{Dynamic} & \colorg & \colorg & \colorg & \colorg & \colorg \\
    KNN  \cite{rubin-etal-2022-learning}              &53.45    &51.96    &78.33   &51.52  & 81.83    \\
        KNN (S-BERT)  \cite{rubin-etal-2022-learning}              &53.07    &52.75    &77.95   &52.65  & 81.83    \\
    MMR  \cite{ye-etal-2023-complementary}            &54.36    &51.18    &77.32   &49.87    & 82.86  \\
    KNN+SC \cite{wang2022self}                        &80.21    &62.59    &83.08   &54.49 & 83.88     \\
    MMR+SC \cite{wang2022self}                        &78.01    &59.45    &81.36   &50.74  & 83.88    \\
    PromptPG \cite{lu2023dynamic}                     & \centering -       & -       &68.23   &53.56  & -    \\

    \colorg \textbf{Static} & \colorg& \colorg& \colorg& \colorg & \colorg \\
    Zero-Shot COT \cite{kojima2023large}              &67.02    &49.60    &57.10   &47.51 & 59.75         \\
    Manual Few-Shot COT \cite{wei2023chainofthought}  &73.46    &44.88    &71.22   &52.22 & 73.06     \\
    Random                                            &67.79    &49.80    &55.89   &53.70 &  81.02     \\
    PS+ \cite{wang-etal-2023-plan}                    &59.30    &46.00    & -      & -   & -      \\
    Auto-COT \cite{zhang2023automatic}                &57.10    &41.70    & -      & -  & 71.20       \\
    GraphCut \cite{iyer2013submodular}                &66.19    &47.24    &60.45   &52.31 & 80.00    \\ 
    FacilityLocation \cite{iyer2013submodular}        &68.61    &48.43    &67.66   &36.79 &  81.63    \\ 
    LENS \cite{li2023finding}                         &69.37    &48.82    &77.27  &54.75  & 79.79    \\ 
    LENS+SC \cite{li2023finding}                         &79.37    & 57.87   &  80.68 & 60.06   & 82.24  \\ 

     \colorg \textbf{Our Approach} & \colorg& \colorg& \colorg& \colorg & \colorg\\
     
    \textbf{\emnlpmodel{}}                 &\colorit 77.86\up{12.24} $\dagger$ &\colorit 53.54\up{9.67}$\dagger$ &\colorit 83.07\up{7.51} $\dagger$ &\colorit 59.46\up{8.60} $\dagger$ &\colorit 85.71\up{5.63} $\dagger$\\
    
    \textbf{\emnlpmodel{}+\selfcon{}}      &\textbf{86.35}\up{24.48} $\ddagger$&63.39\up{29.84} $\ddagger$  &85.52\up{10.68} $\ddagger$   &64.52\up{17.84}  $\ddagger$ & 87.14 \up{9.21}$\dagger$   \\
    
    \textbf{\emnlpmodel{}+\knn+\selfcon{}} &85.14 \up{22.73}$\ddagger$  & 62.20\up{27.41}$\ddagger$ & 86.29\up{12.39} $\ddagger$  &\textbf{65.12}\up{18.94}  $\ddagger$ & \textbf{88.37}\up{10.75}$\dagger$   \\
    
    \textbf{\emnlpmodel{}+\mmr+\selfcon{}} &86.13\up{24.16} $\ddagger$ &\textbf{63.78}\up{30.64} $\ddagger$&\textbf{86.96}\up{12.54}$\ddagger$    &64.60\up{17.99}   $\ddagger$    & 87.55\up{9.73}$\dagger$       \\

    \coloritt  & \coloritt& \coloritt \textbf{GPT-4o-mini}& \coloritt & \coloritt& \coloritt\\

    LENS \cite{li2023finding} &76.19 &64.56 &86.34 & 69.31 & 92.85    \\
   \textbf{\emnlpmodel{}} &93.63    &69.29    &90.12  &72.71  & 95.10    \\

     \bottomrule
    \end{tabular}
    }

    \label{tab:main_result}
\end{table}




\subsection{Performance Comparison}

 To answer \textbf{RQ1}, we compare  \emnlpmodel{} and it's variants with state-of-the-art static and dynamic exemplar selection methods. We observe in Table \ref{tab:main_result} that \emnlpmodel{} outperforms the random baseline, which highlights the non-triviality of the proposed task of selecting task-level representative exemplars. We also observe that \emnlpmodel{} outperforms manual Few-Shot COT~\cite{wei2023chainofthought}. 

We also compare \emnlpmodel{} with LENS \cite{li2023finding} a static exemplar selection method for ICL. We observe that \emnlpmodel{} and its variants significantly outperform LENS. For instance, on GSM8K \emnlpmodel{} outperforms LENS by \textbf{12.24\%}. LENS scores each exemplar independently without considering any interactions between the exemplars, and also assumes access to LLM logits.
However, in \emnlpmodel{}, scores are assigned to subsets, allowing for the implicit capture of the interplay between the exemplars within each subset. This is particularly important for reasoning tasks, as the exemplars need to contain sufficient information for solving diverse reasoning based questions.  We perform a \textit{qualitative analysis} of exemplars chosen by LENS vs \emnlpmodel{} in Section \ref{sec:exemplar_qualitative}.
 
We also observe that existing coreset selection methods like Graph Cut and Facility Location perform worse than or are similar in performance to the random exemplar selection. This indicates the importance of designing methods specific to ICL for exemplar selection. 

 We also observe that \emnlpmodel{} outperforms dynamic exemplar selection methods like KNN, PromptPG and MMR.  
 A significant limitation, apart from additional inference time computational costs, is that dynamic exemplar selection methods do not consider interactions between the exemplars.

\begin{table}[!t]
\footnotesize
    \centering
    \small
     
    \caption{Results for transfer (T) of exemplars selected using \emnlpmodel{} (\emnlpmodelshort{}) on smaller LLMs (Llama2-7b (L) and Mistral-7b (M)) to larger LLM (gpt-3.5-turbo).}
    \begin{tabular}{lcccccc}
    
    \toprule
    
     \textbf{Method}& \multicolumn{1}{c}{\textbf{T}} & \multicolumn{1}{c}{\textbf{GSM}}& \multicolumn{1}{c}{\textbf{Aqua}} & \multicolumn{1}{c}{\textbf{Tab}} & \multicolumn{1}{c}{\textbf{Fin}}
     & \multicolumn{1}{c}{\textbf{Strat}} \\

    
    
    \midrule

    \textbf{\emnlpmodelshort{}}                &  L    &79.07  &53.94  & 80.11     &  54.66  & 85.31    \\
                             &  M   &77.86  &53.54  & 83.07     &  59.46 & 85.71    \\
    \textbf{\emnlpmodelshort{}+\selfcon{}}     &  L    &85.82  &63.78  & 86.76     &  61.16  & 85.10   \\
                             &  M   &86.35  &63.39  & 85.52     &  64.52  & 87.14    \\
    \textbf{\emnlpmodelshort{}+\knn+\selfcon{}}&  L    &85.89  &64.17  & 85.74     &  63.64  & 86.53   \\
                             &  M   &85.14  &62.20  & 86.29     &  65.12 & 88.37    \\
    \textbf{\emnlpmodelshort{}+\mmr+\selfcon{}}&  L    &86.20  &62.99  & 87.81     &  64.60  & 86.12   \\
                             &  M   &86.13  &63.78  & 86.96     &  64.60   & 87.55  \\

     \bottomrule
    \end{tabular}

    \label{tab:llm_transfer}
\end{table}

\subsection{ Transferability of exemplars from smaller LLMs to larger LLMs }
 To answer \textbf{RQ2}, we report the performance on test set in transfer setting across tasks using gpt-3.5-turbo with exemplars selected from Llama2-7b and Mistral-7b as shown in Table \ref{tab:llm_transfer}. In Table \ref{tab:main_result} we report the \emnlpmodel{} results from this transfer setup with exemplars selected from Mistral-7b.
 We observe that the exemplars selected by \emnlpmodel{} using smaller LLMs transfer well to larger LLMs, as indicated by their superior performance compared to baselines through evaluation in the transfer setting. This shows the strong transferability of our selected exemplars and the effectiveness of \emnlpmodel{}, which is robust across different LLMs. We attribute the transferability of the selected exemplars to design choice of \emnlpmodel{}, which remains agnostic to confidence scores from the LLMs.

\subsection{ Robustness of exemplars selected by \emnlpmodel{} compared to other approaches}

We compare the robustness of \emnlpmodel{} to other exemplar selection methods. We measure standard deviation of performance across different subsets of the evaluation set through 10-fold cross validation, as shown in Table \ref{tab:emnlprobustness}. We observe that the exemplars chosen by \emnlpmodel{} results in less variance across different subsets of the evaluation set when compared to other static exemplar selection methods. We also observe that in 3 out of 4 datasets, exemplars chosen by \emnlpmodel{} has less variance in task performance when compared to dynamic exemplar selection methods like KNN and MMR. Exemplars selected through dynamic approaches are not optimized for the task but rather on a per-test-example basis. Consequently, this leads to greater variance in final task performance. 
In \tab{}, we observe that the variance in results is low for all exemplar selection methods. Hence, \emnlpmodel{} helps select exemplars for the task which are more robust than other static methods or dynamic selection methods.

\begin{table}[!t]
    \footnotesize
    \centering
    \caption{Comparison of robustness of \emnlpmodel{} to other approaches. We report standard deviation (lower is better) with scores from different splits of eval. set.}     
    \begin{tabular}{lccccc}
    \toprule
    \small

\textbf{Datasets} & \textbf{GSM} & \textbf{Aqua} & \textbf{Tab} & \textbf{Fin} & \textbf{Strat}\\

    
    \midrule

    Zero-Shot COT    & $\pm$5.18   & $\pm$7.08     &  $\pm$1.84 & $\pm$4.50 & $\pm$4.19     \\
    Few-Shot COT  & $\pm$4.48  &  $\pm$12.03 & $\pm$1.66  &  $\pm$4.76 & $\pm$5.67   \\
    KNN   & $\pm$3.76   & $\pm$5.49  &  $\pm$1.27 &  $\pm$4.17  & $\pm$4.85 \\
    MMR    & $\pm$4.00  & $\pm$10.53  & $\pm$1.68  &  $\pm$6.10 &  $\pm$5.70  \\
    Graph Cut & $\pm$6.38& $\pm$8.18  & $\pm$2.03  &  $\pm$5.29 & $\pm$7.62 \\
    Facility Location & $\pm$4.23  & $\pm$6.71  & $\pm$1.74  &  $\pm$4.94 & $\pm$5.93 \\
    LENS & $\pm$5.04  & $\pm$6.67  & $\pm$1.59  &  $\pm$5.81 & $\pm$3.98 \\
    \textbf{\emnlpmodel{}} & $\pm$\textbf{3.39}  & $\pm$\textbf{4.93}  & $\pm$1.50  &  $\pm$\textbf{3.41} &$\pm$\textbf{3.95} \\
    
      \bottomrule
    \end{tabular}

    \label{tab:emnlprobustness}
\end{table}








\subsection{Exemplar selection efficiency based on number of LLM evaluations}
\label{sec:llms}



\begin{figure}[!t]
\small
\begin{subfigure}{0.48 \linewidth}
\begin{tikzpicture}
\edef\mylst{"69.37","48.82","77.27","54.75","79.79"}
\edef\explora{"77.86","53.54","83.07","59.46","85.71"}

    \begin{axis}[
            ybar=5pt,
            width=1\textwidth,
            bar width=0.25,
            every axis plot/.append style={fill},
            grid=major,
            xtick={1, 2, 3, 4, 5},
            xticklabels={GSM, Aqua, Tab, Fin, Strat},
            xlabel={},
            ylabel style = {font=\small},
        yticklabel style = {font=\boldmath \tiny,xshift=0.05ex},
        xticklabel style ={font=\small,yshift=0.5ex},
            ylabel={Number of LLM Calls (in $10^4$)},
            enlarge x limits=0.15,
            ymin=1000,
            ymax=40000,
            legend style ={font=\small,yshift=0.5ex},
            area legend,
            nodes near coords style={font=\tiny,align=center,text width=2em},
            legend entries={LENS, EXPLORA},
            legend cell align={left},
            legend pos=north west,
            legend columns=-1,
            legend style={/tikz/every even column/.append style={column sep=0.5cm}},
        ]
        \addplot+[
            ybar,
            plotColor1*,
            nodes near coords=\pgfmathsetmacro{\mystring}{{\mylst}[\coordindex]}\textbf{\mystring},
            nodes near coords align={vertical},
            draw=black,
            postaction={
                    pattern=north east lines
                },
        ] plot coordinates {
                (1,24176)
                (2,23111)
                (3,30543)
                (4,24004)
                (5,23347)
            };
        \addplot+[
            ybar,
            plotColor2*,
            draw=black,
            nodes near coords=\pgfmathsetmacro{\mystring}{{\explora}[\coordindex]}\textbf{\mystring},
    nodes near coords align={vertical},
            postaction={
                    pattern=north west lines
                },
        ] plot coordinates {
                (1,3019)
                (2,1954)
                (3,9386)
                (4,2847)
                (5,2190 )
            };

    \end{axis}

\end{tikzpicture}
\caption{LLM calls LENS vs \emnlpmodel{}}
\end{subfigure}
\hfill
\begin{subfigure}{0.48 \linewidth}
\begin{tikzpicture}
\edef\mylst{"","","","",""}
\edef\explora{"","","","",""}

    \begin{axis}[
            ybar=5pt,
            width=1\textwidth,
            bar width=0.25,
            every axis plot/.append style={fill},
            grid=major,
            xtick={1, 2, 3, 4, 5},
            xticklabels={GSM, Aqua, Tab, Fin, Strat},
            xlabel={},
            ylabel style = {font=\small},
        yticklabel style = {font=\boldmath \tiny,xshift=0.5ex},
        xticklabel style ={font=\small,yshift=0.5ex},
            ylabel={Time (hrs)},
            enlarge x limits=0.15,
            ymin=0,
            ymax=62,
            legend style ={font=\small,yshift=0.5ex},
            area legend,
            nodes near coords style={font=\tiny,align=center,text width=2em},
            legend entries={LENS, EXPLORA},
            legend cell align={left},
            legend pos=north west,
            legend columns=-1,
            legend style={/tikz/every even column/.append style={column sep=0.5cm}},
        ]
        \addplot+[
            ybar,
            plotColor3*,
            nodes near coords=\pgfmathsetmacro{\mystring}{{\mylst}[\coordindex]}\textbf{\mystring},
            nodes near coords align={vertical},
            draw=black,
            postaction={
                    pattern=north east lines
                },
        ] plot coordinates {
                (1,40.29)
                (2,38.51)
                (3,50.90)
                (4,40.00)
                (5,38.91)
            };
        \addplot+[
            ybar,
            plotColor4*,
            draw=black,
            nodes near coords=\pgfmathsetmacro{\mystring}{{\explora}[\coordindex]}\textbf{\mystring},
    nodes near coords align={vertical},
            postaction={
                    pattern=north west lines
                },
        ] plot coordinates {
                (1,5.03)
                (2,3.25)
                (3,15.64)
                (4,4.74)
                (5,3.65)
            };

    \end{axis}

\end{tikzpicture}
\caption{Runtime LENS vs \emnlpmodel{}}
\end{subfigure}
\caption{(a) Frugal exemplar selection by \emnlpmodel{}: \textbf{LLM calls} LENS vs \emnlpmodel{} (y-axis) with corresponding EM scores indicated on top of bars. (b) \textbf{Runtime} comparison LENS vs \emnlpmodel{}.}
\label{fig:llm_calls}
\end{figure}
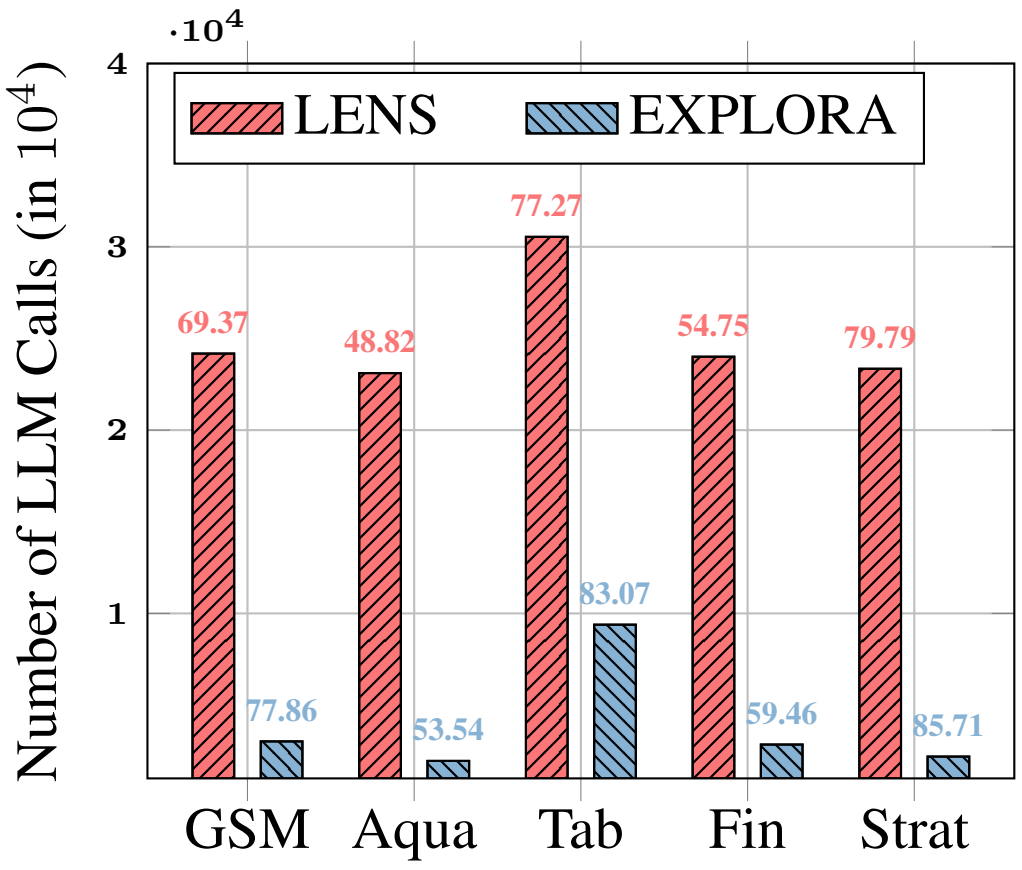
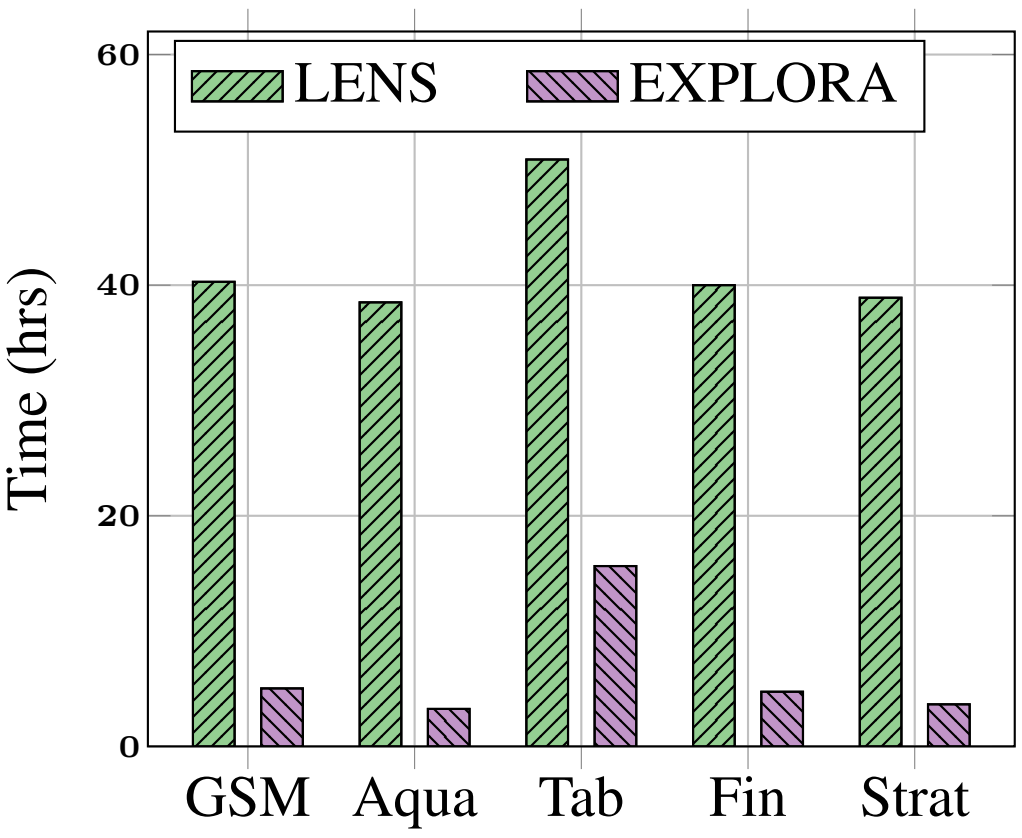

To answer \textbf{RQ3}, we compare the number of calls made to the LLMs during the exemplar selection step. We compare the number of such calls and also running times for the LENS approach and our proposed approach \emnlpmodel{} as shown in Figure \ref{fig:llm_calls}. We observe that LENS has significantly more LLM calls than \emnlpmodel{} (about \textbf{10x}). This is because LENS relies on confidence estimates from the LLM for each training example and computes an informativeness score for all examples in the dataset, incurring expensive LLM calls for each example. Whereas, \emnlpmodel{} computes scores for whole exemplar subsets and employs a exploration based approach, resulting in LLM calls only for small number of subsets. In summary, \emnlpmodel{}  drastically reduces the number of LLM calls (to $\sim$ 11\% of calls made by LENS) and also reduces running time as shown in Figure \ref{fig:llm_calls} during exemplar selection step with significant performance gains.

\subsection{Ablation Studies}
\label{sec:ablation}

We conduct an \textbf{exhaustive evaluation} to compare our exploration method and demonstrate its effectiveness, as shown in Table \ref{tab:exhaustive_evaluation}. Evaluating all possible subsets is infeasible, so we exhaustively evaluated a downsampled set of $40$ subsets ($\cU$ from \emnlpmodel{}) on the validation set. We then selected the subset with the minimum validation loss for subsequent inference on the test set. Our superior performance compared to the exhaustive evaluation is due to modeling the top-$l$ subsets in each round.

\begin{table}[!b]
    \footnotesize
    \centering
    \caption{Ablation studies: exhaustive evaluation, w/o exploration vs proposed exploration (\emnlpmodel{}).}
    \begin{tabular}{lccccc}
    \toprule
    \small

\textbf{Datasets} & \textbf{GSM} & \textbf{Aqua} & \textbf{Tab} & \textbf{Fin} & \textbf{Strat}\\

    \midrule

    Exhaustive eval &76.72   &50.39   &  82.24 &  57.02 & 82.45\\

    \emnlpmodel{} (-exploration) & 75.89& 50.00& 75.16 & 50.30 & 80.40\\
    
    \textbf{\emnlpmodel{} (Llama)} & \textbf{79.07}  & \textbf{53.94}  & 80.11  &  54.66 & \textbf{85.31} \\

    \textbf{\emnlpmodel{} (Mistral)} & \textbf{77.86}  & \textbf{53.54}  & \textbf{83.07}  &  \textbf{59.46} & \textbf{85.71} \\
    
      \bottomrule
    \end{tabular}

    \label{tab:exhaustive_evaluation}
\end{table}

Additionally, we perform an ablation study where we fit the linear model once on the entire downsampled set of $40$ subsets (shown in Table \ref{tab:exhaustive_evaluation}). Then we select the subset with the minimum approximation error (loss) for subsequent inference on the test set. Note that in this ablation, the linear model is fit once for all subsets, whereas in \emnlpmodel{}, we model the top-$l$ subsets in each round.



\begin{table*}[t]
\caption{Overview of the Complex QA datasets used in this study.}
\resizebox{\textwidth}{!}{
\begin{tabular}{lccll}

\hline
\textbf{Dataset} & \textbf{\#Train} & \textbf{\#Test} & \textbf{Example Question} & \textbf{Description} \\ \hline

\colorg    & \colorg   & \colorg     & \colorg \texttt{Claire makes a 3 egg omelet every morning}      & multi-step  \colorg   \\
\colorg \textbf{GSM8K}~\cite{cobbe2021training}& \colorg 7473 & \colorg 1319 & \colorg  \texttt{for breakfast. How many dozens of eggs will}  & arithmetic word  \colorg    \\
\colorg & \colorg & \colorg & \colorg \texttt{she eat in 4 weeks?} & problems \colorg  \\

 &    &   &  \texttt{A trader sold an article at a profit of 20\%}      &   multi-step  \\
\textbf{AquaRat}~\cite{aqua_rat}& 97467 & 254 &  \texttt{for Rs.360. What is the cost price of the} & arithmetic word  \\
&  & & \texttt{article?} & problems  \\

\colorg   & \colorg    & \colorg   & \colorg  \texttt{Allie kept track of how many kilometers she}      & \colorg Table based   \\
\colorg \textbf{TabMWP}~\cite{lu2023dynamic} & \colorg 23059 & \colorg 7686 & \colorg  \texttt{walked during the past 5 days. What is the} &\colorg numerical     \\
\colorg & \colorg & \colorg  & \colorg \texttt{range of the numbers?} &\colorg reasoning \\

 &    &   & \texttt{In 2010 and 2009, what was total fair value}      & Table and Text  \\
\textbf{FinQA}~\cite{chen2022finqa} & 6251 & 1147 & \texttt{in billions of assets segregated for benefit}      & based numerical  \\
& & & \texttt{of securities and futures brokerage customers?}      & reasoning
\\

\colorg   & \colorg    & \colorg   & \colorg  \texttt{Would the chef at Carmine's restaurant panic}      & \colorg multi-step   \\
\colorg \textbf{StrategyQA}~\cite{geva2021did} & \colorg 1800 & \colorg 490 & \colorg  \texttt{if there was no basil?} &\colorg reasoning     \\

\bottomrule
\end{tabular}
}

\label{tab:datasets_overview}
\end{table*}

\subsection{Datasets Description}
\label{sec:datasets}

An overview of the dataset statistics and examples are shown in Table \ref{tab:datasets_overview}.

\textbf{FinQA}: Comprises financial questions over financial reports that require numerical reasoning with structured and unstructured evidence. Here, 23.42\% of the questions only require the information in the text to answer; 62.43\% of the questions
only require the information in the table to answer;
and 14.15\% need both the text and table to answer. Meanwhile, 46.30\% of the examples have
one sentence or one table row as the fact; 42.63\%
has two pieces of facts; and 11.07\% has more than
two pieces of facts. This dataset has 1147 questions in the evaluation set.

\textbf{\aqua{}}: This dataset comprises 100,000 algebraic word problems in the train set with dev and test set each comprising 254 problems. the problems are provided along with answers and natural language rationales providing the step-by-step solution to the problem. An examples problem is shown in Table \ref{tab:datasets_overview}.

\textbf{\tab{}}: It is a tabular-based math word problem-solving dataset with 38,431 questions. \tab{} is rich in diversity, where 74.7\% of the questions in TabMWP belong to free-text questions, while 25.3\% are multi-choice. We treat all questions as free-form type and do not provide any options to the LLM for consistent evaluation. We evaluate on the test set with 7686 problems.

\textbf{\gsm{}}: This dataset consists of linguistically diverse math problems that require multi-step reasoning. The dataset consists of 8.5K problems and we evaluate on the test set of 1319 questions.

\textbf{\strat{}}: To prove the generality of our approach for reasoning tasks, we evaluate on StrategyQA \cite{strategy_qa}, a dataset with implicit and commonsense reasoning questions. Since there is no public test set with ground truth answers, we perform stratified sampling done on 2290 full train set to split into 1800 train and 490 test.

\textbf{Metrics}: For TabMWP and StrategyQA we employ cover-EM \cite{cover_em,self_ask}, a relaxation of Exact Match metric which checks whether the ground truth answer is contained in the generated answer. This helps handle scenarios where LLM generates "4 hours" and the ground truth is "4". For other numerical reasoning datasets, we employ Exact match.


\subsection{Results using Alternate Open Source LLMs}
We report the performance of the proposed exemplar selection approach \emnlpmodel{} on open-source models like Mistral-7b and LLama2-7b. The results are shown in Table \ref{tab:main_result_small_models}. We observe that the absolute  performance across baselines and \emnlpmodel{} is lower than when employing gpt-3.5-turbo  as backbone for the same exemplars. We primarily observe that this is due to the scale of the Language models as Mistral and LLAMA2 models have 7 billion parameters while gpt-3.5-turbo is of much larger scale and the emergent capabilities like In-Context Learning are proportional to scale of the language models \cite{wei2022emergent}.

However, we still observe that \emnlpmodel{} leads to reasonable performance gains over other static exemplar selection methods across the smaller open-source LLMs. We also observe that \emnlpmodel{} and its variants are competitive with dynamic exemplar selection methods.

Our main experiments are carried out in a  transfer setting where exemplar selection is done using small open source LLMs and transferred to larger LLMs. This is done for reducing the cost of LLM inference during exemplar selection, and also to leverage superior performance of LLMs with larger scale during inference. This setting is inspired from the work $\mu$P \cite{yang2022tensor} where the language model hyperparameters are tuned on a smaller LM and transferred to a larger language model.
\begin{table*}[!t]
    \centering
    \footnotesize
        \caption{Results across datasets on \mistral{} and \llamaseven{}.}
    \begin{tabular}{lcccc}
    \toprule
    
     \textbf{Method}& \multicolumn{1}{c}{\textbf{GSM8K}}& \multicolumn{1}{c}{\textbf{AquaRat}} & \multicolumn{1}{c}{\textbf{TabMWP}} & \multicolumn{1}{c}{\textbf{FinQA}} \\

    
    
    \midrule
    \colorg & \colorg & \colorg \textbf{Mistral-7B} & \colorg& \colorg \\\\
       \colorg \textbf{dynamic} & \colorg & \colorg & \colorg & \colorg   \\
    KNN  \cite{rubin-etal-2022-learning}             &37.98  &23.22    &61.74   & 9.06       \\
    MMR  \cite{ye-etal-2023-complementary}           &46.25  &18.11    &52.82   & 10.11      \\

    \colorg \textbf{static} & \colorg& \colorg& \colorg& \colorg\\
    Zero-Shot COT \cite{kojima2023large}             &7.43   &21.65    &43.34   &1.74        \\
    Manual Few-shot COT \cite{wei2023chainofthought} &30.48  &14.90    &46.94   &3.22        \\
    Random                                           &33.81  &22.04    &30.40   &5.52        \\
    GraphCut \cite{iyer2013submodular}               &47.00  &21.65    &59.46   &5.66        \\ 
    FacilityLocation \cite{iyer2013submodular}       &46.25  &14.17    &57.74   &4.96        \\ 
    LENS \cite{li2023finding}                        &46.39  &29.92    &57.69   &5.14        \\

    \colorg \textbf{Our Approach} & \colorg& \colorg& \colorg& \colorg \\
    \emnlpmodel{}                                        & 46.41  &30.07    &58.62   &5.57        \\
    \emnlpmodel{}+\selfcon{}                     &\textbf{61.41}  &\textbf{35.10}   &\textbf{61.96}   &7.41        \\

\midrule
    \colorg & \colorg& \colorg \textbf{Llama2-7B} & \colorg& \colorg \\\\
       \colorg \textbf{dynamic} & \colorg & \colorg & \colorg & \colorg  \\
    KNN  \cite{rubin-etal-2022-learning}             &23.43  &28.34    &54.83   & 10.37      \\
    MMR  \cite{ye-etal-2023-complementary}           &29.64  &21.65    &49.61   & 12.20      \\

    \colorg \textbf{static} & \colorg& \colorg& \colorg& \colorg \\
    Zero-Shot COT \cite{kojima2023large}             &6.14   &6.29     &40.31   &1.67        \\
    Manual Few-shot COT \cite{wei2023chainofthought} &21.15  &20.47    &43.23   &2.87        \\
    Random                                           &18.27  &21.60    &28.41   &4.62        \\
    GraphCut \cite{iyer2013submodular}               &27.29  &21.65    &47.38   &5.40        \\ 
    FacilityLocation \cite{iyer2013submodular}       &27.21  &21.65    &47.23   &5.05        \\ 
    LENS \cite{li2023finding}                        &28.05  &23.22    &48.29   &6.62        \\

    \colorg \textbf{Our Approach} & \colorg& \colorg& \colorg& \colorg \\
    \emnlpmodel{}                                        &28.67  &24.40    &49.96   &6.62        \\
    \emnlpmodel{}+\selfcon{}                             &\textbf{36.85}  &24.01    & \textbf{56.74}  &6.21        \\

     \bottomrule
    \end{tabular}

    \label{tab:main_result_small_models}
\end{table*}

\subsection{Prompts}
\label{sec:prompts}
We demonstrate the instructions issued to the LLM for different tasks discussed in this work, along with some exemplars selected using \emnlpmodel{}. We showcase example prompts for \aqua{} in Figure \ref{prompt:aqua}, for \fin{} in Figure \ref{prompt:finqa}, for \gsm{} in Figure \ref{prompt:gsm8k}, for \strat{} in Figure \ref{prompt:strategy} and for \tab{} in Figure \ref{prompt:tabmwp}.

\subsection{Exemplar Qualitative Analysis}
\label{sec:exemplar_qualitative}
We provide a qualitative analysis of exemplars and compare the exemplars selected using \emnlpmodel{} with exemplars selected using LENS \cite{li2023finding}, the recent state-of-the-art approach. 
The final set of exemplars chosen by LENS vs \emnlpmodel{} for the \aqua{} dataset is shown in Table \ref{tab:exemplar_qualitative_aquarat}. We observe that Question 4 and Question 5 in the set of exemplars chosen by LENS are redundant in that they are very similar problems that require similar reasoning steps and are also similar thematically. Both the questions are centered on the theme of work and time and are phrased in a  similar manner. Hence, they do not add any additional information to solve diverse problems the LLM may encounter during inference. However, we observe that the exemplars chosen by \emnlpmodel{} are problems that require diverse reasoning capabilities and are also different thematically.

We also compare the exemplars chosen by \emnlpmodel{} with LENS for the \fin{} dataset (Table \ref{tab:exemplar_qualitative_fin}). We observe that the exemplars chosen by \emnlpmodel{} comprises diverse set of problems with diverse reasoning. We also observe that \emnlpmodel{} also contains exemplars that require composite numerical operations with multi-step reasoning rationales to arrive at the solutions, whereas LENS mostly has exemplars with single-step solutions.

The exemplars chosen by LENS compared to \emnlpmodel{} for TabMWP are shown in Table \ref{tab:exemplar_qualitative_tabmwp}. We observe that exemplar 1 and exemplar 3 chosen by LENS are redundant, as they represent the same reasoning concept of computing median for a list of numbers. However, we observe that \emnlpmodel{} selects diverse exemplars with each exemplar representing a different reasoning concept.
We also demonstrate the exemplars for GSM8K and StrategyQA in Table \ref{tab:exemplar_qualitative_gsm8k} and Table \ref{tab:exemplar_qualitative_strategyqa} respectively.




\begin{table*}[!t]

\begin{tcolorbox}[title= AQUA Prompt]
\small
\textbf{Instruction}:You are a helpful, respectful and honest assistant helping to solve math word problems requiring reasoning or math using given examples in step by step manner.

\textbf{\textbf{Exemplars}}:

[Question]: \textit{ The average age of three boys is 45 years and their ages are in proportion 3:5:7. What is the age in years of the youngest boy?}

[Options]: A) 9, B) 10, C) 11, D) 12, E) 13

[Explanation]: \textsf{$3x + 5x + 7x = 45$, $x =3$, $3x = 9$}

[Answer]: \textcolor{teal}{\textsf{The option is A}}
\\ \dots \\
\textbf{\textbf{Test Input}}: Question: {}
Options: {}

Explanation: [INS]
Answer: [INS]

\end{tcolorbox}
\captionof{figure}{Prompt for \aqua{}}
\label{prompt:aqua} 
\end{table*}









\begin{table*}[!t]

\begin{tcolorbox}[title= GSM8K Prompt]
\small
\textbf{Instruction}:You are a helpful, respectful and honest assistant helping to solve math word problems or tasks requiring reasoning or math. Follow given examples and solve the problems in step by step manner.

\textbf{\textbf{Exemplars}}:

[Question]: \textit{Samir just turned half the age Hania was $10$ years ago. If in five years Hania will be $45$ years old, what will Samir's age be five years from now?}

[Explanation]: \textsf{If in five years, Hania will be $45$ years old, currently she is $45-5 = 40$ years old. Samir just turned half the age Hania was $10$ years ago, which means she is $30/2 = 15$ years old. In five years, Samir will be $15+5 = 20$ years old.}

[Answer]: \textcolor{teal}{\textsf{20 years old}}
\\ \dots \\
\textbf{\textbf{Test Input}}: Question: {}

Explanation: [INS]
Answer: [INS]

\end{tcolorbox}
\captionof{figure}{Prompt for \gsm{}}
\label{prompt:gsm8k} 
\end{table*}

\begin{table*}[!t]

\begin{tcolorbox}[title= FinQA Prompt]
\small
\textbf{Instruction}:You are a helpful, respectful and honest assistant helping to solve math word problems requiring reasoning or math, using the information from given table and text.

\textbf{\textbf{Exemplars}}:







\textit{Read the following table, and then answer the question:}

[Table]: Year | 2016 | 2015 | 2014 |\\
share-based compensation expense | $30809$ | $21056$ | $29793$ | \\
income tax benefit | $9879$ | $6907$ | $7126$ |

[Question]: \textit{how much percent did the income tax benefit increase from 2014 to 2016?}

[Explanation]: \textsf{$x0=( 9879 - 7126$ ), ans=( $x0 / 7126$ )}

[Answer]: \textcolor{teal}{\textsf{The answer is increased 38.6\%}}
\\ \dots \\
\textbf{\textbf{Test Input}}: Read the following table, and then answer the question:
Table: {}
Question: {}

Explanation: [INS]
Answer: [INS]

\end{tcolorbox}
\captionof{figure}{Prompt for \fin{}}
\label{prompt:finqa} 
\end{table*}
\begin{table*}[!t]

\begin{tcolorbox}[title= StrategyQA Prompt]
\small
\textbf{Instruction}:You are a helpful and honest assistant helping to solve commonsense problems requiring reasoning. Follow the given examples that use the facts to answer a question by decomposing into sub-questions first and then predicting the final answer as "Yes" or "No" only.

\textbf{\textbf{Exemplars}}:

[Facts]: Snowden scored above $145$ on two separate IQ tests. The minimum accepted IQ score for MENSA on the Stanford–Binet is $132$, while for the Cattell it is $148$.

[Question]: \textit{Could Edward Snowden join MENSA?}

[Sub-question 1]: \textsf{What is the minimum accepted IQ score to be admitted to MENSA?\\}
[Sub-question 2]: \textsf{What is Edward Snowden's IQ?\\}
[Sub-question 3]: \textsf{Is \#2 greater than or equal to \#1?}

[Answer]: \textcolor{teal}{\textsf{Yes}}
\\ \dots \\
\textbf{\textbf{Test Input}}: Facts: {} Question: {}
Sub-question: [INS]
Answer: [INS]

\end{tcolorbox}
\captionof{figure}{Prompt for \strat{}}
\label{prompt:strategy} 
\end{table*}

\begin{table*}

\begin{tcolorbox}[title= TabMWP Prompt]
\small
\textbf{Instruction}:You are a helpful, respectful and honest assistant helping to solve math word problems or tasks requiring reasoning or math, using the information from the given table. Solve the given problem step by step providing an explanation for your answer.

\textbf{Exemplars}:

[Table]: Table: Day | Number of tickets \\
Monday | $36$ \\
Tuesday | $43$ \\
Wednesday | $46$ \\
Thursday | $59$ \\
Friday | $37$ \\
Saturday | $46$ \\
Sunday | $51$

[Question]: \textit{The transportation company tracked the number of train tickets sold in the past 7 days. What is the range of the numbers?}

[Explanation]: \textsf{Read the numbers from the table. $36$, $43$, $46$, $59$, $37$, $46$, $51$ \\ First, find the greatest number. The greatest number is $59$. \\ Next, find the least number. The least number is $36$. \\ Subtract the least number from the greatest number: $59$ - $36$ = $23$}

[Answer]: \textcolor{teal}{\textsf{The range is 23}}
\\ \dots \\
\textbf{Test Input}: Table: {}
Question: {}

Explanation: [INS]
Answer: [INS]

\end{tcolorbox}
\captionof{figure}{Prompt for \tab{}}
\label{prompt:tabmwp} 
\end{table*}

\begin{table*}
\caption{Qualitative analysis of exemplars for \textbf{\aqua{}} dataset selected by LENS vs \emnlpmodel{}. Rationale is not completely shown for some questions to conserve space. However, in our experiments all exemplars include rationales.}
\begin{tabular}
{lp{.85\textwidth}}
\toprule
    \textbf{Method} & \textbf{Exemplars} \\
\midrule
\small

LENS  & \textbf{Question}: Cat chases rat 6 hours after the rat runs. \dots \textbf{Options}: A)32kmph, B)26kmph, C)35kmph, D)36kmph, E)32kmph
\textbf{Rationale:} Cat take 10 hours and rat take 4 hours...so speed of rat is (90*4)/10 = 36kmph 
\textbf{Answer: D}
 \\\cline{2-2}
 & \textbf{Question:}  A business executive and his client are charging their dinner tab on the executive's expense account.The \dots?
 \textbf{Options}: ['A)69.55\$', 'B)50.63\$', 'C)60.95\$', 'D)52.15\$', 'E)53.15']  \textbf{Rationale}:  let x is the cost of the food
1.07x is the gross bill after including sales tax
1.15* 1.07x=75 \textbf{Answer}: C \\\cline{2-2}
 & \textbf{Question:}John and David were each given X dollars in advance for each day they were expected to perform at a community festival. John eventually,\dots? 
 \\ &\textbf{Options}: A)11Y, B)15Y, C)13Y, D)10Y, E)5Y \textbf{Rationale:} \dots  \textbf{Answer:} A\\\cline{2-2}
  & \textbf{Question:}A contractor undertakes to do a piece of work in 40 days. \dots \textbf{Options}: A)2, B)5, C)6, D)8, E)9
  \textbf{Rationale:}  [(100$\times$ 35)+(200$\times$ 5)] men can finish the work in 1 day
therefore 4500 men can finish the work in 1 day. 100 men can finish it in 45 days.
This is 5 days behind Schedule 
  \textbf{Answer:} A\\\cline{2-2}
    & \textbf{Question:} A can do a job in 9 days and B can do it in 27 days. A and B working together will finish twice the amount of work in ------- days? \\
 & \textbf{Options}: 'A)22 days', 'B)18 days', 'C)22 6/2 days', 'D)27 days', 'E)9 days'
  \textbf{Rationale:} 1/9 + 1/27= 3/27 = 1/9
9/1 = 9*2 =18 day
  \textbf{Answer:} B\\
  \midrule

\colorg \emnlpmodel{} & \colorg \textbf{Question}: The average age of three boys is 15 years and their ages are in proportion 3:5:7. What is the age in years of youngest boy?
\textbf{Options}: A)9, B)10, C)11, D)12, E)13
\textbf{Rationale: }3x + 5x + 7x = 45,
x =3,
3x = 9
\textbf{Answer: A}
 \\\cline{2-2}\colorg
 & \colorg\textbf{Question:}  Can you deduce the pattern and find the next number in the series? $6, 14, 26, 98$?
  \textbf{Options}: A)276, B)277, C)278, D)279, E)None of these \\\colorg
 & \colorg\textbf{Rationale}:  $6 = 1^1 + 2^1 + 3^1, 
14 = 1^2 + 2^2 + 3^2,
36 = 1^3 + 2^3 + 3^3,
98 = 1^4 + 2^4 + 3^4$
Thus the next number 
 \textbf{Answer}: A \\\cline{2-2}\colorg
 & \colorg\textbf{Question:}In covering 42 km dist, A takes 2 hours more than B \dots \textbf{Options}: A)5 km/h, B)7 km/h, C)10 km/h, D)15 km/h, E)25 km/h \textbf{Rationale:} Let A's speed be X km/hr.
Then, 42/x - 42/2x = 3
6x = 42
x = 7 km/hr \textbf{Answer:} B\\\cline{2-2}\colorg
  &\colorg \textbf{Question:}Find  the number which when multiplied by 15 is increased by 196. \\\colorg
 &\colorg \textbf{Options}: 'A)14', 'B)20', 'C)26', 'D)28', 'E)30'
  \textbf{Rationale:}  Solution
Let the number be x .
Then, 15x - x = 196
‹=›14x = 196
x ‹=› 14 
  \textbf{Answer:} A\\\cline{2-2}\colorg
    & \colorg\textbf{Question:} A certain sum of money at simple interest amounted Rs.980 in 3 years at 5\% per annum, find the sum? \textbf{Options}: 'A)867', 'B)855', 'C)299', 'D)852', 'E)903'
  \textbf{Rationale:} 980 = P [1 + (3*5)/100]
P = 852 
  \textbf{Answer:} D\\
\midrule
\midrule
\end{tabular}

\label{tab:exemplar_qualitative_aquarat}
\end{table*}

\begin{table*}
\caption{Qualitative analysis of exemplars for \textbf{\fin{}} dataset selected by LENS vs \emnlpmodel{}. Rationale is not completely shown for some questions to conserve space. However, in our experiments all exemplars include rationales.}
\begin{tabular}{lp{.85\textwidth}}
\toprule
    \textbf{Method} & \textbf{Exemplars} \\
\midrule
\small

LENS  & \textbf{Table}: | increase ( decrease ) |
average yield | 2.75\% ( 2.75 \% ) |
volume | 0.0 to 0.25 |
\dots
\textbf{Question}: what is the ratio of the acquisitions / divestitures net to the fuel recovery \dots
\textbf{Rationale:} ans=( 1.0 / 0.25 )
\textbf{Answer: }  The answer is 4
 \\\cline{2-2}
 & \textbf{Table:} (in millions) | 2009 | 2008 | 2007 |
sales and transfers of oil \& gas |  -4876 ( 4876 ) |  -6863 ( 6863 ) |  \dots
 \textbf{Question}: were total estimates greater than accretion of discounts?
 \textbf{Rationale}: \dots   \textbf{Answer}: The answer is yes  \\\cline{2-2}
 & \textbf{Table:} | 2007 | 2008 | change |
capital gain distributions received | 22.1 |  5.6 | -16.5 ( 16.5 ) |
\dots
\textbf{Question}: what percentage of tangible book value is made up of cash and cash equivalents and mutual fund investment holdings at december 31 , 2009?
\textbf{Rationale:} ( 1.4 / 2.2 )  \textbf{Answer:}  The answer is 64\%\\\cline{2-2}
  & \textbf{Table:} in millions | 2009 | 2008 | 2007 |
sales | 5680 | 6810 | 6530 |
operating profit | 1091 | 474 | 839 |
 \textbf{Question}: north american printing papers net sales where what percent of total printing paper sales in 2009?
   \textbf{Rationale:} x0=( 2.8 * 1000 ), ans=( x0 * 5680 )
  \textbf{Answer:} The answer is 49\%\\\cline{2-2}
    & \textbf{Table:}  in millions | december 312015 | december 312014 |
total consumer lending | 1917 | 2041 |
total commercial lending | 434 | 542 |
total tdrs | 2351 | 2583 |
nonperforming | 1119 | \dots
 \textbf{Question}: what was the change in specific reserves in all between december 31 , 2015 and december 31 , 2014 in billions?
  \textbf{Rationale:} ( .3 - .4 )
  \textbf{Answer:}  The answer is -0.1\\
  \midrule

\colorg \emnlpmodel{} & \colorg \textbf{Table}: | 2008 | 2007 |
balance at beginning of year | 23.2 | 56.4 |\dots
\textbf{Question}: in 2008 what was the change in the gross unrecognized tax benefits in millions
\textbf{Rationale:}  (611.9 - 23.2 )
\textbf{Answer: } The answer is 588.7
 \\\cline{2-2}\colorg
 & \colorg\textbf{Table:} december 31 2004 | 1054 |
december 31 2005 | 1216 |\dots
\textbf{Rationale}: x0=( 1054 + 1216 ), x1=( x0 + 1219 ), x2=( x1 + 2566 ), ans=( x2 + 4 )
 \textbf{Answer}: The answer is 1513.75 \\\cline{2-2}\colorg
 & \colorg\textbf{Table:} | 2016 | 2015 ( in thousands ) | 2014 |\dots
\textbf{Question}:  how much percent did the income tax benefit increase from 2014 to 2016?
\textbf{Rationale:}  x0=( 9879 - 7126 ), ans=( x0 - 7126 )
\textbf{Answer:} The answer is increased 38.6\%\\\cline{2-2}\colorg
  &\colorg \textbf{Table:}  in billions | 2018 |
january 1 |  33.3 |\dots
\textbf{Question}: How much to assume came from the calls?
  \textbf{Rationale:}  ans=( 6.8 - 4.9 ) 
  \textbf{Answer:} The answer is 1.9 \\\cline{2-2}\colorg
    & \colorg\textbf{Table:}  in millions of dollars | u.s . | outside u.s . | december 31 2008 | december 31 2007 |\dots
\textbf{Question}: what percentage of citigroup 2019s total other commitments as of december 31 , 2008 are outside the u.s.?
  \textbf{Rationale:}  ans=( 236931 / 1349500 )
  \textbf{Answer:} The answer is 18\%\\
\midrule
\midrule
\end{tabular}

\label{tab:exemplar_qualitative_fin}
\end{table*}

\begin{table*}
\caption{Qualitative analysis of exemplars for \textbf{\gsm{}} dataset selected by LENS vs \emnlpmodel{}. Rationale is not completely shown for some questions to conserve space. However, in our experiments all exemplars include rationales.}
\begin{tabular}{lp{.85\textwidth}}
\toprule
    \textbf{Method} & \textbf{Exemplars} \\
\midrule
\small

LENS  & \textbf{Question}: Michael wants to dig a hole 400 feet less deep than twice the depth of the hole \dots ?
\textbf{Rationale:} Since the father dug a hole with a rate of 4 feet per hour, \dots Michael will have to work for 2800/4 = 700 hours.
\textbf{Answer:} 700
 \\\cline{2-2}
 & \textbf{Question:} Erick realized that the price of lemons had risen by $4$ for each lemon. \dots
 \textbf{Rationale}:  The new price for each lemon is $8+4 =12$ For the 80 lemons, \dots Erick received $1260+960 =2220$.
  \textbf{Answer}: 2220 \\\cline{2-2}
 & \textbf{Question:}James decides to build a tin house by collecting 500 tins in a week. \dots? 
\textbf{Rationale:} On the 2nd day, he collected 3 times of first day, which is $3*50 =150$ tins. \dots he'll need to collect $200/4=50$ tins per day. \textbf{Answer:} 50\\\cline{2-2}
  & \textbf{Question:} Darrel is an experienced tracker. He can tell a lot about an animal by the footprints \dots \textbf{Rationale:} \dots If we subtract 1 x from each side, we get x=1, the amount of time in hours.
 \textbf{Answer:} 1\\\cline{2-2}
    & \textbf{Question:} Martha needs to paint all four walls \dots
\textbf{Rationale:} There are 2 walls that are 12' by 10' and 2 walls that are 16' by 10' \dots how many hours she needs to finish: 1680 sq ft / 40 sq ft/hour = 42 hours 
  \textbf{Answer:} 42\\
  \midrule

\colorg \emnlpmodel{} & \colorg \textbf{Question}: The difference between the number of boys and girls in a event is 400. \dots ?
\textbf{Rationale:}  If there are 600 boys at the event, and the difference between boys and girls is 400, there are 600+400=1000 girls.
\dots 60\% of the total number of boys and girls at the event is 60/100*1600=960
\textbf{Answer:} 960
 \\\cline{2-2}\colorg
 & \colorg\textbf{Question:}  Casey is trying to decide which employee she wants to hire. One employee works for $\$20$ an hour. \dots ?
\textbf{Rationale}:  \dots \$20/hour * 40 hours/week = 800/week \dots subtract the smaller weekly cost from the bigger weekly cost: \$800/week - \$640/week = 160/week.
 \textbf{Answer}: 160 \\\cline{2-2}\colorg
 & \colorg\textbf{Question:}Cara has 60 marbles in a bag. 20 of them are yellow, half as many are green, \dots  \textbf{Rationale:} 20 yellow marbles/2=10 green marbles. \dots find the chance of getting a blue marble: 15/60 marbles*100=25\%.
\textbf{Answer:} 25\\\cline{2-2}\colorg
&\colorg \textbf{Question:} Samir just turned half the age Hania was 10 years ago. \dots
\textbf{Rationale:} In five years, Hania will be 45 years old, so she is 45-5=40 years old. \dots In five years, Samir will be 15+5=20 years old. 
\textbf{Answer:} 20\\\cline{2-2}\colorg
& \colorg\textbf{Question:} Jean's business operates 4 pm to 10pm every day Monday through Friday, and from 6 pm to 10 pm on weekends, how many hours is the business open in a week?
\textbf{Rationale:} First, we find the number of hours per weekday by subtracting the smaller number from the larger one \dots We add these two totals together to find that 30+8=38 hours per week.
\textbf{Answer:} 38\\
\midrule
\midrule
\end{tabular}

\label{tab:exemplar_qualitative_gsm8k}
\end{table*}

\begin{table*}
\caption{Qualitative analysis of exemplars for \textbf{\tab{}} dataset selected by LENS vs \emnlpmodel{}. Rationale is not completely shown for some questions to conserve space. However, in our experiments all exemplars include rationales.}
\begin{tabular}{lp{.85\textwidth}}
\toprule
    \textbf{Method} & \textbf{Exemplars} \\
\midrule
\small

LENS  & \textbf{Table}: | Name | Age | Jessica | 2
| Dalton | 7
\dots
 \textbf{Question}: What is the median of the numbers?
\textbf{Rationale:} Arrange the numbers in ascending.
The number in middle is 5.
The median is 5.
\textbf{Answer: } 5
 \\\cline{2-2}
 & \textbf{Table:} | City | Number of houses sold 
| Melville | 878
| New Hamburg | 871
\dots
\textbf{Question}: \dots Where were the fewest houses sold? \textbf{Rationale}: Find the least number in the table. \dots Pennytown corresponds to 817.
   \textbf{Answer}: 817  \\\cline{2-2}
 & \textbf{Table:} | Day | Number of new customers
| Saturday | 2
| Sunday | 2
\dots
\textbf{Question}: What is the median of the numbers?
\textbf{Rationale:} Find the number in middle. The number in middle is 4.
The median is 4.
  \textbf{Answer:} 4 \\\cline{2-2}
  & \textbf{Table:} | Day | Number of cups
| Friday | 8
| Saturday | 4
\dots
 \textbf{Question}: What is the range of the numbers?
\textbf{Rationale:} Subtract the least number from the greatest: 10-0=10. The range is 10.
\textbf{Answer:} 10\\\cline{2-2}
    & \textbf{Table:}  | Price | Quantity demanded | Quantity supplied
|\$700 | 9,800 | 22,600
\dots
\textbf{Question}: At price of \$860, is there shortage or surplus?
 \textbf{Rationale:} At \$860, quantity demanded is less than quantity supplied. 
 \textbf{Answer:}  surplus\\
 \midrule

\colorg \emnlpmodel{} & \colorg \textbf{Table}: | Day | Number of tickets
| Monday | 36
| Tuesday | 43
\dots
\textbf{Question}: What is the range of numbers?
\textbf{Rationale:} Find greatest number. \dots Subtract least from the greatest number: 59 - 36 = 23.
The range is 23.
\textbf{Answer: } 23
 \\\cline{2-2}\colorg
 & \colorg\textbf{Table:} | Stem | Leaf 
| 4 | 2, 7, 9, 9, 9
| 5 | 1
| 6 | 9
\dots
\textbf{Question}:  How many shipments had exactly 73 broken plates?
\textbf{Rationale}:  For the number 73, the stem is 7, and the leaf is 3. \dots 2 shipments had exactly 73 broken plates.
\textbf{Answer}: 2 \\\cline{2-2}\colorg
 & \colorg\textbf{Table:} | purple and red clay bead | \$0.02
| small pink bead | \$0.04
\dots
\textbf{Question}:  Kylie has \$0.05. Does she have enough to buy a small pink and purple and red clay bead?
\textbf{Rationale:}  \dots \$0.04 + \$0.02 = \$0.06.
\$0.06 is more than \$0.05. \textbf{Answer:} Kylie does not have enough money.  \\\cline{2-2}\colorg
  &\colorg \textbf{Table:}  | Price | Quantity demanded | Quantity supplied | 165 | 17,900 | 6,400
\dots
\textbf{Question}: At price of \$885, is there shortage or surplus?
\textbf{Rationale:}  At \$885, quantity demanded is less than quantity supplied. 
\textbf{Answer:} surplus \\\cline{2-2}\colorg
& \colorg\textbf{Table:} | Chickenville | 3:00 A.M. | 12:00 P.M. | 3:30 P.M.
\dots
\textbf{Question}: Doug just missed the 3.00 A.M. train at Chickenville. How long does he have to wait until the next train?
\textbf{Rationale:}  \dots The next train is at 12:00 P. M. The elapsed time is 9 hours.
\textbf{Answer:} 9\\
\midrule
\midrule
\end{tabular}

\label{tab:exemplar_qualitative_tabmwp}
\end{table*}

\begin{table*}
\caption{Qualitative analysis of exemplars for \textbf{\strat{}} dataset selected by LENS vs \emnlpmodel{}. Rationale is not completely shown for some questions to conserve space. However, in our experiments all exemplars include rationales.}
\begin{tabular}{lp{.85\textwidth}}
\toprule
    \textbf{Method} & \textbf{Exemplars} \\
\midrule
\small

LENS & \textbf{Facts}: Penguins are native to deep, cold parts of southern hemisphere. \dots
\textbf{Question:} Would it be common to find a penguin in Miami?
 \textbf{Rationale:} Where is a typical penguin's natural habitat? What conditions make \#1 suitable for penguins? Are all of \#2 present in Miami?
\textbf{Answer: No}
 \\\cline{2-2}
 & \textbf{Facts:} Shirley Bassey recorded the song Diamonds \dots
\textbf{Question:} Is the title of Shirley Bassey's 1971 diamond song a true statement?
 \textbf{Rationale}: What is the title to Shirley Bassey's 1971 diamond song? \dots \textbf{Answer}: No \\\cline{2-2}
 & \textbf{Facts:} The first six numbers in Fibonacci sequence are 1,1,2,3,5,8. \dots  \textbf{Question:} Are there five different single-digit Fibonacci numbers?
\textbf{Rationale:} What are the single-digit numbers in \dots
\textbf{Answer:} Yes\\\cline{2-2}
  & \textbf{Facts:} Katy Perry's gospel album sold about 200 copies. \dots
\textbf{Question:} Do most fans follow Katy Perry for gospel music?
 \textbf{Rationale:} What type of music is Katy Perry known for? Is Gospel music the same as \#1?
 \textbf{Answer:} No\\\cline{2-2}
    & \textbf{Facts:} The Italian Renaissance was from the 13th century to 1600. \dots \textbf{Question:} Was Florence a Theocracy during Italian Renaissance?
  \textbf{Rationale:} When was the Italian Renaissance? \dots
  \textbf{Answer:} Yes\\
  \midrule

\colorg \emnlpmodel{} & \colorg \textbf{Facts}: The average cost of US Boeing 737 plane is \$1.6 million. \dots \textbf{Question}: Is a Boeing 737 cost covered by Wonder Woman box office receipts?
 \textbf{Rationale:}  How much does a Boeing 737 cost?. How much did the 2017 movie Wonder Woman gross? Is \#2 greater than \#1?
\textbf{Answer:} Yes
 \\\cline{2-2}\colorg
 & \colorg \textbf{Facts}: Big Show is a wrestler that weighs 383 pounds. \dots \textbf{Question:}  Can a cheetah generate enough force to topple Big Show?
\colorg\textbf{Rationale}:  How much does Big Show weigh? How much does a cheetah weigh? \dots
 \textbf{Answer}: Yes \\\cline{2-2}\colorg
 & \colorg \textbf{Facts}: Spaghetti and meatballs are a staple on Italian pizzeria menus in US. \dots \textbf{Question:} Do restaurants associate meatballs with the wrong country of origin?
 \textbf{Rationale:} In what country is the oldest evidence of people eating meatballs found? \dots Are \#3 and \#1 different?
\textbf{Answer:} Yes\\\cline{2-2}\colorg
&\colorg \textbf{Facts:} Torah scrolls must be duplicated precisely by a trained scribe. \dots \textbf{Question:} Can you give at least one word from the Torah to all residents of Bunkie Louisiana?
\textbf{Rationale:} How many words are in the Torah? How many residents does Bunkie, Louisiana have? \dots
\textbf{Answer:} Yes\\\cline{2-2}\colorg
&\colorg \textbf{Facts:} Wrestlemania X took place in 1994. \dots \textbf{Question:} Could someone arrived at Wrestlemania X in a Toyota Prius?
\textbf{Rationale:} When did Wrestlemania X hold? \dots
\textbf{Answer:} No\\
\midrule
\midrule
\end{tabular}

\label{tab:exemplar_qualitative_strategyqa}
\end{table*}

\section{Conclusion}
In this work, we propose an efficient and robust task level exemplar subset selection method that identifies highly informative exemplar subsets. The proposed method saves resources by reducing the number of LLM calls, in contrast to the current state-of-the-art. We also observe that the exemplars obtained using smaller LLMs can be well transferred to larger LLMs.
\emnlpmodel{} outperforms existing static and dynamic exemplar selection methods. An exciting future direction would be to investigate domain-adaptive exemplar subset selection, where different task distributions
or user-specific preferences guide exemplar selection.

\clearemptydoublepage
\chapter{Sample Efficient Demonstration Selection for In-Context Learning}
\chaptermark{case}
\label{chap: icml25}

\section{Introduction}
Building on the previous chapter, this chapter tackles the scalability challenges in optimal exemplar subset selection for in-context learning (ICL). We formulate exemplar subset selection as a top-$m$ arms identification problem in the stochastic linear bandit setting and propose a sampling-based algorithm that efficiently explores the large candidate space, enabling scalable and effective exemplar subset selection.

\label{sec:intro_icml}
\begin{figure}
\centering
    \includegraphics[width=0.6\textwidth]{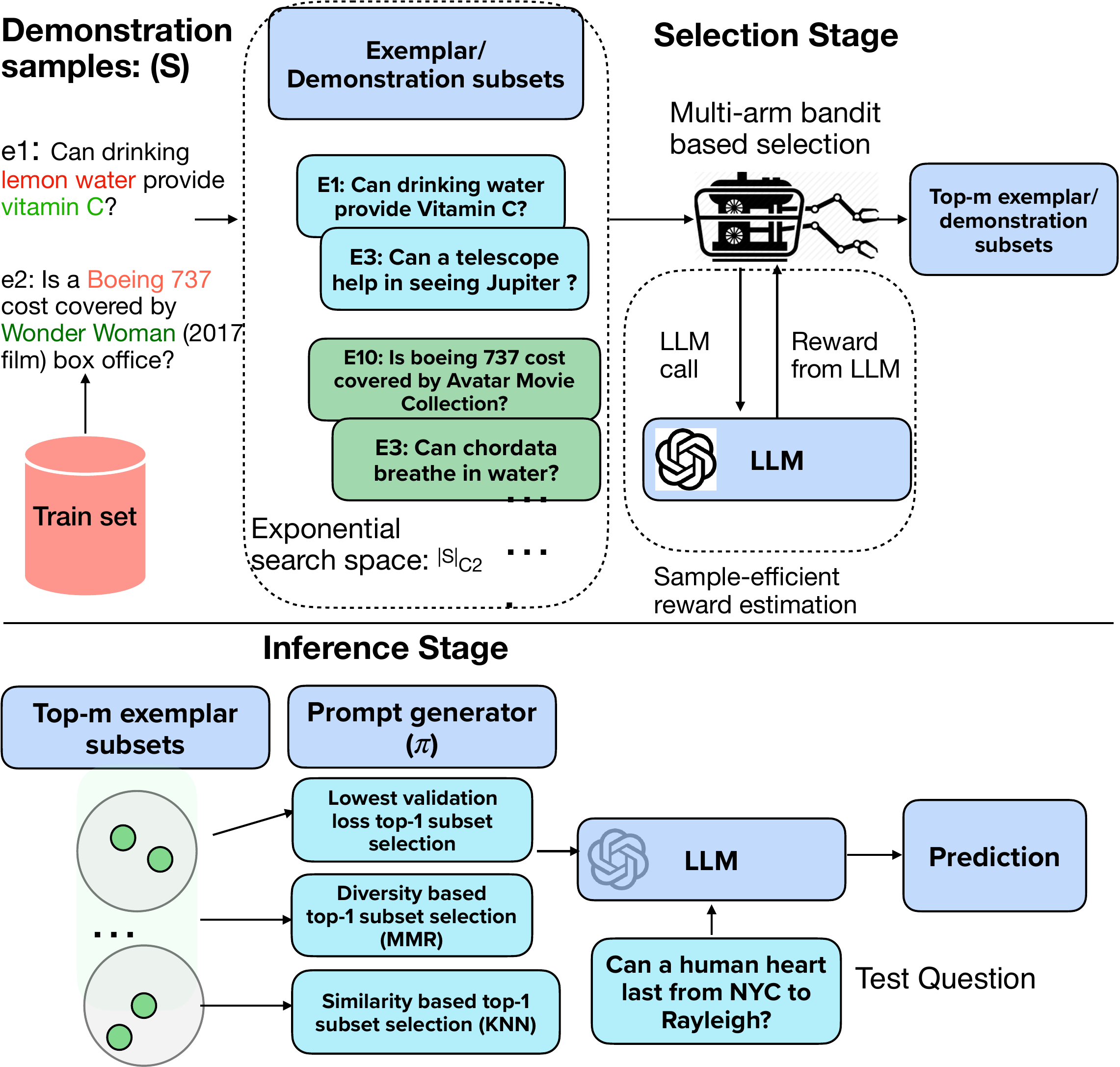}
    \caption{\textbf{Overview of \icmlmodel{} for selection of top-$m$ best exemplar subsets (arms)}.  
  }
    \label{fig:enter-label}
\end{figure}


 
Exemplar/demonstration selection can be classified into two categories: \textit{task-level}, where a static set of exemplars representative of the task is chosen for inference, and \textit{instance-level}, where exemplars are dynamically selected for each test instance during inference \cite{rubin-etal-2022-learning,xiong2024dqlore,ye-etal-2023-complementary}, which introduces overhead during inference. 
Additionally, these methods do not consider the positive and negative interactions between the exemplars. 
In contrast, selecting a static set of exemplars not only eliminates inference-time overhead but also enables prompt caching, allowing for the reuse of key-value (KV) attention states \cite{gim2024promptcachemodularattention}. 
In this work, we propose a hybrid approach where first multiple sets of exemplars are selected at task-level, and then test example-specific prompts are constructed at inference time over the reduced search space (task-level exemplars).
The approaches closest to us are LENS \cite{li2023finding}, which use marginal gains in accuracy as selection metric, and EXPLORA \cite{purohit2024explora}, which uses a heuristic constrastive learning based exploration scheme, incurring relatively high computational costs.

In this work, our primary goal is to propose a principled and sample efficient exemplar selection approach without compromising task performance.
Recent studies aimed at developing theoretically grounded models for ICL \cite{zhang2023trainedtransformerslearnlinear} primarily focus on linear functions and linear transformers. 
We propose to use a linear function based on sentence similarities between the in-context examples and validation examples as the surrogate model for modeling the goodness of in-context learning.
This approach leads to a linear reward model for a multi-armed bandit-based exemplar selection, leading to the linear stochastic bandits setting \cite{abbasi2011improved}.
In this setting, our problem is posed a multiple exemplar-subset selection (MESS).



We formulate the selection of top-$m$ exemplar subsets as the problem of identification of top-$m$ arms \cite{reda2021top} in the stochastic linear bandit setting \cite{reda2021top}. 
The GIFA framework \cite{reda2021top} proposed an efficient gap-index based top-$m$ arms identification algorithm with reduced sample complexity. 
However, the computation of \textit{challenger arm} (current candidates for top-$m$ arms), requires computation of gap-indices between all currently estimated top-$m$ arms and the remaining arms.
This is impractical in our setting since each arm corresponds to a $k$-sized subset of the training exemplar set, leading to an exponential number of candidate arms.
Hence we need an algorithm that can sample arms from the candidate sets.
While some uniform sampling algorithms for top-$m$ arms identification exist, \cite{pmlr-v54-chen17a,pmlr-v30-Kaufmann13} for the general multi-arm bandit setting, to the best of our knowledge, there are no sampling-based algorithms for identification of top-$m$ arms in the stochastic linear bandits setting.

In this work, we propose \icmlmodel{} (\textbf{C}hallenger \textbf{A}rm \textbf{S}ampling for \textbf{E}xemplar Selection) where we propose a principled sampling of challenger arms to form a shortlist challenger set, pruning the space of possible candidate arms (see fig. \ref{fig:enter-label}). 
Our key idea is to iteratively create a low-regret set of selected challenger arms, in addition to the current top-$m$ arms, from uniformly sampled arms.
This leads to a selective exploration-based algorithm that is \textit{sample-efficient}.
We concurrently apply the state-of-the-art gap-index-based algorithm rule for selecting top-$m$ arms out of the total exploration set. We also provide theoretical arguments to justify our novel approach of combined selective exploration and gap-index based identification of top-$m$ arms.
When applied to exemplar selection, we observe improvements in task performance of upto \textbf{
15.19\%} compared to state-of-the-art methods like LENS, competitive performance with competitive approaches like EXPLORA and reduces number of LLM calls (about \textbf{7x}) with speedup of upto \textbf{7x} when compared to state-of-the-art exemplar selection approaches. 

\section{\icmlmodel{}: Challenger Arm Sampling-based Exploration for Exemplar-subset Selection}

In-context learning (ICL) enables LLMs to acquire task-specific knowledge from just a few demonstration examples without updating the model’s parameter. 
However, due to the financial and computational costs and the limitations of LLMs in effectively processing large input contexts, providing all available demonstration examples for a given task is ineffective and impractical.
Therefore, a key challenge is the \textit{efficient and optimal selection of demonstration examples} (also called exemplars), particularly in a black-box setting where access to the model's parameters or confidence estimates is unavailable.
To address this, we propose a novel algorithm for exemplar subset selection. We formulate the task of constructing an optimal prompt as a \textit{multiple exemplar subset selection} problem (section \ref{sec:formulation}).
This is posed as a top-$m$ arm selection problem in stochastic linear bandits \cite{kalyanakrishnan2010efficient,reda2021top} (section \ref{sec:top-m-arm}), leading to a novel sample efficient approach for top-$m$ arm selection, which we call as \icmlmodel{} (section \ref{sec:algo}).
\color{red}
\color{black}

\subsection{Problem Setup- Multiple Exemplar-subset Selection}
\label{sec:formulation_icml}

For a given task, let $u$ denote the input examples and $v$ denote the output labels. 
For simplicity, we include rationales / chain-of-thought reasoning used in the demonstration samples in the example $u$.
Let $\cX = \{u_i, v_i\}^{n}_{i=1} $ be the set of all $n$ potential exemplars and $(u_{test},v_{test})$ denote a test input example and desired output.
A prompt $P$ is constructed from a subset $S\subseteq\cX$ of $k$ exemplars, which is used for the prediction of $u_{test}$.
Hence, $ P = [S, u_{test}] = [(u_{i_1}, v_{i_1}), . . . , (u_{i_k}, v_{i_k}), u_{test}] $.
The prompt $P$ is then passed to a response generator function $f$ which uses a sampling / decoding mechanism to generate responses from an LLM (given by the distribution $\bP_{LLM}$.
Hence, $ f(P) \sim \left(\bP_{LLM}(r|P)\right)$.
The final step is a post-processing $\delta$  applied to an LLM-generated response $f(P)$ for extracting the task-specific output $\hat{v}_{test}$.
Commonly used post-processing strategies include regular-expression matching ($\delta_{regex}$) and  self-consistency ($\delta_{SC}$) \cite{wang2022self}.

While the above-described basic mechanism can be used for in-context learning, a single subset of $k$-exemplars often may not capture all the diverse aspects of a given task.
Hence, prompt generators $\pi$ 
are used to generate prompts specific to a given test input $u_{test}$, from a shortlist of multiple high-scoring exemplar subsets $S_1,..., S_m$, where $S_i\subseteq \cX,\ \forall i=1,...,m$.
Hence, prompt $P$ is calculated as $P = \pi(S_1,..., S_m, u_{test})$.
Popular prompt generators include similarity-based ($\pi_{KNN}$), which selects the subset with the highest semantic similarity to the test example, and diversity-based ($\pi_{MMR}$) (discussed in section \ref{sec:experiments}).
Hence, the entire output generation process can be described as:
\begin{align}
\hat{v}_{test} = \delta(f(P)), & \mbox{ where } P = \pi(U, u_{test}), \nonumber \\ 
&\mbox{ and  } U = (S_1,...,S_m)
\label{eq:predictive-model_static_cml}
\end{align}
Here, $U = (S_1,...,S_m)$ is a set of $m$ subsets of the potential exemplar set $\cX$. 

The main challenge in this work is to select $U$, a high-scoring set of subsets of exemplars, $S_i$, that can be used by a given prompt generator $\pi$ to generate dynamic prompts (test example-specific) that maximize the performance on a given task. We use a separate validation set for measuring the performance of $U$, a selected set of exemplar subsets.
Let $\cV$ be the set of $n'$ validation examples $\{u'_i, v'_i\}^{n'}_{i=1}$, and let the validation accuracy for a  prompt $P$ be defined as:
 $  A(P, \cV) = \frac{1}{n'} \sum_{i=1}^{n'} \ind(v'_i = \delta(f(\pi(U, u'_i)))) $. 
Our problem can be formulated as finding a set $U^*$ of $m$-subsets of $\cX$ such that the corresponding prompt $P$ generated by the prompt generator $\pi$ maximizes the total validation accuracy.
\begin{align}
    &U^* = \argmax_{U\in \cS(\cX)^m} A(\pi(U), \cV) \nonumber \\
    &\mbox{ where } \cS(\cX) \mbox{is the set of all $k$-sized subsets of } \cX \label{eq:mess}
\end{align}
We call this as \textit{multiple exemplar-subset selection} (MESS) formulation for finding the optimal prompt.



\subsection{Top-$m$ Arm Selection formulation for MESS}
\label{sec:top-m-arm}


The MESS problem defined above cannot be solved effectively using naive or heuristic search-based algorithms due to two reasons: (1) the search space $\cS(\cX)^m$ is doubly exponentially large in $k$ and $m$ ($|\cS(\cX)|=O(|\cX|^k)$, and (2) the function $A(P, \cV)$ is computationally expensive due to LLM inference. 
In this section, we take a multi-armed bandit-based approach to implicitly estimate the function $A(P, \cV)$ in a sample-efficient manner, minimizing the number of queries to the LLM.



Let $a\in \{0,1\}^n$ such that $\|a\|_0 = k$ denote the 1-hot encoding for an exemplar subset of size $k$, chosen from the potential exemplar set $\cX$ ($|\cX|=n$). 
The multi-armed bandit instance is constructed as arms $a_i \in \cS(\cX)$ where $i \in \{1,...,|\cS(\cX)|\}$. 
Note that the number of arms is exponential in both $k$ and $n$.
The reward for an arm $a$ is given by the accuracy $A(\pi(a),\cV)$, where $\pi$ is the prompt generated by the subset corresponding to $a$, and $\cV$ is the validation set.

We further assume that the reward for an arm $a$, $\rho(a)$, can be modeled as a linear function of its features, aligning with the linear stochastic bandit setting \cite{abbasi2011improved}. 
Intuitively, given an arm $a$, the \textit{reward scoring function} $\rho(a)$  should be a function of the similarity between the inputs of the selected exemplars, $u_i$, such that $a(i)=1$, and the validation exemplar $u_j'\in \cV$.
In this work, we use a normalized BERT-based similarity score, $\mbox{Sim}_{ij} = \frac{\phi(u_i)^T\phi(u'_j)}{\|\phi(u_i)\|\|\phi(u'_j)\|} $, where $\phi(u)$ is the sentence encoding vector obtained from a pre-trained transformer model, e.g. SentenceBERT.
Let, $\alpha = \{\alpha_i| i=1,...,n\}$ denote the vector of linear coefficients, where each $\alpha_i$ corresponds to the 
$i^{th}$ potential exemplar coefficient in the reward scoring function.
Our linear model for the reward of an arm $a$ is given by:
\begin{align}
 \rho(a) \equiv \rho(a ; \alpha) & = \frac{1}{n'} \sum_{j=1}^{n'} \sum_{i=1}^n (\alpha_i a(i) \mbox{Sim}_{ij})  = \alpha^T x_a  \label{eq:rewardscore}
\end{align}
 
 where  $ x_a(i) = a(i) \left( \frac{1}{n'} \sum_{j=1}^{n'} \mbox{Sim}_{i,j} \right) $.
 Here, $x_a\in \bR^n$ denotes the vector of features of the arm $a$, with non-zero components only for the exemplars that are part of the arm $a$. 
 The observed reward is given by $\hat{\rho}(a; \alpha) = \rho(a; \alpha) + \eta$, where  $\eta$ is a subgaussian noise, i.e. $\mathbb{E}[e^{\lambda \eta}]\leq \exp(\lambda^2 \xi^2 / 2)$, for some variance $\xi^2$. 
The MAB learning algorithm iteratively estimates the unknown coefficients ($\hat{\alpha}_t$), such that the empirical estimate of reward $\hat{\rho}_t(a) \equiv \hat{\rho}(a;\alpha_t) \approx \rho(a;\alpha)$ for the high scoring arms $a$ and a large time index $t> \tau$.
Under the above multi armed bandit setup, we approximate the problem of MESS as finding the set of top-$m$ arms, denoted as $U^* = \{ a_1, ..., a_m \}$.

Under this stochastic linear bandits assumption, the problem of identifying top-$m$ arms can be solved using the Gap-index based algorithms \cite{xu2018fully, reda2021top}, which were unified under the GIFA framework \cite{reda2021top}.
The GIFA framework is a class of iterative algorithms that maintain a set of estimated $m$-best arms, $U_t$, in iteration $t$.
In each iteration $t$, the most ambiguous arm from $U_t$, say $b_t = \argmax_{b\in U_t} \max_{a\in U_t^c} B_t(a,b)$, and the most ambiguous arm from $U_t^c$ (called the \textit{challenger} arm), denoted by $c_t = \argmax_{c\in U_t^c}  B_t(c,b_t)$, are computed.
The arm with the highest variance between $b_t$ and $c_t$ is pulled, and the model parameters are updated. Here $B_t(a,b)$ is called the gap index between arms $a$ and $b$.
For parameter updation, the design matrix $\hat{V}_{t+1}$ is computed as: $\hat{V}_{t+1} = \lambda I_n + \sum_{a\in \cS} N_a x_{a} x_a^T $, where $N_a$ is the number of times an arm $a$ was pulled.
The updated parameters $\hat{\alpha}_{t+1}$ are computed as: $\hat{\alpha}_{t+1}=(\hat{V}_{t+1})^{-1}(\sum_{l=1}^{t+1} r_l x_{a_l})$, where $r_l$ is the reward received by computing the accuracy of the prompt generated by the current arm.
The gap-index between any two arms $i,j$ is computed as: $B_t(i,j)=\hat{\rho}_t(i)-\hat{\rho}_t(j)+W_t(i,j)$, where the confidence term is defined as: 
$W_t(i,j) = C_{t,\delta} (||x_i||_{\HATSIGMA{t}}+||x_j||_{\HATSIGMA{t}})$, 
where, $C_{t,\delta} =  \FREQUENTISTBETA{t} $, $S$ and $L$ are constants, $N$ is the total number of arms pulled, and $\HATSIGMA{t} = \sigma^2 (\hat{V}_{t})^{-1}$.

\color{green}

\color{black}

\subsection{\icmlmodel{}: Challenger-arm sampling-based top-$m$ arm selection}
\label{sec:algo}


Implementing gap-index-based schemes for top-$m$ arm identification, for settings with exponentially large number of arms is infeasible.
The key problem is to identify the most ambiguous arms in each iteration.
We propose to mitigate this problem using: (a) identify a low-regret subset $N_t$ of $m'$ \textit{next-best arms} after $U_t$, and (b) use a GIFA-based algorithm to identify the top-$m$ arms from the set $U_t\cup N_t$.
The problem of combinatorial blowup of arms in the linear bandit setting has been sparsely studied, with selective exploration as one of the strategies (e.g. Algorithm 13, Chapter 23 of \cite{lattimore2020bandit}).
Since it is impractical to explore all arms, the selective exploration scheme uniformly samples arms from the unexplored set and then selects the highest-scoring arms according to the current model. 
It then pulls the selected arms to update the model parameters.

Algorithm \ref{algo:static_subsets_icml} describes the proposed \textit{challenger-arm sampling} based exploration technique, called \icmlmodel{}. 
The set of top-m subsets (arms), $U_0$, is initialized to a random set sampled from $\cS$.
In lines 11 -- 13, we compute the updated $U_t$ by moving the highest scoring arm from $N_{t-1}$ if its score is higher than that of the lowest scoring arm in $U_{t-1}$, which is then moved to $N_{t-1}$.
Using the selective exploration idea, \icmlmodel{} uniformly samples $m'$ arms from $(U_t\cup N_{t-1})^c$, to generate the set $M_t$, and then selects the top-$m'$ arms from $M_t\cup N_{t-1}$ to generate the updated $N_t$.
$N_{t}\cup U_t$ is the high-reward selected set, from which we explore using the selection rule. 
We use the greedy selection rule proposed in \cite{reda2021top}, where we select the arm that minimizes the variance between $s_t$ and $b_t$: $a^* = \argmin_{a\in N_t\cup U_t} ||x_{b_t} - x_{s_t} ||_{(\hat{V}_{t-1} + x_a x_a^T)^{-1}} $.
We call the LLM (line 21 in Algorithm \ref{algo:static_subsets_icml}) after the selection rule, where an arm (i.e., a set of exemplars) is sampled. Specifically, $A(\pi(a(t)),\mathcal{V})$ denotes the computation of accuracy on the validation subset, which requires LLM to generate predictions. This ensures that the LLM’s rationale and output generation processes are explicitly integrated into our algorithm. By doing so, we effectively leverage the gap-index-based multi-arm bandit framework to optimize exemplar selection for ICL using LLMs.
Steps 17 and 18 in algorithm \ref{algo:static_subsets_icml} compute the revised most ambiguous arms $b_t\in U_t$ and $s_t\in N_t$. $s_t$ is \textit{sampled challenger} arm selected from the selected set of next best arms $N_t$ using the gap index $B_t(a,b) = \hat{\rho}_t(a) - \hat{\rho}_t(b) + W_t(a,b)$.
Finally, the revised parameters $\hat{\alpha}_{t+1}$ are computed using the revised design matrix $\hat{V}_{t+1}$ and the least squares estimation formulae described in lines 22 and 23 of algorithm \ref{algo:static_subsets_icml}.
Note that, $\hat{V}_{t+1}$ can be computed from $\hat{V}_{t}$ using the incremental update formula $\hat{V}_{t+1} = \hat{V}_{t} + x_{a_{t+1}} x_{a_{t+1}}^T$.
Hence, $(\hat{V}_{t+1})^{-1}$ can be calculated in $O(n^2)$ time using the Sherman-Morrison formula.
We stop the updates when the convergence criteria for switching the arms between $U_t$ and $N_t$ have been achieved, i.e. $B_t(s_t,b_t)\leq \epsilon$.
The time complexity for each iteration of our algorithm is $O(mm' + n^2 + \mbox{LLM\_inference\_time})$ which is due to lines 17, 21 and 23.
Next, we discuss some theoretical results related to our method.

\noindent\textbf{Comparison with EXPLORA.}
While EXPLORA and \icmlmodel{} both target exemplar selection for in-context learning, they share a common goal but differ in their modeling assumptions, exploration strategy, and theoretical grounding.

In terms of similarity, both approaches formulate exemplar selection as a subset selection problem over a large candidate pool, with the objective of identifying high-quality exemplar sets. To address this, they rely on guided exploration using a learned surrogate/reward function, rather than brute-force search.

The key difference lies in how the selection problem is formalized and solved. EXPLORA adopts a flexible, sampling-based approach. It learns a surrogate scoring function over subsets and performs exploration to identify multiple promising top-$l$ subsets. It does not impose strong structural assumptions on the reward function, which makes it broadly applicable but potentially less sample-efficient. \icmlmodel{}, on the other hand, introduces a more principled formulation based on stochastic linear bandits. Each subset is treated as an arm, and the objective is to identify the top-$m$ arms under a linear reward model. \icmlmodel{} leverages this structure to design a more sample-efficient exploration strategy, including mechanisms such as maintaining challenger sets and prioritizing informative comparisons. 




\begin{algorithm}[!t]
  \SetAlgoLined
 \small
 \caption{\icmlmodel{}}
 \label{algo:static_subsets_icml}
 \small

  \textbf{Input:} 
  $\cX$: set of all training exemplars, $k$: prompt size, $\cS:$ all $k$-subsets of $\cX$, $a\in \cS$: an arm or $k$-subset \\
  \textbf{Define:} \hspace{1.5mm} $ U_t$: set of currently estimated top-$m$ arms.\\
  \hspace{13mm} $N_t$: set of currently estimated next best-$m'$ arms. \\
  \hspace{13mm} $b_t$: the most ambiguous arm from $U_t$\\
  \hspace{13mm} $s_t$: the most ambiguous sampled arm from $N_t$ \\
  \textbf{Initialize:}   $U_0 \leftarrow$ set of random $m$ arms from $\cS$, \hspace{1mm} $t \leftarrow 1$, \hspace{1mm} $\Vec{\alpha}_{1} \leftarrow \cN(0,1)$ \\

\While{$B_t(s_t,b_t) \le \epsilon$ }{   

             \textcolor{cyan}{\textit{Construct $U_t$ by replacing $n_t$ with potentially better arm $c_t$}} \\
             $n_{t} = \argmin_{a\in U_{t-1}} \hat{\rho}_{t}(a) $ \\
             $c_{t} = \argmax_{a\in N_{t-1}} \hat{\rho}_{t}(a) $\\
           \If{
           $\hat\rho_{t}(c_{t}) \ge \hat\rho_{t}(n_{t}) $ }{
           
             $U_t,N_t \gets \mbox{swap}(n_t,c_t)$ from $U_{t-1},N_{t-1}$         
           }

         $M_t \leftarrow s'\sim_{m'} (U_t\cup N_{t-1})^c$ \Comment{\textit{Randomly sample}}
         
         $N_t \leftarrow \mbox{top}_{m'}(M_t \cup N_{t-1}; \hat{\rho}_{(t)})$  \Comment{\textit{Update $N_t$ from $N_{t-1}$ \& $M_t$}}

         \textcolor{cyan}{\textit{Compute the revised most ambiguous arms for convergence}} \\
         $b_{t+1} = \argmax_{b\in U_t} \max_{a\in N_t} \left[ B_t(a,b) \right]  $ \\
         $s_{t+1} =  \argmax_{s\in N_t} \left[ B_t(s,b_{t+1}) \right]  $ 

         \textcolor{cyan}{\textit{Pull selected arm, receive reward, and update parameters}} \\
         $a_{t+1} \leftarrow$ selection\_rule$(U_t,N_t)$
        
         $r_{t+1} = A(\pi(a(t)),\cV)$ \textcolor{cyan}{\textit{ \Comment{LLM inference call}}}

         $\hat{V}_{t+1} = \lambda I_n + \sum_{a\in\cS} N_{a}x_{a} x_{a}^T$ \Comment{\textit{$\lambda$ regularized design matrix}}\\
        
          $\hat{\alpha}_{t+1}=(\hat{V}_{t+1})^{-1}(\sum_{l=1}^{t+1} r_l x_{a_l})$ \Comment{\textit{Least-squares estimate}}\\
         
         $t \gets t+1$

   }
  \textbf{Output:}
 $U_T$: Set of $m$ arms which have the highest reward

\end{algorithm}

\subsection{Sample Complexity bounds for the top-$m$ selection}
\label{sec:convergence}





The ability of \icmlmodel{} to identify the top-$m$ arms and correctly estimate the model parameters $\alpha$ rests on two arguments.
Firstly, the selective exploration strategy results in a low regret set of arms $U_t\cup N_T$.
Specifically, we assume the average regret (total regret / \#iterations) of the set $U_T\cup N_T$ to upper bounded by $\epsilon$. 
While we postpone a rigorous derivation of the regret bound for CASE to a later study, we justify our assumption by using the SETC Algorithm  (Algo 13 in \cite{lattimore2020bandit}), which follows a similar uniform exploration and commitment strategy in the linear bandit setting.
\color{black}
SETC has a regret bound of $O(d\sqrt{n \log(n)})$ where $n$ is the number of time steps. 
Hence, the algorithm will achieve an average regret of at most $\epsilon$ after at most $\exp(W(\frac{\epsilon^2}{C^2 d^2}))$ timesteps, where $W$ is Lambert's function, and $C$ is the constant for the regret bound.

Secondly, once a low regret $U_T \cup N_T$ set is achieved, the gap-index-based algorithm correctly identifies the top-$m$ arms from the set $U_T\cup N_T$. 
Following \cite{reda2021top}, we obtain a high probability ($1-\delta$) upper
bound for  the sample complexity of \icmlmodel{} on the event
$\cE \triangleq \bigcap_{t > 0} \bigcap_{i,j \in \ARMS} \Big(\rho_i-\rho_j \in [-B_t(j,i), B_t(i,j)]\Big),$
    Let $\TOPM$ be the true set of top-$m$ arms.
    We define the true gap of an arm 
    $i$ as $\Delta(i) \triangleq \rho(i)-\rho(m+1)$ if $i \in \TOPM$, $\rho(m)-\rho(i)$ otherwise ($\Delta(i) \geq 0$ for any $i \in \ARMS$).







        


\begin{theorem}\label{th:upper_bounds_linear_topm}
For \icmlmodel{}, 
on event $\cE$ on which the algorithm is ($\varepsilon, m, \delta$)-PAC, stopping time $\tau_{\delta}$ satisfies $\tau_{\delta} \leq \inf \{u \in \rho^{*+}: u > 1+\HA{}C_{\delta,u}^2 + \mathcal{O}(K)\}$, where, for algorithm  with the largest variance selection rule\footnote{or pulling both arms in $\{b_t,c_t\}$ at time $t$}~: 
$\HA{\cA} \triangleq 4\sigma^2\colorboxed{white}{\sum_{a \in \ARMS}} \max \left(\varepsilon,\frac{\varepsilon+\GAP{a}}{3} \right)^{-2},$
\end{theorem}
Above theorem essentially adopts the result in Theorem 2 from \cite{reda2021top} to the setting where we restrict ourselves to arms in $U_T\cup N_T$. It mentions that the $\epsilon$-optimal top-m arms from $U_T\cup N_T$ are present in $U_T$ with prob. $1-\delta$, if $T> \tau_{\delta}$. $K$ is the size of $U_T\cup N_T$.

 \textbf{Proof Overview}:
     The proof builds upon the proofs for classical Top-$m$ linear bandits, LinGapE \cite{xu2018fully} and LinGIFA \cite{réda2021topm} while additionally accounting for the challenger arms shortlist in $N_t$ proposed in this work. To prove it,
one of the key components is the following lemma, which holds for any gap indices of the form $B_t(i,j) \triangleq \EMPMU{i}{t}-\EMPMU{j}{t} + W_t(i,j)$ for $i,j \in \ARMS^2$.

\begin{lemma}\label{lemma:m-LinGapE_bound}
On the event $\cE$, for all $t > 0$, 
$B_t(s_t, b_t)(t) \leq \min(-({\Delta(b_t)} \lor {\Delta(s_t)})+2W_t(b_t,s_t), 0)+W_t(b_t,s_t)$; where $a \lor b= max(a,b)$. 

\end{lemma}
In summary, Theorem \ref{th:upper_bounds_linear_topm} and Lemma \ref{lemma:m-LinGapE_bound} together provide an upper bound on the expected number of arm pulls required by the algorithm, which translates to the number of LLM calls needed when applying CASE to complex reasoning tasks. 
\color{black}

\section{Experimental Results}
 \label{sec:experiments_icml}

We aim to address the following research questions:\\
\noindent\textbf{RQ I.} How sample efficient is \icmlmodel{} compared to state-of-the-art exemplar selection and  stochastic linear bandit methods?\\
\noindent\textbf{RQ II.} Can \icmlmodel{}, choose task-level demonstration samples without sacrificing task performance, compared to state-of-the-art exemplar selection methods?\\
\noindent\textbf{RQ III.} Can \icmlmodel{} work without exploration?

 \subsection{Experimental Setup}
  \label{sec:experiments_sec_1}

\textbf{Synthetic Experiments} For synthetic experiments, we adopt a setup similar to \cite{réda2021topm} and present results on simulated data. We set $\sigma = 0.5$, $\epsilon = 0$, and $\delta = 0.05$ across all experiments. Each experiment is conducted over 500 simulations. We explore various numbers of arms $K \in [7,10,20]$, and set the number of top arms to be identified with the highest means as $m=3$. We choose a challenger set $N_t$ of size $3$ and feature dimension is $3$.


\subsubsection*{Task level Exemplar Selection for ICL}
\textbf{Datasets and Metrics:} We evaluate on well-known datasets that require numerical and commonsense reasoning. For numerical reasoning, we use GSM8K, FinQA, TabMWP and AquaRAT; for commonsense reasoning, we use StrategyQA. We report performance using the official metrics: Exact Match (EM) and Cover-EM \cite{cover_em} for respective datasets.


\noindent \textbf{Hyperparameters (LLMs):}
 For LLMs, we set the temperature to $0.3$ to reduce randomness. To reduce repetition, we apply a presence penalty of $0.6$ and a frequency penalty of $0.8$. The $max\_length$ for generation is set to 900.

\noindent  \textbf{Hyperparameters (\icmlmodel{}):} 
We begin by clustering the training set into $5$ clusters. We then form the set of exemplar subsets ($\cS$), by sampling one exemplar from each cluster \textit{with replacement}.  This approach allows us to explore various combinations of exemplars. Note that the training set to form $\cS$ are same across baselines for a fair comparison. We set $m=|U_t|=10$ to identify the top scoring subsets (arms) and choose a challenger set $N_t$ of size $5$. We set the number of validation examples $\mathcal{V}$ to, $20$ and $\epsilon=0.1$.


\begin{figure}[!t]
\small
\begin{subfigure}{0.32\linewidth}
\begin{tikzpicture}

    \begin{axis}[
        ybar=0.2pt,
            width=4cm,
            height=4.2cm,
            bar width=0.45,
            bar shift=0pt,
            every axis plot/.append style={fill},
            grid=major,
            xticklabel style={rotate=45},
            xtick={1, 2, 3},
            xticklabels={CASE, LinGapE, LinGIFA},
            xlabel={},
            ylabel style = {font= \tiny},
        yticklabel style = {font=\boldmath \tiny, xshift=0.2ex},
        xticklabel style ={font=\small , yshift=0.2ex},
            ylabel={Avg no. of comparisons (in $10^5$) },
            enlarge x limits=0.25,
            ymin=0,
            ymax=2700000,
            legend style ={font=\small,yshift=0.5ex},
            area legend,
            nodes near coords style={font=\tiny,align=center,text width=2em},
            legend pos=north west,
            legend columns=-1,
            legend style={/tikz/every even column/.append style={column sep=0.2cm}},
        ]
        \addplot+[
            ybar=0.2pt,
            plotColor1*,
            draw=black,
            error bars/.cd,
                y dir=both,
                y explicit,
        ] plot coordinates {
                (1,271673.81) +- (0,180.7469)
            };
            \addplot+[           ybar,
            plotColor2*,
            draw=black,
            postaction={
                    pattern=north east lines
                },
            error bars/.cd,
                y dir=both,
                y explicit,] plot coordinates {           (2,1136901.4644) +- (0,135808.6411)};

                        \addplot+[
            ybar,
            plotColor4*,
            draw=black,
            postaction={
                    pattern=north east lines
                },
            error bars/.cd,
                y dir=both,
                y explicit,
        ] plot coordinates {
              (3,2400704.9403) +- (0,217662.8394)
            };

    \end{axis}
\end{tikzpicture}
\caption{}
\end{subfigure}
\hspace{-4.5em}
\begin{subfigure}{0.33\linewidth}
\begin{tikzpicture}[every mark/.append style={mark size=1.2pt}]
    \begin{axis}[
        boxplot/draw direction = y,
            width=0.9\linewidth,
            height=4.3cm,
            ylabel style = {font= \tiny},
            ylabel={Average runtime},
            xticklabel style={rotate=45},
            xtick = {1, 2, 3},
            yticklabel style = {font=\boldmath \tiny, xshift=0.5ex},
        xticklabel style ={font=\small , yshift=0.2ex},
            ymajorgrids,
		xticklabels = {CASE, LinGapE, LinGIFA},
            area legend,
            legend cell align={left},
            legend style={
                    cells={align=left},
                },        ]

        \addplot+[
            boxplot={draw position=1},
        ] table[
                y=time_taken,
                col sep=comma,
            ] {Main_Matter/ICML2025/figures/K_20/CASE_time.csv};
        \addplot+[
            boxplot={draw position=2},
        ] table[
                y=time_taken,
                col sep=comma,
            ] {Main_Matter/ICML2025/figures/K_20/LinGapE.csv};
        \addplot+[
            boxplot={draw position=3},
        ] table[
                y=time_taken,
                col sep=comma,
            ] {Main_Matter/ICML2025/figures/K_20/LinGIFA.csv};

    \end{axis}
\end{tikzpicture}
\caption{}
\end{subfigure}
\hspace{-2.5em}
\begin{subfigure}{0.257\linewidth}
\begin{tikzpicture}
\begin{axis}[
    ylabel style = {font= \tiny},
    xlabel style = {font= \small},
    xlabel=Rounds,
    xticklabel style={font=\small},
    yticklabel style={font=\boldmath \tiny},
    ylabel=Gap Index,
    height=4.3cm,
    legend style={
                    font= \tiny,
                },
    width=4cm,
    xmin=1, xmax=600,
    ymin=0, ymax=1]
    ytick={0,0.1,0.2,0.3}
    xtick={1,50,100,150,200,300...,500}
\addplot[smooth,mark=*,red] plot coordinates {
    (1,0.72)
    (100,0.21)
    (200,0.13)
    (300,0.11)
    (400,0.08)
    (500,0.07)
    (600,0.06)};
\addlegendentry{\icmlmodel{}}
\addplot[smooth,mark=*,blue] plot coordinates {
    (1,0.67)
    (50,0.50)
    (100,0.29)
    (200,0.19)
    (300,0.16)
    (400,0.10)
    (500,0.06)
    (600,0.04)};
\addlegendentry{LinGapE}
\addplot[smooth,mark=square,purple] plot coordinates {
    (1,0.95)
    (50,0.32)
    (100,0.18)
    (200,0.11)
    (300,0.10)
    (400,0.096)
    (500,0.08)
    (600,0.075)};
\addlegendentry{LinGIFA}
\end{axis}
    \end{tikzpicture}
\caption{}
\end{subfigure}
\begin{subfigure}{0.24\linewidth}
\begin{tikzpicture}
\begin{axis}[
    ylabel style = {font= \tiny},
    xlabel style = {font= \small},
    xlabel=Rounds,
    xticklabel style={font=\small},
    yticklabel style={font=\boldmath \tiny},
    ylabel=Simple Regret,
    height=4.3cm,
    legend style={
                    font= \tiny,
                },
    width=4cm,
    xmin=0, xmax=600,
    ymin=0, ymax=0.25],
    xtick={1,50,100,150,200,300...,500}
\addplot[smooth,mark=*,red] plot coordinates {
    (1,0.06)
    (100,0.05)
    (200,0.04)
    (300,0.04)
    (400,0.03)
    (500,0.02)
    (600,0.01)

    };
\addlegendentry{\icmlmodel{}}
\addplot[smooth,mark=*,blue] plot coordinates {
    (1,0.08)
    (100,0.04)
    (200,0.03)
    (300,0.03)
    (400,0.02)
    (500,0.02)};
\addlegendentry{LinGapE}
\addplot[smooth,mark=square,purple] plot coordinates {
    (1,0.17)
    (100,0.11)
    (200,0.06)
    (300,0.03)
    (400,0.02)
    (500,0.01)
    (600,0.01)};
\addlegendentry{LinGIFA}
\end{axis}
    \end{tikzpicture}
\centering
\caption{}
\end{subfigure}
\caption{Top-$m$ arm identification by \icmlmodel{}, LinGIFA and LinGapE for K=$20$, m=$3$, N=$3$. 
(a) Average number of comparisons across simulations (b) Average runtime (in seconds)  (c) Gap Index comparison and (d) Simple regret comparison for each round across simulations}
\label{fig:comparison_time_20}
\end{figure}
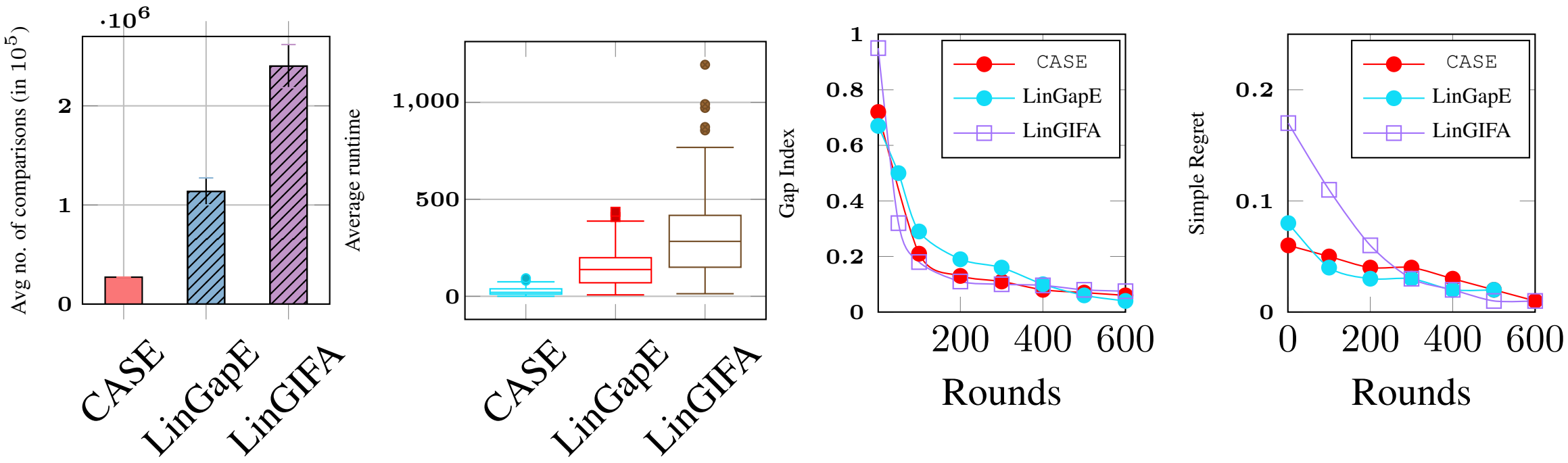

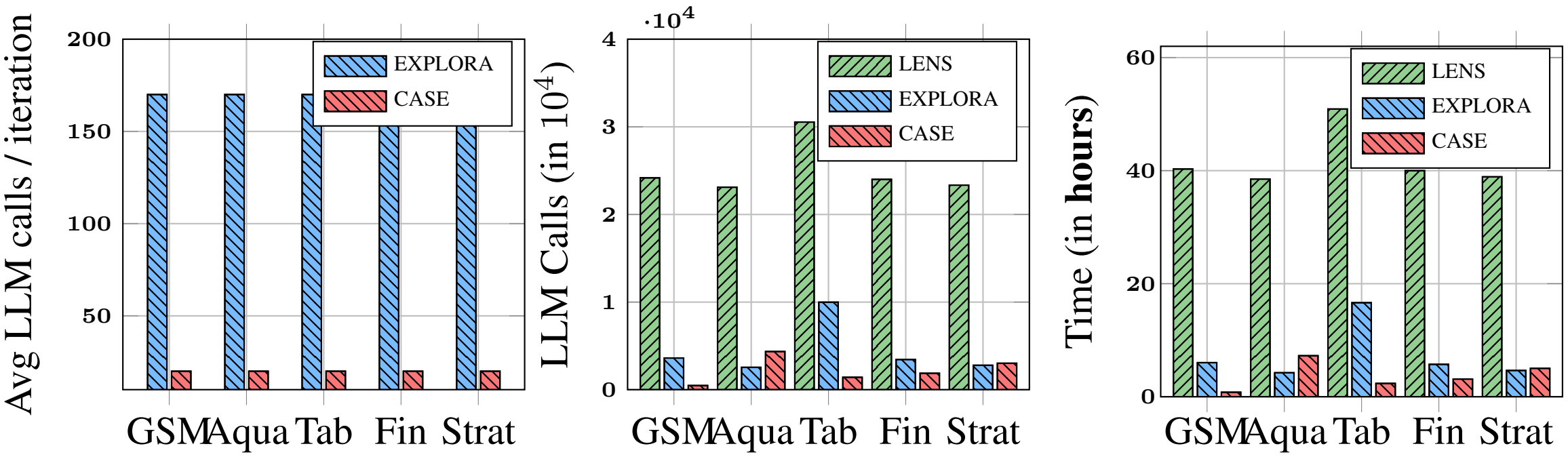
\begin{figure*}[!t]
\small
\begin{subfigure}{0.32 \linewidth}
\begin{tikzpicture}
\edef\lens{"","","","",""}
\edef\explora{"","","","",""}
\edef\case{"","","","",""}
    \begin{axis}[
            ybar=1.3pt,
            width=1\textwidth,
            bar width=0.25,
            height=5cm,
            width=5.5cm,
            every axis plot/.append style={fill},
            grid=major,
            xtick={1, 2, 3, 4, 5},
            xticklabels={GSM, Aqua, Tab, Fin, Strat},
            xlabel={},
            ylabel style = {font=\small},
        yticklabel style = {font=\boldmath \tiny,xshift=0.15ex},
        xticklabel style ={font=\small,yshift=0.1ex},
            ylabel={Avg LLM calls / iteration},
            enlarge x limits=0.15,
            ymin=10,
            ymax=200,
            legend style ={font=\tiny,yshift=0.5ex},
            area legend,
            nodes near coords style={font=\tiny,align=center,text width=2em},
            legend entries={EXPLORA, CASE},
            legend cell align={left},
            legend pos=north east,
            legend style={/tikz/every even column/.append style={column sep=0.5cm}},
        ]

        \addplot+[
            ybar,
            plotColor6*,
            draw=black,
            nodes near coords=\pgfmathsetmacro{\mystring}{{\explora}[\coordindex]}\textbf{\mystring},
    nodes near coords align={vertical},
            postaction={
                    pattern=north west lines
                },
        ] plot coordinates {
                (1,170)
                (2,170)
                (3,170)
                (4,170)
                (5,170)
            };

        \addplot+[
            ybar,
            plotColor1*,
            draw=black,
            nodes near coords=\pgfmathsetmacro{\mystring}{{\case}[\coordindex]}\textbf{\mystring},
    nodes near coords align={vertical},
            postaction={
                    pattern=north west lines
                },
        ] plot coordinates {
                (1,20)
                (2,20)
                (3,20)
                (4,20)
                (5,20)
            };

    \end{axis}

\end{tikzpicture}
\caption{Average number of \\LLM calls/iteration.}
\end{subfigure}
\hspace{1mm}
\begin{subfigure}{0.32\linewidth}
\begin{tikzpicture}
\edef\lens{"","","","",""}
\edef\explora{"","","","",""}
\edef\case{"","","","",""}
    \begin{axis}[
            ybar=1.3pt,
            width=1\textwidth,
            bar width=0.25,
            height=5cm,
            width=5.5cm,
            every axis plot/.append style={fill},
            grid=major,
            xtick={1, 2, 3, 4, 5},
            xticklabels={GSM, Aqua, Tab, Fin, Strat},
            xlabel={},
            ylabel style = {font=\small},
        yticklabel style = {font=\boldmath \tiny,xshift=0.15ex},
        xticklabel style ={font=\small,yshift=0.1ex},
            ylabel={LLM Calls (in $10^4$)},
            enlarge x limits=0.15,
            ymin=10,
            ymax=40000,
            legend style ={font=\tiny,yshift=0.5ex},
            area legend,
            nodes near coords style={font=\tiny,align=center,text width=2em},
            legend entries={LENS, EXPLORA, CASE},
            legend cell align={left},
            legend pos=north east,
            legend style={/tikz/every even column/.append style={column sep=0.5cm}},
        ]
        \addplot+[
            ybar,
            plotColor3*,
            nodes near coords=\pgfmathsetmacro{\mystring}{{\lens}[\coordindex]}\textbf{\mystring},
            nodes near coords align={vertical},
            draw=black,
            postaction={
                    pattern=north east lines
                },
        ] plot coordinates {
                (1,24176)
                (2,23111)
                (3,30543)
                (4,24004)
                (5,23347)
            };

        \addplot+[
            ybar,
            plotColor6*,
            draw=black,
            nodes near coords=\pgfmathsetmacro{\mystring}{{\explora}[\coordindex]}\textbf{\mystring},
    nodes near coords align={vertical},
            postaction={
                    pattern=north west lines
                },
        ] plot coordinates {
                (1,3619)
                (2,2554)
                (3,9986)
                (4,3447)
                (5,2790 )
            };

        \addplot+[
            ybar,
            plotColor1*,
            draw=black,
            nodes near coords=\pgfmathsetmacro{\mystring}{{\case}[\coordindex]}\textbf{\mystring},
    nodes near coords align={vertical},
            postaction={
                    pattern=north west lines
                },
        ] plot coordinates {
                (1,480)
                (2,4360)
                (3,1420)
                (4,1880)
                (5,3020)
            };

    \end{axis}

\end{tikzpicture}
\caption{LLM calls LENS, \\EXPLORA vs \icmlmodel{}}
\end{subfigure}
\hspace{1mm}
\begin{subfigure}{0.32\linewidth}
\begin{tikzpicture}
\edef\lens{"","","","",""}
\edef\explora{"","","","",""}
\edef\case{"","","","",""}

    \begin{axis}[
            ybar=1.3pt,
            width=1\textwidth,
            bar width=0.25,
            height=5cm,
            width=5.5cm,
            every axis plot/.append style={fill},
            grid=major,
            xtick={1, 2, 3, 4, 5},
            xticklabels={GSM, Aqua, Tab, Fin, Strat},
            xlabel={},
            ylabel style = {font=\small},
        yticklabel style = {font=\boldmath \tiny,xshift=0.5ex},
        xticklabel style ={font=\small,yshift=0.5ex},
            ylabel={Time (in \textbf{hours})},
            enlarge x limits=0.15,
            ymin=0,
            ymax=62,
            legend style ={font=\tiny,yshift=0.5ex},
            area legend,
            nodes near coords style={font=\tiny,align=center,text width=2em},
            legend entries={LENS, EXPLORA, CASE},
            legend cell align={left},
            legend pos=north east,
            legend style={/tikz/every even column/.append style={column sep=0.5cm}},
        ]
        \addplot+[
            ybar,
            plotColor3*,
            nodes near coords=\pgfmathsetmacro{\mystring}{{\lens}[\coordindex]}\textbf{\mystring},
            nodes near coords align={vertical},
            draw=black,
            postaction={
                    pattern=north east lines
                },
        ] plot coordinates {
                (1,40.29)
                (2,38.51)
                (3,50.90)
                (4,40.00)
                (5,38.91)
            };

        \addplot+[
            ybar,
            plotColor6*,
            draw=black,
            nodes near coords=\pgfmathsetmacro{\mystring}{{\explora}[\coordindex]}\textbf{\mystring},
    nodes near coords align={vertical},
            postaction={
                    pattern=north west lines
                },
        ] plot coordinates {
                (1,6.03)
                (2,4.25)
                (3,16.64)
                (4,5.74)
                (5,4.65)
            };

        \addplot+[
            ybar,
            plotColor1*,
            draw=black,
            nodes near coords=\pgfmathsetmacro{\mystring}{{\case}[\coordindex]}\textbf{\mystring},
    nodes near coords align={vertical},
            postaction={
                    pattern=north west lines
                },
        ] plot coordinates {
                (1,0.8)
                (2,7.26)
                (3,2.36)
                (4,3.13)
                (5,5.03)
            };

    \end{axis}

\end{tikzpicture}
\caption{Runtime LENS, \\EXPLORA vs \icmlmodel{}}
\end{subfigure}

\caption{Sample efficiency of \icmlmodel{} compared to LENS and EXPLORA.}
\label{fig:transfer_calls_time}
\end{figure*}

\noindent  \textbf{Baselines:} 
  We compare against instance-level exemplar selection methods, such as MMR \cite{ye-etal-2023-complementary} and KNN \cite{rubin-etal-2022-learning}, which use diversity and similarity-based measures to select exemplars for each test example. For fair comparison, we set the number of exemplars to $5$ and configure MMR with $\lambda=0.5$ to balance similarity and diversity. We also evaluate against coreset selection methods like Graphcut and Facility Location \cite{iyer2013submodular}. Finally, we compare with LENS \cite{li2023finding} and EXPLORA \cite{purohit2024explora},  state-of-the-art task-level exemplar selection approaches.

\noindent  \textbf{\icmlmodel{} Hybrid Variants:} 
  We also propose hybrid variants of \icmlmodel{}, where we select instance-level exemplars subset from the top-$m$ subsets identified by \icmlmodel{} using KNN or MMR, thereby reducing the search space. Our hybrid approach scores entire subsets by aggregating the similarity scores of each exemplar within the subset to the test instance, thereby preserving the interactions between exemplars. 

\begin{table*}[!t]
    \footnotesize
    \small

    \centering
    \caption{Results across datasets (we use 5-shot for all methods). Percentage improvements are reported over LENS \cite{li2023finding}. $\dagger$ indicates statistical significance using t-test over LENS at 0.05 level and $\ddagger$  at 0.01 level.}
    \resizebox{\textwidth}{!}{%
    \begin{tabular}{llllll}

    \toprule
     \textbf{Method}& \multicolumn{1}{l}{\textbf{GSM8K}}& \multicolumn{1}{l}{\textbf{AquaRat}} & \multicolumn{1}{l}{\textbf{TabMWP}} & \multicolumn{1}{l}{\textbf{FinQA}} &
     \multicolumn{1}{l}{\textbf{StrategyQA}} 

     \\

    \midrule

      & &  \textbf{GPT-3.5-turbo}&  & & \\
    
       \colorg \textbf{Instance level} & \colorg & \colorg & \colorg & \colorg & \colorg \\
    KNN (S-BERT)  \cite{rubin-etal-2022-learning}              &53.07    &52.75    &77.95   &52.65  & 81.83    \\
    MMR  \cite{ye-etal-2023-complementary}            &54.36    &51.18    &77.32   &49.87 & 82.86     \\
    KNN+SC \cite{wang2022self}                        &80.21    &62.59    &83.08   &54.49   & 83.88   \\
    MMR+SC \cite{wang2022self}                        &78.01    &59.45    &81.36   &50.74 & 83.88     \\
    PromptPG \cite{lu2023dynamic}                     & -       & -       &68.23   &53.56 & -     \\

    \colorg \textbf{Task level} & \colorg & \colorg & \colorg & \colorg & \colorg \\
    
    Zero-Shot COT \cite{kojima2023large}              &67.02    &38.15    &57.10   &47.51 & 59.75      \\
    Manual Few-Shot COT \cite{wei2023chainofthought}  &73.46    &44.88    &71.22   &52.22 & 73.06     \\
    Random                                            &67.79    &49.80    &55.89   &53.70   & 81.02    \\
    PS+ \cite{wang-etal-2023-plan}                    &59.30    &46.00    & -      & -     & -    \\
    GraphCut \cite{iyer2013submodular}                &66.19    &47.24    &60.45   &52.31 & 80.00      \\ 
    FacilityLocation \cite{iyer2013submodular}        &68.61    &48.43    &67.66   &36.79 & 81.63      \\ 
    Active-prompt \cite{diao-etal-2024-active} & 71.20 & 51.57 & - & - & 74.49 \\
        EXPLORA \cite{purohit2024explora} & 77.86 & 53.54 & 83.07 & 59.46 & 85.71 \\
    LENS \cite{li2023finding}                         &69.37    &48.82    &77.27   &54.75 & 79.79     \\ 
    

     \colorg \textbf{Our Approach} & \colorg & \colorg & \colorg & \colorg & \colorg \\
    \textbf{\icmlmodel{}}                 &\colorit 79.91\up{15.19} $\ddagger$  &\colorit 54.72\up{12.09} &\colorit 83.42\up{7.96}$\ddagger$  & \colorit 59.72\up{9.08}$\dagger$  &\colorit 84.49 \up{5.89}$\dagger$
    \\
         \colorg \textbf{Hybrid Variants (Ours)} & \colorg & \colorg & \colorg & \colorg & \colorg \\
    \textbf{\icmlmodel{}+\knn+\selfcon{}}      &\textbf{87.49}\up{26.12}$\ddagger$    & \textbf{64.17}\up{31.44}$\ddagger$  & \textbf{86.23}\up{11.60}$\ddagger$   & \textbf{64.25} \up{17.35}$\ddagger$ & \textbf{85.92}\up{7.68}$\ddagger$    \\

    \textbf{\icmlmodel{}+\mmr+\selfcon{}}      & 85.60 \up{23.40}$\ddagger$    & 62.60\up{28.23}$\ddagger$  & 85.91\up{11.18}$\ddagger$   & 63.47\up{15.93}$\ddagger$  & 84.69\up{6.14}$\ddagger$  \\
\hline

      & &  \textbf{GPT-4o-mini}&  & & \\ \hline

    LENS \cite{li2023finding} &76.19 &64.56 &86.34 & 69.31 & 92.85    \\
   \textbf{\icmlmodel{}} &  \textbf{91.13}  & \textbf{73.23}   & \textbf{89.73} & \textbf{72.89} & \textbf{95.92 }   \\

     \bottomrule
    \end{tabular}
    } 

    \label{tab:main_result_icml}

\end{table*}


\subsection{Performance of \icmlmodel{} Compared to Existing Gap-Index-Based Approaches}
To address \textbf{RQ1}, we conduct synthetic experiments following the setup in Section \ref{sec:experiments_sec_1}. We evaluate metrics such as average runtime, the average number of comparisons for gap index computation, \color{black} for multi-armed bandit (MAB) approaches including LinGapE, LinGIFA, and \icmlmodel{}. The results for $K=20$, $m=3$, and $N=3$ are shown in Figure \ref{fig:comparison_time_20}. Other synthetic experiments are presented in Section \ref{appendix:synthetic}. In Figure \ref{fig:comparison_time_20}(a), we observe that \icmlmodel{} significantly reduces the number of comparisons required for gap index computations compared to state-of-the-art gap-index-based MAB approaches like LinGapE, LinGIFA. This improvement is largely due to the principled challenger arm sampling strategy, pruning the space of possible challenger arms ($N_t$), resulting in efficient gap index computations. The efficiency gains stem from the fact that $|N_t| < |U_t^c|$, where existing gap-index frameworks use the entire $U_t^c$ to select challenger arms. From Figure \ref{fig:comparison_time_20}(b), we also observe that runtime of \icmlmodel{} is lower when compared to LinGapE (about \textbf{5.6x}) and LinGIFA (about \textbf{12x}) due to lower number of arm comparisons and gap-index computations.  In Figures \ref{fig:comparison_time_20}(c) and \ref{fig:comparison_time_20}(d), we analyze the gap index ($B_t(s_t,b_t)$) and simple regret across rounds (averaged across simulations) and observe that they approach 0 as the number of rounds increases. This demonstrates that, \icmlmodel{} samples good arms with our shortlist of $N_t$ serving as a good approximation of challenger arms. \icmlmodel{} converges with much lower gap index computations and has lower runtime compared to existing state-of-the-art gap-index MAB algorithms.

Since, EXPLORA uses an exploration based setting for selecting  ICL demonstrations, we compare number of LLM calls  per-iteration as shown in Figure \ref{fig:transfer_calls_time}a. We observe that \icmlmodel{} requires \textbf{8 $\times$} less calls per-iteration on average per iteration, proving to be extremely sample efficient. We also compare the total number of LLM calls made by \icmlmodel{}, EXPLORA and LENS (shown in Figure \ref{fig:transfer_calls_time}(b)) for the application of exemplar selection for ICL. We observe that \icmlmodel{} reduces LLM calls significantly compared to LENS (about \textbf{6x to 10.5x}). \icmlmodel{} is also sample efficient when compared to EXPLORA requiring upto \textbf{7x} less LLM calls (reduces number of LLM calls from 9986 when using EXPLORA for TabMWP to 1420 in \icmlmodel{} \& 3619 to 480 for GSM8K ) and also reduces the exemplar selection time by \textbf{7x} (shown in Figure \ref{fig:transfer_calls_time}(c)). We observe that the total number of LLM calls for \icmlmodel{} is slightly higher than EXPLORA on \aqua{} benchmark. This is primarily because EXPLORA is heuristic and stops after 10 iterations, while \icmlmodel{} runs till convergence criteria is met. However, as mentioned earlier, per-iteration \icmlmodel{} requires \textbf{8x} fewer calls than EXPLORA rendering it more sample efficient.
This efficiency gains are due to extensive LLM calls by LENS for all training samples. EXPLORA though more efficient than LENS, employs a heuristic approach for reward sampling/arm pulls (LLM calls with exemplar subsets) which results in exploration of less significant exemplar subsets (arms) and is less sample efficient. In contrast, \icmlmodel{} employs a novel challenger set sampling mechanism dramatically reduces the number of subsets (arms) that need to be explored and evaluated.

\subsection{Performance Comparison on Exemplar Selection}

To address \textbf{RQ II}, we compare \icmlmodel{} and its variants against state-of-the-art exemplar selection methods. Table \ref{tab:main_result_icml} shows that \icmlmodel{} consistently outperforms random, as well as Few-Shot COT~\cite{wei2023chainofthought} methods, which rely on random or hand-picked samples without accounting for the interactions between exemplars and task-level performance. Furthermore, classical coreset selection methods like Graph Cut and Facility Location, perform worse or on par with random selection as they were not designed for the ICL paradigm.
We also observe that \icmlmodel{} outperforms dynamic selection methods like KNN, PromptPG, and MMR. We also report the performance of \icmlmodel{} on open-source models like Mistral-7b and Llama2-7b in Section \ref{sec:small_llms}.
Beyond the efficiency gained during inference, task-level exemplars demonstrate greater robustness (see Section \ref{sec:robustness}) compared to dynamic methods. The independent selection of exemplars in dynamic methods may result in negative interactions or skill redundancy, where lexically different exemplars may represent similar skills. To further support the claim that \icmlmodel{} selects more representative task-level exemplars, we conduct a \textit{qualitative analysis} comparing exemplars chosen by LENS and \icmlmodel{} (see Section \ref{sec:exemplar_qualitative}). We find that \icmlmodel{} consistently selects exemplars with diverse skills required for solving tasks similar to EXPLORA, while being significantly efficient, whereas LENS selects exemplars with redundant skills. Hence, we observe that \icmlmodel{} is \textit{competitive} with EXPLORA in terms of task performance while being significantly \textbf{sample-efficient} (upto \textbf{7x}) which is the primary goal of our work. \icmlmodel{} can be viewed as a more structured and sample-efficient variant under the linearity assumption. When this assumption is reasonable, CASE can achieve better performance with fewer LLM calls. However, EXPLORA offers greater modeling flexibility and does not rely on the linear bandit assumption, which can make it more robust in scenarios where the reward is non-linear.
\label{sec:transfer}
For \icmlmodel{}, we evaluate the performance of gpt-3.5-turbo by \textbf{re-using exemplars} selected by smaller models, such as Llama2-7b (see Section \ref{sec:reuse}, Figure \ref{fig:reuse}). In Table \ref{tab:main_result_icml} we show the results of exemplar reuse from Mistral-7b.
We observe that exemplars selected by \icmlmodel{} using smaller LLMs transfer well to larger LLMs, promoting exemplar reuse and efficiency. 

\begin{table}[!b]
\small
    \caption{Ablation studies: one-time sampling, w/o exploration vs proposed exploration (\icmlmodel{}).}
    \centering
    \begin{tabular}{lccccc}
    \toprule

\textbf{Datasets} & \textbf{GSM} & \textbf{Aqua} & \textbf{Tab} & \textbf{Fin} & \textbf{Strat}\\

    \midrule

    One-time sampling &76.72   &50.39   &  81.23 &  54.14 & 80.20\\

    \icmlmodel{} (-exploration)  & 76.57 &47.64 & 77.17 & 45.95 & 80.00  \\
    
    \textbf{\icmlmodel{} ( from Llama)} & \textbf{77.79}  & \textbf{56.30}  & \textbf{83.65}  & \textbf{57.72} & \textbf{82.24} \\

    \textbf{\icmlmodel{} (from Mistral)} & \textbf{79.91}  & \textbf{54.72}  & \textbf{83.42}  &  \textbf{59.72} & \textbf{84.49} \\
    
      \bottomrule
    \end{tabular}

    \label{tab:exhaustive_evaluation_icml}
\end{table}


\subsection{Ablation Studies}
\label{sec:ablation_icml}

 To answer \textbf{RQ3}, we conduct several ablation studies (shown in Table \ref{tab:exhaustive_evaluation_icml}), including one-time sampling of all exemplar subsets and a variant of \icmlmodel{} without exploration, to highlight the need for an exploration-based MAB approach. In one-time sampling approach, we sample each subset once, evaluate them on validation set, and select the subset with lowest validation loss. Inference results using the selected subset are presented in Table \ref{tab:exhaustive_evaluation_icml}. We observe that one-time sampling underperforms compared to \icmlmodel{} as it evaluates all arms only once and lacks sufficient information to confidently identify the best arms. This method tends to overfit the validation set and leads to suboptimal selection without incorporating exploration or exploitation mechanisms.

Furthermore, we conduct an ablation where we fit the linear model once on a set of $\cS$ subsets (as shown in Table  \ref{tab:exhaustive_evaluation_icml}) and select the subset with the highest mean for test set inference.  Unlike \icmlmodel{}, which models the top-$m$ subsets in each round, this ablation fits the linear model once for all subsets. Since, this ablation is devoid of exploration mechanism it does not result in confident estimation of top-m arms resulting in suboptimal performance.

\subsection{Proof of lemma 1}
\label{sec:sample_complexity_proof}
\begin{proof}
    To prove the above case, we first introduce the following property. We primarily follow the proof structure of GIFA framework \cite{reda2021top} with some modifications required for \icmlmodel{} due to the shortlist $N_t$ and our swapping rule to compute $U_t$. \\
    Let $\TOPM$ be the true set of top-$m$ arms and $(S_m^*)^c$ denote the true set remaining worst arms.
    
    \textbf{Property 1}: For $b_t \in U_t$ and $s_t \in N_t$
    it holds that $\EMPMU{b_t}{t}\ge\EMPMU{s_t}{t}$.
    Hence, it follows that $B_t(s_t,b_t) = \EMPGAP{s_t}{b_t}{t} + W_t(b_t,s_t) \le W_t(b_t,s_t)$ as $\EMPGAP{s_t}{b_t}{t}<0$
From property 1, we can establish that $B_t(s_t,b_t) \le W_t(b_t,s_t) $.
Hence, to show that \[B_t(s_t, b_t)  \leq -({\Delta(b_t)} \lor \Delta(s_t))+3W_t(b_t,s_t)\] we consider the following scenarios:
\paragraph{(i)} \textbf{$b_t \in \TOPM$ and $s_t \notin \TOPM$}: In that case, 
\[\Delta(b_t) = \rho(b_t) - \rho(m+1) ; \Delta(s_t) = \rho(m) - \rho(s_t)\] 

 As event $\cE$ holds,
 \[B_t(s_t,b_t) = -B_t(b_t,s_t)+2W_t(b_t,s_t) \leq \Delta(s_t,b_t)+2W_t(b_t,s_t)\]
 
 As $s_t \notin \TOPM$, 
 \[\rho(s_t) \leq \rho(m+1)\] \[ \Delta(s_t,b_t) \leq  \rho(m+1) - \rho(b_t) = -{\Delta(b_t)}\] 
 
 But as $b_t \in \TOPM$, it also holds that $\rho(b_t) \geq \rho(m)$, and $\Delta(s_t,b_t) \leq  \rho(s_t) - \rho(m) = -{\Delta(s_t)}$.
 \\
 
 Hence $B_t(s_t, b_t) \leq -({\Delta(b_t)} \lor {\Delta(s_t)})+2W_t(b_t,c_t) \leq -(\Delta(b_t) \lor {\Delta(s_t)})+3W_t(b_t,c_t)$.

\paragraph{(ii)} \textbf{ $b_t \notin \TOPM$ and $s_t \in \TOPM$ }:
\[ \Delta(s_t) = \rho(s_t) - \rho(m+1) ; \Delta(b_t) = \rho(m) - \rho(b_t)\]  

By Property 1,
\[B_t(s_t,b_t) \le W_t(b_t,s_t) \le \hat\Delta_t(b_t,s_t) + W_t(b_t,s_t)  = B_t(b_t,s_t)\] as $\hat\rho_t(b_t) \ge \hat\rho_t(s_t)$. Further, as $\cE$ holds, \[B_t(b_t,s_t) = -B_t(s_t,b_t) +  2W_t(b_t,s_t)  \le \Delta(b_t,s_t)+  2W_t(b_t,s_t)\]

As $b_t \notin \TOPM$, $\rho(b_t) \le \rho(m+1)$
and hence $\Delta(b_t,s_t) \le \rho(m+1)-\rho(s_t) = -\Delta(s_t)$
As $s_t \in \TOPM$, $\rho(s_t) \ge \rho(m)$
and hence $\Delta(b_t,s_t) \le \rho(b_t) - \rho(m) = -\Delta(b_t)$.
\\

Hence $B_t(s_t, b_t) \leq -({\Delta(b_t)} \lor {\Delta(s_t)})+2W_t(b_t,c_t) \leq -(\Delta(b_t) \lor {\Delta(s_t)})+3W_t(b_t,c_t)$.

\paragraph{(iii)} \textbf{$b_t \notin \TOPM$ and $s_t \notin \TOPM$}: 
We state that there exists a $b \in \TOPM$ that belongs to $N_t$.  At any time t,
    \[        M_t \leftarrow s'\sim_{m'} (U_t \cup N_{t-1})^c   \]
       \[ N_t \leftarrow \mbox{top}_{m'}(M_t \cup N_{t-1}; \hat{\rho}_{(t-1)})\]
       Due to the above sampling approach adopted for $N_t$ which captures the next m' arms with the highest means, we posit that $N_t$ captures at least one arm in $\TOPM$.
Assuming the event $\cE$ holds and $b \in \TOPM$,
\[W_t(b_t,s_t) \ge B_t(s_t,b_t) \ge B_t(b,b_t)\]

As by the definition of $s_t$, which is one of the most ambiguous arms with \textbf{largest gap to $b_t$} $B_t(s_t,b_t) \ge B_t(b,b_t)$. Hence, $ B_t(s_t,b_t) \ge B_t(b,b_t)$. From this and event $\cE$ it follows that
\[B_t(s_t,b_t) \ge B_t(b,b_t) \ge \rho(b)- \rho(b_t) \ge \rho(m)-\rho(b_t)\].
Hence $ W_t(b_t,s_t) \ge B_t(s_t,b_t) \ge \Delta(b_t)$. Using event $\cE$,

$B_t(s_t,b_t) \le \Delta(s_t,b_t) + 2W_t(b_t,s_t) = (\rho(s_t)-\rho(m))+(\rho(m)-\rho(b_t)) + 2 W_t(b_t,s_t)$

From above Eq and since $B_t(s_t,b_t) \ge \Delta(b_t)$, 

$B_t(s_t,b_t) \le -\Delta(s_t) + \Delta(b_t) + 2 W_t(b_t,s_t) \\ \le -\Delta(s_t) + 3 W_t(b_t,s_t)$

Also from Property 1 and $W_t(b_t,s_t) \ge \Delta(b_t)$, it holds that

$B_t(s_t,b_t) \le W_t(b_t,s_t) = - W_t(b_t,s_t) + 2W_t(b_t,s_t) \le -\Delta(b_t) +2 W_t(b_t,s_t) \le -\Delta(b_t) + 3W_t(b_t,s_t) $\\

Hence $B_t(s_t, b_t) \leq -(\Delta(b_t) \lor {\Delta(s_t)})+3W_t(b_t,c_t)$.

\paragraph{(iv)} \textbf{$b_t \in \TOPM$ and $s_t \in \TOPM$}:
Then there exists a $s \notin S_m^*$ and $s \in U_t$
In that case, 
\[\Delta(b_t) = \rho(b_t) - \rho(m+1) ; \Delta(s_t) = \rho(s_t) - \rho(m+1)\] 
 
 Also by definition of $b_t$ and $s_t$, it holds that $B_t(s_t,b_t) = \max_{i\in U_t} \max_{j\in N_t} \left[ B_t(j,i) \right] $
 Since there exists $s \in U_t$ and $s_t \in N_t$,
 
 $B_t(s_t,b_t) = \max_{i\in U_t} \max_{j\in N_t} \left[ B_t(j,i) \right] \ge \max_{j\in N_t}  B_t(j,s) \ge B_t(s_t,s) \ge \rho(s_t)-\rho(s) \ge \rho(s_t)-\rho(m+1)$

 As $\rho(s_t)-\rho(m+1) = \Delta(s_t)$,
 $B_t(s_t,b_t) \ge \Delta(s_t)$
 By property 1, $B_t(s_t,b_t) \le W_t(b_t,s_t)$.
 Hence, \[\Delta(s_t) \le B_t(s_t,b_t) \le W_t(b_t,s_t)\]

 On event $\cE$ it follows that
 $B_t(s_t,b_t) \le \rho(s_t)-\rho(b_t) + 2 W_t(b_t,s_t)$ as $(B(s_t,b_t) \le W_t(b_t,s_t)$
 Then $\rho(s_t)-\rho(b_t)$ can be expressed as $\rho(s_t) - \rho(m+1) + \rho (m+1) -\rho(b_t)$. hence,
 
 $B_t(s_t,b_t) \le \rho(s_t) - \rho(m+1) + \rho (m+1) -\rho(b_t + 2W_t(b_t,s_t) \le \Delta(s_t) - \Delta(b_t) + 2W_t(b_t,s_t)$
 
 We already know that $B_t(s_t,b_t) \ge \Delta(s_t)$ resulting in,
 
$(a)  B_t(s_t,b_t) \le - \Delta(b_t) + 3W_t(b_t,s_t)$

 Now to prove $B_t(s_t,b_t) \le - \Delta(s_t) + 3W_t(b_t,s_t)$, we rely on property 1,
 \[B(s_t,b_t) \le W_t(b_t,s_t) \le -W_t(b_t,s_t) + 2 W_t(b_t,s_t)\]
 As $W_t(b_t,s_t) \ge \Delta(s_t)$, $-W_t(b_t,s_t) \le -\Delta(s_t)$.
 
 Therefore,

 $(b) B(s_t,b_t) \le W_t(b_t,s_t) \le -W_t(b_t,s_t) + 2 W_t(b_t,s_t) \le - \Delta(s_t) + W_t(b_t,s_t) \le -\Delta(s_t) + 3 W_t(b_t,s_t)$\\

 From (a) and (b)  $B_t(s_t, b_t) \leq -(\Delta(b_t) \lor {\Delta(s_t)})+3W_t(b_t,c_t)$.
\end{proof}

\subsection{Proof Structure for Theorem 1}
\begin{proof}
    Combining Lemma 4 with stopping rule $B_t(s_t,b_t) \le \epsilon$ following Lemma 8 in \cite{reda2021top} directly yields 
    \[  \NA{a_t}{t} \leq 4\sigma^2 C_{\delta,t}^2\max \left( \varepsilon, \frac{\varepsilon+\GAP{a_{t}}}{3} \right)^{-2}\]
where $\NA{a_t}{t}$ is the number of times arms $a$ is sampled.This is equivalent  to the sample complexity term $\HA{\cA}$ in Theorem 1. Hence, maximum number of samplings on event $\cE$ is upper-bound by $\inf_{u \in \bR^{*+}} \{u > 1+\HA{\text{LinGIFA}}C_{\delta,u}^2\}$, where, \\$\HA{\text{LinGIFA}} \triangleq 4\sigma^2\sum_{a \in \ARMS} \max \left( \varepsilon, \frac{\varepsilon+\GAP{a}}{3} \right)^{-2}$.

\end{proof}

\begin{table}[!b]
    \small
    \centering
        \caption{Comparison of robustness of \icmlmodel{} to other approaches. We report standard deviation (lower is better) with scores from different splits of the evaluation set.}
    \begin{tabular}{lccccc}
    \toprule

\textbf{Datasets} & \textbf{GSM8K} & \textbf{AquaRat} & \textbf{TabMWP} & \textbf{FinQA} & \textbf{StrategyQA}\\

    
    \midrule

    Zero-Shot COT    & $\pm$5.18   & $\pm$7.08     &  $\pm$1.84 & $\pm$4.50 & $\pm$4.19     \\
    Few-Shot COT  & $\pm$4.48  &  $\pm$12.03 & $\pm$1.66  &  $\pm$4.76 & $\pm$5.67   \\
    KNN   & $\pm$3.76   & $\pm$5.49  &  $\pm$1.27 &  $\pm$4.17  & $\pm$4.85 \\
    MMR    & $\pm$4.00  & $\pm$10.53  & $\pm$1.68  &  $\pm$6.10 &  $\pm$5.70  \\
    Graph Cut & $\pm$6.38& $\pm$8.18  & $\pm$2.03  &  $\pm$5.29 & $\pm$7.62 \\
    Facility Location & $\pm$4.23  & $\pm$6.71  & $\pm$1.74  &  $\pm$4.94 & $\pm$5.93 \\
    LENS & $\pm$5.04  & $\pm$6.67  & $\pm$1.59  &  $\pm$5.81 & $\pm$3.98 \\
    \textbf{\icmlmodel{}} & $\pm$\textbf{3.47}  & $\pm$6.86  & $\pm$\textbf{0.88}  &  $\pm$\textbf{3.72} &$\pm$\textbf{2.91} \\
    
      \bottomrule
    \end{tabular}

    \label{tab:robustness_icml}
\end{table}

\subsection{Results using Alternate Open Source LLMs}
\label{sec:small_llms}
We also report the performance of exemplars from  \icmlmodel{} on open-source models like Mistral-7b and LLama2-7b. The results are shown in Table \ref{tab:main_result_small_models_icml}. We observe that the absolute  performance across baselines and \icmlmodel{} is lower for smaller LLMs like Llama2 and Mistral-7b when compared to gpt-3.5-turbo or gpt-4o-mini. We observe that this is due to the scale of the Language models as Mistral and LlAMA2 models have 7 billion parameters while gpt-3.5-turbo is of much larger scale and the emergent capabilities like ICL, reasoning capabilities are more pronounced in large scale models \cite{wei2022emergent}.

However, we still observe that \icmlmodel{} leads to reasonable performance gains over other static exemplar selection methods across the smaller open-source LLMs. We also observe that \icmlmodel{} is competitive with instance-level/dynamic exemplar selection methods.

Our main experiments are carried out in an exemplar reuse setup where exemplar selection is done using small open source LLMs and transferred to larger LLMs. This is done to reduce the LLM inference cost during exemplar selection. This setup also leverages the reasoning and emergent capabilities of large scale LLMs. This philosophy is inspired from the work $\mu$P \cite{yang2022tensor} where the language model hyperparameters are tuned using smaller LM and transferred to a larger LM for the task under consideration.

\begin{table*}[hbt!]
    \centering
    \footnotesize
        \caption{Results across datasets on \mistral{} and \llamaseven{} (5-shot exemplars).}
    \begin{tabular}{lccccc}
    \toprule
    
     \textbf{Method}& \multicolumn{1}{c}{\textbf{GSM8K}}& \multicolumn{1}{c}{\textbf{AquaRat}} & \multicolumn{1}{c}{\textbf{TabMWP}} & \multicolumn{1}{c}{\textbf{FinQA}} & \multicolumn{1}{c}{\textbf{StrategyQA}} \\

    
    
    \midrule
        \colorg & \colorg & \colorg \textbf{Mistral-7B} & \colorg & \colorg & \colorg \\\\
       \colorg \textbf{Instance-level} & \colorg & \colorg & \colorg & \colorg & \colorg \\
    KNN  \cite{rubin-etal-2022-learning}             &  28.00  & 23.16& 45.3& 9.06 &78.27    \\
    MMR  \cite{ye-etal-2023-complementary}           & 28.97& 18.11 & 47.61 &10.11 & 79.95    \\

    \colorg \textbf{Task-level} & \colorg& \colorg& \colorg& \colorg & \colorg\\
    Zero-shot-COT \cite{kojima2023large} & 7.42 & 18.89 &38.96  & 1.74 & 35.37 \\
        Manual Few-shot COT & 22.36 & 14.90 & 41.93& 3.22 & 62.55\\

    LENS \cite{li2023finding}   & 26.08 & 14.17                         &41.82   & 5.14 &   76.12     \\

    \colorg \textbf{Our Approach} & \colorg& \colorg& \colorg& \colorg & \colorg\\
    \icmlmodel{}                                        &  \textbf{32.6} &  21.2   &  \textbf{45.55} & \textbf{11.24}  &  77.75  \\

\midrule

        \colorg & \colorg & \colorg \textbf{Llama2-7B} & \colorg & \colorg & \colorg \\\\
       \colorg \textbf{Instance-level} & \colorg & \colorg & \colorg & \colorg & \colorg  \\
    KNN  \cite{rubin-etal-2022-learning}             & 22.51 & 23.62 & 43.02 & 10.37   & 76.35   \\
    MMR  \cite{ye-etal-2023-complementary}           & 21.60   & 21.65  & 41.66 & 12.20 & 76.32  \\

    \colorg \textbf{Task-level} & \colorg& \colorg& \colorg& \colorg & \colorg\\
  Zero-shot-COT \cite{kojima2023large} & 6.14 & 6.29 & 12.64 & 1.67 &53.27\\
          Manual Few-shot COT  & 19.26 & 20.47& 23.62& 2.87  & 64.29 \\
    LENS \cite{li2023finding}                        &17.06  &19.29    &33.20   &6.62 & 73.06        \\

    \colorg \textbf{Our Approach} & \colorg& \colorg& \colorg& \colorg & \colorg \\
    \icmlmodel{}                                        & 21.91 & \textbf{24.02}   &    \textbf{44.69} &   9.59 &  \textbf{77.55}  \\

     \bottomrule
    \end{tabular}

    \label{tab:main_result_small_models_icml}
\end{table*}


\subsection{ Robustness of exemplars selected by \icmlmodel{}}
\label{sec:robustness_icml}
We compare the robustness of \icmlmodel{} to other exemplar selection methods. We measure standard deviation of performance across different subsets of the evaluation set through 10-fold cross validation, as shown in Table \ref{tab:robustness_icml}. We observe that in 3 out of 4 datasets, exemplars chosen by \icmlmodel{} has less variance in task performance when compared to other exemplar selection methods. Exemplars selected through instance-level approaches are not optimized for the task but rather on a per-test-example basis. Consequently, this leads to greater variance in final task performance. Hence, \icmlmodel{} helps select exemplars for the task which are more robust than other static methods or instance-level selection methods.

\subsection{Exemplar Reuse by \icmlmodel{}} 
\label{sec:reuse}
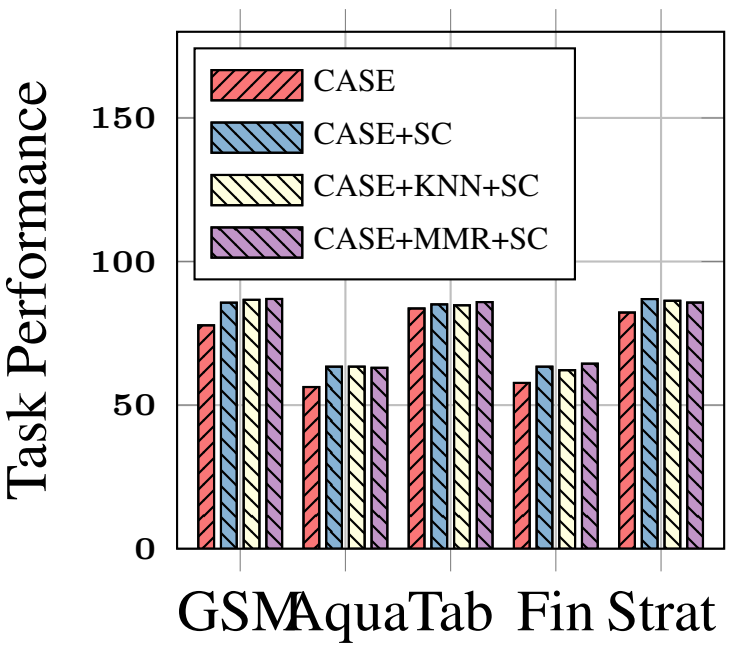
\begin{figure}[!b]
\centering
\begin{tikzpicture}
\edef\mylst{"77.79","56.30","83.65","57.72","82.24"}
\edef\case{"85.67","63.38","85.08","63.38","86.93"}
\edef\caseknn{"85.67","63.38","85.08","63.38","86.93"}
\edef\casemmr{"85.67","63.38","85.08","63.38","86.93"}

    \begin{axis}[
            ybar=1.3pt,
            width=1\textwidth,
            bar width=0.15,
            height=5cm,
            width=5.2cm,
            every axis plot/.append style={fill},
            grid=major,
            xtick={1, 2, 3, 4, 5},
            xticklabels={GSM, Aqua, Tab, Fin, Strat},
            ylabel style = {font=\small},
        yticklabel style = {font=\boldmath \tiny,xshift=0.05ex},
        xticklabel style ={font=\small,yshift=0.1ex},
            ylabel={Task Performance},
            enlarge x limits=0.15,
            ymin=0,
            ymax=180,
            area legend,
            legend style ={font=\tiny},
            legend entries={CASE, CASE+SC,CASE+KNN+SC,CASE+MMR+SC},
            legend cell align={left},
            legend pos = {north west},
            legend style={/tikz/every even column/.append style={column sep=0.5cm}},
        ]
        \addplot+[
            ybar,
            plotColor1*,
            nodes near coords align={vertical},
            draw=black,
            postaction={
                    pattern=north east lines
                },
        ] plot coordinates {
                (1,77.79)
                (2,56.30)
                (3,83.65)
                (4,57.72)
                (5,82.24)
            };
        \addplot+[
            ybar,
            plotColor2*,
            draw=black,
    nodes near coords align={vertical},
            postaction={
                    pattern=north west lines
                },
        ] plot coordinates {
                (1,85.67)
                (2,63.38)
                (3,85.08)
                (4,63.38)
                (5,86.93)
            };
 
        \addplot+[
            ybar,
            plotColor5*,
            draw=black,
    nodes near coords align={vertical},
            postaction={
                    pattern=north west lines
                },
        ] plot coordinates {
                (1,86.66)
                (2,63.39)
                (3,84.76)
                (4,62.16)
                (5,86.33)
            };

                    \addplot+[
            ybar,
            plotColor4*,
            draw=black,
    nodes near coords align={vertical},
            postaction={
                    pattern=north west lines
                },
        ] plot coordinates {
                (1,86.96)
                (2,62.99)
                (3,85.88)
                (4,64.43)
                (5,85.71)
            };
            
    \end{axis}

\end{tikzpicture}
\caption{Reuse, Llama2 to gpt-3.5-turbo.}
\label{fig:reuse}
\end{figure}

For \icmlmodel{}, we evaluate the performance of gpt-3.5-turbo using exemplars selected by smaller models, such as Llama2-7b and Mistral-7b. Figure \ref{fig:reuse} shows the exemplars selected from Llama2-7b using \icmlmodel{} reused for gpt-3.5-turbo. In Table \ref{tab:main_result_icml} we present the results of exemplar reuse from Mistral-7b for \icmlmodel{}.
We observe that exemplars selected by \icmlmodel{} using smaller LLMs perform well with larger LLMs, promoting both exemplar reuse and efficiency. 

\subsection{Exemplar Qualitative Analysis}
\label{sec:exemplar_qualitative_icml}
We provide a qualitative analysis of exemplars and compare the exemplars selected using \icmlmodel{} with exemplars selected using LENS \cite{li2023finding}, the recent state-of-the-art approach. The final set of exemplars chosen by LENS vs \icmlmodel{} for the \aqua{} dataset is shown in Table \ref{tab:exemplar_qualitative_aquarat_icml}. We observe that Question 4 and Question 5 in the set of exemplars chosen by LENS are redundant in that they are very similar problems that require similar reasoning steps and are also similar thematically. Both the questions are centered on the theme of work and time and are phrased in a  similar manner. Hence, they do not add any additional information to solve diverse problems the LLM may encounter during inference. However, we observe that the exemplars chosen by \icmlmodel{} are problems that require diverse reasoning capabilities and are also different thematically.

We also compare the exemplars chosen by \icmlmodel{} with LENS for the \fin{} dataset. We observe that the exemplars chosen by \icmlmodel{} comprises diverse set of problems. We also observe that \icmlmodel{} also contains exemplars that require composite numerical operations with multi-step reasoning rationales to arrive at the solutions, whereas LENS mostly has exemplars with single-step solutions.

The exemplars chosen by LENS compared to \icmlmodel{} for TabMWP are shown in Table \ref{tab:exemplar_qualitative_tabmwp_icml}. We observe that exemplar 1 and exemplar 3 chosen by LENS are redundant, as they represent the same reasoning concept of computing median for a list of numbers. However, we observe that \icmlmodel{} selects diverse exemplars, with each exemplar representing a different reasoning concept. We also demonstrate the exemplars for GSM8K and StrategyQA in Table \ref{tab:exemplar_qualitative_gsm8k_icml} and Table \ref{tab:exemplar_qualitative_strategyqa_icml} respectively.

\begin{figure*}[!t]
\small
\begin{subfigure}{0.32\linewidth}
\begin{tikzpicture}

    \begin{axis}[
        ybar=1.2pt,
            width=4cm,
            height=4.2cm,
            bar width=0.25,            
            bar shift=0pt,
            every axis plot/.append style={fill},
            grid=major,
            xticklabel style={rotate=45},
            xtick={1, 2, 3},
            xticklabels={\icmlmodel{}, LinGapE, LinGIFA},
            xlabel={},
            ylabel style = {font= \tiny},
        yticklabel style = {font= \tiny, xshift=0.5ex},
        xticklabel style ={font=\tiny , yshift=0.5ex},
            ylabel={Avg no. of comparisons (in $10^5$)},
            enlarge x limits=0.15,
            ymin=0,
            ymax=140000,
            legend style ={font=\small,yshift=0.5ex},
            area legend,
            nodes near coords style={font=\tiny,align=center,text width=2em},
            legend pos=north west,
            legend columns=-1,
            legend style={/tikz/every even column/.append style={column sep=0.5cm}},
        ]
        \addplot+[
            ybar,
            plotColor1*,
            draw=black,
            error bars/.cd,
                y dir=both,
                y explicit,
        ] plot coordinates {
                (1,2952.48) +- (0,239.78)
            };
            \addplot+[           ybar,
            plotColor2*,
            draw=black,
            postaction={
                    pattern=north east lines
                },
            error bars/.cd,
                y dir=both,
                y explicit,] plot coordinates {           (2,40558.04) +- (0,7816.46)};

                        \addplot+[
            ybar,
            plotColor4*,
            draw=black,
            postaction={
                    pattern=north east lines
                },
            error bars/.cd,
                y dir=both,
                y explicit,
        ] plot coordinates {
              (3,119502.11) +- (0,8400.49)
            };

    \end{axis}
\end{tikzpicture}
\caption{}
\end{subfigure}
\hspace{-4em}
\begin{subfigure}{0.33\linewidth}
\begin{tikzpicture}[every mark/.append style={mark size=1.2pt}]
    \begin{axis}[
        boxplot/draw direction = y,
            width=0.9\linewidth,
            height=4.3cm,
            ylabel style = {font= \tiny},
            ylabel={Avg runtime},
            xticklabel style={rotate=45},
            xtick = {1, 2, 3},
            yticklabel style = {font= \tiny, xshift=0.5ex},
        xticklabel style ={font=\tiny , yshift=0.2ex},
            ymajorgrids,
		xticklabels = {CASE, LinGapE, LinGIFA},
            area legend,
            legend cell align={left},
            legend style={
                    cells={align=left},
                },        ]

        \addplot+[
            boxplot={draw position=1},
        ] table[
                y=time_taken,
                col sep=comma,
            ] {Main_Matter/ICML2025/figures/K_7/CASE_time.csv};
        \addplot+[
            boxplot={draw position=2},
        ] table[
                y=time_taken,
                col sep=comma,
            ] {Main_Matter/ICML2025/figures/K_7/LinGapE.csv};
        \addplot+[
            boxplot={draw position=3},
        ] table[
                y=time_taken,
                col sep=comma,
            ] {Main_Matter/ICML2025/figures/K_7/LinGIFA.csv};

    \end{axis}
\end{tikzpicture}
\caption{}
\end{subfigure}
\hspace{-3em}
\begin{subfigure}{0.257\linewidth}
\begin{tikzpicture}
\begin{axis}[
    ylabel style = {font= \tiny},
    xlabel style = {font= \tiny},
    xlabel=Rounds,
    xticklabel style={font=\tiny},
    yticklabel style={font=\tiny},
    ylabel=Gap Index,
    height=4.3cm,
    legend style={
                    font= \tiny,
                },
    width=4cm,
    xmin=1, xmax=200,
    ymin=0, ymax=1]
    ytick={0,0.1,0.2,0.3}
    xtick={1,50,100,150,200,300...,500}
\addplot[smooth,mark=*,red] plot coordinates {
    (1,0.61)
    (50,0.20)
    (100,0.06)
        (150,0.03)
    (200,0.02)};
\addlegendentry{\icmlmodel{}}
\addplot[smooth,mark=*,blue] plot coordinates {
    (1,0.65)
    (50,0.24)
    (100,0.08)
    (150,0.05)
    (200,0.04)};
\addlegendentry{LinGapE}
\addplot[smooth,mark=square,purple] plot coordinates {
    (1,0.84)
    (50,0.22)
    (100,0.09)
    (150,0.04)
    (200,0.01)
};
\addlegendentry{LinGIFA}
\end{axis}
    \end{tikzpicture}
\caption{}
\end{subfigure}
\hspace{-1.5em}
\begin{subfigure}{0.25\linewidth}
\begin{tikzpicture}
\begin{axis}[
    ylabel style = {font= \tiny},
    xlabel style = {font= \tiny},
    xlabel=Rounds,
    xticklabel style={font=\tiny},
    yticklabel style={font=\tiny},
    ylabel=Simple Regret,
    height=4.3cm,
    legend style={
                    font= \tiny,
                },
    width=4cm,
    xmin=0, xmax=200,
    ymin=0, ymax=0.15],
    xtick={1,50,100,150,200,300...,500}
\addplot[smooth,mark=*,red] plot coordinates {
    (1,0.06)
    (50,0.04)
    (100,0.03)
    (150,0.02)
    (200,0.01)

    };
\addlegendentry{\icmlmodel{}}
\addplot[smooth,mark=*,blue] plot coordinates {
    (1,0.08)
        (50,0.04)
    (100,0.02)
        (150,0.02)
    (200,0.015)
    };
\addlegendentry{LinGapE}
\addplot[smooth,mark=square,purple] plot coordinates {
    (1,0.14)
        (50,0.03)
    (100,0.02)
        (150,0.02)
    (200,0.01)
};
\addlegendentry{LinGIFA}
\end{axis}
    \end{tikzpicture}
\caption{}
\end{subfigure}

\caption{Top-$m$ arm identification by \icmlmodel{}, LinGIFA and LinGapE for K=$7$, m=$3$, N=$3$. (a) Average number of comparisons across simulations (b) Average runtime (in seconds)  (c) Gap Index comparison and (d) Simple regret comparison for each round across simulations }
\label{fig:synthetic_K_7}
\end{figure*}
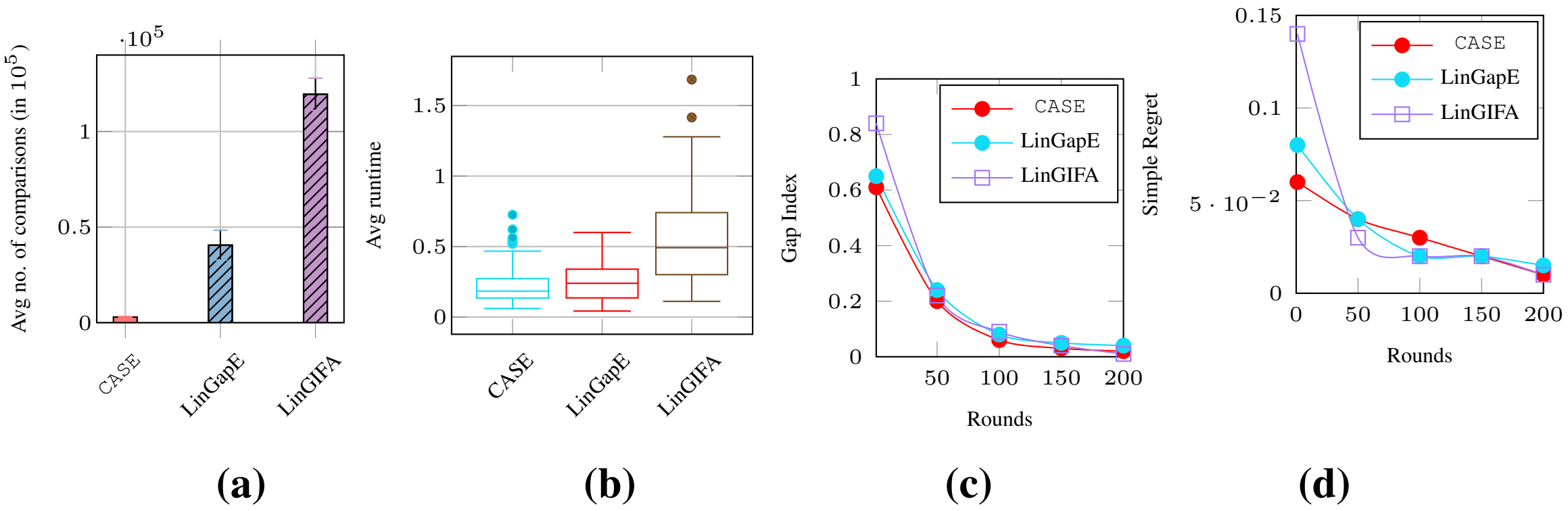

\begin{figure*}[!t]
\small
\begin{subfigure}{0.32\linewidth}
\begin{tikzpicture}

    \begin{axis}[
        ybar=1.2pt,
            width=4cm,
            height=4.2cm,
            bar width=0.25,
            bar shift=0pt,
            every axis plot/.append style={fill},
            xticklabel style={rotate=45},
            grid=major,
            xtick={1, 2, 3},
            xticklabels={\icmlmodel{}, LinGapE, LinGIFA},
            xlabel={},
            ylabel style = {font= \tiny},
        yticklabel style = {font= \tiny, xshift=0.5ex},
        xticklabel style ={font=\tiny , yshift=0.5ex},
            ylabel={Avg no. of comparisons (in $10^5$)},
            enlarge x limits=0.15,
            ymin=0,
            ymax=2500251,
            legend style ={font=\tiny,yshift=0.5ex},
            area legend,
            nodes near coords style={font=\tiny,align=center,text width=2em},
            legend pos=north west,
            legend columns=-1,
            legend style={/tikz/every even column/.append style={column sep=0.5cm}},
        ]
        \addplot+[
            ybar,
            plotColor1*,
            draw=black,
            error bars/.cd,
                y dir=both,
                y explicit,
        ] plot coordinates {
                (1,20366.84) +- (0,1725.50)
            };
            \addplot+[           ybar,
            plotColor2*,
            draw=black,
            postaction={
                    pattern=north east lines
                },
            error bars/.cd,
                y dir=both,
                y explicit,] plot coordinates {           (2,948206.10) +- (0,78979.82)};

                        \addplot+[
            ybar,
            plotColor4*,
            draw=black,
            postaction={
                    pattern=north east lines
                },
            error bars/.cd,
                y dir=both,
                y explicit,
        ] plot coordinates {
              (3,2180251.73) +- (0,218446.38)
            };

    \end{axis}
\end{tikzpicture}
\caption{}
\end{subfigure}
\hspace{-4.2em}
\begin{subfigure}{0.33\linewidth}
\begin{tikzpicture}[every mark/.append style={mark size=1.2pt}]
    \begin{axis}[
        boxplot/draw direction = y,
            width=0.9\linewidth,
            height=4.3cm,
            ylabel style = {font= \tiny},
            ylabel={Avg runtime},
            xticklabel style={rotate=45},
            xtick = {1, 2, 3},
            yticklabel style = {font= \small, xshift=0.5ex},
        xticklabel style ={font=\tiny , yshift=0.2ex},
            ymajorgrids,
		xticklabels = {CASE, LinGapE, LinGIFA},
            area legend,
            legend cell align={left},
            legend style={
                    cells={align=left},
                },        ]

        \addplot+[
            boxplot={draw position=1},
        ] table[
                y=time_taken,
                col sep=comma,
            ] {Main_Matter/ICML2025/figures/K_10/CASE.csv};
        \addplot+[
            boxplot={draw position=2},
        ] table[
                y=time_taken,
                col sep=comma,
            ] {Main_Matter/ICML2025/figures/K_10/LinGapE.csv};
        \addplot+[
            boxplot={draw position=3},
        ] table[
                y=time_taken,
                col sep=comma,
            ] {Main_Matter/ICML2025/figures/K_10/LinGIFA.csv};

    \end{axis}
\end{tikzpicture}
\caption{}
\end{subfigure}
\hspace{-3em}
\begin{subfigure}{0.257\linewidth}
\begin{tikzpicture}
\begin{axis}[
    ylabel style = {font= \tiny},
    xlabel style = {font= \tiny},
    xlabel=Rounds,
    xticklabel style={font=\tiny},
    yticklabel style={font=\tiny},
    ylabel=Gap Index,
    height=4.3cm,
    legend style={
                    font= \tiny,
                },
    width=4cm,
    xmin=1, xmax=600,
    ymin=0, ymax=1]
    ytick={0,0.1,0.2,0.3}
    xtick={1,50,100,150,200,300...,500}
\addplot[smooth,mark=*,red] plot coordinates {
    (1,0.57)
    (100,0.20)
    (200,0.12)
    (300,0.09)
    (400,0.06)
    (500,0.05)
    (600,0.03)};
\addlegendentry{\icmlmodel{}}
\addplot[smooth,mark=*,blue] plot coordinates {
    (1,0.65)
    (100,0.22)
    (200,0.12)
    (300,0.09)
    (400,0.06)
    (500,0.04)
     (600,0.03)};
\addlegendentry{LinGapE}
\addplot[smooth,mark=square,purple] plot coordinates {
    (1,0.69)
    (100,0.18)
    (200,0.15)
    (300,0.10)
    (400,0.08)
    (500,0.05)
    (600,0.04)};
\addlegendentry{LinGIFA}
\end{axis}
    \end{tikzpicture}
\caption{}
\end{subfigure}
\hspace{-1.5em}
\begin{subfigure}{0.24\linewidth}
\begin{tikzpicture}
\begin{axis}[
    ylabel style = {font= \tiny},
    xlabel style = {font= \tiny},
    xlabel=Rounds,
    xticklabel style={font=\tiny},
    yticklabel style={font=\tiny},
    ylabel=Simple Regret,
    height=4.3cm,
    legend style={
                    font= \tiny,
                },
    width=4cm,
    xmin=0, xmax=600,
    ymin=0, ymax=0.2],
    xtick={1,50,100,150,200,300...,500}
\addplot[smooth,mark=*,red] plot coordinates {
    (1,0.06)
    (100,0.03)
    (200,0.01)
    (300,0.01)
    (400,0.01)
    (500,0.008)
    (600,0.008)

    };
\addlegendentry{\icmlmodel{}}
\addplot[smooth,mark=*,blue] plot coordinates {
    (1,0.09)
    (100,0.05)
    (200,0.034)
    (300,0.035)
    (400,0.02)
    (500,0.012)
    (600,0.01)
    };
\addlegendentry{LinGapE}
\addplot[smooth,mark=square,purple] plot coordinates {
    (1,0.14)
    (100,0.03)
    (200,0.02)
    (300,0.02)
    (400,0.01)
    (500,0.01)
    (600,0.01)};
\addlegendentry{LinGIFA}
\end{axis}
    \end{tikzpicture}
\caption{}
\end{subfigure}
\caption{Top-$m$ arm identification by \icmlmodel{}, LinGIFA and LinGapE for K=$10$, m=$3$, N=$3$. (a) Average number of comparisons across simulations (b) Average runtime (in seconds)  (c) Gap Index comparison and (d) Simple regret comparison for each round across simulations }
\label{fig:synthetic_K_10}
\end{figure*}
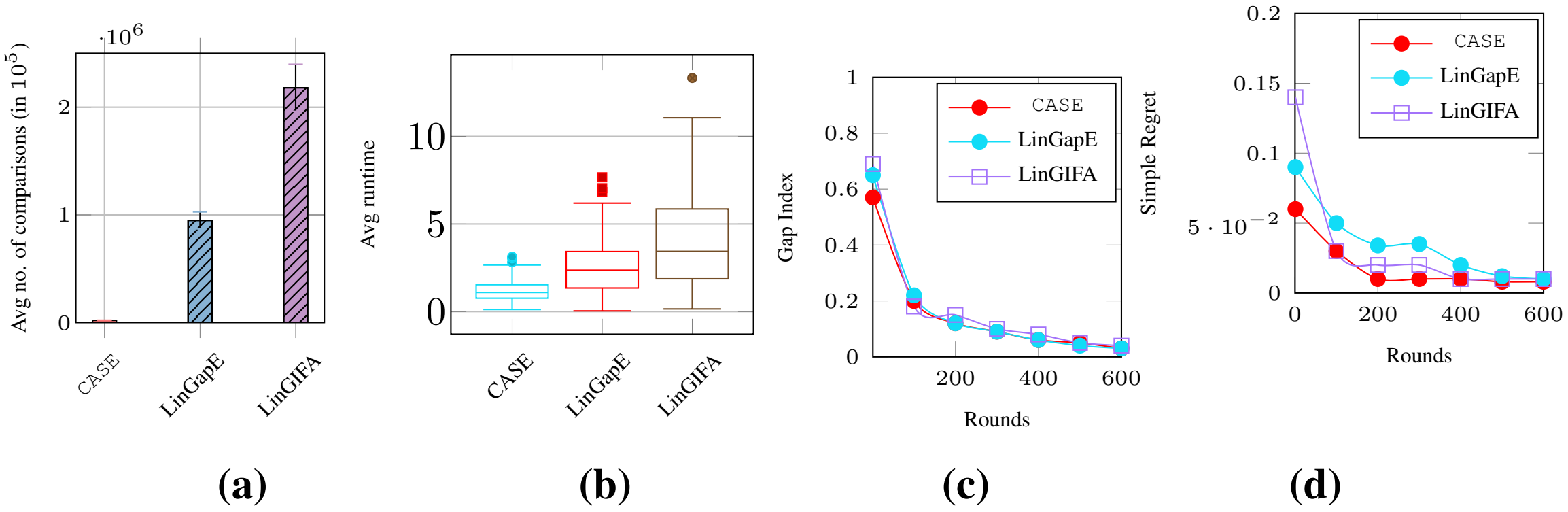

\subsection{Synthetic Experiments - Efficiency and Convergence Analysis}
\label{appendix:synthetic}
We further present the results for synthetic experiments for scenarios where $K=7,m=3,N=3$ and $K=10,m=3,N=3$ in Figures \ref{fig:synthetic_K_7} and \ref{fig:synthetic_K_10}. We observe that in both the cases, \icmlmodel{} \textbf{drastically reduces} the number of gap-index computations and comparison based operations (comparing arms). For instance,  for $K=10,m=3$ scenario, on average across 500 simulations \icmlmodel{} only requires 20366.84 comparisons, whereas LinGapE requires 948206.10 comparisons and LinGIFA requires 2180251.73 comparisons.  This is due to the shortlist of challenger arms $N_t$ maintained by the proposed approach \icmlmodel{}. We also observe that this results in significant reduction in time (approx. \textbf{6x} lower compared to LinGIFA and \textbf{2.5x} compared to LinGapE for $K=10$ case) due to low number of comparisons. We observe that the gap index and simple regret approaches 0 in a similar trend for all algorithms. This demonstrates that \icmlmodel{} converges with much lower gap index computations and has lower runtime compared to existing state-of-the-art gap index algorithms.



\begin{table*}
\caption{Qualitative analysis of exemplars for \textbf{\aqua{}} dataset selected by LENS vs \icmlmodel{}. Rationale is not completely shown for some questions to conserve space. However, in our experiments all exemplars include rationales.}
\begin{tabular}{lp{.85\textwidth}}
\toprule
    \textbf{Method} & \textbf{Exemplars} \\
\midrule
\small

LENS  & \textbf{Question}: A cat chases a rat 6 hrs after the rat runs. \dots \textbf{Options}: A)32, B)26, C)35, D)36, E)32
\textbf{Rationale:} Cat take 10 hrs and rat take 4 hrs...then distance is 90*4.so speed of rat is (90*4)/10 = 36kmph 
\textbf{Answer: D}
 \\\cline{2-2}
 & \textbf{Question:}  A business executive and his client are charging their dinner tab on the executive's expense account.The \dots?
 \textbf{Options}: ['A)69.55\$', 'B)50.63\$', 'C)60.95\$', 'D)52.15\$', 'E)53.15']  \textbf{Rationale}:  let x is the cost of the food
1.07x is the gross bill after including sales tax
1.15* 1.07x=75 \textbf{Answer}: C \\\cline{2-2}
 & \textbf{Question:}John and David were each given X dollars in advance for each day they were expected to perform at a community festival. John eventually,\dots? 
 \\ &\textbf{Options}: A)11Y, B)15Y, C)13Y, D)10Y, E)5Y \textbf{Rationale:} \dots  \textbf{Answer:} A\\\cline{2-2}
  & \textbf{Question:}A contractor undertakes to do a piece of work in 40 days. \dots \textbf{Options}: A)2, B)5, C)6, D)8, E)9
  \textbf{Rationale:}  [(100$\times$ 35)+(200$\times$ 5)] men can finish the work in 1 day
therefore 4500 men can finish the work in 1 day. 100 men can finish it in  $\frac{4500}{100}$ = 45 days.
5 days behind Schedule 
  \textbf{Answer:} A\\\cline{2-2}
    & \textbf{Question:} A can do a job in 9 days and B can do it in 27 days. \dots \\
 & \textbf{Options}: 'A)22 days', 'B)18 days', 'C)22 6/2 days', 'D)27 days', 'E)9 days'
  \textbf{Rationale:} 1/9 + 1/27= 3/27 = 1/9
9/1 = 9*2 =18 day
  \textbf{Answer:} B\\
  \midrule

\colorg \icmlmodel{} & \colorg \textbf{Question}: In a 1000 m race, A beats B by 50 m and B beats C by 100 m. \dots
 \textbf{Options}: A)156 m, B)140 m, C)145 m, D)169 m, E)172 m
\textbf{Rationale:} \dots So in 1000 m race A beats C by 1000 - 855 = 145 m.
\textbf{Answer: C}
\textbf{Question:}
 Count the numbers between 10 - 99 which yield a remainder of 3 \dots \textbf{Options}: A)Two, B)Five, C)Six, D)Four, E)One \textbf{Rationale}: \dots The Numbers giving remainder 2 when divided by 5 = 12, 57 = 2  \textbf{Answer}: A \\\cline{2-2}\colorg
 & \colorg\textbf{Question:} A train running at the speed of 60 km/hr crosses a pole in 3 sec. \dots	
 \textbf{Options}: A)60, B)50, C)75, D)100, E)120 \textbf{Rationale:} Speed = 60*(5/18) m/sec = 50/3 m/sec. Length of Train = (50/3) * 3 = 50 meter. \textbf{Answer:} B\\\cline{2-2}\colorg
  &\colorg \textbf{Question:} If n is an integer greater than 7, which of the following is divisible by 3? \textbf{Options}: A)1. n (n+1) (n-4), B)2. n (n+2) (n-1), C)3. n (n+3) (n-5), D)4. n (n+4) (n-2), E)5. n (n+5) (n-6)
  \textbf{Rationale:}  \dots
So n+4 and n+1 are same if we need to find out the 3's multiple. \dots 
  \textbf{Answer:} D\\\cline{2-2}\colorg
    & \colorg\textbf{Question:} A merchant gains or loses, in a bargain, a certain sum. I\dots \textbf{Options}: A)80, B)-140, C)140, D)120, E)None
     \textbf{Rationale:} \dots x + 280 - 20 = 120. And x = -140.
  \textbf{Answer:} B\\
\midrule
\midrule
\end{tabular}

\label{tab:exemplar_qualitative_aquarat_icml}
\end{table*}

\begin{table*}
\caption{Qualitative analysis of exemplars for \textbf{\fin{}} dataset selected by LENS vs \icmlmodel{}. Rationale is not completely shown for some questions to conserve space. However, in our experiments all exemplars include rationales.}
\begin{tabular}{lp{.85\textwidth}}
\toprule
    \textbf{Method} & \textbf{Exemplars} \\
\midrule
\small

LENS  & \textbf{Table}: | increase ( decrease ) |
average yield | 2.75\% ( 2.75 \% ) |
\dots
\textbf{Question}: what is the ratio of the acquisitions / divestitures net to the fuel recovery \dots
\\ & \textbf{Rationale:} ans=( 1.0 / 0.25 )
\textbf{Answer: }  The answer is 4
 \\\cline{2-2}
 & \textbf{Table:}  ( in millions ) | 2009 | 2008 | 2007 |sales and transfers of oil and gas|  \dots
 \\ & \textbf{Question}: were total revisions of estimates greater than accretion of discounts?
 \textbf{Rationale}: \dots   \textbf{Answer}: The answer is yes  \\\cline{2-2}
 & \textbf{Table:} | 2007 | 2008 | change |
capital gain distributions received | 22.1 |  5.6 | \dots
\textbf{Question}: what percentage of tangible book value is made up of cash and cash equivalents \dots
\textbf{Rationale:} ( 1.4 / 2.2 )  \textbf{Answer:}  The answer is 64\%\\\cline{2-2}
  & \textbf{Table:} in millions | 2009 | 2008 | 2007 |
sales | 5680 | 6810 | 6530 |
\dots
\textbf{Question}: \dots what percent of total printing paper sales in 2009?
   \textbf{Rationale:} x0=( 2.8 * 1000 ), ans=( x0 * 5680 )
  \textbf{Answer:} The answer is 49\%\\\cline{2-2}
    & \textbf{Table:}  in millions | december 312015 | december 312014 |
\dots
\textbf{Question}: what change in specific reserves in all between december 31 , 2015 and december 31 , 2014 in billions?
  \textbf{Rationale:} ( .3 - .4 )
  \textbf{Answer:}  The answer is -0.1\\
  \midrule

\colorg \icmlmodel{} & \colorg \textbf{Table}: in millions | total | 
balance december 31 2006 | \$ 124 | 
\dots
\textbf{Question}: in 2006 what was the ratio of the class a shares and promissory notes \dots
\textbf{Rationale:} ans=( 200 / 400 )
\textbf{Answer: } 0.5
 \\\cline{2-2}\colorg
 & \colorg\textbf{Table:} | 2018 | 2017 | 2016 | 
allowance for other funds | \$ 24 | \$ 19 | \$ 15 | 
\dots
\textbf{Question}: how much did allowance for other funds increase from 2016 to 2018?
\textbf{Rationale}: x0=( 24 - 15 ),ans=( x0 / 15 )
 \textbf{Answer}: 60\% \\\cline{2-2}\colorg
 & \colorg\textbf{Table:} ( dollars in millions ) | 2001 ( 1 ) | 2000 | 1999 ( 2 ) | change 00-01 | \dots
\textbf{Question}: what is the growth rate in total fee revenue in 2001?
  \textbf{Rationale:}  x0=( 2832 - 2665 ),ans=( x0 / 2665 )
 \textbf{Answer:} 6.30\%\\\cline{2-2}\colorg
  &\colorg \textbf{Table:}  | increase (decrease) | 
average yield | 2.75\% (2.75 \%) | 
volume | 0.0 to 0.25 | 
\dots
\textbf{Question}: what is ratio of insurance recovery to incremental cost 
  \textbf{Rationale:}  ans=(40.0/12.0)
  \textbf{Answer:} 3.33 \\\cline{2-2}\colorg
    & \colorg\textbf{Table:}  \$ in millions | as of december 2018 | as of december 2017 | 
\dots \textbf{Question}: what was the change in fair value of retained interests in billions as of december 2018 and december 2017?
  \textbf{Rationale:}  ans=( 3.28 - 2.13 )
  \textbf{Answer:} 1.15\\
\midrule
\midrule
\end{tabular}

\label{tab:exemplar_qualitative_fin_icml}
\end{table*}

\begin{table*}
\caption{Qualitative analysis of exemplars for \textbf{\gsm{}} dataset selected by LENS vs \icmlmodel{}. Rationale is not completely shown for some questions to conserve space. However, in our experiments all exemplars include rationales.}
\begin{tabular}{lp{.85\textwidth}}
\toprule
    \textbf{Method} & \textbf{Exemplars} \\
\midrule
\small

LENS  & \textbf{Question}: Michael wants to dig a hole 400 feet less deep \dots ?
\textbf{Rationale:} if the father took 400 hours digging the hole, he dug a hole 4*400 = 1600 feet deep. \dots Michael will have to work for 2800/4 = 700 hours.
\textbf{Answer:} 700
 \\\cline{2-2}
 & \textbf{Question:} When Erick went to the market to sell his fruits, he realized that the price of lemons had risen by $4$. \dots?
 \textbf{Rationale}:  The new price for each lemon is $8+4 =12$  \dots Erick received $1260+960 =2220$.
\textbf{Answer}: 2220 \\\cline{2-2}
 & \textbf{Question:} James decides to build a tin house by collecting 500 tins in a week. \dots? 
\textbf{Rationale:} On the second day, he collected $3*50 =150$ tins. \dots he'll need to collect $200/4=50$ tins per day to reach his goal. \textbf{Answer:} 50\\\cline{2-2}
  & \textbf{Question:} Darrel is an experienced tracker. He can tell about an animal \dots ?  \textbf{Rationale:} \dots If we subtract 1 x from each side, we get x=1, the amount of time in hours.
 \textbf{Answer:} 1\\\cline{2-2}
    & \textbf{Question:} Martha needs to paint all four walls in her 12 foot by 16 foot kitchen, \dots
  \textbf{Rationale:} \dots how many hours she needs to finish: 1680 sq ft / 40 sq ft/hour = 42 hours 
  \textbf{Answer:} 42\\
  \midrule

\colorg \icmlmodel{} & \colorg \textbf{Question}: Each class uses 200 sheets of paper per day. \dots
\textbf{Rationale:}  Each class uses 200 x 5 = 1000 sheets of paper in a week. Thus, there are 9000/1000 = 9 classes in the school.
\textbf{Answer:} 9
 \\\cline{2-2}\colorg
 & \colorg\textbf{Question:}  If Jenna has twice as much money in her bank account as Phil does, \dots
\textbf{Rationale}:  \dots
Since Bob has \$60 in his account, so he has \$60-\$40=\$20 more than Jenna.
 \textbf{Answer}: 20 \\\cline{2-2}\colorg
 & \colorg\textbf{Question:}Carlos bought a box of 50 chocolates. 3 of them were caramels \dots
\textbf{Rationale:} \dots find the number of truffles by adding 7 to the number of caramels: 3 caramels + 6 = 9 \dots
\textbf{Answer:} 64\\\cline{2-2}\colorg
&\colorg \textbf{Question:} Janet has 60 less than four times as many siblings as Masud. \dots
\textbf{Rationale:} \dots Janet has 60 less than four times as many siblings as Masud, a total of 240-60=180 siblings. \dots 180-45=135
\textbf{Answer:} 135\\\cline{2-2}\colorg
& \colorg\textbf{Question:} Gavin has had 4 dreams every day for a year now. \dots
 \textbf{Rationale:} Gavin has had 4*365 = 1460 dreams this year. Gavin had 2*1460 = 2920 dreams last year. The total number of dreams he has had in the two years is 2920+1460=4380 dreams.
\textbf{Answer:} 4380\\
\midrule
\midrule
\end{tabular}

\label{tab:exemplar_qualitative_gsm8k_icml}
\end{table*}

\begin{table*}
\caption{Qualitative analysis of exemplars for \textbf{\tab{}} dataset selected by LENS vs \icmlmodel{}. Rationale is not completely shown for some questions to conserve space. However, in our experiments all exemplars include rationales.}
\begin{tabular}{lp{.85\textwidth}}
\toprule
    \textbf{Method} & \textbf{Exemplars} \\
\midrule
\small

LENS  & \textbf{Table}: | Name | Age (years)
| Jessica | 2
| Dalton | 7
| Kelsey | 5
\dots
 \textbf{Question}: A girl compared the ages of her cousins. What is the median of the numbers?
\textbf{Rationale:} \dots The number in the middle is 5.
The median is 5.
\textbf{Answer: } 5
 \\\cline{2-2}
 & \textbf{Table:} | City | Number of houses sold 
| Melville | 878
\dots
\textbf{Question}: \dots Where were the fewest houses sold? \textbf{Rationale}:  \dots The least number is 817.
Now find the corresponding city. Pennytown corresponds to 817.
   \textbf{Answer}: 817  \\\cline{2-2}
 & \textbf{Table:} |Day|Number of new customers|Saturday|2|Sunday|2 \dots
\textbf{Question} An analyst saw how many new customers it had each day. What is the median of the numbers?
\textbf{Rationale:} \dots The median is 4.
  \textbf{Answer:} 4 \\\cline{2-2}
  & \textbf{Table:} | Day | Number of cups
| Friday | 8
| Saturday | 4
\dots
 \textbf{Question}: \dots What is the range of the numbers?
\textbf{Rationale:} \dots Subtract the least number from the greatest number: 10-0=10. The range is 10.
\textbf{Answer:} 10\\\cline{2-2}
    & \textbf{Table:}  | Price | Quantity demanded | Quantity supplied
|\$700 | 9,800 | 22,600
\dots
\textbf{Question}: At a price of \$860, is there a shortage or a surplus?
 \textbf{Rationale:} \dots quantity demanded is less than quantity supplied. \textbf{Answer:}  surplus\\
 \midrule

\colorg \icmlmodel{} & \colorg \textbf{Table}: 
Number of siblings | Frequency
0 | 19
1 | 12
2 | 13
3 | 9
\textbf{Question}: \dots How many students have fewer than 2 siblings?
\textbf{Rationale:} Find rows for 0 and 1 sibling. Add frequencies for these rows. 19 + 12 = 31
\textbf{Answer: } 31
 \\\cline{2-2}\colorg
 & \colorg\textbf{Table:} | Apples | Peaches
Organic | 2 | 7
Non-organic | 7 | 3
\textbf{Question}: \dots What is the probability that a randomly selected friend preferred organic and tasted peaches? 
\textbf{Rationale}:  Let A be the event "the friend preferred organic" and B be the event "the friend tasted peaches" \dots
\textbf{Answer}: Jul-19 \\\cline{2-2}\colorg
 & \colorg\textbf{Table:} dance performance ticket | \$29.00
play ticket | \$32.00
\dots
\textbf{Question}:  How much money does Hannah need to buy a ballet ticket and 7 orchestra tickets?		
\textbf{Rationale:}  Find the cost of 7 orchestra tickets. \$58.00 * 7 = \$406.00 . Now find the total cost. \$37.00 + \$406.00 = \$443.00. \textbf{Answer:} 443  \\\cline{2-2}\colorg
  &\colorg \textbf{Table:}  Price | Quantity demanded | Quantity supplied
\$665 | 15,500 | 16,200
\dots
\textbf{Question}: At price of \$1,045, is there a shortage or a surplus?
\textbf{Rationale:} \dots the quantity demanded is less than the quantity supplied. 
\textbf{Answer:} surplus \\\cline{2-2}\colorg
& \colorg\textbf{Table:} Comfy Pillows Resort | 4:15 A.M | 2:30 P.M | 10:00 P.M
\dots
\textbf{Question}: Marshall got on the train at Rollercoaster Land at 5.45 A.M. What time will he get to Floral Gardens?
\textbf{Rationale:}  \dots Marshall will get to Floral Gardens at 6:45 A.M.
\textbf{Answer:} 6:45 A.M.\\
\midrule
\midrule
\end{tabular}

\label{tab:exemplar_qualitative_tabmwp_icml}
\end{table*}

\begin{table*}
\caption{Qualitative analysis of exemplars for \textbf{\strat{}} dataset selected by LENS vs \icmlmodel{}. Rationale is not completely shown for some questions to conserve space. However, in our experiments all exemplars include rationales.}
\begin{tabular}{lp{.85\textwidth}}
\toprule
    \textbf{Method} & \textbf{Exemplars} \\
\midrule
\small

LENS & \textbf{Facts}: Penguins are native to the deep, very cold parts of the southern hemisphere \dots 
 \textbf{Question:} Would it be common to find a penguin in Miami?
 \textbf{Rationale:} Where is a typical penguin's natural habitat? What conditions make \#1 suitable for penguins? Are all of \#2 present in Miami?
\textbf{Answer: No}
 \\\cline{2-2}
 & \textbf{Facts:} Shirley Bassey recorded the song Diamonds are Forever in 1971 \dots
\textbf{Question:} Is the title of Shirley Bassey's 1971 diamond song a true statement?
 \textbf{Rationale}: What is the title to Shirley Bassey's 1971 diamond song? Do diamonds last for the period in \#1? \textbf{Answer}: No \\\cline{2-2}
 & \textbf{Facts:}  First six numbers in Fibonacci sequence are 1,1,2,3,5,8 \dots \textbf{Question:} Are there five different single-digit Fibonacci numbers?
\textbf{Rationale:} \dots How many unique numbers are in \#1? Does \#2 equal 5?
\textbf{Answer:} Yes\\\cline{2-2}
  & \textbf{Facts:} Katy Perry's gospel album sold about 200 copies \dots
\textbf{Question:} Do most fans follow Katy Perry for gospel music?
 \textbf{Rationale:} What type of music is Katy Perry known for? Is Gospel music the same as \#1?
 \textbf{Answer:} No\\\cline{2-2}
    & \textbf{Facts:} The Italian Renaissance was a period of history \dots \textbf{Question:} Was Florence a Theocracy during Italian Renaissance?
  \textbf{Rationale:} When was the Italian Renaissance? \dots
  \textbf{Answer:} Yes\\
  \midrule

\colorg \icmlmodel{} & \colorg \textbf{Facts}: U2 is an Irish rock band that formed in 1976. \dots \textbf{Question}: Did U2 play a concert at the Polo Grounds?	
 \textbf{Rationale:} When was U2 formed? When was the Polo Grounds demolished? Is \#1 before \#2?
\textbf{Answer:} No
 \\\cline{2-2}\colorg
 & \colorg \textbf{Facts}: The capacity of Tropicana Field is 36,973 \dots \textbf{Question:}  Can you fit every resident of Auburn in Tropicana Field?
\colorg\textbf{Rationale}:  What is the capacity of Tropicana Field? \dots Is \#1 greater than \#2?
 \textbf{Answer}: Yes \\\cline{2-2}\colorg
 & \colorg \textbf{Facts}: Door to door advertising involves someone going to \dots
 \textbf{Question:} During the pandemic, is door to door advertising considered inconsiderate?
 \textbf{Rationale:} \dots Does doing \#1 go against \#2 and \#3?
\textbf{Answer:} Yes\\\cline{2-2}\colorg
&\colorg \textbf{Facts:} Mosquitoes cannot survive in the climate of Antarctica \dots \textbf{Question:} Do you need to worry about Zika virus in Antarctica?
\textbf{Rationale:} What animal spreads the Zika Virus? \dots Can \#1 survive in \#2?
\textbf{Answer:} No\\\cline{2-2}\colorg
&\colorg \textbf{Facts:} Bob Marley had 9 children \dots
\textbf{Question:} Could Bob Marley's children hypothetically win tug of war against Kublai Khan's children?
\textbf{Rationale:} How many children did Bob Marley have? How many children did Kublai Khan have? Is \#1 greater than \#2?
\textbf{Answer:} No\\
\midrule
\midrule
\end{tabular}

\label{tab:exemplar_qualitative_strategyqa_icml}
\end{table*}

\section{Conclusion}
In this work, we propose an efficient exemplar subset selection method that identifies highly informative exemplar subsets for ICL. Our approach significantly reduces the number of LLM calls, offering a clear advantage over state-of-the-art methods in terms of sample efficiency without sacrificing task performance. Additionally, exemplars selected using smaller LLMs can be reused for larger models. 
A future direction could be extending \icmlmodel{} to multi-modal in-context learning, where demonstrations consist of text, image, or tabular combinations. Another direction is to integrate retrieval-augmented generation (RAG) pipelines with \icmlmodel{} to better handle open-domain or long-context tasks.

\clearemptydoublepage
\chapter{\textcolor{black}{Conclusion}}
\chaptermark{\textcolor{black}{Conclusion}}
\label{chap: conclusion}
\color{black}
In conclusion, this thesis presents a unified exploration of subset selection as a powerful tool for building robust and efficient machine learning systems. We addressed diverse challenges across federated learning, network pruning, and reasoning with large language models, demonstrating how carefully chosen data or model components can yield significant gains in performance, efficiency, and resilience. Our subset selection-based defense for federated learning leverages an external defense dataset to detect poisoned data and identify malicious client updates, all while preserving privacy. In the context of convolutional neural networks, we proposed filter pruning strategies based on subset selection, enabling deployment on resource-constrained devices with minimal accuracy trade-offs. Lastly, we leverage subset selection to identify optimal exemplars, enabling a scalable and sample-efficient prompting strategy for reasoning with language models.
Together, these contributions underscore the versatility and impact of subset selection, offering scalable and practical solutions that advance the goals of trustworthy and efficient machine learning.

\section{Summary of contributions}
This thesis advances the field of machine learning by exploring subset selection techniques as a foundational tool for building robust and efficient models. Across diverse settings, including federated learning, model compression, in-context learning with large language models, we demonstrate how carefully selected data or model subsets can offer computational efficiency, enhanced robustness, and performance comparable to full-scale datasets or models. The contributions of this thesis can be summarized as follows:

\begin{itemize}
    \item {\it Subset-Selection-Based Defense for Robust Federated Learning:} In our first contribution of the thesis, we proposed \ecaimodel{}, a novel subset selection-based defense mechanism that enhances robustness in federated learning. Unlike prior defenses which rely on gradient information or strong assumptions about attacker behavior, \ecaimodel{} operates in the federated averaging setup and leverages a small, external defense dataset to jointly train (a) a poisoned data detector and (b) a client importance model. These components are learned via alternating minimization, allowing the server to down-weight malicious updates during aggregation, without access to raw client data or gradients. Our approach demonstrates that subset selection can play a pivotal role in mitigating edge-case and backdoor attacks, offering a privacy-preserving defense for federated learning.

    \item {\it Subset Selection for Efficient Whole-Network Pruning:} In our second contribution of the thesis, we address the challenge of deploying deep convolutional neural networks on resource-constrained devices by introducing a greedy hierarchical framework for whole-network filter pruning (\tmlrmodel{}). We design a two-level approach that first identifies the most prunable layer based on output reconstruction error, and then selects filters to prune using a sparse approximation strategy. We propose \fpback{}, a fast backward elimination algorithm that approximates the filter pruning problem efficiently. This pruning pipeline achieves substantial FLOPs reduction with minimal accuracy loss, outperforming existing layerwise or heuristics-based pruning methods. Our work highlights how subset selection over filters can result in efficient, accurate, and interpretable model compression strategies.

    \item{\it Optimal Exemplar Subset Selection for In-Context Learning:} In our third contribution of the thesis, we proposed \emnlpmodel{}, a static exemplar subset selection framework for in-context learning (ICL) in large language models (LLM). \emnlpmodel{} approximates the loss for a given exemplar subset using a scoring function. We propose a sampling-based bandit algorithm to efficiently learn the parameters of this scoring function and estimate the top-$l$ exemplar subsets, with significantly fewer LLM calls compared to exhaustive search. Unlike prior methods, \emnlpmodel{} captures interactions between exemplars and selects subsets that generalize well across tasks. This work shows that exemplar subset selection, when guided by downstream loss modeling, can substantially reduce computational cost while achieving competitive performance for complex reasoning tasks.

    \item{\it Sample-Efficient Exemplar Subset Selection through Bandit-Based Strategies:} Building upon \emnlpmodel{}, in our final contribution of the thesis, we propose \icmlmodel{} (Challenger Arm Sampling for Exemplar Selection), a sample-efficient exemplar subset selection for in-context learning. We formulate the selection of top-$m$ exemplar subsets as the problem of identification of top-$m$ arms in the stochastic linear bandit setting. Unlike existing approaches that require exhaustive comparisons over exponentially many candidate subsets, \icmlmodel{} introduces a sampling-based challenger arm selection strategy that prunes the search space efficiently. By iteratively building a shortlist of promising candidates and applying gap-index-based selection, \icmlmodel{} enables sample-efficient exemplar subset selection for complex reasoning tasks.

\end{itemize}
\section{Future research directions}
In this thesis, we demonstrated how subset selection can serve as a unifying principle for building efficient, robust, and privacy-preserving machine learning systems across diverse settings such as federated learning, network pruning, and large language model prompting. While the presented contributions offer promising directions, several important avenues remain open for future research.
\begin{enumerate}
    \item In our first contribution, we proposed \ecaimodel, a data-driven defense against targeted model poisoning attacks in federated learning. An extension of this work would be to explore adaptive defense dataset construction, where the defense dataset evolves over time based on the attack patterns detected in recent client updates. This will enhance the real-world applicability of our defense in sensitive domains.
    
    \item In our second contribution, we focused on a greedy hierarchical pruning framework for convolutional neural networks (\tmlrmodel{}). While effective, it remains limited to convolution-based architectures. A compelling future direction would be to adapt these subset selection based pruning strategies to transformer-based backbones and emerging architectures.

    \item In our third work, we proposed \emnlpmodel{}, a static exemplar subset selection strategy for in-context learning with large language models. An exciting direction would be to investigate domain-adaptive exemplar subset selection, where different task distributions or user-specific preferences guide exemplar selection. This could further minimize LLM inference calls while maintaining high task performance across dynamic real-world settings.

    \item In our final contribution, we proposed \icmlmodel{}, an exploration-based approach for sample-efficient exemplar subset selection. While we showed that bandit-based strategies can scale to large exemplar spaces, extending it to multi-modal in-context learning, where demonstrations consist of text, image, or tabular combinations, poses interesting technical challenges. Another direction is to integrate retrieval-augmented generation (RAG) pipelines with \icmlmodel{} to better handle open-domain or long-context tasks.
    
\end{enumerate}

\clearemptydoublepage
\bibliographystyle{abbrv}
\bibliography{Main.bib}

@inproceedings{liu2018trojaning,
  title={Trojaning attack on neural networks},
  author={Liu, Yingqi and Ma, Shiqing and Aafer, Yousra and Lee, Wen-Chuan and Zhai, Juan and Wang, Weihang and Zhang, Xiangyu},
  booktitle={25th Annual Network And Distributed System Security Symposium (NDSS 2018)},
  year={2018},
  organization={Internet Soc}
}

@article{nguyen2020input,
  title={Input-aware dynamic backdoor attack},
  author={Nguyen, Tuan Anh and Tran, Anh},
  journal={Advances in Neural Information Processing Systems},
  volume={33},
  pages={3454--3464},
  year={2020}
}

@article{li2022backdoor,
  title={Backdoor learning: A survey},
  author={Li, Yiming and Jiang, Yong and Li, Zhifeng and Xia, Shu-Tao},
  journal={IEEE Transactions on Neural Networks and Learning Systems},
  year={2022},
  publisher={IEEE}
}

@inproceedings{mcmahan2017communication,
  title={Communication-efficient learning of deep networks from decentralized data},
  author={McMahan, Brendan and Moore, Eider and Ramage, Daniel and Hampson, Seth and y Arcas, Blaise Aguera},
  booktitle={Artificial intelligence and statistics},
  pages={1273--1282},
  year={2017},
  organization={PMLR}
}

@article{bjorck2018understanding,
  title={Understanding batch normalization},
  author={Bjorck, Nils and Gomes, Carla P and Selman, Bart and Weinberger, Kilian Q},
  journal={Advances in neural information processing systems},
  volume={31},
  year={2018}
}

@article{lubana2021beyond,
  title={Beyond batchnorm: towards a unified understanding of normalization in deep learning},
  author={Lubana, Ekdeep S and Dick, Robert and Tanaka, Hidenori},
  journal={Advances in Neural Information Processing Systems},
  volume={34},
  pages={4778--4791},
  year={2021}
}

@article{awais2020revisiting,
  title={Revisiting internal covariate shift for batch normalization},
  author={Awais, Muhammad and Iqbal, Md Tauhid Bin and Bae, Sung-Ho},
  journal={IEEE Transactions on Neural Networks and Learning Systems},
  volume={32},
  number={11},
  pages={5082--5092},
  year={2020},
  publisher={IEEE}
}

@article{guo2020deep,
  title={A deep look into neural ranking models for information retrieval},
  author={Guo, Jiafeng and Fan, Yixing and Pang, Liang and Yang, Liu and Ai, Qingyao and Zamani, Hamed and Wu, Chen and Croft, W Bruce and Cheng, Xueqi},
  journal={Information Processing \& Management},
  volume={57},
  number={6},
  pages={102067},
  year={2020},
  publisher={Elsevier}
}

@inproceedings{li2020convergence,
  title={On the Convergence of FedAvg on Non-IID Data},
  author={Li, Xiang and Huang, Kaixuan and Yang, Wenhao and Wang, Shusen and Zhang, Zhihua},
  booktitle={International Conference on Learning Representations},
  year={2020}
}

@article{hochreiter1997long,
  title={Long short-term memory},
  author={Hochreiter, Sepp and Schmidhuber, J{\"u}rgen},
  journal={Neural computation},
  volume={9},
  number={8},
  pages={1735--1780},
  year={1997},
  publisher={MIT Press}
}

@article{go2009twitter,
  title={Twitter sentiment classification using distant supervision},
  author={Go, Alec and Bhayani, Richa and Huang, Lei},
  journal={CS224N project report, Stanford},
  volume={1},
  number={12},
  pages={2009},
  year={2009}
}

@article{lecun1998gradient,
  title={Gradient-based learning applied to document recognition},
  author={LeCun, Yann and Bottou, L{\'e}on and Bengio, Yoshua and Haffner, Patrick},
  journal={Proceedings of the IEEE},
  volume={86},
  number={11},
  pages={2278--2324},
  year={1998},
  publisher={Ieee}
}

@inproceedings{cohen2017emnist,
  title={EMNIST: Extending MNIST to handwritten letters},
  author={Cohen, Gregory and Afshar, Saeed and Tapson, Jonathan and Van Schaik, Andre},
  booktitle={2017 international joint conference on neural networks (IJCNN)},
  pages={2921--2926},
  year={2017},
  organization={IEEE}
}

@inproceedings{awan2021contra,
  title={Contra: Defending against poisoning attacks in federated learning},
  author={Awan, Sana and Luo, Bo and Li, Fengjun},
  booktitle={European Symposium on Research in Computer Security},
  pages={455--475},
  year={2021},
  organization={Springer}
}

@inproceedings{chen2021fedequal,
  title={FedEqual: Defending Model Poisoning Attacks in Heterogeneous Federated Learning},
  author={Chen, Ling-Yuan and Chiu, Te-Chuan and Pang, Ai-Chun and Cheng, Li-Chen},
  booktitle={2021 IEEE Global Communications Conference (GLOBECOM)},
  pages={1--6},
  year={2021},
  organization={IEEE}
}

@inproceedings{panda2022sparsefed,
  title={SparseFed: Mitigating Model Poisoning Attacks in Federated Learning with Sparsification},
  author={Panda, Ashwinee and Mahloujifar, Saeed and Bhagoji, Arjun Nitin and Chakraborty, Supriyo and Mittal, Prateek},
  booktitle={International Conference on Artificial Intelligence and Statistics},
  year={2022},
  organization={PMLR}
}

@inproceedings{yin2018byzantine,
  title={Byzantine-robust distributed learning: Towards optimal statistical rates},
  author={Yin, Dong and Chen, Yudong and Kannan, Ramchandran and Bartlett, Peter},
  booktitle={International Conference on Machine Learning},
  pages={5650--5659},
  year={2018},
  organization={PMLR}
}

@inproceedings{guerraoui2018hidden,
  title={The hidden vulnerability of distributed learning in byzantium},
  author={ El Mhamdi, El Mahdi and Guerraoui, Rachid and Rouault, S{\'e}bastien},
  booktitle={International Conference on Machine Learning},
  pages={3521--3530},
  year={2018},
  organization={PMLR}
}

@inproceedings{bagdasaryan2020backdoor,
  title={How to backdoor federated learning},
  author={Bagdasaryan, Eugene and Veit, Andreas and Hua, Yiqing and Estrin, Deborah and Shmatikov, Vitaly},
  booktitle={International Conference on Artificial Intelligence and Statistics},
  pages={2938--2948},
  year={2020},
  organization={PMLR}
}

@inproceedings{harikumar2021scalable,
  title={Scalable Backdoor Detection in Neural Networks},
  author={Harikumar, H and Le, Vuong and Rana, Santu and Bhattacharya, S and Gupta, Sunil and Venkatesh, Svetha},
  booktitle={ECML PKDD 2020: Joint European Conference on Machine Learning and Knowledge Discovery in Databases},
  pages={289--304},
  year={2021},
  organization={Springer}
}

@inproceedings{blanchard2017machine,
  title={Machine learning with adversaries: Byzantine tolerant gradient descent},
  author={Blanchard, Peva and El Mhamdi, El Mahdi and Guerraoui, Rachid and Stainer, Julien},
  booktitle={Proceedings of the 31st International Conference on Neural Information Processing Systems},
  pages={118--128},
  year={2017}
}

@article{sun2019can,
  title={Can you really backdoor federated learning?},
  author={Sun, Ziteng and Kairouz, Peter and Suresh, Ananda Theertha and McMahan, H Brendan},
  journal={arXiv preprint arXiv:1911.07963},
  year={2019}
}

@article{wang2020attack,
  title={Attack of the Tails: Yes, You Really Can Backdoor Federated Learning},
  author={Wang, Hongyi and Sreenivasan, Kartik and Rajput, Shashank and Vishwakarma, Harit and Agarwal, Saurabh and Sohn, Jy-yong and Lee, Kangwook and Papailiopoulos, Dimitris},
  journal={Advances in neural information processing systems},
  year={2020}
}

@article{pillutla2019robust,
  title={Robust aggregation for federated learning},
  author={Pillutla, Krishna and Kakade, Sham M and Harchaoui, Zaid},
  journal={arXiv preprint arXiv:1912.13445},
  year={2019}
}

@inproceedings{xie2021crfl,
  title={Crfl: Certifiably robust federated learning against backdoor attacks},
  author={Xie, Chulin and Chen, Minghao and Chen, Pin-Yu and Li, Bo},
  booktitle={International Conference on Machine Learning},
  pages={11372--11382},
  year={2021},
  organization={PMLR}
}

@article{cao2020fltrust,
  title={Fltrust: Byzantine-robust federated learning via trust bootstrapping},
  author={Cao, Xiaoyu and Fang, Minghong and Liu, Jia and Gong, Neil Zhenqiang},
  journal={arXiv preprint arXiv:2012.13995},
  year={2020}
}

@article{cao2022flcert,
  title={FLCert: Provably Secure Federated Learning Against Poisoning Attacks},
  author={Cao, Xiaoyu and Zhang, Zaixi and Jia, Jinyuan and Gong, Neil Zhenqiang},
  journal={IEEE Transactions on Information Forensics and Security},
  volume={17},
  pages={3691--3705},
  year={2022},
  publisher={IEEE}
}

@inproceedings{zheng2022data,
  title={Data-free backdoor removal based on channel lipschitzness},
  author={Zheng, Runkai and Tang, Rongjun and Li, Jianze and Liu, Li},
  booktitle={Computer Vision--ECCV 2022: 17th European Conference, Tel Aviv, Israel, October 23--27, 2022, Proceedings, Part V},
  pages={175--191},
  year={2022},
  organization={Springer}
}

@inproceedings{liu2018fine,
  title={Fine-pruning: Defending against backdooring attacks on deep neural networks},
  author={Liu, Kang and Dolan-Gavitt, Brendan and Garg, Siddharth},
  booktitle={International Symposium on Research in Attacks, Intrusions, and Defenses},
  pages={273--294},
  year={2018},
  organization={Springer}
}

@article{wu2020mitigating,
  title={Mitigating backdoor attacks in federated learning},
  author={Wu, Chen and Yang, Xian and Zhu, Sencun and Mitra, Prasenjit},
  journal={arXiv preprint arXiv:2011.01767},
  year={2020}
}

@inproceedings{10.1145/3564121.3564139,
author = {Purohit, Kiran and Parvathgari, Anurag and Das, Soumi and Bhattacharya, Sourangshu},
title = {Accurate and Efficient Channel Pruning via Orthogonal Matching Pursuit},
year = {2023},
isbn = {9781450398473},
publisher = {Association for Computing Machinery},
address = {New York, NY, USA},
url = {https://doi.org/10.1145/3564121.3564139},
doi = {10.1145/3564121.3564139},
booktitle = {Proceedings of the Second International Conference on AI-ML Systems},
articleno = {16},
numpages = {8},
location = {Bangalore, India},
series = {AIMLSystems '22}
}

@inproceedings{yin2020dreaming,
  title={Dreaming to distill: Data-free knowledge transfer via deepinversion},
  author={Yin, Hongxu and Molchanov, Pavlo and Alvarez, Jose M and Li, Zhizhong and Mallya, Arun and Hoiem, Derek and Jha, Niraj K and Kautz, Jan},
  booktitle={Proceedings of the IEEE/CVF Conference on Computer Vision and Pattern Recognition},
  pages={8715--8724},
  year={2020}
}

@article{tian2022comprehensive,
  title={A comprehensive survey on poisoning attacks and countermeasures in machine learning},
  author={Tian, Zhiyi and Cui, Lei and Liang, Jie and Yu, Shui},
  journal={ACM Computing Surveys},
  volume={55},
  number={8},
  pages={1--35},
  year={2022},
  publisher={ACM New York, NY}
}

@inproceedings{saha2020hidden,
  title={Hidden trigger backdoor attacks},
  author={Saha, Aniruddha and Subramanya, Akshayvarun and Pirsiavash, Hamed},
  booktitle={Proceedings of the AAAI conference on artificial intelligence},
  volume={34},
  pages={11957--11965},
  year={2020}
}

@article{chen2017targeted,
  title={Targeted backdoor attacks on deep learning systems using data poisoning},
  author={Chen, Xinyun and Liu, Chang and Li, Bo and Lu, Kimberly and Song, Dawn},
  journal={arXiv preprint arXiv:1712.05526},
  year={2017}
}

@inproceedings{fung2020limitations,
  title={The limitations of federated learning in sybil settings},
  author={Fung, Clement and Yoon, Chris JM and Beschastnikh, Ivan},
  booktitle={23rd International Symposium on Research in Attacks, Intrusions and Defenses (RAID 2020)},
  pages={301--316},
  year={2020}
}

@inproceedings{ozdayi2021defending,
  title={Defending against backdoors in federated learning with robust learning rate},
  author={Ozdayi, Mustafa Safa and Kantarcioglu, Murat and Gel, Yulia R},
  booktitle={Proceedings of the AAAI Conference on Artificial Intelligence},
  volume={35},
  pages={9268--9276},
  year={2021}
}

@article{lin2020ensemble,
  title={Ensemble distillation for robust model fusion in federated learning},
  author={Lin, Tao and Kong, Lingjing and Stich, Sebastian U and Jaggi, Martin},
  journal={Advances in Neural Information Processing Systems},
  volume={33},
  pages={2351--2363},
  year={2020}
}

@inproceedings{li2020neural,
  title={Neural Attention Distillation: Erasing Backdoor Triggers from Deep Neural Networks},
  author={Li, Yige and Lyu, Xixiang and Koren, Nodens and Lyu, Lingjuan and Li, Bo and Ma, Xingjun},
  booktitle={International Conference on Learning Representations},
  year={2020}
}

@inproceedings{cao2021provably,
  title={Provably secure federated learning against malicious clients},
  author={Cao, Xiaoyu and Jia, Jinyuan and Gong, Neil Zhenqiang},
  booktitle={Proceedings of the AAAI conference on artificial intelligence},
  volume={35},
  pages={6885--6893},
  year={2021}
}

@article{kuzmin2019taxonomy,
  title={Taxonomy and evaluation of structured compression of convolutional neural networks},
  author={Kuzmin, Andrey and Nagel, Markus and Pitre, Saurabh and Pendyam, Sandeep and Blankevoort, Tijmen and Welling, Max},
  journal={arXiv preprint arXiv:1912.09802},
  year={2019}
}

@article{he2018soft,
  title={Soft filter pruning for accelerating deep convolutional neural networks},
  author={He, Yang and Kang, Guoliang and Dong, Xuanyi and Fu, Yanwei and Yang, Yi},
  journal={arXiv preprint arXiv:1808.06866},
  year={2018}
}

@inproceedings{he2020learning,
  title={Learning filter pruning criteria for deep convolutional neural networks acceleration},
  author={He, Yang and Ding, Yuhang and Liu, Ping and Zhu, Linchao and Zhang, Hanwang and Yang, Yi},
  booktitle={Proceedings of the IEEE/CVF conference on computer vision and pattern recognition},
  pages={2009--2018},
  year={2020}
}

@inproceedings{he2019filter,
  title={Filter pruning via geometric median for deep convolutional neural networks acceleration},
  author={He, Yang and Liu, Ping and Wang, Ziwei and Hu, Zhilan and Yang, Yi},
  booktitle={Proceedings of the IEEE/CVF conference on computer vision and pattern recognition},
  pages={4340--4349},
  year={2019}
}

@inproceedings{joo2021linearly,
  title={Linearly replaceable filters for deep network channel pruning},
  author={Joo, Donggyu and Yi, Eojindl and Baek, Sunghyun and Kim, Junmo},
  booktitle={Proceedings of the AAAI Conference on Artificial Intelligence},
  volume={35},
  pages={8021--8029},
  year={2021}
}

@article{zhuang2018discrimination,
  title={Discrimination-aware channel pruning for deep neural networks},
  author={Zhuang, Zhuangwei and Tan, Mingkui and Zhuang, Bohan and Liu, Jing and Guo, Yong and Wu, Qingyao and Huang, Junzhou and Zhu, Jinhui},
  journal={Advances in neural information processing systems},
  volume={31},
  year={2018}
}

@inproceedings{lin2020hrank,
  title={Hrank: Filter pruning using high-rank feature map},
  author={Lin, Mingbao and Ji, Rongrong and Wang, Yan and Zhang, Yichen and Zhang, Baochang and Tian, Yonghong and Shao, Ling},
  booktitle={Proceedings of the IEEE/CVF conference on computer vision and pattern recognition},
  pages={1529--1538},
  year={2020}
}

@article{you2019gate,
  title={Gate decorator: Global filter pruning method for accelerating deep convolutional neural networks},
  author={You, Zhonghui and Yan, Kun and Ye, Jinmian and Ma, Meng and Wang, Ping},
  journal={Advances in neural information processing systems},
  volume={32},
  year={2019}
}

@article{han2015learning,
  title={Learning both weights and connections for efficient neural network},
  author={Han, Song and Pool, Jeff and Tran, John and Dally, William},
  journal={Advances in neural information processing systems},
  volume={28},
  year={2015}
}

@inproceedings{he2017channel,
  title={Channel pruning for accelerating very deep neural networks},
  author={He, Yihui and Zhang, Xiangyu and Sun, Jian},
  booktitle={Proceedings of the IEEE international conference on computer vision},
  pages={1389--1397},
  year={2017}
}

@inproceedings{luo2017thinet,
  title={Thinet: A filter level pruning method for deep neural network compression},
  author={Luo, Jian-Hao and Wu, Jianxin and Lin, Weiyao},
  booktitle={Proceedings of the IEEE international conference on computer vision},
  pages={5058--5066},
  year={2017}
}

@inproceedings{ioffe2015batch,
  title={Batch normalization: Accelerating deep network training by reducing internal covariate shift},
  author={Ioffe, Sergey and Szegedy, Christian},
  booktitle={International conference on machine learning},
  pages={448--456},
  year={2015},
  organization={PMLR}
}

@inproceedings{liu2017learning,
  title={Learning efficient convolutional networks through network slimming},
  author={Liu, Zhuang and Li, Jianguo and Shen, Zhiqiang and Huang, Gao and Yan, Shoumeng and Zhang, Changshui},
  booktitle={Proceedings of the IEEE international conference on computer vision},
  pages={2736--2744},
  year={2017}
}

@article{hinton2015distilling,
  title={Distilling the knowledge in a neural network},
  author={Hinton, Geoffrey and Vinyals, Oriol and Dean, Jeff},
  journal={arXiv preprint arXiv:1503.02531},
  volume={2},
  number={7},
  year={2015}
}

@inproceedings{tan2019efficientnet,
  title={Efficientnet: Rethinking model scaling for convolutional neural networks},
  author={Tan, Mingxing and Le, Quoc},
  booktitle={International conference on machine learning},
  pages={6105--6114},
  year={2019},
  organization={PMLR}
}

@article{simonyan2014very,
  title={Very deep convolutional networks for large-scale image recognition},
  author={Simonyan, Karen and Zisserman, Andrew},
  journal={arXiv preprint arXiv:1409.1556},
  year={2014}
}

@article{dong2019network,
  title={Network pruning via transformable architecture search},
  author={Dong, Xuanyi and Yang, Yi},
  journal={Advances in Neural Information Processing Systems},
  volume={32},
  year={2019}
}

@inproceedings{fletcher2008robust,
  title={Robust statistics on Riemannian manifolds via the geometric median},
  author={Fletcher, P Thomas and Venkatasubramanian, Suresh and Joshi, Sarang},
  booktitle={2008 IEEE Conference on Computer Vision and Pattern Recognition},
  pages={1--8},
  year={2008},
  organization={IEEE}
}

@article{tropp2007signal,
  title={Signal recovery from random measurements via orthogonal matching pursuit},
  author={Tropp, Joel A and Gilbert, Anna C},
  journal={IEEE Transactions on information theory},
  volume={53},
  number={12},
  pages={4655--4666},
  year={2007},
  publisher={IEEE}
}

@article{cai2011orthogonal,
  title={Orthogonal matching pursuit for sparse signal recovery with noise},
  author={Cai, T Tony and Wang, Lie},
  journal={IEEE Transactions on Information theory},
  volume={57},
  number={7},
  pages={4680--4688},
  year={2011},
  publisher={IEEE}
}

@inproceedings{rachwan2022winning,
  title={Winning the lottery ahead of time: Efficient early network pruning},
  author={Rachwan, John and Z{\"u}gner, Daniel and Charpentier, Bertrand and Geisler, Simon and Ayle, Morgane and G{\"u}nnemann, Stephan},
  booktitle={International Conference on Machine Learning},
  pages={18293--18309},
  year={2022},
  organization={PMLR}
}

@article{frankle2018lottery,
  title={The lottery ticket hypothesis: Finding sparse, trainable neural networks},
  author={Frankle, Jonathan and Carbin, Michael},
  journal={arXiv preprint arXiv:1803.03635},
  year={2018}
}

@inproceedings{kang2020operation,
  title={Operation-aware soft channel pruning using differentiable masks},
  author={Kang, Minsoo and Han, Bohyung},
  booktitle={International Conference on Machine Learning},
  pages={5122--5131},
  year={2020},
  organization={PMLR}
}

@inproceedings{huang2018data,
  title={Data-driven sparse structure selection for deep neural networks},
  author={Huang, Zehao and Wang, Naiyan},
  booktitle={Proceedings of the European conference on computer vision (ECCV)},
  pages={304--320},
  year={2018}
}

@inproceedings{lin2019towards,
  title={Towards optimal structured cnn pruning via generative adversarial learning},
  author={Lin, Shaohui and Ji, Rongrong and Yan, Chenqian and Zhang, Baochang and Cao, Liujuan and Ye, Qixiang and Huang, Feiyue and Doermann, David},
  booktitle={Proceedings of the IEEE/CVF conference on computer vision and pattern recognition},
  pages={2790--2799},
  year={2019}
}

@article{wen2016learning,
  title={Learning structured sparsity in deep neural networks},
  author={Wen, Wei and Wu, Chunpeng and Wang, Yandan and Chen, Yiran and Li, Hai},
  journal={Advances in neural information processing systems},
  volume={29},
  year={2016}
}

@article{chen2021only,
  title={Only train once: A one-shot neural network training and pruning framework},
  author={Chen, Tianyi and Ji, Bo and Ding, Tianyu and Fang, Biyi and Wang, Guanyi and Zhu, Zhihui and Liang, Luming and Shi, Yixin and Yi, Sheng and Tu, Xiao},
  journal={Advances in Neural Information Processing Systems},
  volume={34},
  pages={19637--19651},
  year={2021}
}

@inproceedings{ament2021optimality,
  title={On the optimality of backward regression: Sparse recovery and subset selection},
  author={Ament, Sebastian and Gomes, Carla},
  booktitle={ICASSP 2021-2021 IEEE International Conference on Acoustics, Speech and Signal Processing (ICASSP)},
  pages={5599--5603},
  year={2021},
  organization={IEEE}
}

@article{couvreur2000optimality,
  title={On the optimality of the backward greedy algorithm for the subset selection problem},
  author={Couvreur, Christophe and Bresler, Yoram},
  journal={SIAM Journal on Matrix Analysis and Applications},
  volume={21},
  number={3},
  pages={797--808},
  year={2000},
  publisher={SIAM}
}

@article{reeves1999efficient,
  title={An efficient implementation of the backward greedy algorithm for sparse signal reconstruction},
  author={Reeves, Stanley J},
  journal={IEEE Signal Processing Letters},
  volume={6},
  number={10},
  pages={266--268},
  year={1999},
  publisher={IEEE}
}

@article{el2022data,
  title={Data-efficient structured pruning via submodular optimization},
  author={El Halabi, Marwa and Srinivas, Suraj and Lacoste-Julien, Simon},
  journal={Advances in Neural Information Processing Systems},
  volume={35},
  pages={36613--36626},
  year={2022}
}

@article{sui2021chip,
  title={Chip: Channel independence-based pruning for compact neural networks},
  author={Sui, Yang and Yin, Miao and Xie, Yi and Phan, Huy and Aliari Zonouz, Saman and Yuan, Bo},
  journal={Advances in Neural Information Processing Systems},
  volume={34},
  pages={24604--24616},
  year={2021}
}

@inproceedings{murti2022tvsprune,
  title={TVSPrune-Pruning Non-discriminative filters via Total Variation separability of intermediate representations without fine tuning},
  author={Murti, Chaitanya and Narshana, Tanay and Bhattacharyya, Chiranjib},
  booktitle={The Eleventh International Conference on Learning Representations},
  year={2023}
}

@inproceedings{chen2022over,
  title={Over-parameterized Model Optimization with Polyak-$\{$$\backslash$L$\}$ ojasiewicz Condition},
  author={Chen, Yixuan and Shi, Yubin and Dong, Mingzhi and Yang, Xiaochen and Li, Dongsheng and Wang, Yujiang and Dick, Robert P and Lv, Qin and Zhao, Yingying and Yang, Fan and Gu, Ning and Shang, Li},
  booktitle={The Eleventh International Conference on Learning Representations},
  year={2023}
}

@inproceedings{yu2018nisp,
  title={Nisp: Pruning networks using neuron importance score propagation},
  author={Yu, Ruichi and Li, Ang and Chen, Chun-Fu and Lai, Jui-Hsin and Morariu, Vlad I and Han, Xintong and Gao, Mingfei and Lin, Ching-Yung and Davis, Larry S},
  booktitle={Proceedings of the IEEE conference on computer vision and pattern recognition},
  pages={9194--9203},
  year={2018}
}

@inproceedings{goel2020survey,
  title={A survey of methods for low-power deep learning and computer vision},
  author={Goel, Abhinav and Tung, Caleb and Lu, Yung-Hsiang and Thiruvathukal, George K},
  booktitle={2020 IEEE 6th World Forum on Internet of Things (WF-IoT)},
  pages={1--6},
  year={2020},
  organization={IEEE}
}

@article{vadera2022methods,
  title={Methods for pruning deep neural networks},
  author={Vadera, Sunil and Ameen, Salem},
  journal={IEEE Access},
  volume={10},
  pages={63280--63300},
  year={2022},
  publisher={IEEE}
}

@article{he2023structured,
  title={Structured Pruning for Deep Convolutional Neural Networks: A survey},
  author={He, Yang and Xiao, Lingao},
  journal={arXiv preprint arXiv:2303.00566},
  year={2023}
}

@inproceedings{baker2016designing,
  title={Designing Neural Network Architectures using Reinforcement Learning},
  author={Baker, Bowen and Gupta, Otkrist and Naik, Nikhil and Raskar, Ramesh},
  booktitle={International Conference on Learning Representations},
  year={2017}
}

@inproceedings{zoph2016neural,
  title={Neural Architecture Search with Reinforcement Learning},
  author={Zoph, Barret and Le, Quoc},
  booktitle={International Conference on Learning Representations},
  year={2017}
}

@article{hoefler2021sparsity,
  title={Sparsity in deep learning: Pruning and growth for efficient inference and training in neural networks},
  author={Hoefler, Torsten and Alistarh, Dan and Ben-Nun, Tal and Dryden, Nikoli and Peste, Alexandra},
  journal={The Journal of Machine Learning Research},
  volume={22},
  number={1},
  pages={10882--11005},
  year={2021},
  publisher={JMLRORG}
}

@article{lebedev2018speeding,
  title={Speeding-up convolutional neural networks: A survey},
  author={Lebedev, Vadim and Lempitsky, Victor},
  journal={Bulletin of the Polish Academy of Sciences. Technical Sciences},
  volume={66},
  number={6},
  pages={799--811},
  year={2018},
  publisher={Polska Akademia Nauk. Czytelnia Czasopism PAN}
}

@inproceedings{wang2019eigendamage,
  title={Eigendamage: Structured pruning in the kronecker-factored eigenbasis},
  author={Wang, Chaoqi and Grosse, Roger and Fidler, Sanja and Zhang, Guodong},
  booktitle={International conference on machine learning},
  pages={6566--6575},
  year={2019},
  organization={PMLR}
}

@inproceedings{nonnenmacher2021sosp,
  title={SOSP: Efficiently Capturing Global Correlations by Second-Order Structured Pruning},
  author={Nonnenmacher, Manuel and Pfeil, Thomas and Steinwart, Ingo and Reeb, David},
  booktitle={International Conference on Learning Representations},
  year={2021}
}

@inproceedings{molchanov2019importance,
  title={Importance estimation for neural network pruning},
  author={Molchanov, Pavlo and Mallya, Arun and Tyree, Stephen and Frosio, Iuri and Kautz, Jan},
  booktitle={Proceedings of the IEEE/CVF conference on computer vision and pattern recognition},
  pages={11264--11272},
  year={2019}
}

@inproceedings{peng2019collaborative,
  title={Collaborative channel pruning for deep networks},
  author={Peng, Hanyu and Wu, Jiaxiang and Chen, Shifeng and Huang, Junzhou},
  booktitle={International Conference on Machine Learning},
  pages={5113--5122},
  year={2019},
  organization={PMLR}
}

@inproceedings{liu2021group,
  title={Group fisher pruning for practical network compression},
  author={Liu, Liyang and Zhang, Shilong and Kuang, Zhanghui and Zhou, Aojun and Xue, Jing-Hao and Wang, Xinjiang and Chen, Yimin and Yang, Wenming and Liao, Qingmin and Zhang, Wayne},
  booktitle={International Conference on Machine Learning},
  pages={7021--7032},
  year={2021},
  organization={PMLR}
}

@inproceedings{han2015deep,
  title={Deep compression: Compressing deep neural networks with pruning, trained quantization and huffman coding},
  author={Han, Song and Mao, Huizi and Dally, William J},
  booktitle={International Conference on Learning Representations},
  year={2016}
}

@inproceedings{redmon2016you,
  title={You only look once: Unified, real-time object detection},
  author={Redmon, Joseph and Divvala, Santosh and Girshick, Ross and Farhadi, Ali},
  booktitle={Proceedings of the IEEE conference on computer vision and pattern recognition},
  pages={779--788},
  year={2016}
}

@article{minaee2021image,
  title={Image segmentation using deep learning: A survey},
  author={Minaee, Shervin and Boykov, Yuri and Porikli, Fatih and Plaza, Antonio and Kehtarnavaz, Nasser and Terzopoulos, Demetri},
  journal={IEEE transactions on pattern analysis and machine intelligence},
  volume={44},
  number={7},
  pages={3523--3542},
  year={2021},
  publisher={IEEE}
}

@inproceedings{jiang2022channel,
  title={On the Channel Pruning using Graph Convolution Network for Convolutional Neural Network Acceleration.},
  author={Jiang, Di and Cao, Yuan and Yang, Qiang},
  booktitle={IJCAI},
  pages={3107--3113},
  year={2022}
}

@article{guan2022dais,
  title={Dais: Automatic channel pruning via differentiable annealing indicator search},
  author={Guan, Yushuo and Liu, Ning and Zhao, Pengyu and Che, Zhengping and Bian, Kaigui and Wang, Yanzhi and Tang, Jian},
  journal={IEEE Transactions on Neural Networks and Learning Systems},
  year={2022},
  publisher={IEEE}
}

@article{tukan2022pruning,
  title={Pruning neural networks via coresets and convex geometry: Towards no assumptions},
  author={Tukan, Murad and Mualem, Loay and Maalouf, Alaa},
  journal={Advances in Neural Information Processing Systems},
  volume={35},
  pages={38003--38019},
  year={2022}
}

@inproceedings{liebenweinprovable,
  title={Provable Filter Pruning for Efficient Neural Networks},
  author={Liebenwein, Lucas and Baykal, Cenk and Lang, Harry and Feldman, Dan and Rus, Daniela},
  booktitle={International Conference on Learning Representations},
  year={2019}
}

@article{mussay2021data,
  title={Data-independent structured pruning of neural networks via coresets},
  author={Mussay, Ben and Feldman, Dan and Zhou, Samson and Braverman, Vladimir and Osadchy, Margarita},
  journal={IEEE Transactions on Neural Networks and Learning Systems},
  volume={33},
  number={12},
  pages={7829--7841},
  year={2021},
  publisher={IEEE}
}

@misc{v2023incontextabilitytransferquestion,
      title={In-Context Ability Transfer for Question Decomposition in Complex QA}, 
      author={Venktesh V and Sourangshu Bhattacharya and Avishek Anand},
      year={2023},
      eprint={2310.18371},
      archivePrefix={arXiv},
      primaryClass={cs.CL},
      url={https://arxiv.org/abs/2310.18371}, 
}

@inproceedings{zhang-etal-2022-active,
    title = "Active Example Selection for In-Context Learning",
    author = "Zhang, Yiming  and
      Feng, Shi  and
      Tan, Chenhao",
    editor = "Goldberg, Yoav  and
      Kozareva, Zornitsa  and
      Zhang, Yue",
    booktitle = "Proceedings of the 2022 Conference on Empirical Methods in Natural Language Processing",
    year = "2022"
}

@inproceedings{few_shot,
 author = {Brown, Tom and Mann, Benjamin and Ryder, Nick and Subbiah, Melanie and Kaplan, Jared D and Dhariwal, Prafulla and Neelakantan, Arvind and Shyam, Pranav and Sastry, Girish and Askell, Amanda and Agarwal, Sandhini and Herbert-Voss, Ariel and Krueger, Gretchen and Henighan, Tom and Child, Rewon and Ramesh, Aditya and Ziegler, Daniel and Wu, Jeffrey and Winter, Clemens and Hesse, Chris and Chen, Mark and Sigler, Eric and Litwin, Mateusz and Gray, Scott and Chess, Benjamin and Clark, Jack and Berner, Christopher and McCandlish, Sam and Radford, Alec and Sutskever, Ilya and Amodei, Dario},
 booktitle = {Advances in Neural Information Processing Systems},
 title = {Language Models are Few-Shot Learners},
 year = {2020}
}

@misc{cobbe2021training,
      title={Training Verifiers to Solve Math Word Problems}, 
      author={Karl Cobbe and Vineet Kosaraju and Mohammad Bavarian and Mark Chen and Heewoo Jun and Lukasz Kaiser and Matthias Plappert and Jerry Tworek and Jacob Hilton and Reiichiro Nakano and Christopher Hesse and John Schulman},
      year={2021},
      eprint={2110.14168},
      archivePrefix={arXiv},
      primaryClass={cs.LG}
}

@inproceedings{chiang-chen-2019-semantically,
    title = "Semantically-Aligned Equation Generation for Solving and Reasoning Math Word Problems",
    author = "Chiang, Ting-Rui  and
      Chen, Yun-Nung",
    booktitle = "Proceedings of the 2019 Conference of the North {A}merican Chapter of the Association for Computational Linguistics: Human Language Technologies, Volume 1 (Long and Short Papers)",
    year = "2019",
}

@article{geva2021did,
  title={Did aristotle use a laptop? a question answering benchmark with implicit reasoning strategies},
  author={Geva, Mor and Khashabi, Daniel and Segal, Elad and Khot, Tushar and Roth, Dan and Berant, Jonathan},
  journal={Transactions of the Association for Computational Linguistics},
  volume={9},
  pages={346--361},
  year={2021},
  publisher={MIT Press One Rogers Street, Cambridge, MA 02142-1209, USA journals-info~…}
}

@article{xie2021explanation,
  title={An explanation of in-context learning as implicit bayesian inference},
  author={Xie, Sang Michael and Raghunathan, Aditi and Liang, Percy and Ma, Tengyu},
  journal={arXiv preprint arXiv:2111.02080},
  year={2021}
}

@inproceedings{zhang2021explain,
  title={Explain and predict, and then predict again},
  author={Zhang, Zijian and Rudra, Koustav and Anand, Avishek},
  booktitle={Proceedings of the 14th ACM international conference on web search and data mining},
  pages={418--426},
  year={2021}
}

@article{anand2022explainable,
  title={Explainable information retrieval: A survey},
  author={Anand, Avishek and Lyu, Lijun and Idahl, Maximilian and Wang, Yumeng and Wallat, Jonas and Zhang, Zijian},
  journal={arXiv preprint arXiv:2211.02405},
  year={2022}
}

@inproceedings{venktesh2024quantemp,
  title={QuanTemp: A real-world open-domain benchmark for fact-checking numerical claims},
  author={Venktesh, V and Anand, Abhijit and Anand, Avishek and Setty, Vinay},
  booktitle={47th International ACM SIGIR Conference on Research and Development in Information Retrieval, SIGIR 2024},
  pages={650--660},
  year={2024},
  organization={Association for Computing Machinery (ACM)}
}

@article{v2024dexter,
  title={DEXTER: A Benchmark for open-domain Complex Question Answering using LLMs},
  author={V, Venktesh and Prabhu, Deepali and Anand, Avishek},
  journal={arXiv preprint arXiv:2406.17158},
  year={2024}
}

@inproceedings{purohit2024explora,
  title={EXPLORA: Efficient Exemplar Subset Selection for Complex Reasoning},
  author={Purohit, Kiran and Venktesh, V and Devalla, Raghuram and Yerragorla, Krishna and Bhattacharya, Sourangshu and Anand, Avishek},
  booktitle={Proceedings of the 2024 Conference on Empirical Methods in Natural Language Processing},
  year={2024}
}

@inproceedings{grotov2016online,
  title={Online learning to rank for information retrieval: Sigir 2016 tutorial},
  author={Grotov, Artem and De Rijke, Maarten},
  booktitle={Proceedings of the 39th International ACM SIGIR conference on Research and Development in Information Retrieval},
  pages={1215--1218},
  year={2016}
}

@inproceedings{diao-etal-2024-active,
    title = "Active Prompting with Chain-of-Thought for Large Language Models",
    author = "Diao, Shizhe  and
      Wang, Pengcheng  and
      Lin, Yong  and
      Pan, Rui  and
      Liu, Xiang  and
      Zhang, Tong",
    booktitle = "Proceedings of the 62nd Annual Meeting of the Association for Computational Linguistics (Volume 1: Long Papers)",
    year = "2024"
}

@inproceedings{zoghi2017online,
  title={Online learning to rank in stochastic click models},
  author={Zoghi, Masrour and Tunys, Tomas and Ghavamzadeh, Mohammad and Kveton, Branislav and Szepesvari, Csaba and Wen, Zheng},
  booktitle={International conference on machine learning},
  pages={4199--4208},
  year={2017},
  organization={PMLR}
}

@inproceedings{li2019onlineltrs,
  title={Online learning to rank with features},
  author={Li, Shuai and Lattimore, Tor and Szepesv{\'a}ri, Csaba},
  booktitle={International Conference on Machine Learning},
  pages={3856--3865},
  year={2019},
  organization={PMLR}
}

@misc{réda2021topm,
      title={Top-m identification for linear bandits}, 
      author={Clémence Réda and Emilie Kaufmann and Andrée Delahaye-Duriez},
      year={2021},
      eprint={2103.10070},
      archivePrefix={arXiv},
      primaryClass={cs.LG}
}

@misc{fiez2019sequentialexperimentaldesigntransductive,
      title={Sequential Experimental Design for Transductive Linear Bandits}, 
      author={Tanner Fiez and Lalit Jain and Kevin Jamieson and Lillian Ratliff},
      year={2019},
      eprint={1906.08399},
      archivePrefix={arXiv},
      primaryClass={stat.ML},
      url={https://arxiv.org/abs/1906.08399}, 
}

@misc{li2023optimalexplorationharderthompson,
      title={Optimal Exploration is no harder than Thompson Sampling}, 
      author={Zhaoqi Li and Kevin Jamieson and Lalit Jain},
      year={2023},
      eprint={2310.06069},
      archivePrefix={arXiv},
      primaryClass={stat.ML},
      url={https://arxiv.org/abs/2310.06069}, 
}

@article{jedra2020optimal,
  title={Optimal best-arm identification in linear bandits},
  author={Jedra, Yassir and Proutiere, Alexandre},
  journal={Advances in Neural Information Processing Systems},
  volume={33},
  pages={10007--10017},
  year={2020}
}

@inproceedings{reda2021top,
  title={Top-m identification for linear bandits},
  author={R{\'e}da, Cl{\'e}mence and Kaufmann, Emilie and Delahaye-Duriez, Andr{\'e}e},
  booktitle={International Conference on Artificial Intelligence and Statistics},
  pages={1108--1116},
  year={2021},
  organization={PMLR}
}

@inproceedings{kalyanakrishnan2010efficient,
  title={Efficient selection of multiple bandit arms: Theory and practice.},
  author={Kalyanakrishnan, Shivaram and Stone, Peter},
  booktitle={ICML},
  volume={10},
  pages={511--518},
  year={2010}
}

@inproceedings{kalyanakrishnan2012pac,
  title={PAC subset selection in stochastic multi-armed bandits.},
  author={Kalyanakrishnan, Shivaram and Tewari, Ambuj and Auer, Peter and Stone, Peter},
  booktitle = "International Conference on Machine Learning (ICML)",
  year={2012}
}

@misc{kojima2023large,
      title={Large Language Models are Zero-Shot Reasoners}, 
      author={Takeshi Kojima and Shixiang Shane Gu and Machel Reid and Yutaka Matsuo and Yusuke Iwasawa},
      year={2023},
      eprint={2205.11916},
      archivePrefix={arXiv},
      primaryClass={cs.CL}
}

@misc{gim2024promptcachemodularattention,
      title={Prompt Cache: Modular Attention Reuse for Low-Latency Inference}, 
      author={In Gim and Guojun Chen and Seung-seob Lee and Nikhil Sarda and Anurag Khandelwal and Lin Zhong},
      year={2024},
      eprint={2311.04934},
      archivePrefix={arXiv},
      primaryClass={cs.CL},
      url={https://arxiv.org/abs/2311.04934}, 
}

@misc{zhang2023trainedtransformerslearnlinear,
      title={Trained Transformers Learn Linear Models In-Context}, 
      author={Ruiqi Zhang and Spencer Frei and Peter L. Bartlett},
      year={2023},
      eprint={2306.09927},
      archivePrefix={arXiv},
      primaryClass={stat.ML},
      url={https://arxiv.org/abs/2306.09927}, 
}

@inproceedings{
xiong2024dqlore,
title={{DQ}-LoRe: Dual Queries with Low Rank Approximation Re-ranking for In-Context Learning},
author={Jing Xiong and Zixuan Li and Chuanyang Zheng and Zhijiang Guo and Yichun Yin and Enze Xie and Zhicheng YANG and Qingxing Cao and Haiming Wang and Xiongwei Han and Jing Tang and Chengming Li and Xiaodan Liang},
booktitle={The Twelfth International Conference on Learning Representations},
year={2024}
}

@misc{zhao2021calibrate,
      title={Calibrate Before Use: Improving Few-Shot Performance of Language Models}, 
      author={Tony Z. Zhao and Eric Wallace and Shi Feng and Dan Klein and Sameer Singh},
      year={2021},
      eprint={2102.09690},
      archivePrefix={arXiv},
      primaryClass={cs.CL}
}

@misc{guo2022deepcore,
      title={DeepCore: A Comprehensive Library for Coreset Selection in Deep Learning}, 
      author={Chengcheng Guo and Bo Zhao and Yanbing Bai},
      year={2022},
      eprint={2204.08499},
      archivePrefix={arXiv},
      primaryClass={cs.LG}
}

@misc{tonglet2023seer,
      title={SEER : A Knapsack approach to Exemplar Selection for In-Context HybridQA}, 
      author={Jonathan Tonglet and Manon Reusens and Philipp Borchert and Bart Baesens},
      year={2023},
      eprint={2310.06675},
      archivePrefix={arXiv},
      primaryClass={cs.CL}
}

@inproceedings{lu-etal-2022-fantastically,
    title = "Fantastically Ordered Prompts and Where to Find Them: Overcoming Few-Shot Prompt Order Sensitivity",
    author = "Lu, Yao  and
      Bartolo, Max  and
      Moore, Alastair  and
      Riedel, Sebastian  and
      Stenetorp, Pontus",
    booktitle = "Proceedings of the 60th Annual Meeting of the Association for Computational Linguistics (Volume 1: Long Papers)",
    year = "2022",
}

@misc{ye2023compositional,
      title={Compositional Exemplars for In-context Learning}, 
      author={Jiacheng Ye and Zhiyong Wu and Jiangtao Feng and Tao Yu and Lingpeng Kong},
      year={2023},
      eprint={2302.05698},
      archivePrefix={arXiv},
      primaryClass={cs.CL}
}

@misc{wang2023survey,
      title={A Survey on Table-and-Text HybridQA: Concepts, Methods, Challenges and Future Directions}, 
      author={Dingzirui Wang and Longxu Dou and Wanxiang Che},
      year={2023},
      eprint={2212.13465},
      archivePrefix={arXiv},
      primaryClass={cs.CL}
}

@inproceedings{rubin-etal-2022-learning,
    title = "Learning To Retrieve Prompts for In-Context Learning",
    author = "Rubin, Ohad  and
      Herzig, Jonathan  and
      Berant, Jonathan",
    booktitle = "Proceedings of the 2022 Conference of the North American Chapter of the Association for Computational Linguistics: Human Language Technologies",
    year = "2022"
}

@inproceedings{ye-etal-2023-complementary,
    title = "Complementary Explanations for Effective In-Context Learning",
    author = "Ye, Xi  and
      Iyer, Srinivasan  and
      Celikyilmaz, Asli  and
      Stoyanov, Veselin  and
      Durrett, Greg  and
      Pasunuru, Ramakanth",
    booktitle = "Findings of the Association for Computational Linguistics: ACL 2023",
    year = "2023",
}

@inproceedings{
zhang2023automatic,
title={Automatic Chain of Thought Prompting in Large Language Models},
author={Zhuosheng Zhang and Aston Zhang and Mu Li and Alex Smola},
booktitle={The Eleventh International Conference on Learning Representations },
year={2023},
url={https://openreview.net/forum?id=5NTt8GFjUHkr}
}

@misc{su2022selective,
      title={Selective Annotation Makes Language Models Better Few-Shot Learners}, 
      author={Hongjin Su and Jungo Kasai and Chen Henry Wu and Weijia Shi and Tianlu Wang and Jiayi Xin and Rui Zhang and Mari Ostendorf and Luke Zettlemoyer and Noah A. Smith and Tao Yu},
      year={2022},
      eprint={2209.01975},
      archivePrefix={arXiv},
      primaryClass={cs.CL}
}

@misc{wei2022emergent,
      title={Emergent Abilities of Large Language Models}, 
      author={Jason Wei and Yi Tay and Rishi Bommasani and Colin Raffel and Barret Zoph and Sebastian Borgeaud and Dani Yogatama and Maarten Bosma and Denny Zhou and Donald Metzler and Ed H. Chi and Tatsunori Hashimoto and Oriol Vinyals and Percy Liang and Jeff Dean and William Fedus},
      year={2022},
      eprint={2206.07682},
      archivePrefix={arXiv},
      primaryClass={cs.CL}
}

@misc{cover_em,
      title={Knowledge-Aware Language Model Pretraining}, 
      author={Corby Rosset and Chenyan Xiong and Minh Phan and Xia Song and Paul Bennett and Saurabh Tiwary},
      year={2021},
      eprint={2007.00655},
      archivePrefix={arXiv},
      primaryClass={cs.CL}
}

@misc{roy2016solving,
      title={Solving General Arithmetic Word Problems}, 
      author={Subhro Roy and Dan Roth},
      year={2016},
      eprint={1608.01413},
      archivePrefix={arXiv},
      primaryClass={cs.CL}
}

@misc{strategy_qa,
      title={Did Aristotle Use a Laptop? A Question Answering Benchmark with Implicit Reasoning Strategies}, 
      author={Mor Geva and Daniel Khashabi and Elad Segal and Tushar Khot and Dan Roth and Jonathan Berant},
      year={2021},
      eprint={2101.02235},
      archivePrefix={arXiv},
      primaryClass={cs.CL}
}

@inproceedings{shin-etal-2020-autoprompt,
    title = "{A}uto{P}rompt: {E}liciting {K}nowledge from {L}anguage {M}odels with {A}utomatically {G}enerated {P}rompts",
    author = "Shin, Taylor  and
      Razeghi, Yasaman  and
      Logan IV, Robert L.  and
      Wallace, Eric  and
      Singh, Sameer",
    booktitle = "Proceedings of the 2020 Conference on Empirical Methods in Natural Language Processing (EMNLP)",
    year = "2020"
}

@misc{self_ask,
      title={Measuring and Narrowing the Compositionality Gap in Language Models}, 
      author={Ofir Press and Muru Zhang and Sewon Min and Ludwig Schmidt and Noah A. Smith and Mike Lewis},
      year={2023},
      eprint={2210.03350},
      archivePrefix={arXiv},
      primaryClass={cs.CL}
}

@misc{wei2023chainofthought,
      title={Chain-of-Thought Prompting Elicits Reasoning in Large Language Models}, 
      author={Jason Wei and Xuezhi Wang and Dale Schuurmans and Maarten Bosma and Brian Ichter and Fei Xia and Ed Chi and Quoc Le and Denny Zhou},
      year={2023},
      eprint={2201.11903},
      archivePrefix={arXiv},
      primaryClass={cs.CL}
}

@inproceedings{2wikimultihopqa,
    title = "Constructing A Multi-hop {QA} Dataset for Comprehensive Evaluation of Reasoning Steps",
    author = "Ho, Xanh  and
      Duong Nguyen, Anh-Khoa  and
      Sugawara, Saku  and
      Aizawa, Akiko",
    booktitle = "Proceedings of the 28th International Conference on Computational Linguistics",
    year = "2020",
}

@inproceedings{
complex_cot,
title={Complexity-Based Prompting for Multi-step Reasoning},
author={Yao Fu and Hao Peng and Ashish Sabharwal and Peter Clark and Tushar Khot},
booktitle={The Eleventh International Conference on Learning Representations },
year={2023},
url={https://openreview.net/forum?id=yf1icZHC-l9}
}

@inproceedings{wang-etal-2023-plan,
    title = "Plan-and-Solve Prompting: Improving Zero-Shot Chain-of-Thought Reasoning by Large Language Models",
    author = "Wang, Lei  and
      Xu, Wanyu  and
      Lan, Yihuai  and
      Hu, Zhiqiang  and
      Lan, Yunshi  and
      Lee, Roy Ka-Wei  and
      Lim, Ee-Peng",
    booktitle = "Proceedings of the 61st Annual Meeting of the Association for Computational Linguistics (Volume 1: Long Papers)",
    year = "2023"
}

@misc{lu2023dynamic,
      title={Dynamic Prompt Learning via Policy Gradient for Semi-structured Mathematical Reasoning}, 
      author={Pan Lu and Liang Qiu and Kai-Wei Chang and Ying Nian Wu and Song-Chun Zhu and Tanmay Rajpurohit and Peter Clark and Ashwin Kalyan},
      year={2023},
      eprint={2209.14610},
      archivePrefix={arXiv},
      primaryClass={cs.LG}
}

@misc{chen2022program,
      title={Program of Thoughts Prompting: Disentangling Computation from Reasoning for Numerical Reasoning Tasks}, 
      author={Wenhu Chen and Xueguang Ma and Xinyi Wang and William W. Cohen},
      year={2022},
      eprint={2211.12588},
      archivePrefix={arXiv},
      primaryClass={cs.CL}
}

@misc{chen2022finqa,
      title={FinQA: A Dataset of Numerical Reasoning over Financial Data}, 
      author={Zhiyu Chen and Wenhu Chen and Charese Smiley and Sameena Shah and Iana Borova and Dylan Langdon and Reema Moussa and Matt Beane and Ting-Hao Huang and Bryan Routledge and William Yang Wang},
      year={2022},
      eprint={2109.00122},
      archivePrefix={arXiv},
      primaryClass={cs.CL}
}

@misc{yang2022tensor,
      title={Tensor Programs V: Tuning Large Neural Networks via Zero-Shot Hyperparameter Transfer}, 
      author={Greg Yang and Edward J. Hu and Igor Babuschkin and Szymon Sidor and Xiaodong Liu and David Farhi and Nick Ryder and Jakub Pachocki and Weizhu Chen and Jianfeng Gao},
      year={2022},
      eprint={2203.03466},
      archivePrefix={arXiv},
      primaryClass={cs.LG}
}

@misc{chang2023data,
      title={Data Curation Alone Can Stabilize In-context Learning}, 
      author={Ting-Yun Chang and Robin Jia},
      year={2023},
      eprint={2212.10378},
      archivePrefix={arXiv},
      primaryClass={cs.CL}
}

@inproceedings{aqua_rat,
    title = "Program Induction by Rationale Generation: Learning to Solve and Explain Algebraic Word Problems",
    author = "Ling, Wang  and
      Yogatama, Dani  and
      Dyer, Chris  and
      Blunsom, Phil",
    booktitle = "Proceedings of the 55th Annual Meeting of the Association for Computational Linguistics (Volume 1: Long Papers)",
    year = "2017",
}

@misc{roy2022question:book,
  title={Question answering for the curated web: Tasks and methods in qa over knowledge bases and text collections},
  author={Roy, Rishiraj Saha and Anand, Avishek},
  year={2022},
  publisher={Springer Nature}
}

@inproceedings{li2023finding,
  title={Finding Support Examples for In-Context Learning},
  author={Li, Xiaonan and Qiu, Xipeng},
  booktitle={The 2023 Conference on Empirical Methods in Natural Language Processing},
  year={2023}
}

@inproceedings{wang2022self,
  title={Self-Consistency Improves Chain of Thought Reasoning in Language Models},
  author={Wang, Xuezhi and Wei, Jason and Schuurmans, Dale and Le, Quoc V and Chi, Ed H and Narang, Sharan and Chowdhery, Aakanksha and Zhou, Denny},
  booktitle={The Eleventh International Conference on Learning Representations},
  year={2023}
}

@article{xu2024misconfidence,
  title={Misconfidence-based demonstration selection for llm in-context learning},
  author={Xu, Shangqing and Zhang, Chao},
  journal={arXiv preprint arXiv:2401.06301},
  year={2024}
}

@inproceedings{chaudhuri2019pac,
  title={PAC identification of many good arms in stochastic multi-armed bandits},
  author={Chaudhuri, Arghya Roy and Kalyanakrishnan, Shivaram},
  booktitle={International Conference on Machine Learning},
  pages={991--1000},
  year={2019},
  organization={PMLR}
}

@article{abbasi2011improved,
  title={Improved algorithms for linear stochastic bandits},
  author={Abbasi-Yadkori, Yasin and P{\'a}l, D{\'a}vid and Szepesv{\'a}ri, Csaba},
  journal={Advances in neural information processing systems},
  volume={24},
  year={2011}
}

@book{lattimore2020bandit,
  title={Bandit algorithms},
  author={Lattimore, Tor and Szepesv{\'a}ri, Csaba},
  year={2020},
  publisher={Cambridge University Press}
}

@inproceedings{UgapE,
 author = {Gabillon, Victor and Ghavamzadeh, Mohammad and Lazaric, Alessandro},
 booktitle = {Advances in Neural Information Processing Systems},
 editor = {F. Pereira and C.J. Burges and L. Bottou and K.Q. Weinberger},
 pages = {},
 publisher = {Curran Associates, Inc.},
 title = {Best Arm Identification: A Unified Approach to Fixed Budget and Fixed Confidence},
 url = {https://proceedings.neurips.cc/paper_files/paper/2012/file/8b0d268963dd0cfb808aac48a549829f-Paper.pdf},
 volume = {25},
 year = {2012}
}

@InProceedings{pmlr-v54-chen17a,
  title = 	 {{Nearly Instance Optimal Sample Complexity Bounds for Top-k Arm Selection}},
  author = 	 {Chen, Lijie and Li, Jian and Qiao, Mingda},
  booktitle = 	 {Proceedings of the 20th International Conference on Artificial Intelligence and Statistics},
  pages = 	 {101--110},
  year = 	 {2017},
  editor = 	 {Singh, Aarti and Zhu, Jerry},
  volume = 	 {54},
  series = 	 {Proceedings of Machine Learning Research},
  month = 	 {20--22 Apr},
  publisher =    {PMLR},
  url = 	 {https://proceedings.mlr.press/v54/chen17a.html}
}

@InProceedings{pmlr-v30-Kaufmann13,
  title = 	 {Information Complexity in Bandit Subset Selection},
  author = 	 {Kaufmann, Emilie and Kalyanakrishnan, Shivaram},
  booktitle = 	 {Proceedings of the 26th Annual Conference on Learning Theory},
  pages = 	 {228--251},
  year = 	 {2013},
  editor = 	 {Shalev-Shwartz, Shai and Steinwart, Ingo},
  volume = 	 {30},
  series = 	 {Proceedings of Machine Learning Research},
  address = 	 {Princeton, NJ, USA},
  month = 	 {12--14 Jun},
  publisher =    {PMLR},
  url = 	 {https://proceedings.mlr.press/v30/Kaufmann13.html}
}

@InProceedings{pmlr-v28-bubeck13,
  title = 	 {Multiple Identifications in Multi-Armed Bandits},
  author = 	 {Bubeck, Séebastian and Wang, Tengyao and Viswanathan, Nitin},
  booktitle = 	 {Proceedings of the 30th International Conference on Machine Learning},
  pages = 	 {258--265},
  year = 	 {2013},
  editor = 	 {Dasgupta, Sanjoy and McAllester, David},
  volume = 	 {28},
  series = 	 {Proceedings of Machine Learning Research},
  address = 	 {Atlanta, Georgia, USA},
  month = 	 {17--19 Jun},
  publisher =    {PMLR},
  url = 	 {https://proceedings.mlr.press/v28/bubeck13.html}
}

@inproceedings{xu2018fully,
  title={A fully adaptive algorithm for pure exploration in linear bandits},
  author={Xu, Liyuan and Honda, Junya and Sugiyama, Masashi},
  booktitle={International Conference on Artificial Intelligence and Statistics},
  pages={843--851},
  year={2018},
  organization={PMLR}
}

@InProceedings{pmlr-v119-degenne20a,
  title = 	 {Gamification of Pure Exploration for Linear Bandits},
  author =       {Degenne, R{\'e}my and Menard, Pierre and Shang, Xuedong and Valko, Michal},
  booktitle = 	 {Proceedings of the 37th International Conference on Machine Learning},
  pages = 	 {2432--2442},
  year = 	 {2020},
  editor = 	 {III, Hal Daumé and Singh, Aarti},
  volume = 	 {119},
  series = 	 {Proceedings of Machine Learning Research},
  month = 	 {13--18 Jul},
  publisher =    {PMLR},
  url = 	 {https://proceedings.mlr.press/v119/degenne20a.html}
}

@article{guyon2003introduction,
  title={An introduction to variable and feature selection},
  author={Guyon, Isabelle and Elisseeff, Andr{\'e}},
  journal={Journal of machine learning research},
  volume={3},
  number={Mar},
  pages={1157--1182},
  year={2003}
}

@article{borodin2009determinantal,
  title={Determinantal point processes},
  author={Borodin, Alexei},
  journal={arXiv preprint arXiv:0911.1153},
  year={2009}
}

@article{gillenwater2014expectation,
  title={Expectation-maximization for learning determinantal point processes},
  author={Gillenwater, Jennifer A and Kulesza, Alex and Fox, Emily and Taskar, Ben},
  journal={Advances in Neural Information Processing Systems},
  volume={27},
  year={2014}
}

@inproceedings{kulesza2011k,
  title={k-dpps: Fixed-size determinantal point processes},
  author={Kulesza, Alex and Taskar, Ben},
  booktitle={Proceedings of the 28th International Conference on Machine Learning (ICML-11)},
  pages={1193--1200},
  year={2011}
}

@inproceedings{rdusseeun1987clustering,
  title={Clustering by means of medoids},
  author={Rdusseeun, LKPJ and Kaufman, P},
  booktitle={Proceedings of the statistical data analysis based on the L1 norm conference, neuchatel, switzerland},
  volume={31},
  pages={28},
  year={1987}
}

@article{lloyd1982least,
  title={Least squares quantization in PCM},
  author={Lloyd, Stuart},
  journal={IEEE transactions on information theory},
  volume={28},
  number={2},
  pages={129--137},
  year={1982},
  publisher={IEEE}
}

@book{farahani2009facility,
  title={Facility location: concepts, models, algorithms and case studies},
  author={Farahani, Reza Zanjirani and Hekmatfar, Masoud},
  year={2009},
  publisher={Springer Science \& Business Media}
}

@inproceedings{sener2018active,
  title={Active Learning for Convolutional Neural Networks: A Core-Set Approach},
  author={Sener, Ozan and Savarese, Silvio},
  booktitle={International Conference on Learning Representations},
  year={2018}
}

@inproceedings{sinha2020small,
  title={Small-gan: Speeding up gan training using core-sets},
  author={Sinha, Samarth and Zhang, Han and Goyal, Anirudh and Bengio, Yoshua and Larochelle, Hugo and Odena, Augustus},
  booktitle={International Conference on Machine Learning},
  pages={9005--9015},
  year={2020},
  organization={PMLR}
}

@article{frey2005mixture,
  title={Mixture modeling by affinity propagation},
  author={Frey, Brendan J and Dueck, Delbert},
  journal={Advances in neural information processing systems},
  volume={18},
  year={2005}
}

@inproceedings{givoni2011hierarchical,
  title={Hierarchical affinity propagation},
  author={Givoni, Inmar E and Chung, Clement and Frey, Brendan J},
  booktitle={Proceedings of the Twenty-Seventh Conference on Uncertainty in Artificial Intelligence},
  pages={238--246},
  year={2011}
}

@inproceedings{buchbinder2014submodular,
  title={Submodular maximization with cardinality constraints},
  author={Buchbinder, Niv and Feldman, Moran and Naor, Joseph and Schwartz, Roy},
  booktitle={Proceedings of the twenty-fifth annual ACM-SIAM symposium on Discrete algorithms},
  pages={1433--1452},
  year={2014},
  organization={SIAM}
}

@article{krause2008robust,
  title={Robust Submodular Observation Selection.},
  author={Krause, Andreas and McMahan, H Brendan and Guestrin, Carlos and Gupta, Anupam},
  journal={Journal of Machine Learning Research},
  volume={9},
  number={12},
  year={2008}
}

@inproceedings{wei2014submodular,
  title={Submodular subset selection for large-scale speech training data},
  author={Wei, Kai and Liu, Yuzong and Kirchhoff, Katrin and Bartels, Chris and Bilmes, Jeff},
  booktitle={2014 IEEE International Conference on Acoustics, Speech and Signal Processing (ICASSP)},
  pages={3311--3315},
  year={2014},
  organization={IEEE}
}

@inproceedings{lin2009graph,
  title={Graph-based submodular selection for extractive summarization},
  author={Lin, Hui and Bilmes, Jeff and Xie, Shasha},
  booktitle={2009 IEEE Workshop on Automatic Speech Recognition \& Understanding},
  pages={381--386},
  year={2009},
  organization={IEEE}
}

@article{li20131,
  title={A 1.488 approximation algorithm for the uncapacitated facility location problem},
  author={Li, Shi},
  journal={Information and Computation},
  volume={222},
  pages={45--58},
  year={2013},
  publisher={Elsevier}
}

@inproceedings{shmoys1997approximation,
  title={Approximation algorithms for facility location problems},
  author={Shmoys, David B and Tardos, {\'E}va and Aardal, Karen},
  booktitle={Proceedings of the twenty-ninth annual ACM symposium on Theory of computing},
  pages={265--274},
  year={1997}
}

@article{bachem2017practical,
  title={Practical coreset constructions for machine learning},
  author={Bachem, Olivier and Lucic, Mario and Krause, Andreas},
  journal={arXiv preprint arXiv:1703.06476},
  year={2017}
}

@article{feldman2011scalable,
  title={Scalable training of mixture models via coresets},
  author={Feldman, Dan and Faulkner, Matthew and Krause, Andreas},
  journal={Advances in neural information processing systems},
  volume={24},
  year={2011}
}

@inproceedings{feldman2010coresets,
  title={Coresets and sketches for high dimensional subspace approximation problems},
  author={Feldman, Dan and Monemizadeh, Morteza and Sohler, Christian and Woodruff, David P},
  booktitle={Proceedings of the twenty-first annual ACM-SIAM symposium on Discrete Algorithms},
  pages={630--649},
  year={2010},
  organization={SIAM}
}

@article{mirzasoleiman2020robustcoresets,
  title={Coresets for robust training of deep neural networks against noisy labels},
  author={Mirzasoleiman, Baharan and Cao, Kaidi and Leskovec, Jure},
  journal={Advances in Neural Information Processing Systems},
  volume={33},
  pages={11465--11477},
  year={2020}
}

@inproceedings{killamsetty2021glister,
  title={Glister: Generalization based data subset selection for efficient and robust learning},
  author={Killamsetty, Krishnateja and Sivasubramanian, Durga and Ramakrishnan, Ganesh and Iyer, Rishabh},
  booktitle={Proceedings of the AAAI conference on artificial intelligence},
  volume={35},
  pages={8110--8118},
  year={2021}
}

@article{iyer2013submodular,
  title={Submodular optimization with submodular cover and submodular knapsack constraints},
  author={Iyer, Rishabh K and Bilmes, Jeff A},
  journal={Advances in neural information processing systems},
  volume={26},
  year={2013}
}

@inproceedings{LUCB,
author = {Kalyanakrishnan, Shivaram and Tewari, Ambuj and Auer, Peter and Stone, Peter},
title = {PAC subset selection in stochastic multi-armed bandits},
year = {2012},
isbn = {9781450312851},
publisher = {Omnipress},
address = {Madison, WI, USA},
booktitle = {Proceedings of the 29th International Coference on International Conference on Machine Learning},
pages = {227–234},
numpages = {8},
location = {Edinburgh, Scotland},
series = {ICML'12}
}
\clearemptydoublepage

\normalsize \backmatter \singlespace

\chapter{Publications from the Thesis}

The publications are listed in reverse chronological order.

\begin{enumerate}

    \item {\bf Kiran Purohit*}, Venktesh V*, Sourangshu Bhattacharya, Avishek Anand. "Sample Efficient Demonstration Selection for In-Context Learning". International Conference on Machine Learning (ICML) 2025.
    
    \item {\bf Kiran Purohit}, Venktesh V, Raghuram Devalla, Krishna Yerragorla, Sourangshu Bhattacharya, Avishek Anand. "EXPLORA: Efficient Exemplar Subset Selection for Complex Reasoning". Empirical Methods in Natural Language Processing (EMNLP-main) 2024.

    \item {\bf Kiran Purohit}, Anurag Parvathgari, Sourangshu Bhattacharya. "A Greedy Hierarchical Approach to Whole-Network Filter-Pruning in CNNs". Transactions on Machine Learning Research (TMLR) 2024.

    \item {\bf Kiran Purohit}, Soumi Das, Sourangshu Bhattacharya, Santu Rana. "A Data-Driven Defense against Edge-case Model Poisoning Attacks on Federated Learning". European Conference on Artificial Intelligence (ECAI) 2024.

    \item {\bf Kiran Purohit}, Anurag Parvathgari, Soumi Das, Sourangshu Bhattacharya. "Accurate and Efficient Channel Pruning via Orthogonal Matching Pursuit". International Conference on AI-ML Systems (AIMLSystems) 2022.

\end{enumerate}
\clearemptydoublepage

\chapter{All Publications}

The following is a list of publications during my tenure as a student in IIT Kharagpur in reverse chronological order. 

\begin{enumerate}
    \item {\bf Kiran Purohit}, Ramasuri Narayanam, Soumyabrata Pal. "From Tokens to Steps: Verification-Aware Speculative Decoding for Efficient Multi-Step Reasoning". Association for Computational Linguistics (ACL-findings) 2026.

    \item {\bf Kiran Purohit*}, Venktesh V*, Sourangshu Bhattacharya, Avishek Anand. "Sample Efficient Demonstration Selection for In-Context Learning". International Conference on Machine Learning (ICML) 2025.
    
    \item {\bf Kiran Purohit}, Venktesh V, Raghuram Devalla, Krishna Yerragorla, Sourangshu Bhattacharya, Avishek Anand. "EXPLORA: Efficient Exemplar Subset Selection for Complex Reasoning". Empirical Methods in Natural Language Processing (EMNLP-main) 2024.

    \item {\bf Kiran Purohit}, Anurag Parvathgari, Sourangshu Bhattacharya. "A Greedy Hierarchical Approach to Whole-Network Filter-Pruning in CNNs". Transactions on Machine Learning Research (TMLR) 2024.

    \item {\bf Kiran Purohit}, Soumi Das, Sourangshu Bhattacharya, Santu Rana. "A Data-Driven Defense against Edge-case Model Poisoning Attacks on Federated Learning". European Conference on Artificial Intelligence (ECAI) 2024.

    \item {\bf Kiran Purohit}, Anurag Parvathgari, Soumi Das, Sourangshu Bhattacharya. "Accurate and Efficient Channel Pruning via Orthogonal Matching Pursuit". International Conference on AI-ML Systems (AIMLSystems) 2022.

\end{enumerate}
\clearemptydoublepage

\phantomsection \addcontentsline{toc}{chapter}{Index}
\renewcommand{\baselinestretch}{1} \small \normalsize

\end{document}